\documentclass[]{phai}

\usepackage{booktabs}
\usepackage{url}
\usepackage{graphicx}
\usepackage{amsmath}
\usepackage{amssymb}
\usepackage{xcolor}
\usepackage{colortbl}
\usepackage{multirow}
\usepackage{tabularx}
\usepackage{subcaption}
\usepackage{adjustbox}
\usepackage{xspace}
\usepackage{tikz}
\usetikzlibrary{arrows.meta,positioning,calc,fit}

\newcommand{\method}{AGT\xspace}
\newcommand{\dataset}{AmodalDrive\xspace}
\newcommand{\obs}{\mathcal{S}}   %
\newcommand{\unobs}{\mathcal{U}} %
\newcommand{\phbox}[3]{\tikz{\node[draw,fill=black!5,minimum width=#1,minimum height=#2,inner sep=2pt,font=\scriptsize,align=center]{#3};}}
\definecolor{stage1}{HTML}{0E9BC4}
\definecolor{stage2}{HTML}{7570B3}
\definecolor{stage3}{HTML}{D95F02}
\definecolor{stage4}{HTML}{E7298A}
\newcommand{\stage}[2]{\textcolor{stage#1}{\textbf{#2}}}

\title{AGT: Amodal 4D Reconstruction from Obstructed Driving Videos}

\author[1,*]{Bodong Bi}
\author[2,*]{Nuo Chen}
\author[3]{Hongyu Xu}
\author[2]{Xiaoqiang Kong}
\author[4]{Baoru Huang}
\author[4]{Anh Nguyen}
\author[2]{Yang Zhou}
\author[2,\dagger]{Zhiwen Fan}

\affiliation[1]{University of Michigan, Ann Arbor}
\affiliation[2]{Texas A\&M University}
\affiliation[3]{General Motors}
\affiliation[4]{University of Liverpool}

\contribution[*]{Equal contribution}
\contribution[\dagger]{Corresponding author}

\abstract{
With the recent advancement of 4D Gaussian Splatting (4DGS) reconstruction, autonomous driving policies are increasingly trained and evaluated in reconstructed simulation worlds. However, these reconstructions rely on clean, curated data from dedicated autonomous driving datasets, which limits their scale. In-the-wild driving videos are abundant on the web, but they carry no annotations and are obstructed by occluders, reflections and watermarks. To bridge this gap, we present \textbf{A}modal \textbf{G}aussian \textbf{T}ransformer (AGT), a feed-forward model for amodal 4D reconstruction. It reconstructs the full 4D scene from obstructed driving videos, including the parts that camera-attached occluders hide. As the camera moves, other frames observe part of each occluded region, and no input frame observes the rest. AGT therefore reconstructs the observed part from the input frames in a single forward pass and fills only the unobserved part with generative completion. To train and evaluate the model, we build AmodalDrive, a dataset synthesized from dashcam videos and curated driving datasets. Trained only on the Waymo part of AmodalDrive, AGT outperforms prior feed-forward and per-scene optimization methods by 3 dB in PSNR on its test split. It also transfers to other datasets without fine-tuning and to real in-the-wild driving videos. In closed-loop simulation, scenes reconstructed by AGT are more consistent with a clean reference world than those of the baseline method.
}

\date{\today}
\metadata[Code]{\url{https://github.com/phai-lab/AGT}}
\metadata[Project Page]{\url{https://agt4d.github.io/}}

\begin{document}

\maketitle

\begin{figure*}[!htb]
  \centering
  \includegraphics[width=\textwidth]{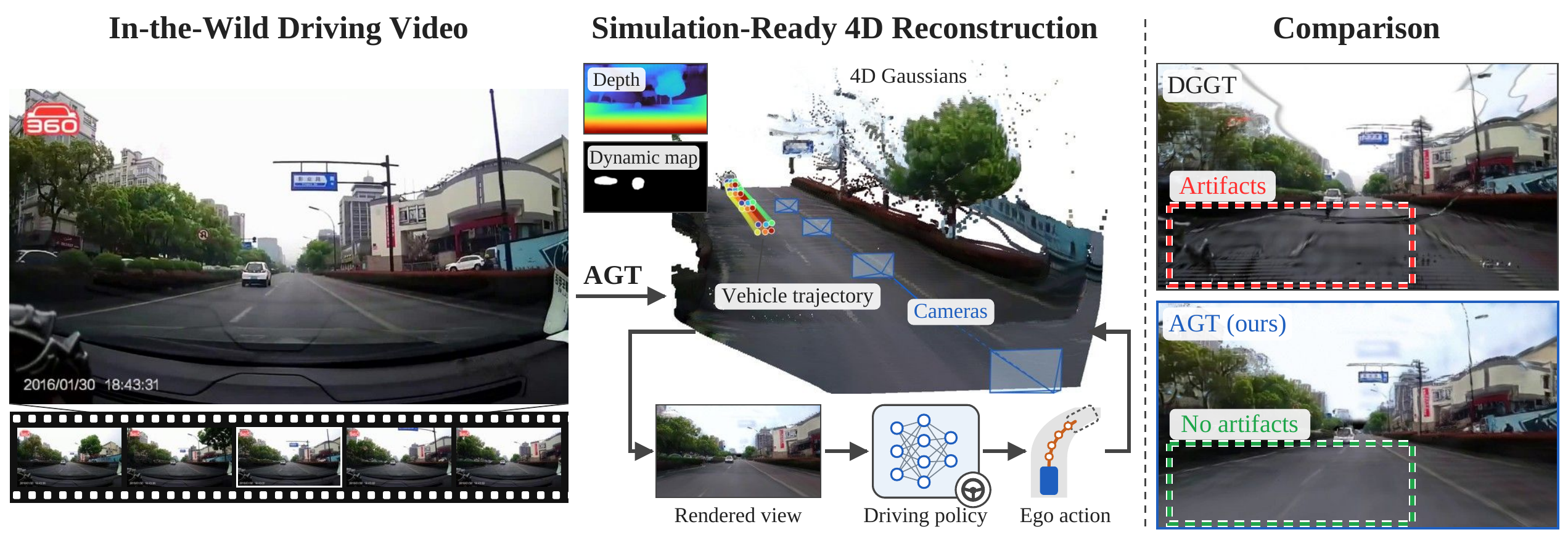}
  \caption{\textbf{\method} turns in-the-wild driving videos, which are obstructed by occluders, reflections and watermarks, into complete 4D Gaussian scenes, together with camera poses, depth, dynamic maps and motion. A single forward pass reconstructs the observed regions and leaves the unobserved regions empty. To make the scene ready for downstream closed-loop driving simulation, these regions are then filled by generative completion. The comparison on the right shows that the existing feed-forward method DGGT~\citep{chen2026dggt} leaves clear artifacts in the occluded region, while our result has none.}
  \label{fig:teaser}
\end{figure*}

\section{Introduction}
\label{sec:intro}

Empowered by recent advances in 3D and 4D Gaussian Splatting (3D/4DGS)~\citep{kerbl20233d,chen2026periodic,yang2024deformable,chen2025omnire,wu20244d,yan2024street,zhou2024drivinggaussian}, driving videos can now be reconstructed into photorealistic 4D scenes that can be rendered from free viewpoints. Recent feed-forward models~\citep{wang2025vggt,yang2025storm,chen2026dggt,huang2026instant,wang2024dust3r,chen2024mvsplat,lu2026drivingrecon} no longer require per-scene optimization and complete the reconstruction in a single forward pass. Built on these reconstructed scenes, autonomous driving policies are increasingly trained and evaluated in closed-loop simulation~\citep{nvidia2025alpasim,zhou2025hugsim,gao2026rad,yang2023unisim,10657387,NEURIPS2024_32768f7f}. However, almost all of these scenes are reconstructed from datasets collected by dedicated vehicle fleets~\citep{sun2020scalability,caesar2020nuscenes,wilson2023argoverse,physicalai_av,caesar2022nuplanclosedloopmlbasedplanning,9565009}. Such data is expensive to collect and covers limited regions and events. This limits the scale and diversity of reconstruction-based simulation.

In-the-wild driving videos on the web are a natural data source to overcome this limit: they are abundant and cover diverse regions, weather conditions and rare events~\citep{yu2020bdd100k,fang2024abductive,chen2026physics,liu2026openlongtail,ghosh2026dash2sim}. However, these videos carry no annotations, and their frames contain obstructions that are attached to the camera, such as the hood, the dashboard, windshield reflections and watermarks. Existing driving scene reconstruction methods, either per-scene optimization~\citep{kerbl20233d,chen2026periodic,yang2024deformable,chen2025omnire} or feed-forward~\citep{chen2026dggt,yang2025storm,lin2025depth,huang2026instant}, assume that every pixel shows the scene. Given such videos, the obstructions disturb the geometry estimation and are reconstructed as part of the scene, leading to severe degradation of the reconstructed scenes.

To bridge this gap, we present Amodal Gaussian Transformer (\method), a feed-forward model for amodal 4D reconstruction of driving scenes. As illustrated in \cref{fig:teaser}, it reconstructs the full 4D scene from obstructed driving videos, including the parts that camera-attached occluders hide. \method explicitly separates the whole input scene into observed regions and unobserved regions and treats them differently. It first recovers correct geometry under obstructed inputs, with masked attention and distillation from clean inputs. It then propagates observability across frames based on this geometry and reconstructs appearance only in the observed regions. The unobserved regions are filled by diffusion-based generative completion. For training and evaluation, we build \dataset: we separate real occluder layers from web-scale dashcam videos and composite them onto existing autonomous driving datasets, which yields pixel-aligned paired data. Through novel view synthesis on \dataset, reconstruction of real in-the-wild driving videos, and closed-loop simulation with recent driving policies, we demonstrate the effectiveness of \method. This study introduces these major contributions:
\begin{itemize}
\item We present \method, a feed-forward model for amodal 4D reconstruction from obstructed driving videos, which turns web-scale dashcam videos into a scalable data source for reconstruction-based simulation.
\item We build a scalable data curation pipeline that separates real occluder layers from internet dashcam videos and composites them onto clean driving scenes. With it, we obtain \dataset, a paired dataset and benchmark for amodal 4D reconstruction, built from about 1{,}200 real occluder layers and existing large-scale autonomous driving datasets.
\item Extensive experiments show that \method clearly outperforms existing feed-forward and per-scene optimization methods on \dataset and on real in-the-wild driving videos, and transfers to other datasets without fine-tuning. In closed-loop simulation with recent driving policies, its reconstructed scenes are also more consistent with a clean reference world than those of the baseline method.
\end{itemize}

\section{Related Work}
\label{sec:related}

\paragraph{Gaussian Splatting for Driving Scenes.} 3D Gaussian Splatting~\citep{kerbl20233d} represents a driving scene with explicit Gaussians and renders photorealistic images in real time. Per-scene optimization methods fit a separate set of Gaussians to each driving scene, and represent dynamic objects with periodic vibration, deformation fields or scene graphs~\citep{chen2026periodic,yang2024deformable,chen2025omnire}. These methods achieve high quality, but every scene has to be optimized on its own, and accurate camera poses are required. Feed-forward methods, such as STORM~\citep{yang2025storm}, DGGT~\citep{chen2026dggt} and Instant NuRec~\citep{huang2026instant}, replace the optimization with a single forward pass. These models are built on a Vision Transformer~\citep{dosovitskiy2020vit} or on geometry foundation models such as VGGT~\citep{wang2025vggt} and Depth Anything~3~\citep{lin2025depth}, and predict the Gaussian attributes directly. However, for driving scenes, both the per-scene and the feed-forward methods are developed and evaluated on data collected by dedicated vehicle fleets~\citep{sun2020scalability,caesar2020nuscenes,wilson2023argoverse}, and assume that every pixel shows the scene. In contrast, our feed-forward method handles obstructed driving video, where camera-attached occluders hide part of every frame.

\paragraph{Amodal and In-the-Wild Reconstruction.} Recent works have started to use web-scale driving videos for reconstruction and simulation. AGG~\citep{dong2026robust} optimizes a 4D Gaussian scene graph for each YouTube driving video, and focuses on correcting inaccurate pose and depth priors. Dash2Sim~\citep{ghosh2026dash2sim} recovers driving logs from dashcam videos for planner simulation. Neither of them handles the obstructions that are attached to the camera. DC-Gaussian~\citep{wang2024dc} and RIDE-Splat~\citep{hayes2026ride} jointly optimize a 3DGS scene and a camera-attached layer to remove reflections and small objects on the windshield. Similar self-supervised decompositions are also used to remove distractors in the scene and screen-space occlusions~\citep{wang2025desplat,overdulve2026ssa,9578784,10204699,kulhanek2024wildgaussians3dgaussiansplatting,10.1145/3727143}. These decomposition methods rely on parallax: scene content that moves with the camera may be absorbed into the layer~\citep{hayes2026ride,overdulve2026ssa}. They also require per-scene optimization and do not model dynamic objects. Amodal reconstruction recovers complete 3D content from occluded images or videos~\citep{wu2025amodal3r,qu2026deocc,doh2025occlusion}. These methods target single objects or humans, and rely on generative priors to produce the occluded part. In contrast, our method targets the whole 4D driving scene. It reconstructs the observed region in a single forward pass, and leaves only the regions that no frame observes to generative completion.

\section{The \dataset Dataset}
\label{sec:data}
\begin{figure}[!htbp]
\centering
\includegraphics[width=\linewidth]{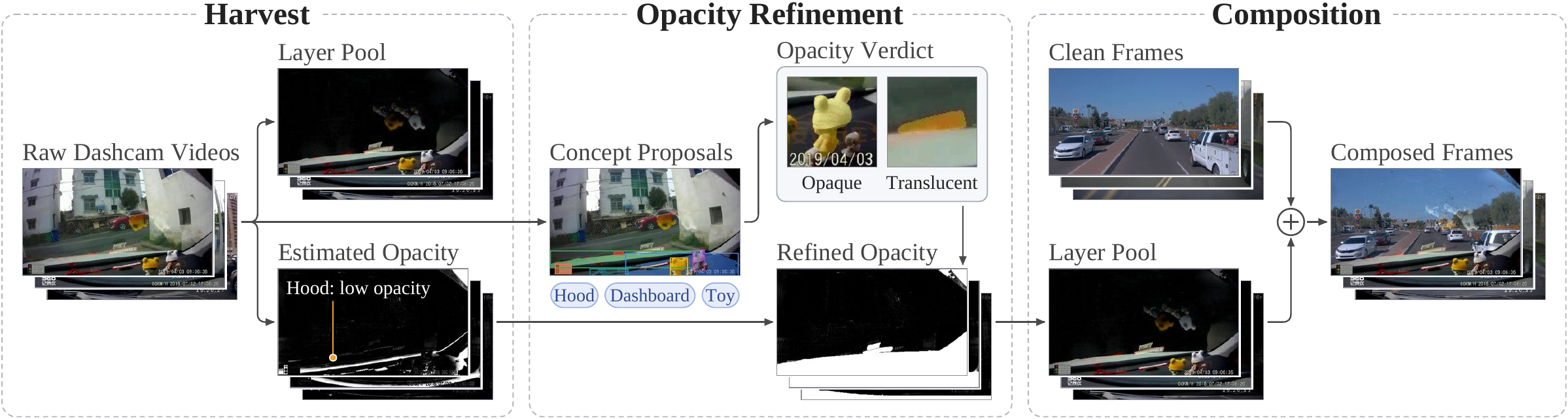}
\caption{\textbf{\dataset curation pipeline.} We collect a large number of dashcam videos from the internet, separate their occluder layers, refine the layer opacity, and composite them onto clean driving videos to obtain paired training data.}
\label{fig:data}
\end{figure}
\paragraph{Overview.} In-the-wild driving videos carry no camera poses, depth or clean targets, so they cannot be used for training directly. We therefore simulate them. As shown in \cref{fig:data}, our scalable pipeline separates the camera-attached occluder layers from web-scale dashcam videos and composites them onto clean, fully annotated driving clips from Waymo~\citep{sun2020scalability}, nuScenes~\citep{caesar2020nuscenes} and other common driving datasets. In the resulting dataset, \dataset, every obstructed video has a pixel-aligned clean counterpart together with cameras, depth and motion labels. To prevent leakage, we keep the official train/test splits of the source datasets and de-duplicate the occluder layers, so that no layer appears on both sides.

\subsection{Occluder Layers Harvest}
\label{sec:data_harvest}
\paragraph{Layer Decomposition.} The occluders in a dashcam video, such as the hood, a phone mount or the reflection of the dashboard on the windshield, are rigidly attached to the camera, whereas the scene behind them moves with the ego-vehicle. Inspired by DC-Gaussian~\citep{wang2024dc}, we extract a static occluder layer from each video through joint photometric reconstruction:
\begin{equation}
\min_{\mathcal G,\alpha,O}\sum_t
\left\|I_t-\bigl[(1-\alpha)B_t(\mathcal G)+\alpha O\bigr]\right\|_1.
\label{eq:layer_model}
\end{equation}
Here, $I_t$ is frame $t$ of the video, $\mathcal G$ is a 3D Gaussian scene~\citep{kerbl20233d} that models the content behind the occluder, and $B_t(\mathcal G)$ is its rendering at frame $t$. The occluder opacity $\alpha\in[0,1]$ and color $O$ are fixed in image coordinates across frames. Only daytime videos are used, because the decomposition needs a well-exposed scene behind the occluder.

\label{sec:data_annotate}
\paragraph{Opacity Refinement.} The estimated opacity may remain low on solid parts such as the hood or dashboard, which should hide the scene behind them completely. A concept segmenter~\citep{ICLR2026_e0982cbc} proposes these parts and a vision-language verifier~\citep{qwen35blog} confirms them. We set the opacity to one inside the verified regions and keep the estimated opacity elsewhere, so that the reflections on the windshield remain translucent. The result is the refined layer $(\hat\alpha, \hat O)$.

\paragraph{Quality Control.} The source videos are uncleaned internet uploads: some yield no clean layer, some are repeated uploads of the same recording, and in some the vehicle barely moves, so that the decomposition absorbs the scene into the layer. We discard videos with a stationary camera before separation, and afterwards de-duplicate the layers and remove the low-quality ones. Finally, every remaining layer is inspected by a human. Of 4{,}121 input videos, 1{,}178 occluder layers remain in \dataset{} and form its layer pool. Details are given in the supplementary material.

\subsection{Composing Paired Data}
\label{sec:data_compose}

\paragraph{Composition.} A refined layer from the pool is alpha-composited onto every clean frame $C_t$ of a scene, which gives the composed frame $\tilde I_t=(1-\hat\alpha)\,C_t+\hat\alpha\hat O$. All layers come from daytime videos, so a layer pasted as is would be far brighter than a night scene. For night scenes, we therefore match the brightness and color of the opaque parts to the scene and strongly reduce the reflected color in the translucent regions before composition.

\paragraph{Labels.} Besides the clean frames, each clip of \dataset comes with an occluder mask $M$, a sky label and a motion label. The mask $M$ is the verified opaque region of the composited layer (\cref{sec:data_annotate}). The sky label is predicted on the clean frames by a semantic segmentation model~\citep{xie2021segformer}. The motion label marks moving vehicles, pedestrians and riders, and is built as in DGGT~\citep{chen2026dggt}.

\section{\method Architecture}
\label{sec:method}
\begin{figure*}[!htbp]
\centering
\includegraphics[width=\textwidth]{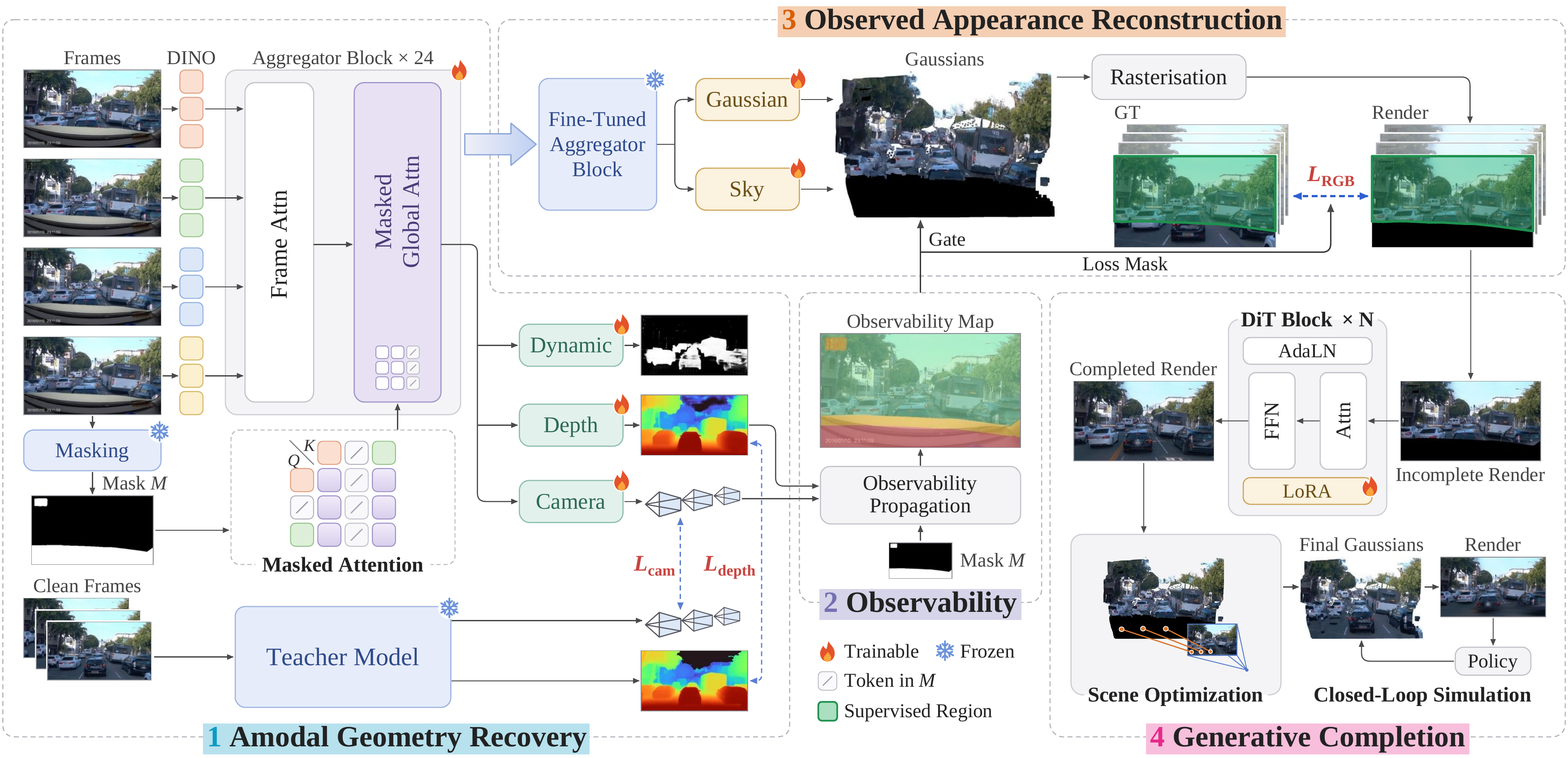}
\caption{\textbf{Overview of \method.} Given an obstructed driving video, \method \stage{1}{first} recovers correct geometry under the obstructed inputs with masked attention and teacher depth distillation. \stage{2}{Second}, it computes the observability of every pixel from this geometry. \stage{3}{Third}, it reconstructs appearance only in the observed regions. \stage{4}{Finally}, the unobserved regions are filled by generative completion and optimized into the Gaussian scene, which is then ready for downstream closed-loop simulation.}
\label{fig:pipeline}
\end{figure*}

\paragraph{Overview.} \Cref{fig:pipeline} illustrates the architecture of \method. The input is an in-the-wild driving clip $\{I_t\}_{t=1}^{N}$ of $N$ frames without annotations, in which the same camera-attached occluder covers part of every frame. The clip also comes with a binary mask $M$ of the occluder region. The mask is not fed to the network as an input. It only masks the occluder tokens in the attention layers and defines observability. In a single forward pass, the network predicts cameras, depth, motion and a set of Gaussians, which are rendered into the clean scene at the input or novel viewpoints. \method is built in three steps: amodal geometry recovery (\cref{sec:stage1}), observed appearance reconstruction (\cref{sec:stage2}), and generative completion of the unobserved region (\cref{sec:stage3}).

\subsection{Base Feed-forward Reconstruction Model}
\label{sec:base}
\method follows the feed-forward 4D reconstruction pipeline of DGGT~\citep{chen2026dggt}, which uses VGGT~\citep{wang2025vggt} as backbone. Its aggregator encodes the input frames, and its camera and depth heads predict the camera and depth map of each frame. Each pixel is lifted to 3D with its depth and camera, and becomes the center of one Gaussian. A Gaussian head predicts the other attributes of each Gaussian. A dynamic head predicts the probability that each pixel moves, and a motion head moves the dynamic Gaussians to timestamps between the input frames. A sky model renders the distant background. \method inherits these components, and modifies both the architecture and its training to handle obstructed inputs, as described next.

\subsection{Amodal Geometry Recovery}
\label{sec:stage1}
The positions of the Gaussians and the observability map of \cref{sec:stage2} are both decided by depth and cameras, so geometry must be correct before appearance can be reconstructed well. \method therefore trains geometry first and appearance afterwards. In this stage, we only unfreeze the model backbone, the camera, depth and dynamic heads. Given the obstructed frames $\{I_t\}$ and the occluder mask $M$, the network predicts a depth map $D_t$, camera parameters $\Pi_t$ and a dynamic map $P_t$ for each frame. The goal is to make these outputs match the ones predicted from clean inputs.

\paragraph{Masked Attention.} Tokens in the occluder region contain no scene content and disturb the predictions for the other regions. We therefore mask these tokens in the global attention layers of the aggregator:
\begin{equation}
\operatorname{Attn}(Q, K, V) = \operatorname{softmax}\!\left(\frac{QK^{\top}}{\sqrt{d}} + \mathbf{1}\mathbf{b}^{\top}\right) V,
\label{eq:masked_attn}
\end{equation}
where $Q$, $K$ and $V$ are the queries, keys and values of the tokens of all frames, $d$ is the dimension of each attention head, and $b_j = -\infty$ if token $j$ is a patch token inside $M$ and $b_j = 0$ otherwise. The mask blocks information in one direction only: no token can read from an occluder token, but an occluder token still acts as a query and reads from the visible tokens of all frames. The network can therefore still predict the depth behind the occluder.

\paragraph{Clean-Input Distillation.} A frozen DGGT~\citep{chen2026dggt} serves as the teacher. It takes the pixel-aligned clean clip $\{C_t\}$ of \dataset without any mask and outputs depth $\hat{D}_t$ and camera parameters $\hat{\Pi}_t$. The student is initialized from the same weights and takes the obstructed frames and $M$. Its depth and cameras are supervised by the outputs of the teacher:
\begin{equation}
\mathcal{L}_\text{geo} = \bigl\| \log D - \log \hat{D} \bigr\|_1 + \bigl\| \Pi - \hat{\Pi} \bigr\|_1,
\label{eq:geo_loss}
\end{equation}
where the depth term is averaged over all non-sky pixels of the clip and the camera term is averaged over the frames. The dynamic head is supervised at the same time by the motion label $\hat{P}$ of \dataset, with a binary cross-entropy loss $\mathcal{L}_\text{dyn} = \operatorname{BCE}\bigl(P, \hat{P}\bigr)$. The total loss of this stage is $\mathcal{L}_\text{geo} + \mathcal{L}_\text{dyn}$.

\subsection{Observed Appearance Reconstruction}
\label{sec:stage2}
\label{sec:observability}
\begin{figure}[!htbp]
\centering
\includegraphics[width=0.65\linewidth]{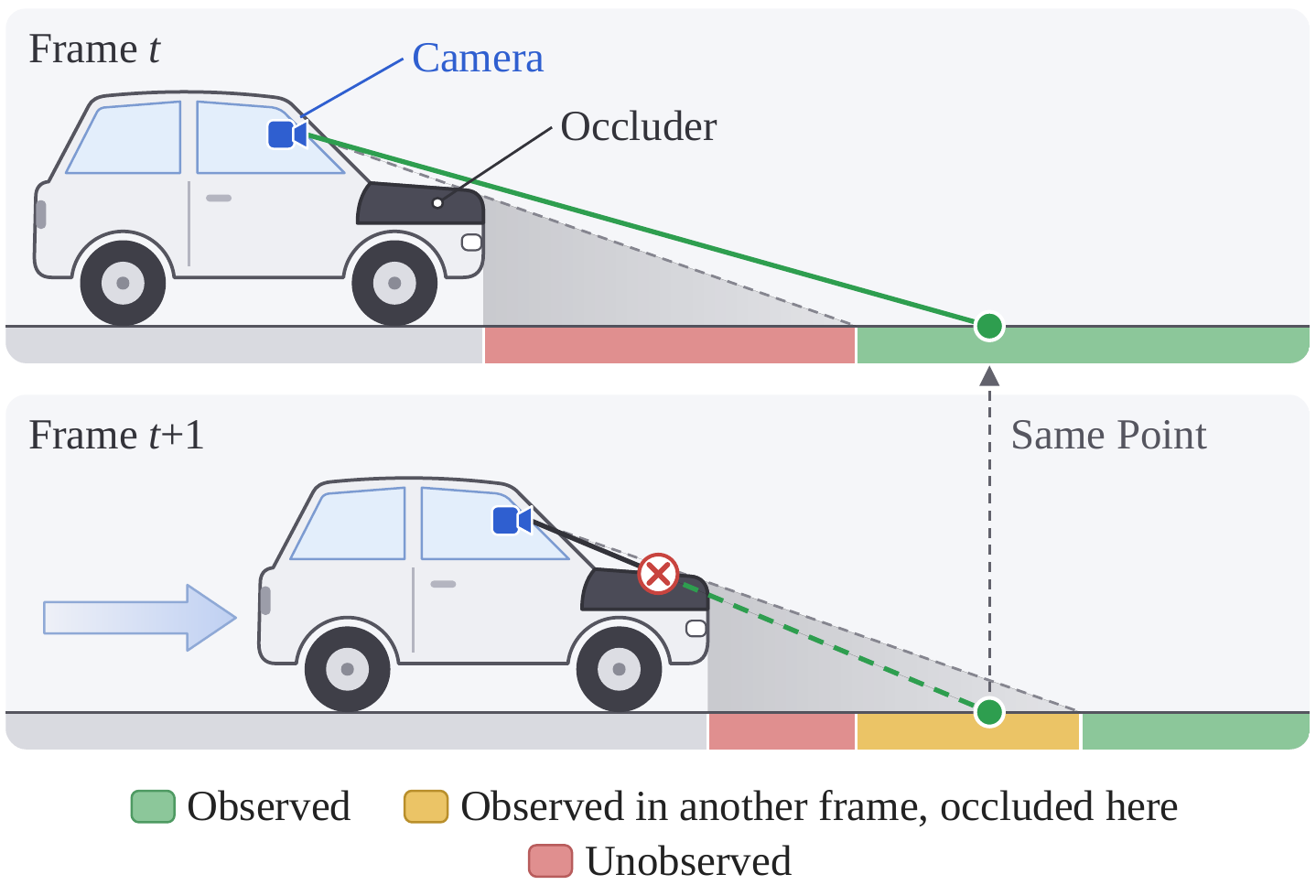}
\caption{\textbf{Illustration of observability across frames.} At frame $t$ (top), the green point is seen directly by the camera and lies in the green observed region. At frame $t+1$ (bottom), the same point is hidden behind the occluder, but it has already been observed at frame $t$. It therefore still counts as observed and lies in the yellow region. The red region is observed by no input frame, where we do not train the model to recover appearance.}
\label{fig:observability}
\end{figure}
Behind the occluder, the clean target of a frame contains two kinds of pixels. Some pixels show scene points that another input frame observes without occlusion, which can be recovered from the input. The other pixels show points that no input frame observes. Supervising them would force the network to predict content it has never observed and lead to potential instability and image degradation. We therefore reconstruct appearance only on the observed pixels and leave the unobserved ones to generative completion (\cref{sec:stage3}).

\paragraph{Observability Propagation.} For each pixel behind the occluder, we check whether another input frame sees its scene point, as shown in \cref{fig:observability}. We lift the pixel to a 3D point with the depth and camera, and project this point into every other input frame. A frame observes the point if the point falls outside the occluder mask $M$ in that frame and is not hidden behind another surface. We check the latter by comparing depths: the depth of the point must agree with the depth that the frame predicts at the same location. For example, a road point that falls outside $M$ in another frame but lies under a vehicle there is not observed. The pixel is observed if at least one frame observes its point. This gives the observability map, which splits frame $t$ into the unobserved region and the observed region:
\begin{equation}
\begin{aligned}
\unobs_t &= \{\, p \in M \mid \text{no frame } t' \neq t \text{ observes } p \,\},\\
\obs_t &= \Omega \setminus \unobs_t,
\end{aligned}
\label{eq:observability}
\end{equation}
where $\Omega$ is the image domain.

\paragraph{Appearance Reconstruction.} In this stage, we only unfreeze the Gaussian head and the sky model, both of which are initialized from DGGT~\citep{chen2026dggt}. The Gaussians are rendered at the input frames and at held-out frames of the same clip, with the clean frames of \dataset as targets. The observability map enters training in two ways. First, it acts as a gate on the Gaussians: a Gaussian whose source pixel lies in $\unobs_t$ is supported by no input frame, so its opacity is set to zero, in training and at test time. Second, it acts as a loss mask: the photometric loss is computed only on observed pixels:
\begin{equation}
\mathcal{L}_\text{pho} = \mathcal{L}_{1}^{\obs} + \lambda\, \mathcal{L}_\text{LPIPS}^{\obs},
\label{eq:app_loss}
\end{equation}
where $\obs$ collects the observed pixels of all rendered frames, $\mathcal{L}_{1}^{\obs}$ and $\mathcal{L}_\text{LPIPS}^{\obs}$ are the $L_1$ loss and LPIPS~\citep{zhang2018unreasonable} averaged over $\obs$, and $\lambda$ is the weight of the LPIPS term. In addition, a sky loss $\mathcal{L}_\text{sky}$ keeps the Gaussians transparent on sky pixels, which are rendered by the sky model, and we keep the lifespan regularizer $\mathcal{L}_\text{life}$ of DGGT~\citep{chen2026dggt}. The total loss of this stage is $\mathcal{L}_\text{RGB} = \mathcal{L}_\text{pho} + \mathcal{L}_\text{sky} + \mathcal{L}_\text{life}$. Both terms are detailed in the supplementary material.

\subsection{Generative Completion}
\label{sec:stage3}
No input frame carries information about the unobserved region $\unobs$, so its content cannot be reconstructed and must be generated instead. We first generate this content with an image diffusion model. We then optimize the Gaussian scene to absorb it, so that the completion becomes part of the 4D representation.

\paragraph{Render Completion.} We first render the scene into an image, and then fill its hole with an image diffusion model. Specifically, we render the scene at the first input view and obtain an image $R_1$, which is empty in $\unobs_1$. We adopt the pre-trained FLUX.1 Fill~\citep{flux2024,labs2025flux1kontextflowmatching} model, which takes $R_1$ and the mask of $\unobs_1$ as input and generates a completed render $\hat{C}_1$. Completing this single view is sufficient. The camera moves forward with the vehicle, so the scene points left unobserved in any later frame are a subset of those left unobserved in the first frame. The completion is written into the Gaussian scene, so the holes of all other frames are filled when they are rendered. To adapt the model to driving scenes and to the appearance of our renders, we fine-tune it with LoRA~\citep{hu2021lora} on \dataset.

\paragraph{Scene Optimization.} We then write $\hat{C}_1$ into the scene by optimizing only the color and opacity of the Gaussians from previous stage. The Gaussians whose opacity was set to zero in \cref{sec:stage2}, are enabled again here. The render at the first view is supervised by the completed render $\hat{C}_1$ with an $L_1$ loss and an LPIPS loss. To preserve the reconstructed content, we add a preservation term, which keeps the renders unchanged outside their unobserved regions. Motion is estimated after this step, because a moving object that falls partly inside the unobserved region is incomplete before completion.

\subsection{Training and Inference}
\label{sec:train_infer}
Training and inference differ in three ways. First, the teacher is used only in training: it predicts depth and cameras on the clean clip to supervise the geometry stage, and it is not needed at inference. Second, observability is computed from different sources. In training, it is precomputed from the depth and cameras that the teacher predicts on the clean clip, for both the input frames and the held-out frames. At inference no clean clip exists, so it is computed from the predictions of \method on the obstructed clip, and only for the input frames. Third, the occluder mask $M$ comes from different sources. In training, $M$ is taken from the labels of \dataset. At inference, we segment each input frame with the concept segmenter and the vision-language verifier used to annotate \dataset.

\section{Experiments}
\label{sec:experiments}

\subsection{Setup}
\label{sec:setup}
\paragraph{Evaluation Protocol.} For each test clip, the model takes four obstructed frames as input and renders the held-out frames between them at cameras interpolated from the predicted poses. The renders are compared with the corresponding clean frames of \dataset. We report PSNR, SSIM~\citep{1284395} and LPIPS on the full frame and on the observed region $\obs$ (\cref{sec:observability}). Recovering the unobserved region $\unobs$ is an inpainting task rather than a reconstruction task, so SSIM is not suitable there. On $\unobs$, we report PSNR, LPIPS and DISTS~\citep{ding2020image} instead. Both regions are precomputed from the clean clip and are the same for all methods. Depth is evaluated with AbsRel and D-RMSE. More details are given in the supplementary material.

\paragraph{Data.} We train only on the Waymo source of \dataset (798 scenes), and evaluate on the test split of the same source (150 scenes). To test zero-shot generalization, we build obstructed clips in the same way from the test splits of nuScenes~\citep{caesar2020nuscenes} and Argoverse2~\citep{wilson2023argoverse}, and evaluate on them without fine-tuning. To evaluate real-world performance, we use dashcam clips from MM-AU~\citep{fang2024abductive} and BDD100K~\citep{yu2020bdd100k}. These clips have no clean ground truth, so we only compare qualitatively, and none of them is used to build \dataset.

\paragraph{Baselines.} We compare \method with a wide range of methods in three groups. The general per-scene optimization methods are 3DGS~\citep{kerbl20233d}, PVG~\citep{chen2026periodic} and Deformable-GS~\citep{yang2024deformable}, all run with DriveStudio~\citep{chen2025omnire}. The obstruction-aware per-scene methods are DC-Gaussian~\citep{wang2024dc} and RIDE-Splat~\citep{hayes2026ride}. The feed-forward methods are DGGT~\citep{chen2026dggt}, STORM~\citep{yang2025storm}, Depth Anything~3~\citep{lin2025depth} and Instant NuRec~\citep{huang2026instant}, with their released weights and without fine-tuning on \dataset. All baselines share the same input protocol. The methods that require camera poses (the per-scene methods, STORM and Instant NuRec) are given the camera poses and intrinsics estimated by VGGT~\citep{wang2025vggt}.

\subsection{Main Results}
\label{sec:main_results}
\begin{table*}[!htbp]
\caption{\textbf{Quantitative results of novel view synthesis on the Waymo test split of \dataset.} Higher PSNR and SSIM, and lower LPIPS, DISTS, AbsRel and D-RMSE indicate better performance. All methods take four obstructed frames as input, and the task is to render the held-out frames between them, which are compared with the corresponding clean frames. Detailed experimental settings are provided in the supplementary material.}
\label{tab:main}
\centering
\small
\setlength{\tabcolsep}{3pt}
\begin{adjustbox}{max width=\textwidth}
\begin{tabular}{@{}lccc ccc ccc cc@{}}
\toprule
\multirow{2}{*}{Method} & \multicolumn{3}{c}{Full frame} & \multicolumn{3}{c}{Observed region $\obs$} & \multicolumn{3}{c}{Unobserved region $\unobs$} & \multicolumn{2}{c}{Depth} \\
\cmidrule{2-4}\cmidrule{5-7}\cmidrule{8-10}\cmidrule{11-12}
 & PSNR$\uparrow$ & SSIM$\uparrow$ & LPIPS$\downarrow$ & PSNR$\uparrow$ & SSIM$\uparrow$ & LPIPS$\downarrow$ & PSNR$\uparrow$ & LPIPS$\downarrow$ & DISTS$\downarrow$ & AbsRel$\downarrow$ & D-RMSE$\downarrow$ \\
\midrule
DGGT~\citep{chen2026dggt} & 18.52 & 0.594 & 0.275 & 20.05 & 0.643 & 0.190 & 13.63 & 0.621 & 0.359 & 0.177 & 5.63 \\
STORM~\citep{yang2025storm} & 19.45 & 0.614 & 0.413 & 20.69 & 0.650 & 0.340 & 15.86 & 0.606 & 0.330 & 0.199 & 6.94 \\
Depth Anything 3~\citep{lin2025depth} & 18.90 & 0.508 & 0.321 & 19.54 & 0.529 & 0.250 & 16.89 & 0.545 & 0.324 & 0.365 & 9.50 \\
Instant NuRec~\citep{huang2026instant} & 17.41 & 0.511 & 0.493 & 17.65 & 0.518 & 0.427 & 17.35 & 0.556 & 0.345 & 0.401 & 10.12 \\
3DGS~\citep{kerbl20233d} & 17.43 & 0.491 & 0.455 & 18.43 & 0.517 & 0.383 & 16.94 & 0.528 & 0.336 & 0.667 & 14.58 \\
PVG~\citep{chen2026periodic} & 18.22 & 0.525 & 0.398 & 19.47 & 0.556 & 0.323 & 16.93 & 0.533 & 0.333 & 0.676 & 14.68 \\
Deformable-GS~\citep{yang2024deformable} & 17.80 & 0.532 & 0.380 & 19.18 & 0.572 & 0.303 & 16.14 & 0.542 & 0.345 & 0.659 & 14.49 \\
DC-Gaussian~\citep{wang2024dc} & 11.99 & 0.242 & 0.570 & 12.16 & 0.259 & 0.550 & 11.25 & 0.639 & 0.434 & 0.617 & 14.76 \\
RIDE-Splat~\citep{hayes2026ride} & 15.11 & 0.382 & 0.505 & 15.27 & 0.396 & 0.458 & 14.98 & 0.572 & 0.373 & 0.603 & 14.34 \\
\midrule
\method w/o completion & \underline{21.87} & \underline{0.679} & \underline{0.182} & \textbf{22.65} & \textbf{0.701} & \textbf{0.128} & \underline{19.52} & \underline{0.400} & \underline{0.288} & \underline{0.122} & \underline{4.89} \\
\method & \textbf{22.46} & \textbf{0.681} & \textbf{0.172} & \textbf{22.65} & \underline{0.699} & \underline{0.129} & \textbf{22.90} & \textbf{0.318} & \textbf{0.267} & \textbf{0.114} & \textbf{4.83} \\
\bottomrule
\end{tabular}
\end{adjustbox}
\end{table*}
\newlength{\qw}\setlength{\qw}{0.1365\textwidth}
\newcommand{\qside}[2]{\raisebox{\dimexpr(\depth-\height)/2-0.5676\qw*(#1-2)/2-0.9pt*(#1-1)\relax}[0pt][0pt]{\rotatebox[origin=c]{90}{\scriptsize\vphantom{dy}#2}}}
\begin{figure*}[!htbp]
\centering
\setlength{\tabcolsep}{1pt}
\renewcommand{\arraystretch}{0.5}
\begin{tabular}{@{}c@{\hspace{2pt}}ccccccc@{}}
 & \scriptsize Input & \scriptsize GT & \scriptsize PVG & \scriptsize STORM & \scriptsize DGGT & \scriptsize Instant NuRec & \scriptsize \textbf{\method} \\[2pt]
\qside{4}{AmodalDrive} & \includegraphics[width=\qw]{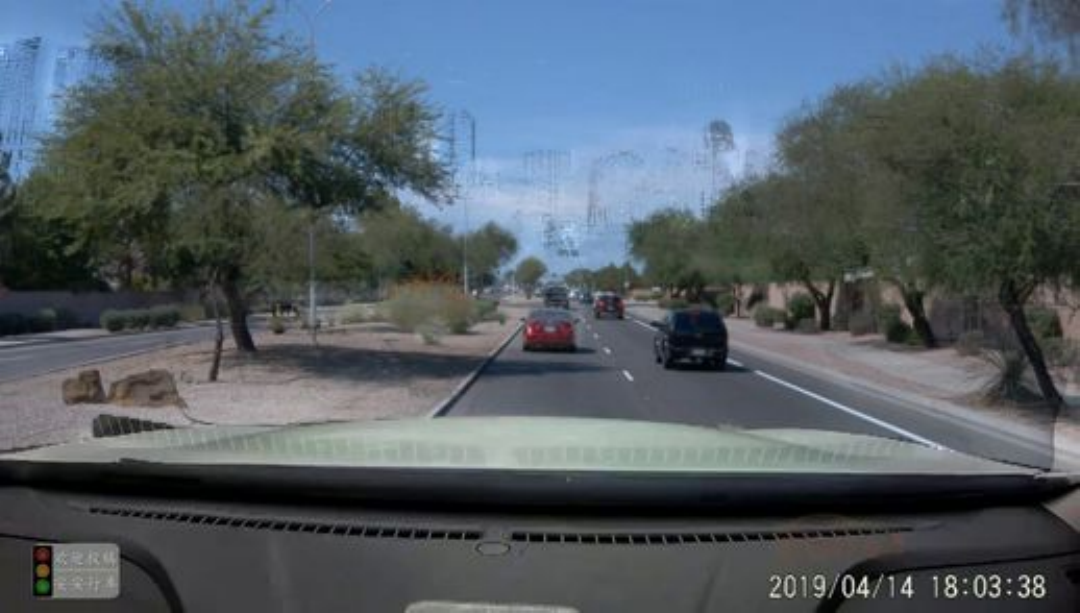} & \includegraphics[width=\qw]{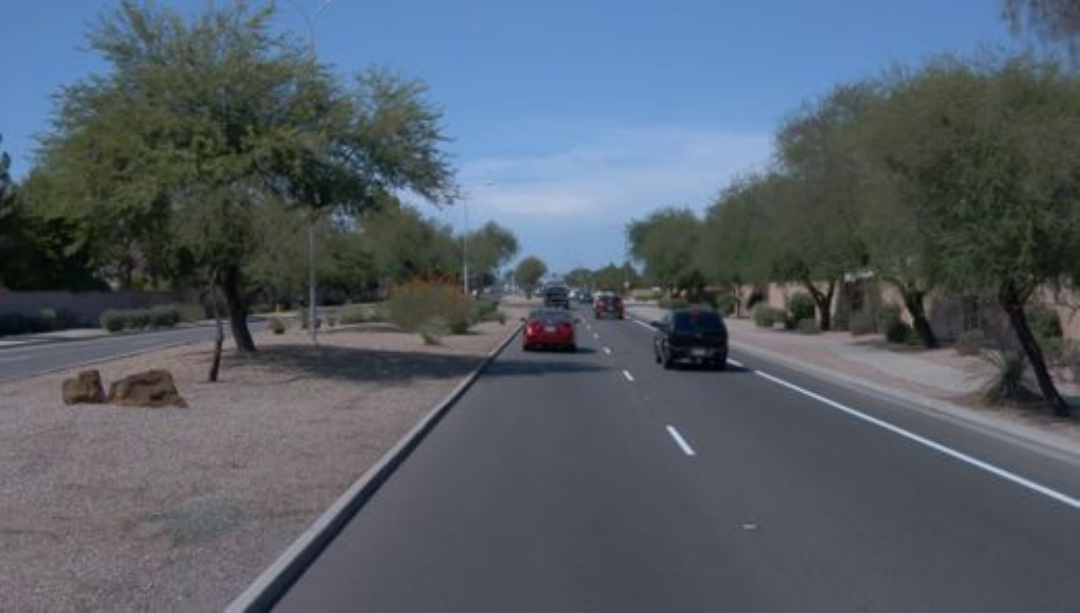} & \includegraphics[width=\qw]{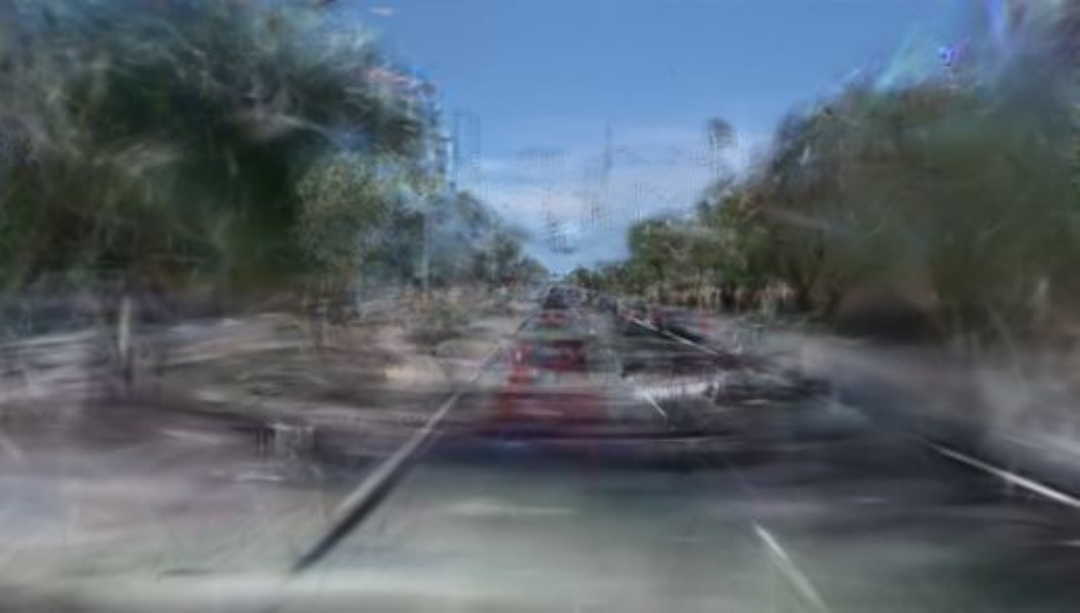} & \includegraphics[width=\qw]{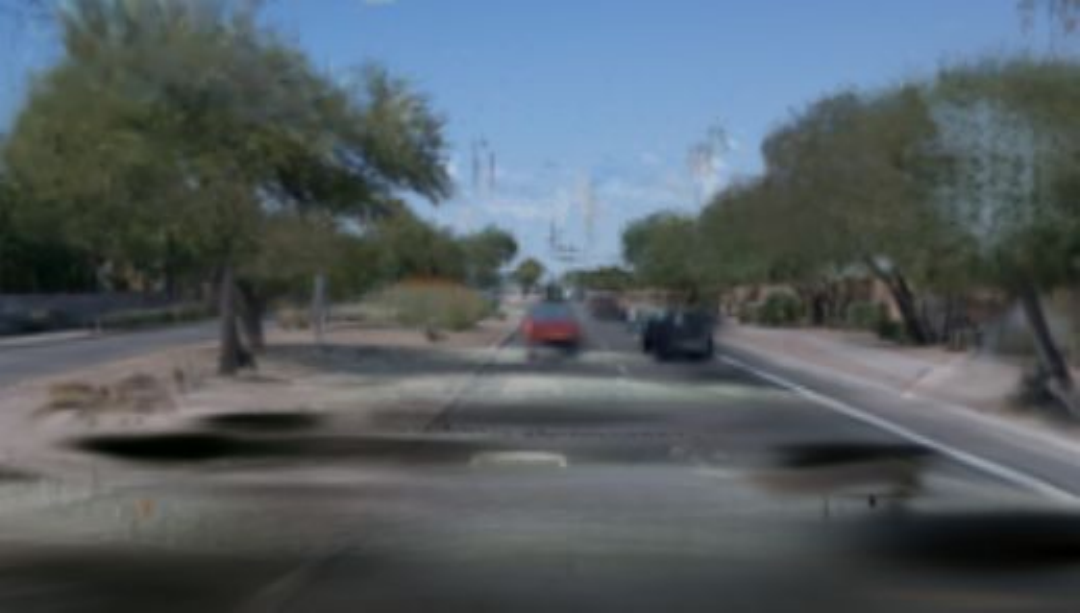} & \includegraphics[width=\qw]{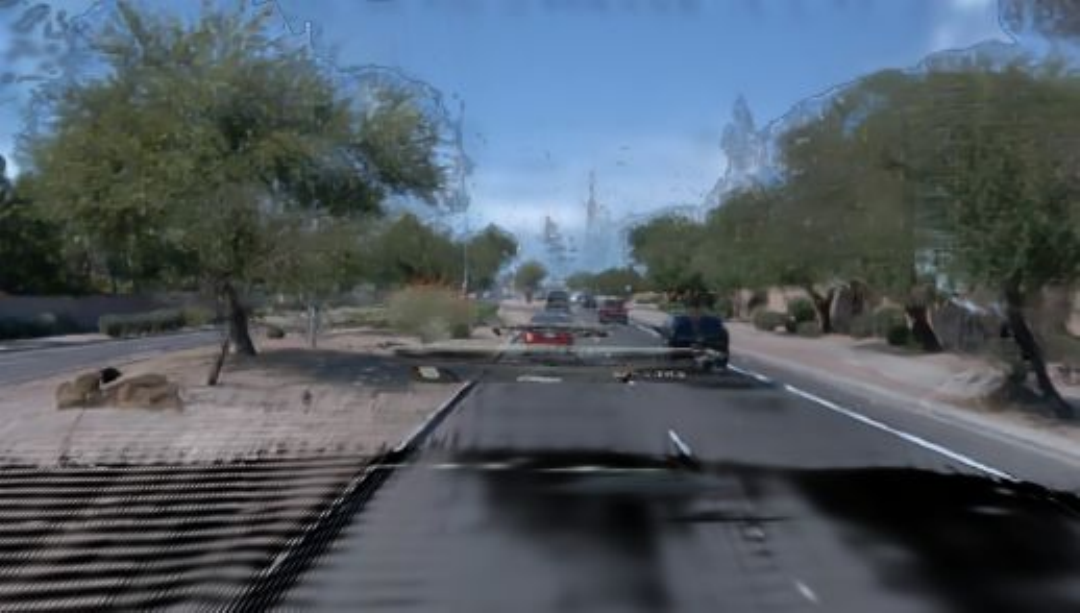} & \includegraphics[width=\qw]{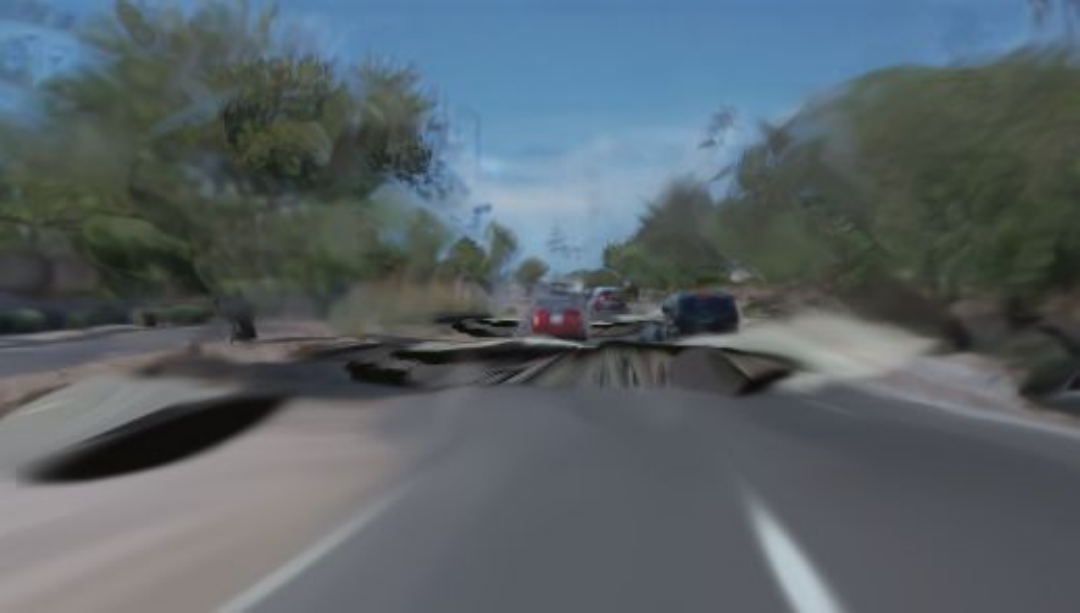} & \includegraphics[width=\qw]{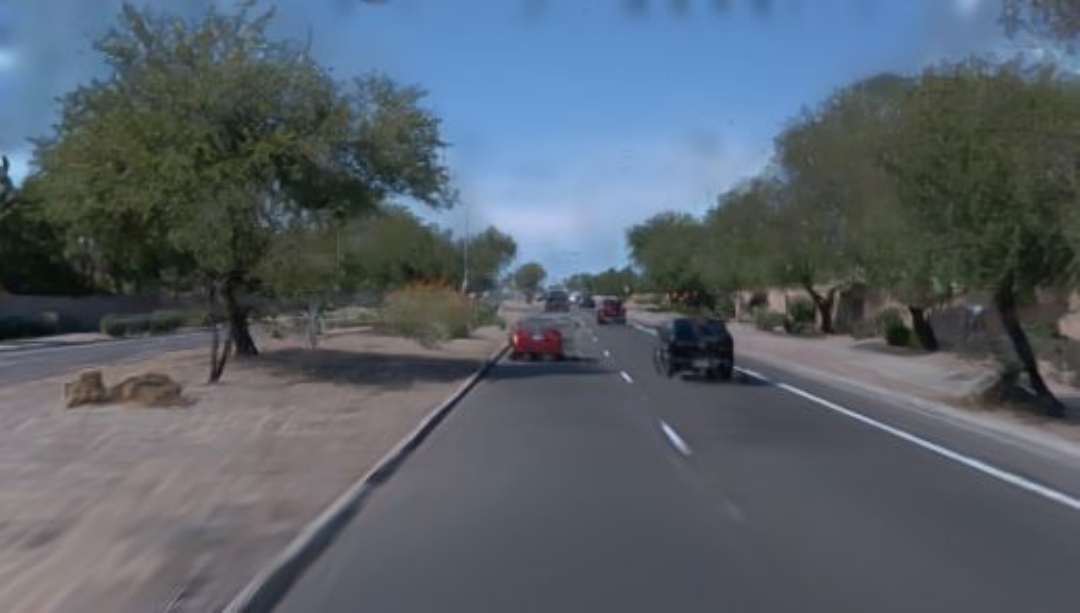} \\
 & \includegraphics[width=\qw]{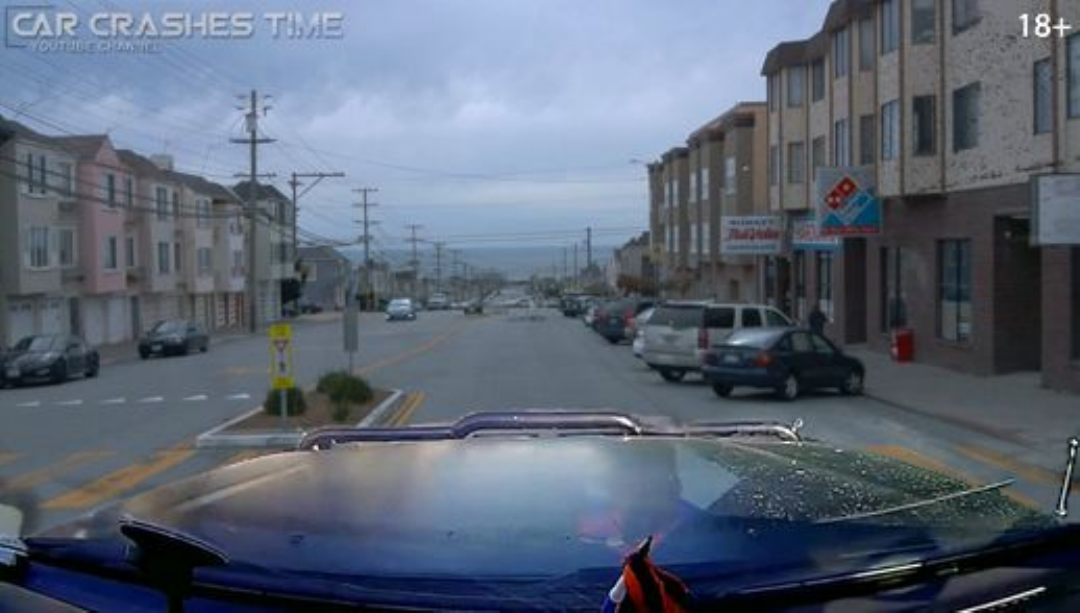} & \includegraphics[width=\qw]{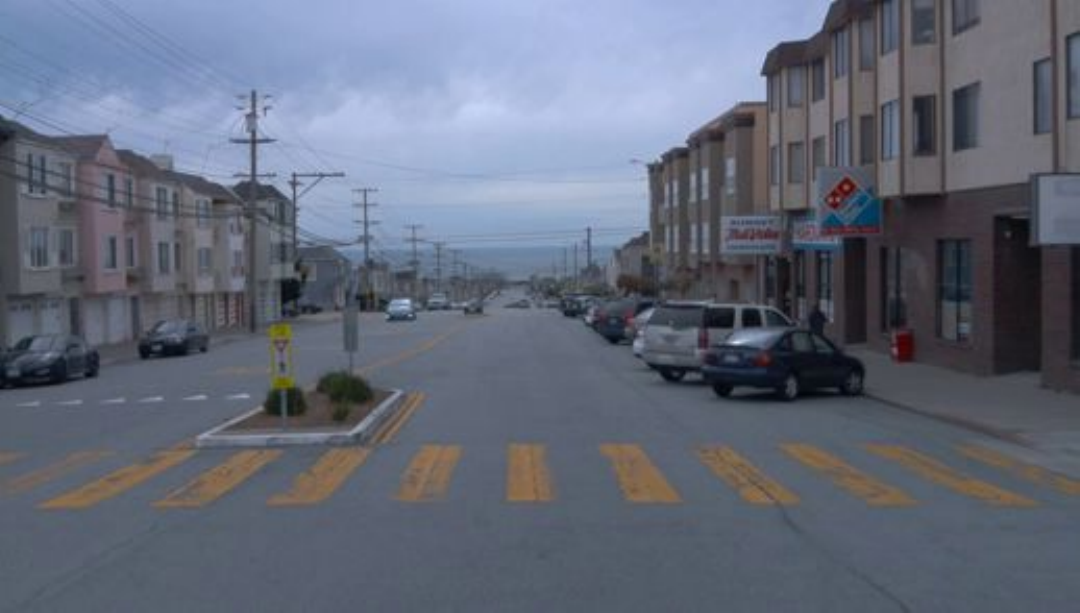} & \includegraphics[width=\qw]{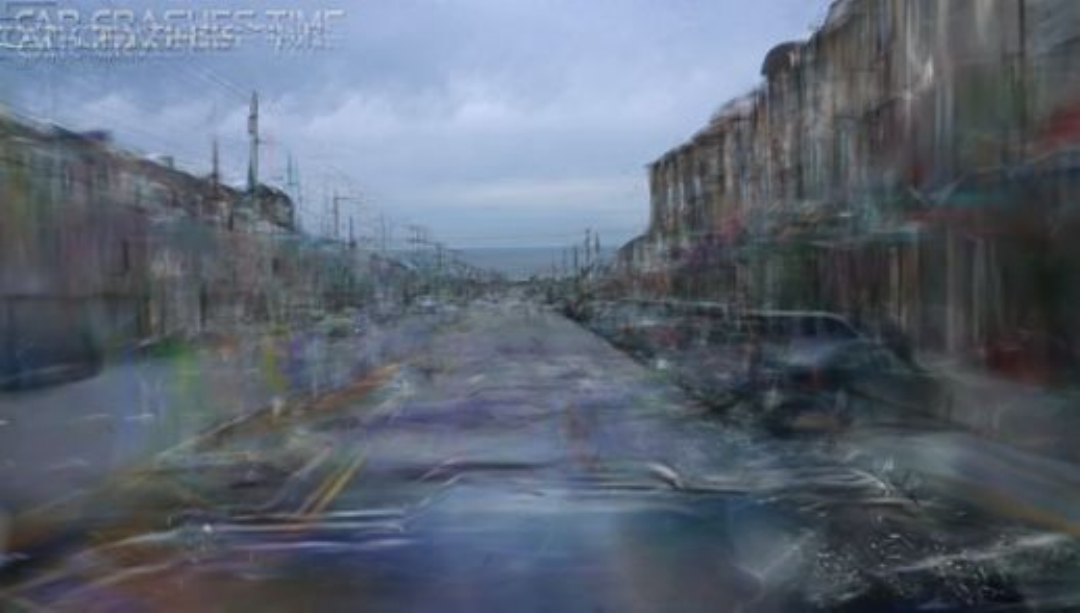} & \includegraphics[width=\qw]{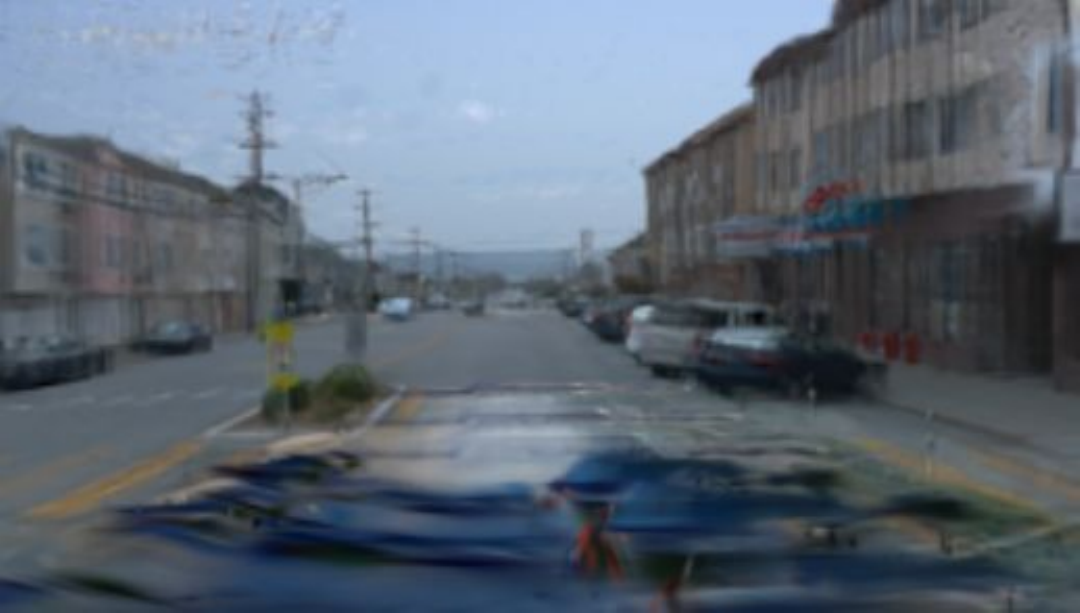} & \includegraphics[width=\qw]{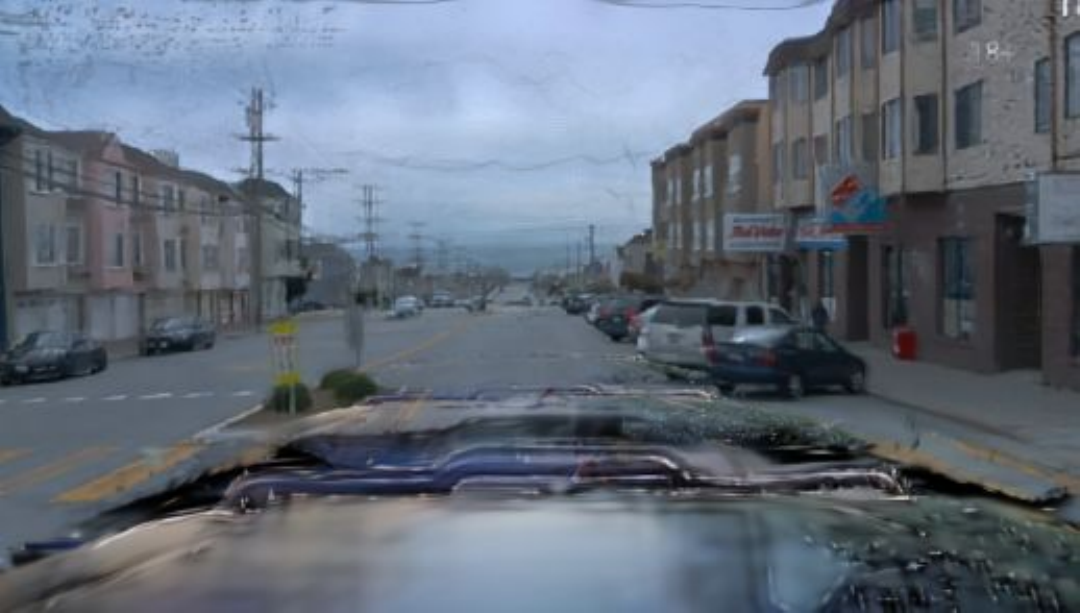} & \includegraphics[width=\qw]{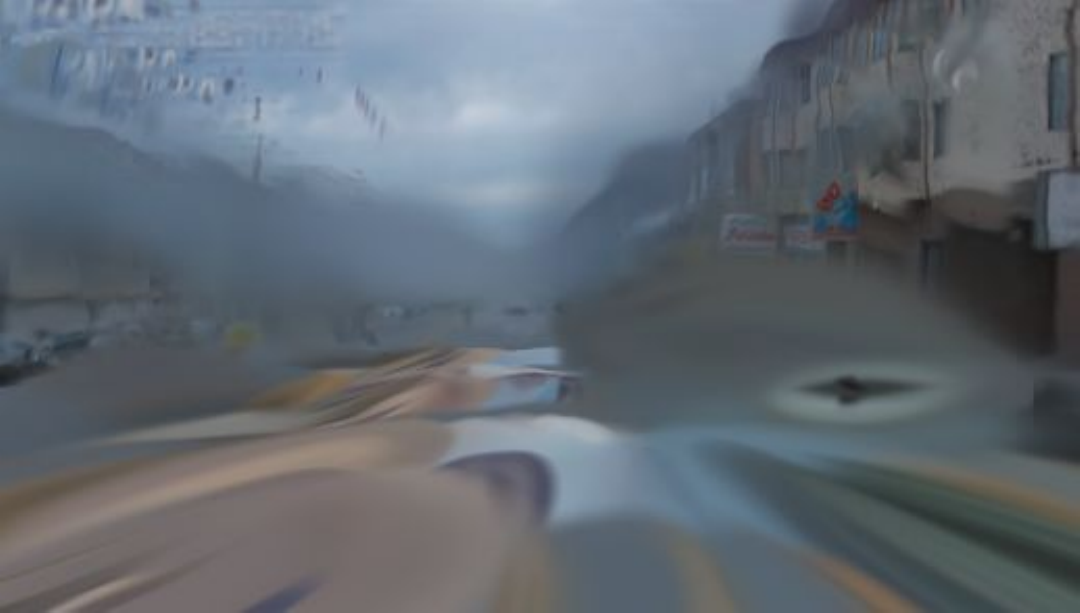} & \includegraphics[width=\qw]{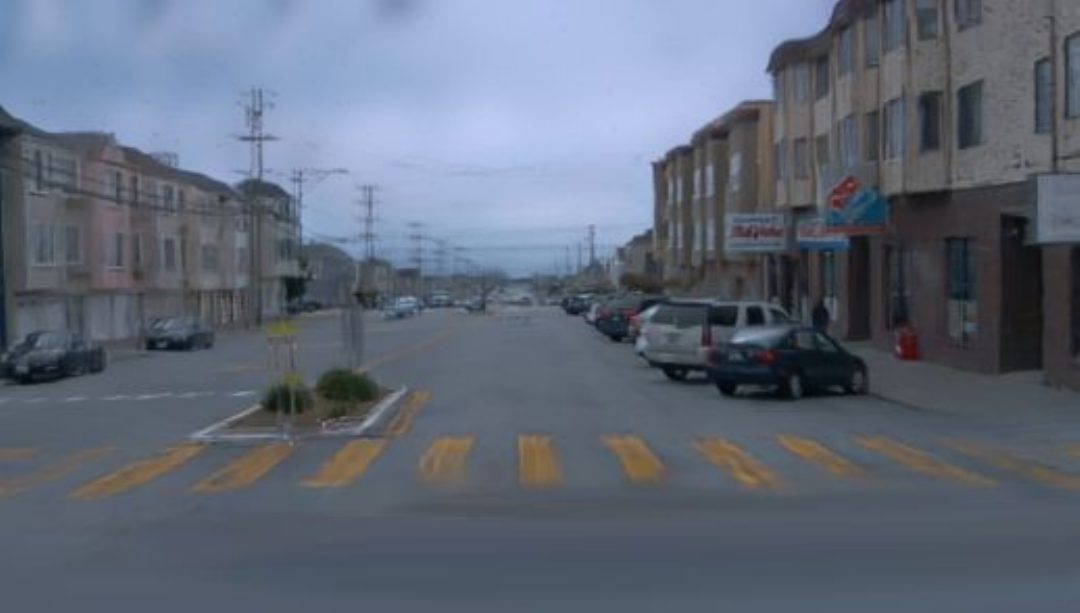} \\
 & \includegraphics[width=\qw]{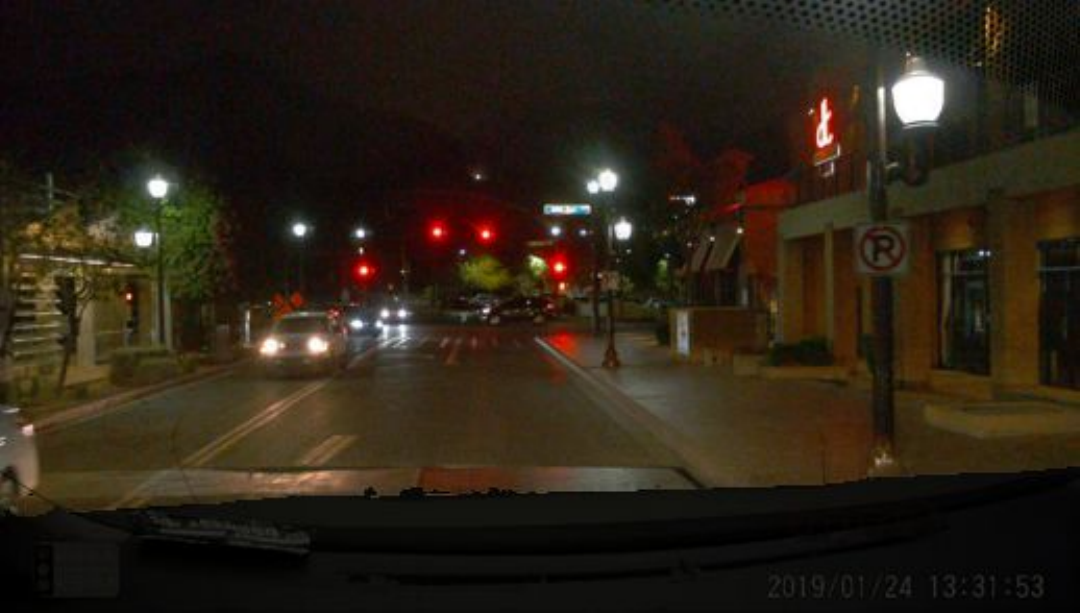} & \includegraphics[width=\qw]{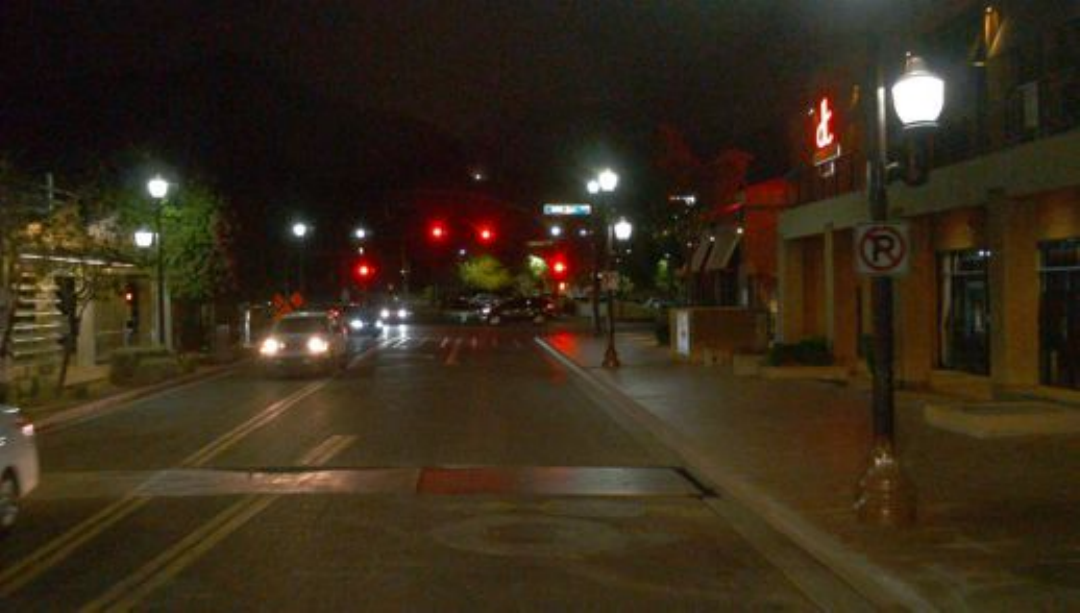} & \includegraphics[width=\qw]{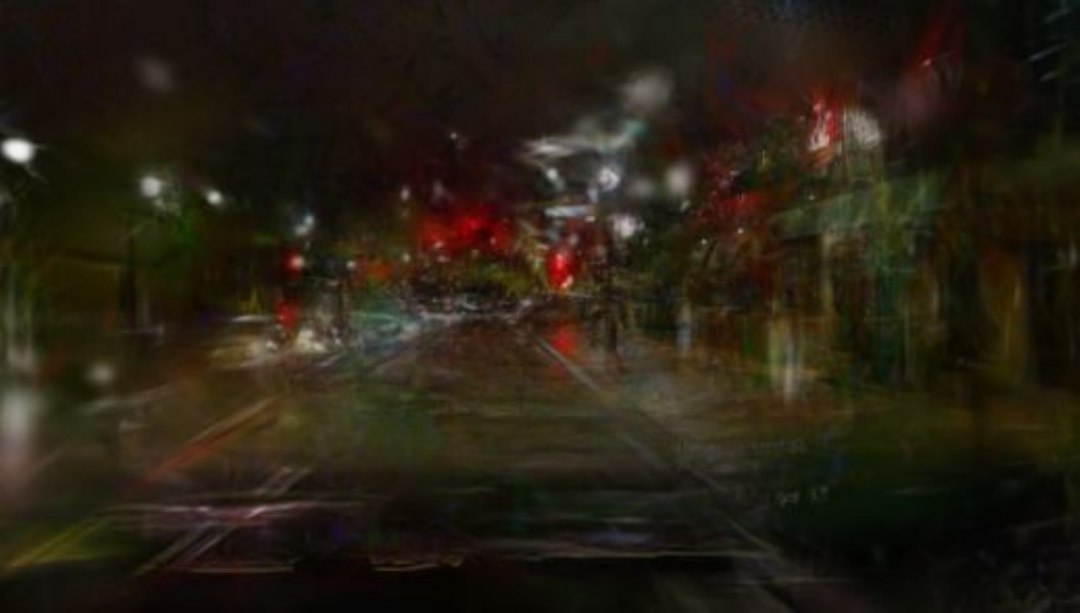} & \includegraphics[width=\qw]{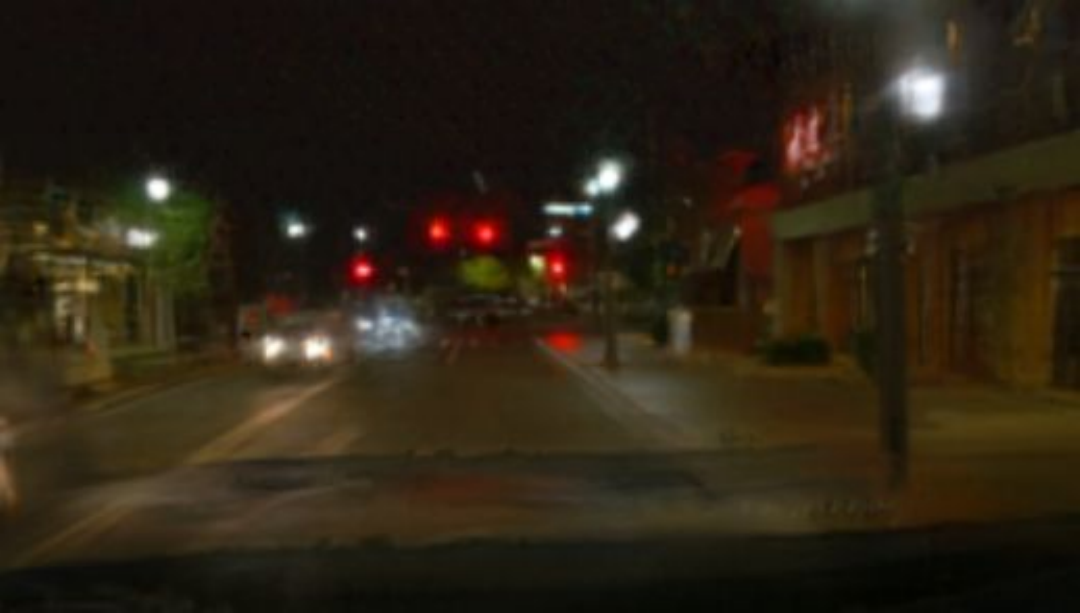} & \includegraphics[width=\qw]{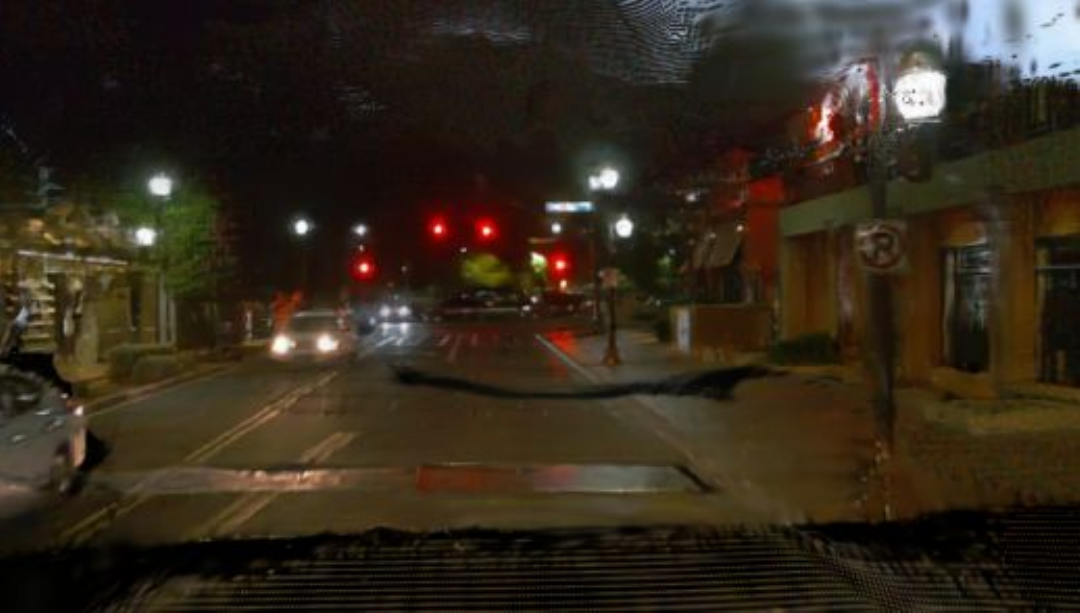} & \includegraphics[width=\qw]{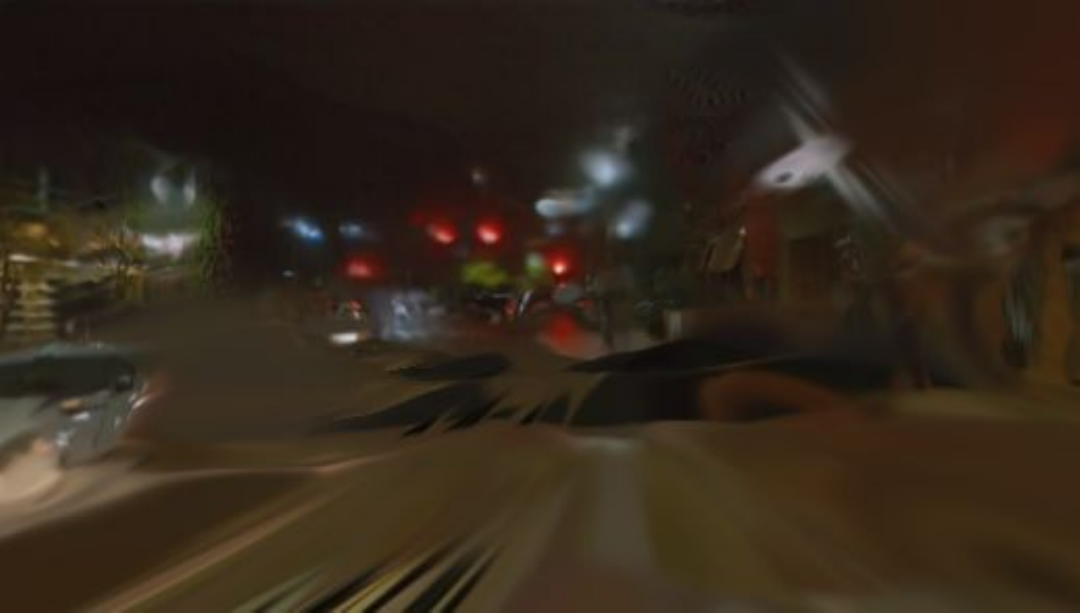} & \includegraphics[width=\qw]{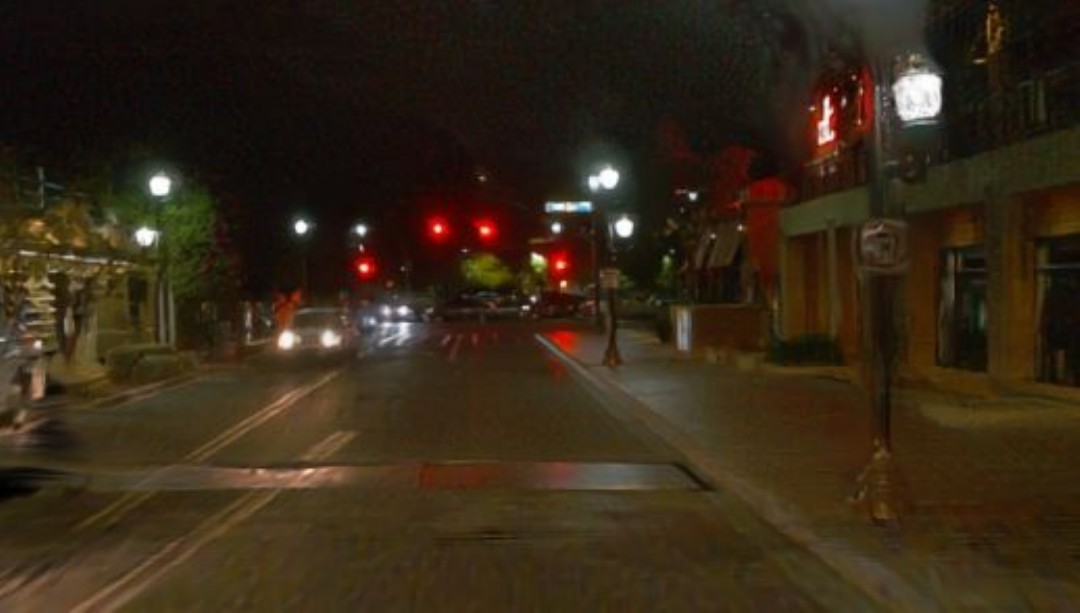} \\
 & \includegraphics[width=\qw]{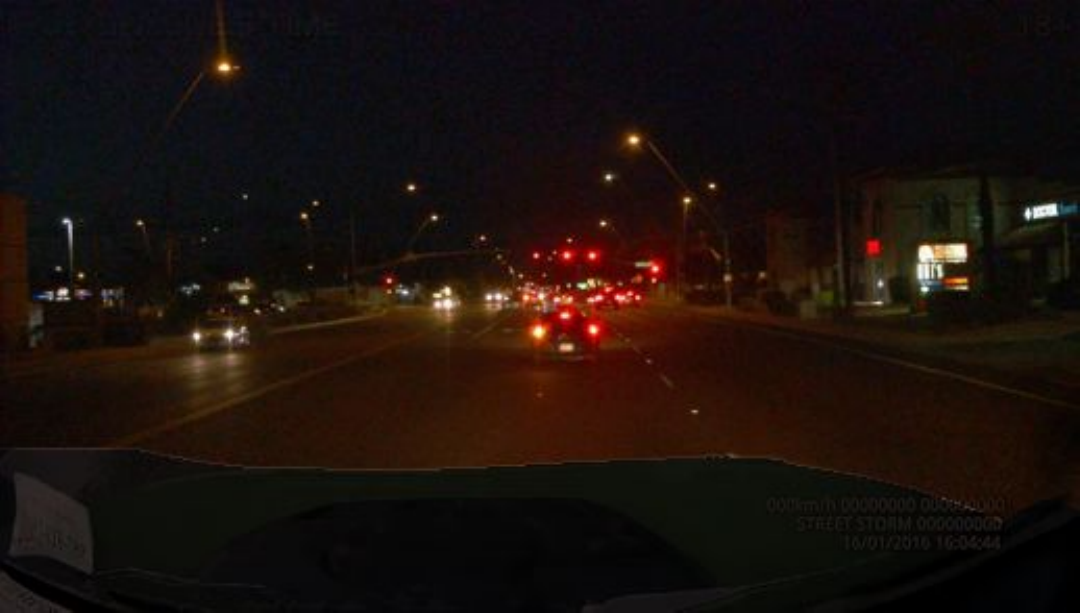} & \includegraphics[width=\qw]{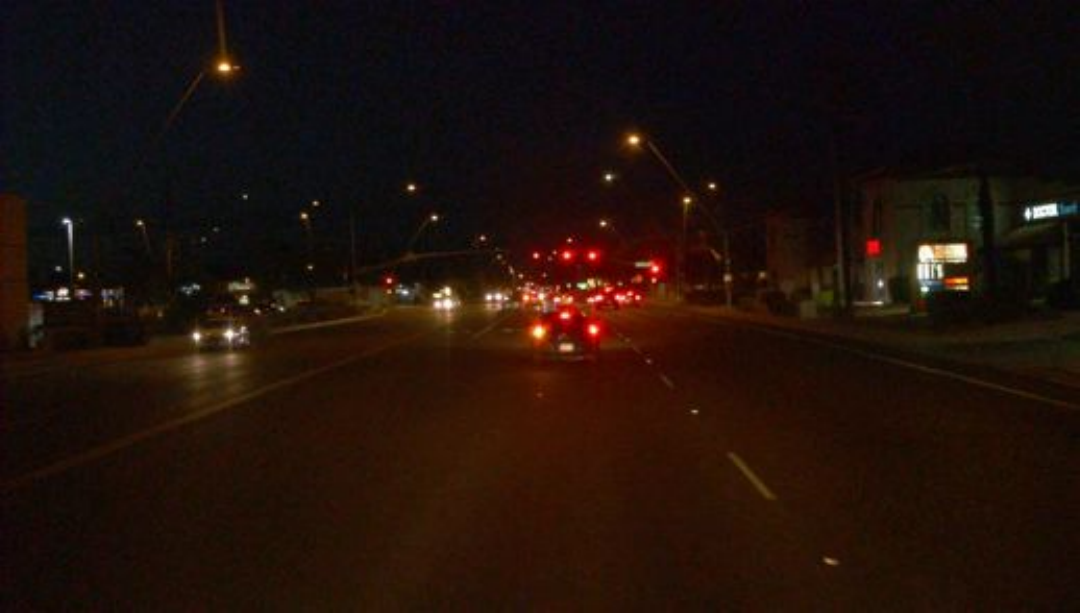} & \includegraphics[width=\qw]{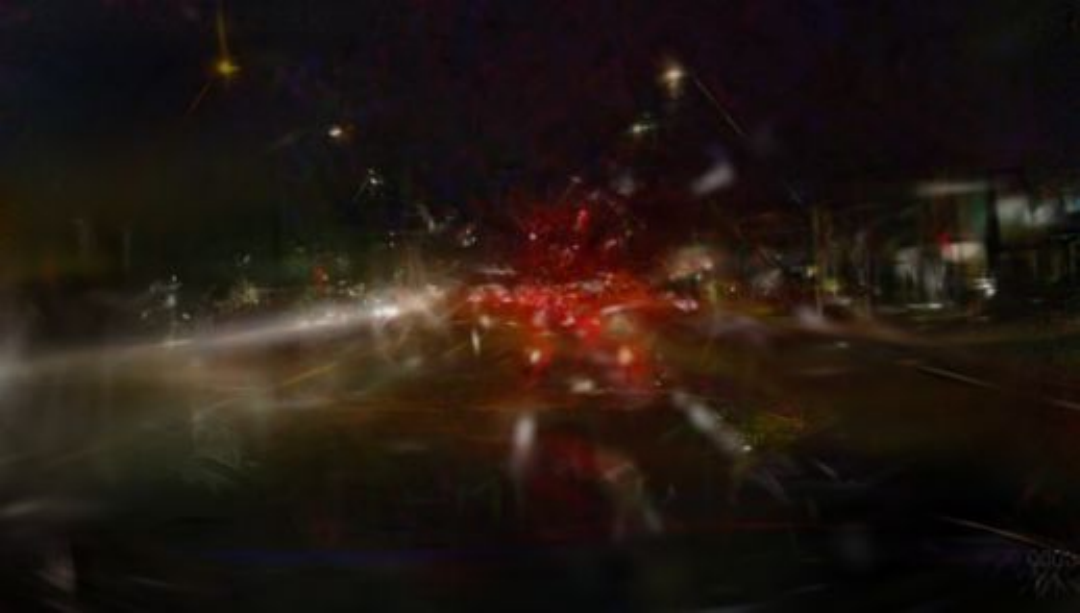} & \includegraphics[width=\qw]{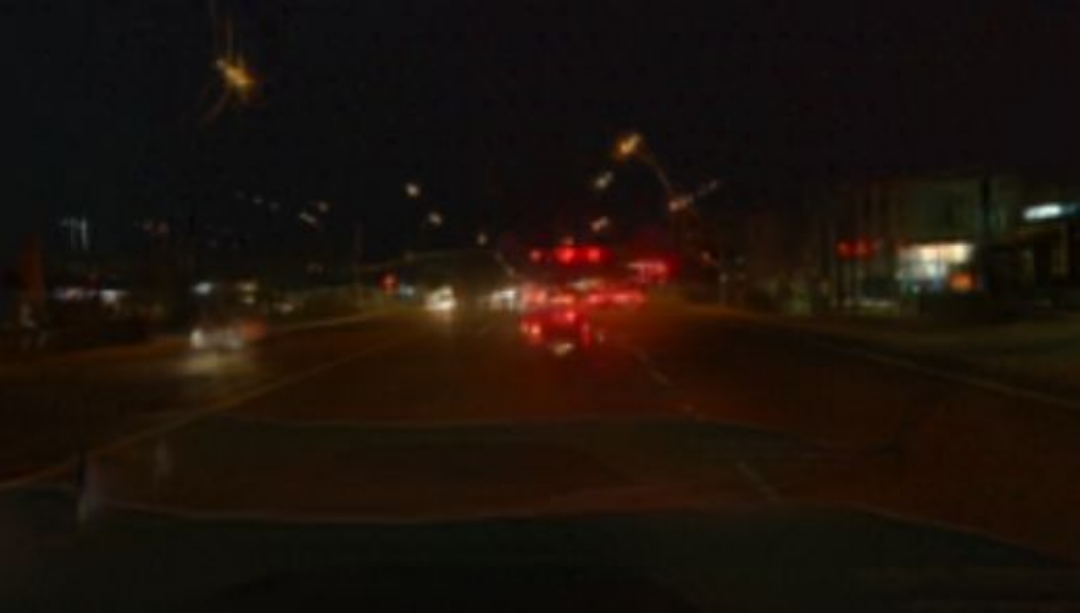} & \includegraphics[width=\qw]{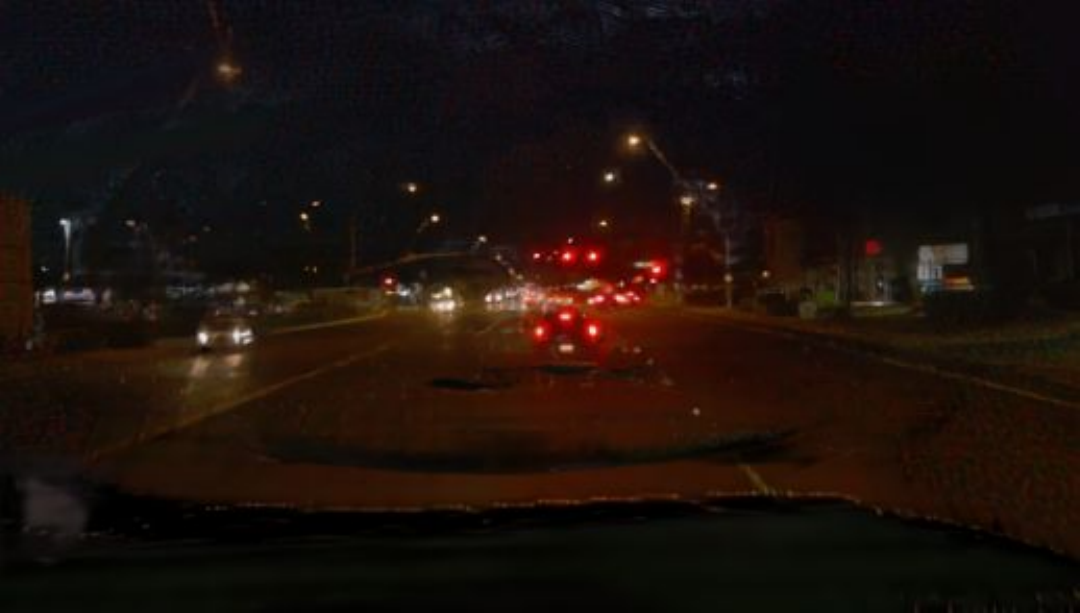} & \includegraphics[width=\qw]{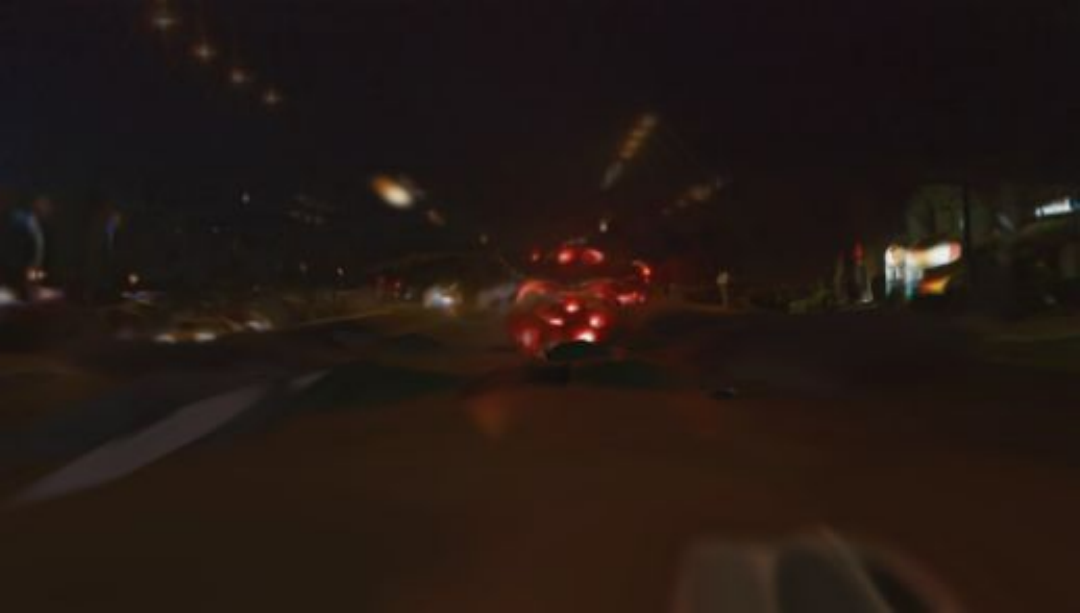} & \includegraphics[width=\qw]{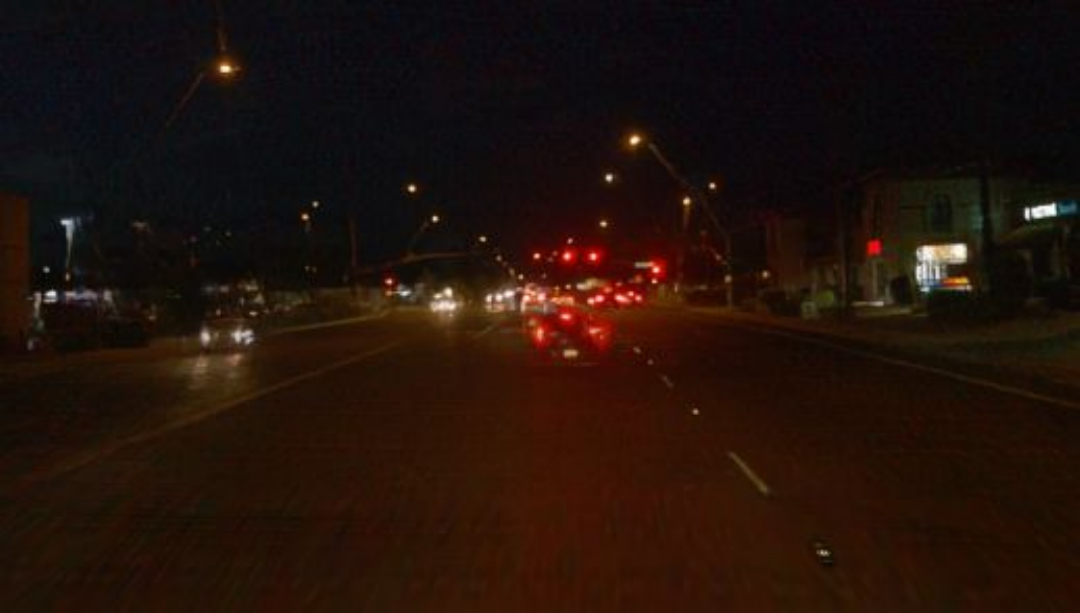} \\
 & \multicolumn{7}{c@{}}{\raisebox{1.3pt}[0pt][0pt]{\tikz{\draw[dashed,gray] (0,0) -- (\dimexpr 7\qw+12pt\relax,0);}}} \\
\qside{2}{In-the-wild driving videos} & \includegraphics[width=\qw]{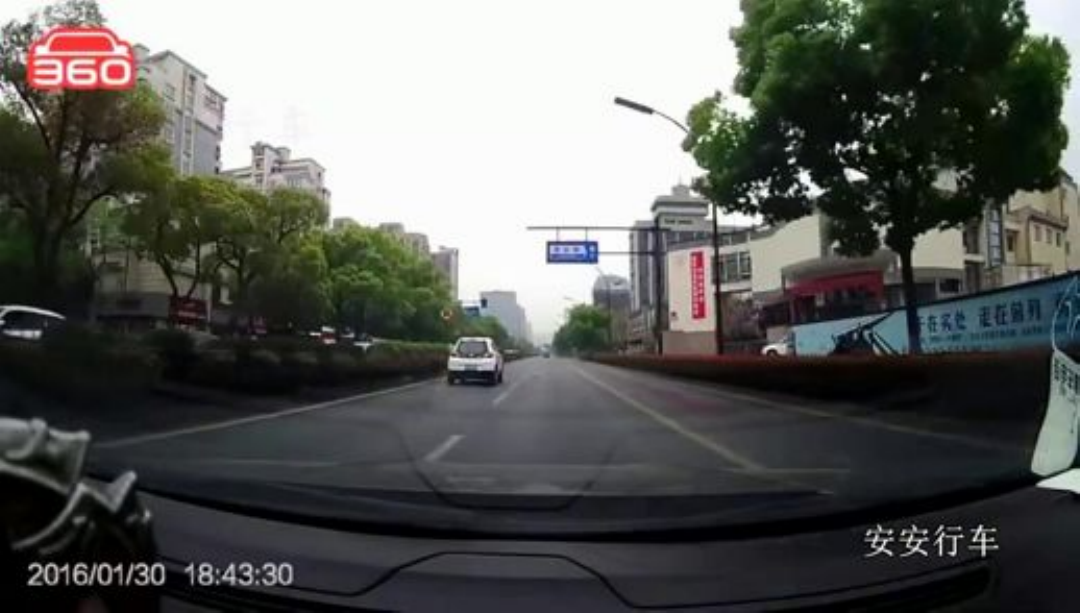} & \phbox{\qw}{0.567\qw}{no GT} & \includegraphics[width=\qw]{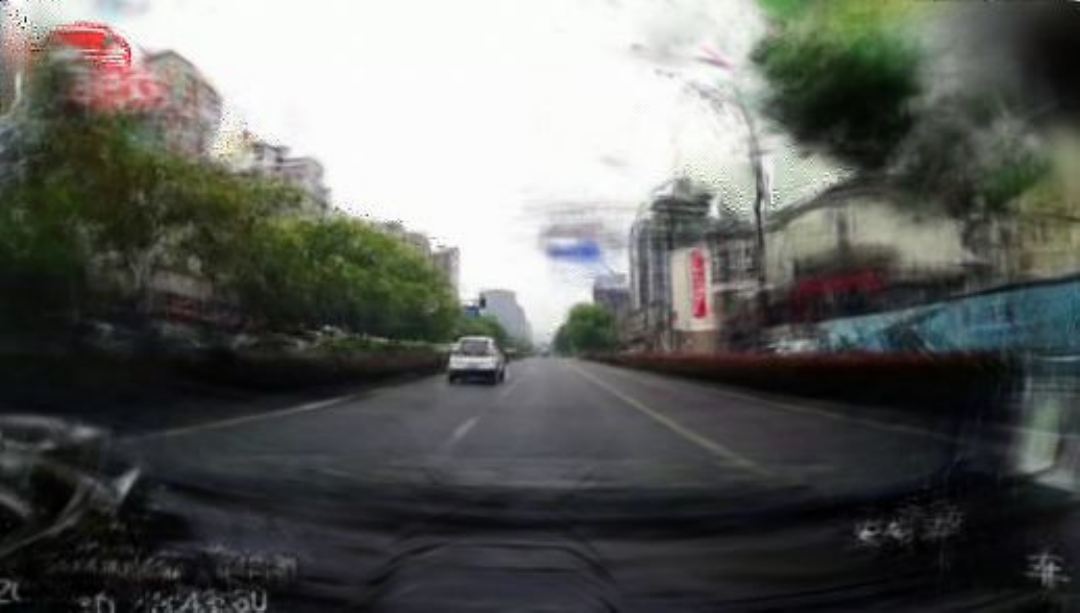} & \includegraphics[width=\qw]{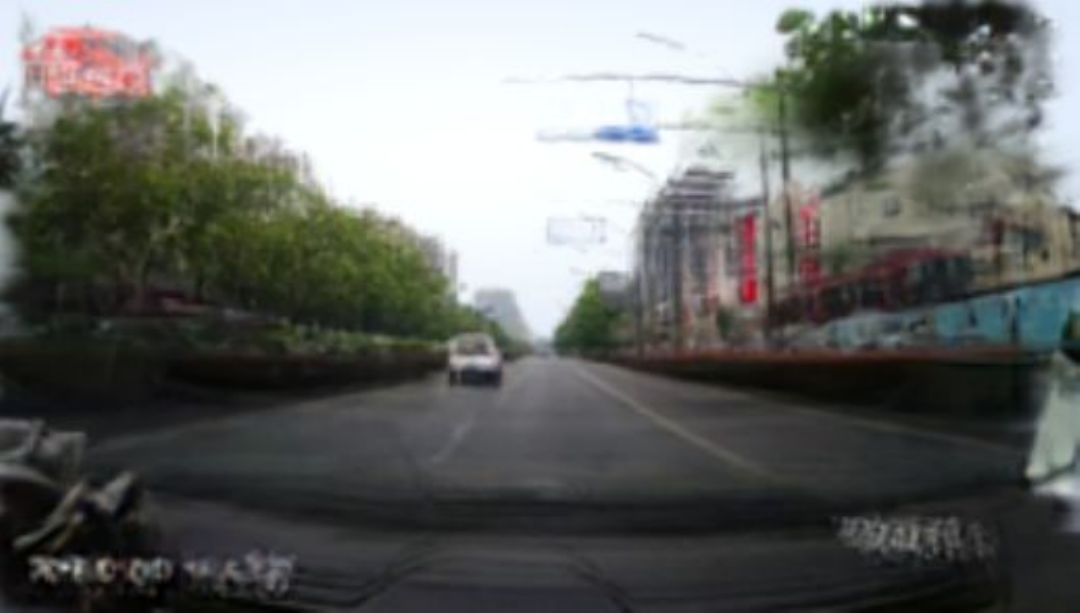} & \includegraphics[width=\qw]{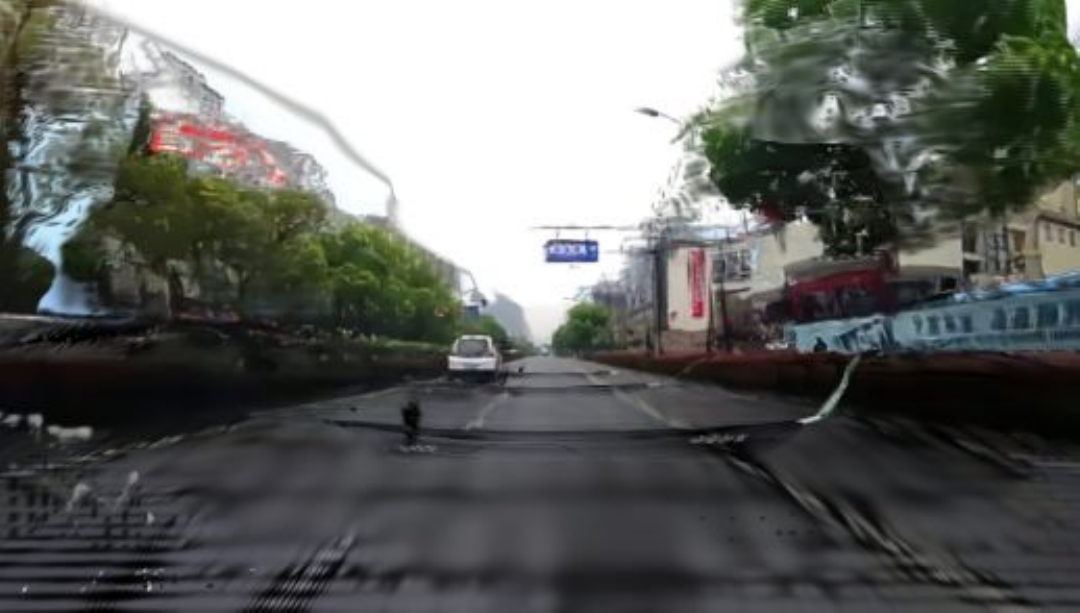} & \includegraphics[width=\qw]{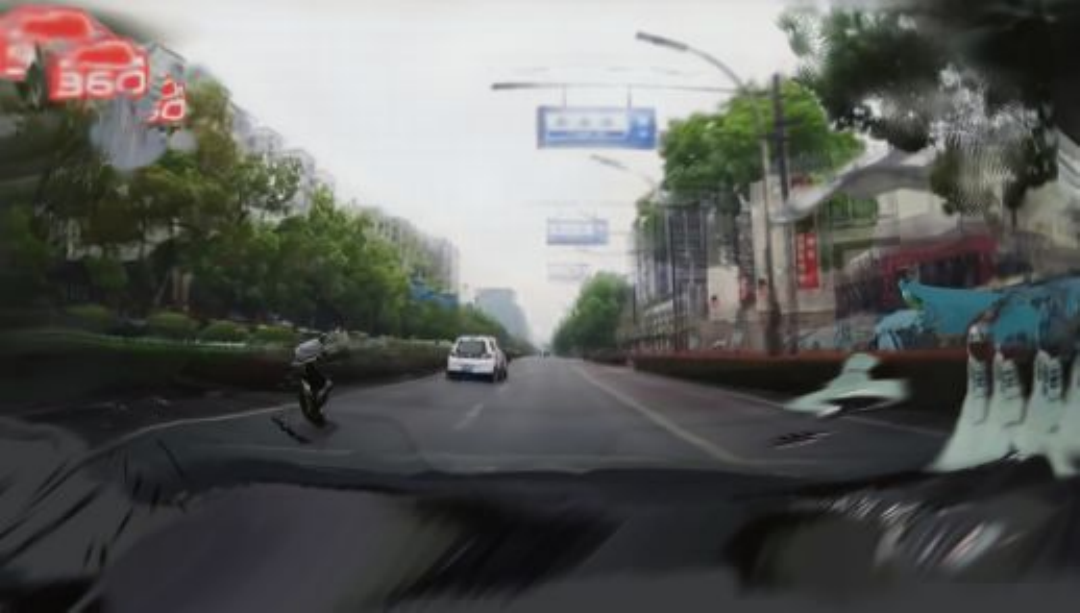} & \includegraphics[width=\qw]{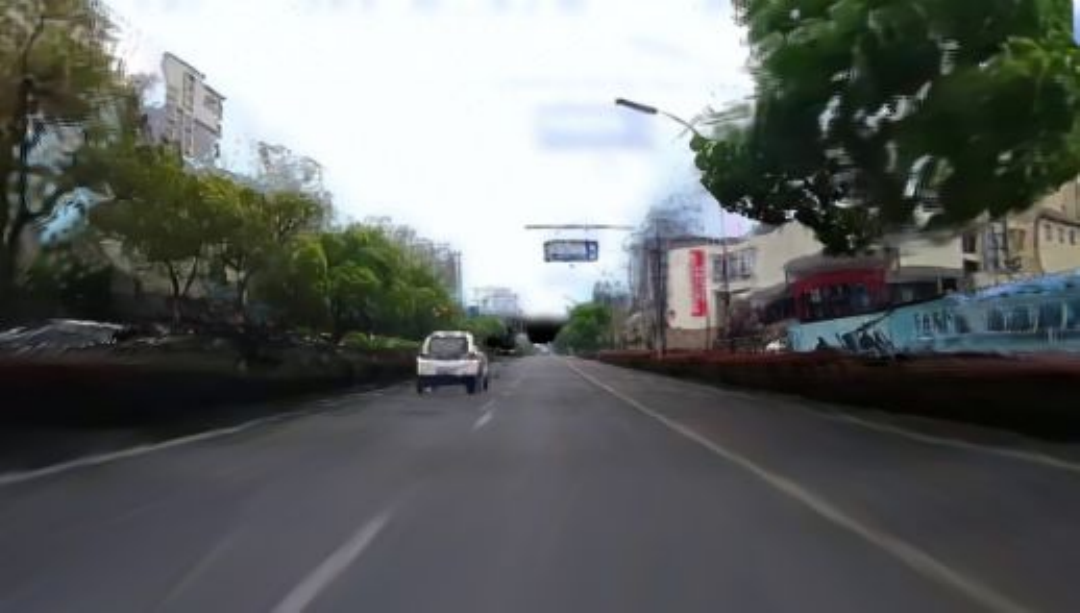} \\
 & \includegraphics[width=\qw]{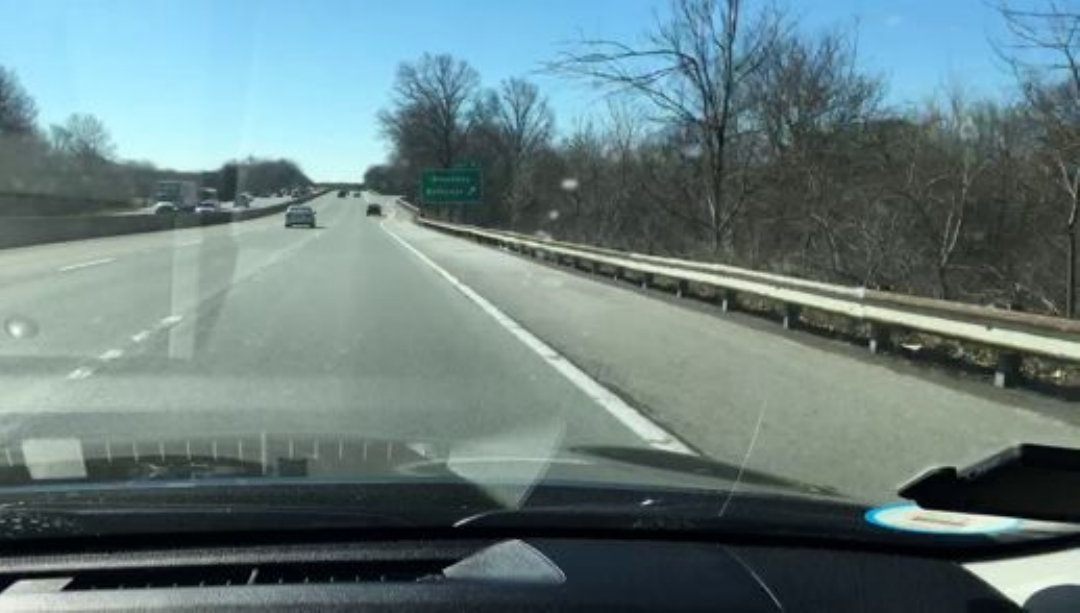} & \phbox{\qw}{0.567\qw}{no GT} & \includegraphics[width=\qw]{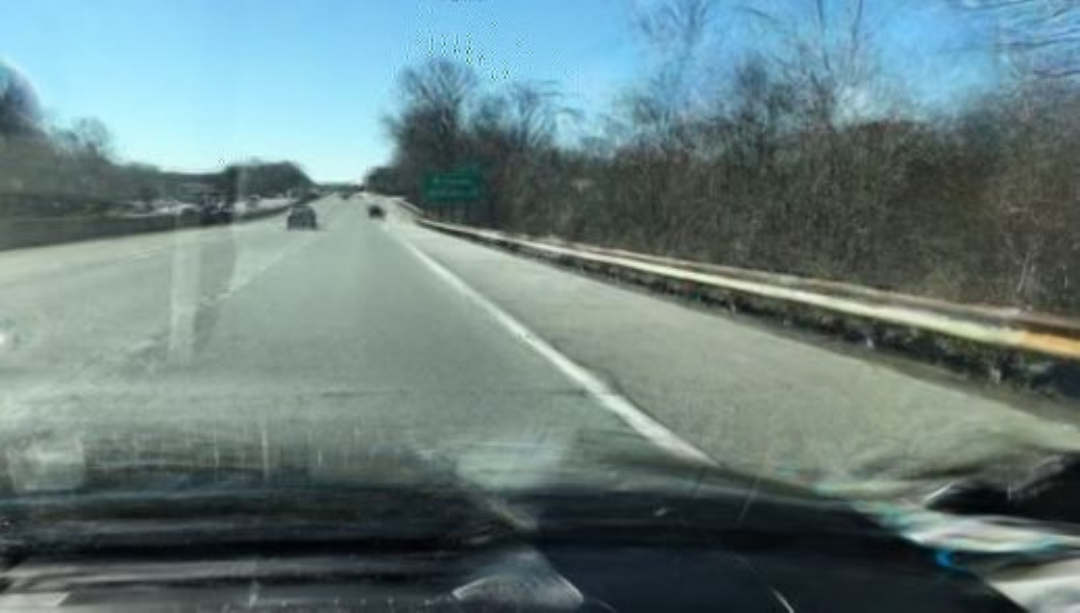} & \includegraphics[width=\qw]{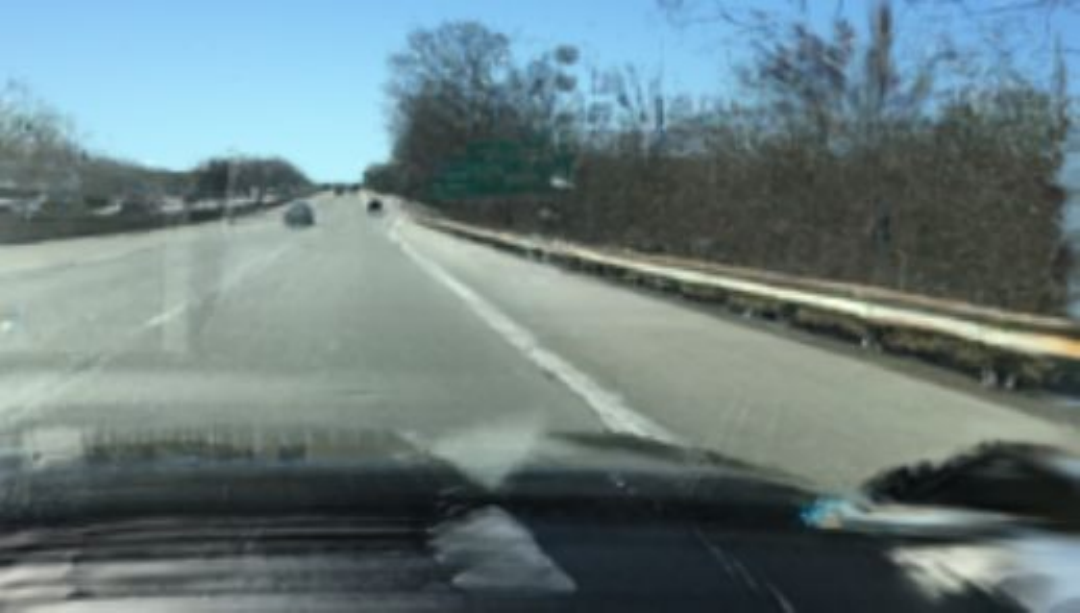} & \includegraphics[width=\qw]{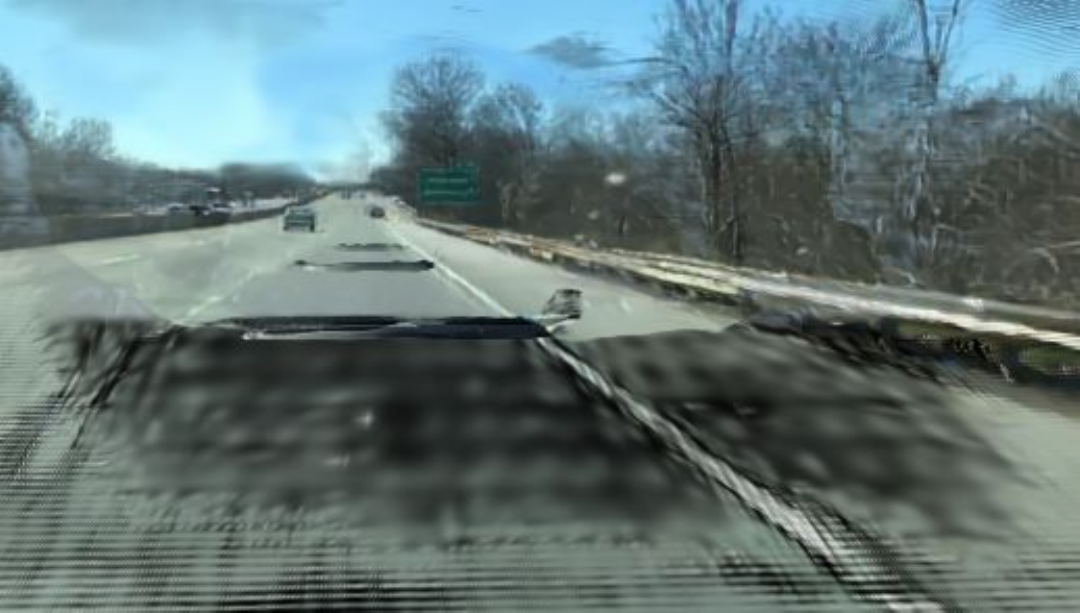} & \includegraphics[width=\qw]{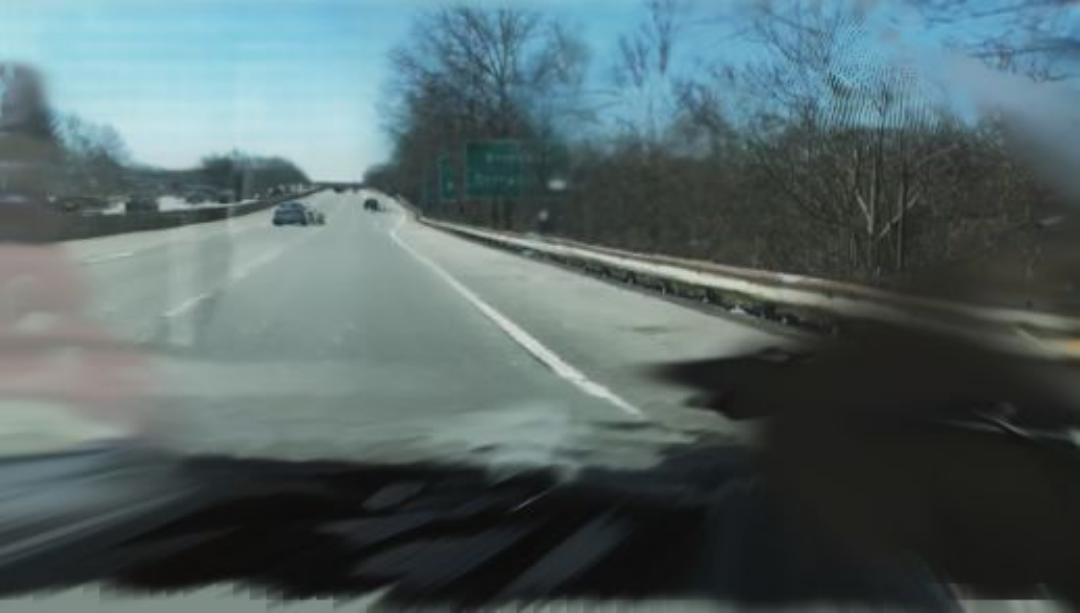} & \includegraphics[width=\qw]{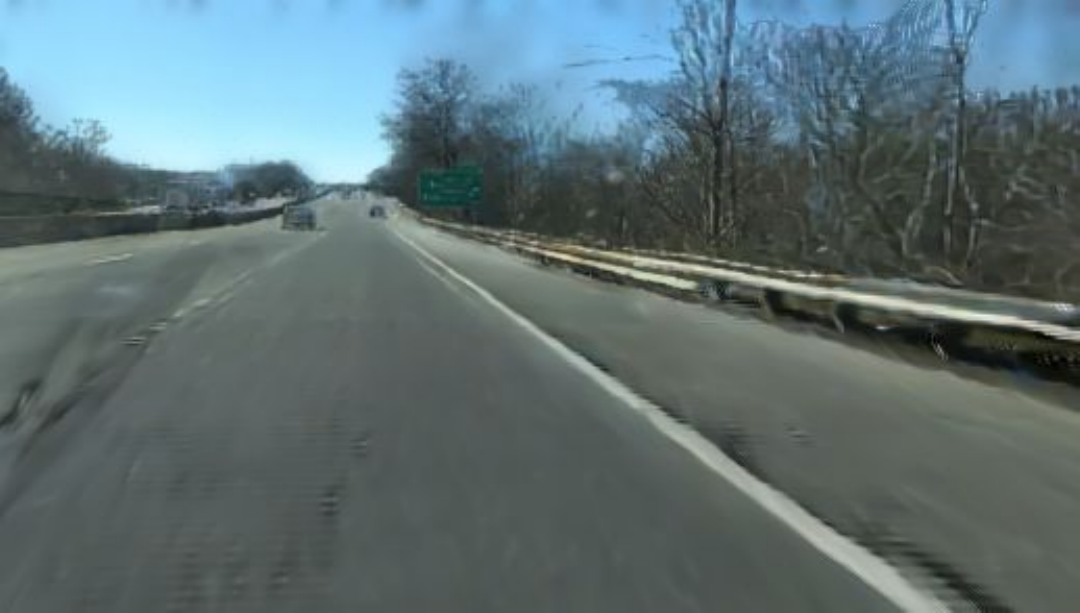} \\
\end{tabular}
\caption{\textbf{Qualitative comparison} of baseline methods and our method on the \dataset dataset and real in-the-wild driving videos. Top: synthetic clips from the Waymo test split of \dataset. Bottom: real dashcam videos from MM-AU~\citep{fang2024abductive} and BDD100K~\citep{yu2020bdd100k}, which have no ground truth.}
\label{fig:qualitative}
\end{figure*}
\begin{table}[!htbp]
\caption{\textbf{Zero-shot generalization} on nuScenes and Argoverse2. Our model shows generalization ability in zero-shot NVS on other datasets.}
\label{tab:zeroshot}
\centering
\small
\setlength{\tabcolsep}{0pt}
\begin{tabular*}{\linewidth}{@{\extracolsep{\fill}}l cccc cccc@{}}
\toprule
\multirow{2}{*}{Method} & \multicolumn{4}{c}{nuScenes} & \multicolumn{4}{c}{Argoverse2} \\
\cmidrule(r{2pt}){2-5}\cmidrule(l{2pt}){6-9}
 & PSNR$\uparrow$ & SSIM$\uparrow$ & LPIPS$\downarrow$ & AbsRel$\downarrow$ & PSNR$\uparrow$ & SSIM$\uparrow$ & LPIPS$\downarrow$ & AbsRel$\downarrow$ \\
\midrule
DGGT & 17.30 & 0.584 & \underline{0.326} & \underline{0.209} & 16.72 & 0.571 & \underline{0.303} & \underline{0.201} \\
STORM & \underline{18.70} & \underline{0.605} & 0.413 & 0.280 & \underline{17.90} & \underline{0.588} & 0.433 & 0.313 \\
Depth Anything 3 & 18.36 & 0.507 & 0.347 & 0.567 & 17.67 & 0.483 & 0.343 & 0.409 \\
Instant NuRec & 17.94 & 0.545 & 0.400 & 0.331 & 16.22 & 0.488 & 0.541 & 0.456 \\
\midrule
\method & \textbf{19.94} & \textbf{0.674} & \textbf{0.216} & \textbf{0.170} & \textbf{20.40} & \textbf{0.655} & \textbf{0.197} & \textbf{0.168} \\
\bottomrule
\end{tabular*}
\end{table}
\paragraph{Novel View Synthesis.} \Cref{tab:main} reports the results on the Waymo test split of \dataset, where \method outperforms all baselines on every image quality and depth metric. The completion further improves the quality of the unobserved region and leaves the observed region almost unchanged. \Cref{fig:qualitative} (top) provides the qualitative comparison. PVG is optimized from only four input frames, and its scenes are blurry overall. STORM and DGGT reconstruct the occluders as part of the scene, which leaves obvious artifacts on the road, while the scenes of Instant NuRec collapse. In contrast, \method removes the occluders and recovers the occluded road, which gives a clean reconstruction. To further assess generalization, we evaluate on nuScenes and Argoverse2 in a zero-shot setting, as shown in \cref{tab:zeroshot}, where the model is trained only on Waymo and is not fine-tuned. \method achieves the best results on all metrics of both datasets, which shows its generalization and robustness on different camera setups and driving scenes.

\paragraph{Real-World Performance.} In-the-wild driving videos, such as dashcam videos, are the input that this task faces in practice. Their cameras and scenes differ from the Waymo data used for training, and their occluders are captured by the camera rather than composited. \Cref{fig:qualitative} (bottom) shows the qualitative comparison. The baselines fail in the same way as on the synthetic data: the occluders and watermarks are kept in the scene or leave artifacts on the road. \method still produces a clean and complete reconstruction, which shows that our model transfers to real videos.

\subsection{More Analysis}
\label{sec:ablation}
\begin{table}[!htbp]
\caption{\textbf{Ablation of the training data and the model components.} Top: data components added one at a time. Bottom: model components added one at a time to the baseline fine-tuned on \dataset.}
\label{tab:ablation}
\centering
\small
\setlength{\tabcolsep}{0pt}
\begin{tabular*}{\linewidth}{@{\extracolsep{\fill}}l ccc ccc@{}}
\toprule
\multirow{2}{*}{Setting} & \multicolumn{3}{c}{Observed region $\obs$} & \multicolumn{3}{c}{Unobserved region $\unobs$} \\
\cmidrule(r{2pt}){2-4}\cmidrule(l{2pt}){5-7}
 & PSNR$\uparrow$ & SSIM$\uparrow$ & LPIPS$\downarrow$ & PSNR$\uparrow$ & LPIPS$\downarrow$ & DISTS$\downarrow$ \\
\midrule
\multicolumn{7}{@{}l@{}}{\textit{Training data, \cref{sec:data}}} \\
Random Masks & 21.16 & 0.668 & 0.151 & 11.50 & 0.616 & 0.351 \\
+ Real Opaque Occluders & \underline{21.86} & \underline{0.694} & \underline{0.136} & \underline{18.48} & \underline{0.413} & \underline{0.293} \\
+ Translucent Reflections & \textbf{22.65} & \textbf{0.701} & \textbf{0.128} & \textbf{19.52} & \textbf{0.400} & \textbf{0.288} \\
\midrule
\multicolumn{7}{@{}l@{}}{\textit{Model components, \cref{sec:method}}} \\
Baseline + \dataset & 22.33 & 0.682 & 0.178 & 21.57 & 0.428 & 0.311 \\
+ Amodal Geo. Recovery & \underline{22.46} & \underline{0.687} & \underline{0.138} & \underline{22.39} & \underline{0.339} & \underline{0.273} \\
+ Observ. Recon. \& Gen. Comp. & \textbf{22.65} & \textbf{0.699} & \textbf{0.129} & \textbf{22.90} & \textbf{0.318} & \textbf{0.267} \\
\bottomrule
\end{tabular*}
\end{table}
\paragraph{Ablation on Training Data.} We first fix the model to \method without generative completion and build up its training data step by step, as shown in the upper part of \cref{tab:ablation}. We start from random free-form masks with the same occlusion rate as the harvested layers. Replacing the masks with the opaque regions of the harvested layers of \cref{sec:data_harvest} improves all metrics, and adding the translucent reflections gives the full \dataset and improves the performance further.

\newlength{\ablw}\setlength{\ablw}{0.2\linewidth}
\begin{figure}[!htbp]
\centering
\setlength{\tabcolsep}{1pt}
\renewcommand{\arraystretch}{0.5}
\begin{tabular}{@{}cccc@{}}
\scriptsize Input & \scriptsize \shortstack{Baseline\\+ \dataset} & \scriptsize \shortstack{+ Amodal Geo.\\Recovery} & \scriptsize \shortstack{+ Observ. Recon.\\\& Gen. Comp.} \\[2pt]
\includegraphics[width=\ablw]{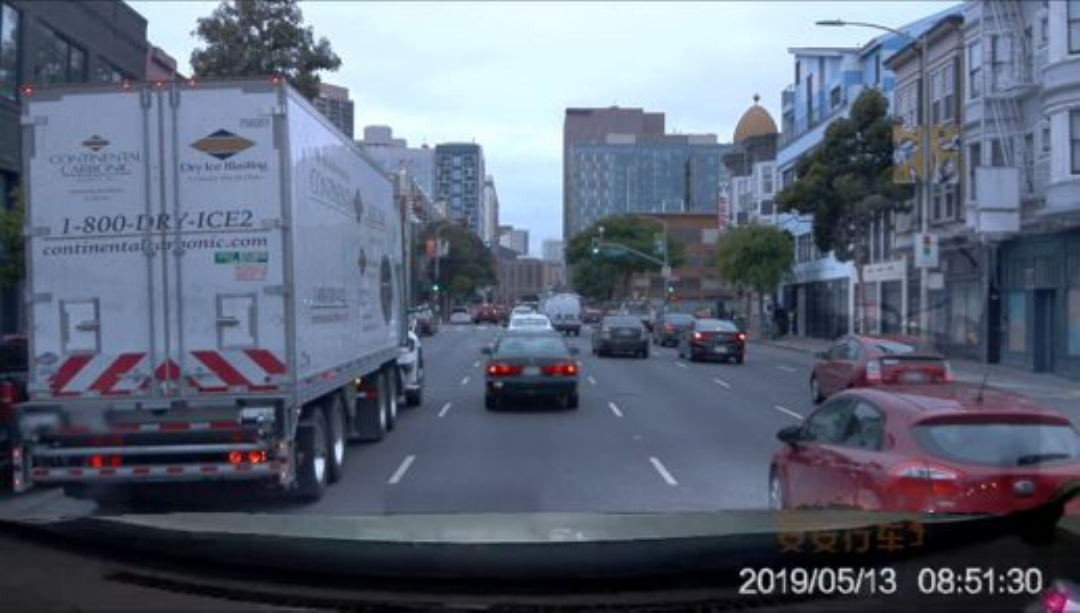} & \includegraphics[width=\ablw]{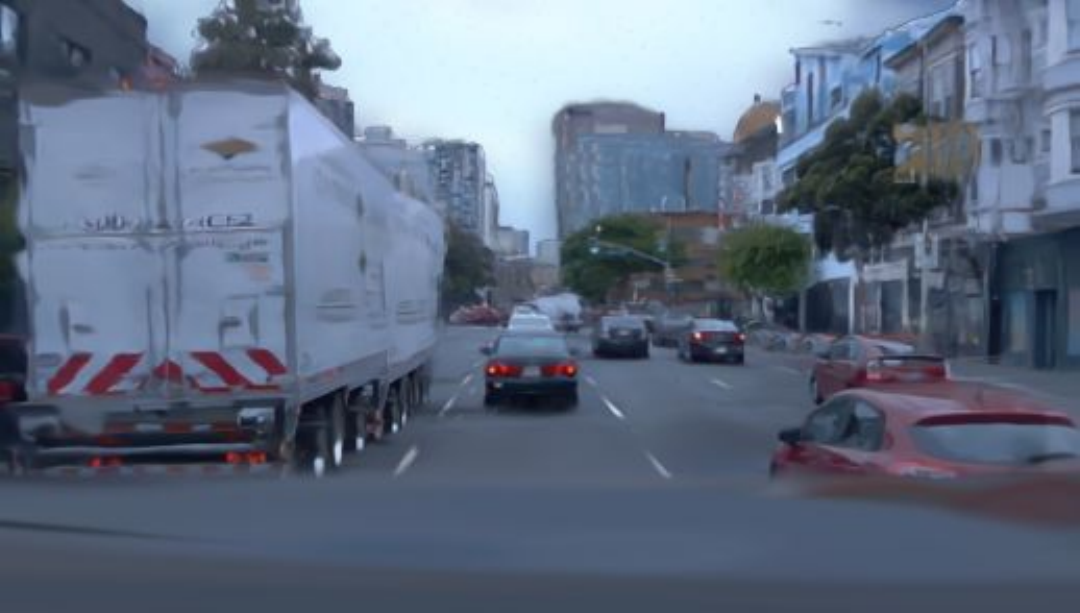} & \includegraphics[width=\ablw]{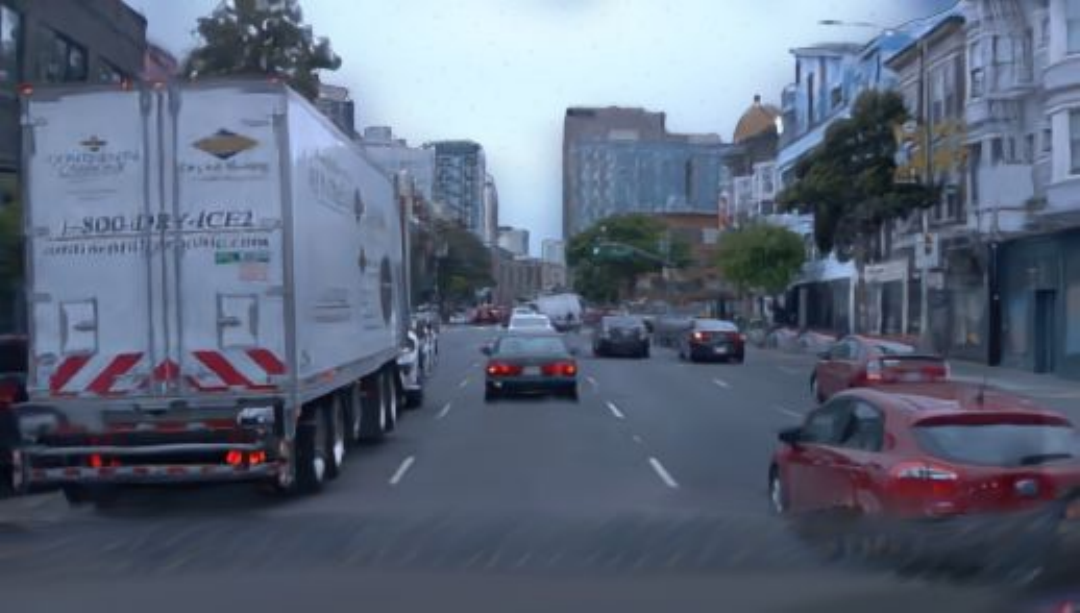} & \includegraphics[width=\ablw]{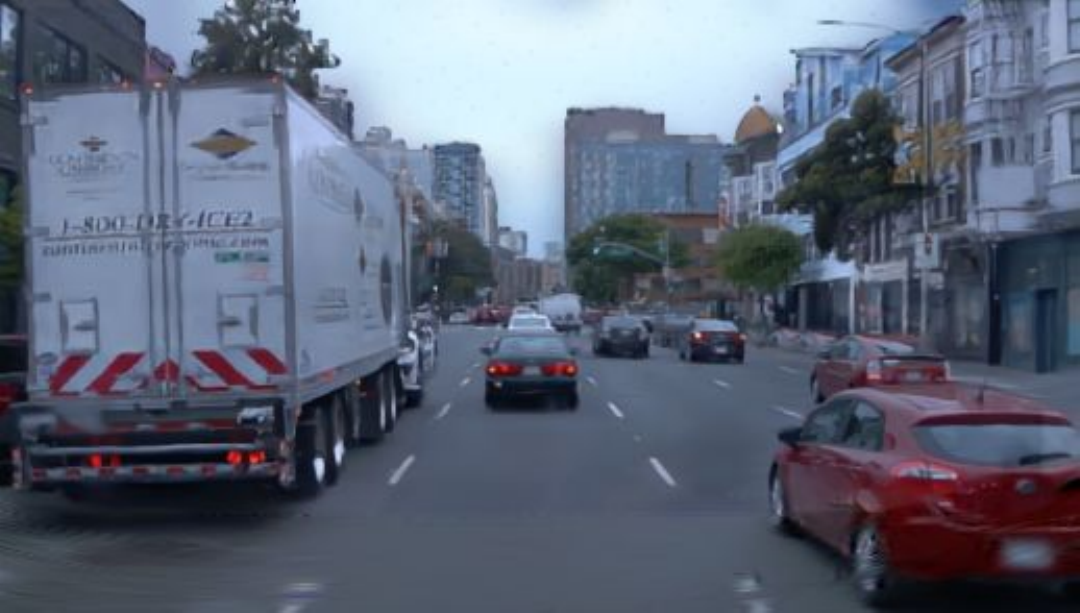} \\
\includegraphics[width=\ablw]{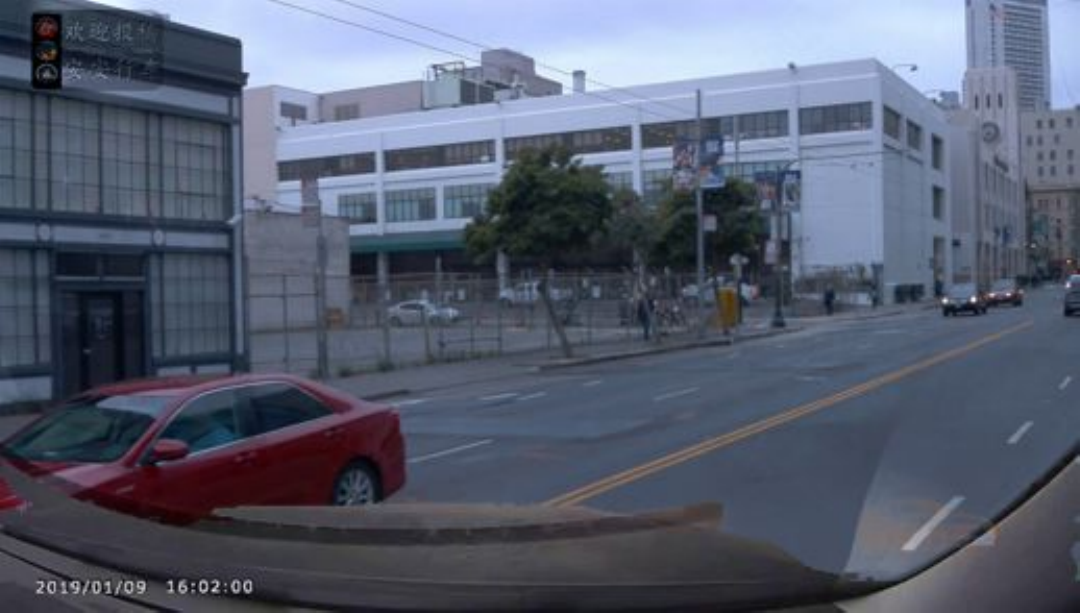} & \includegraphics[width=\ablw]{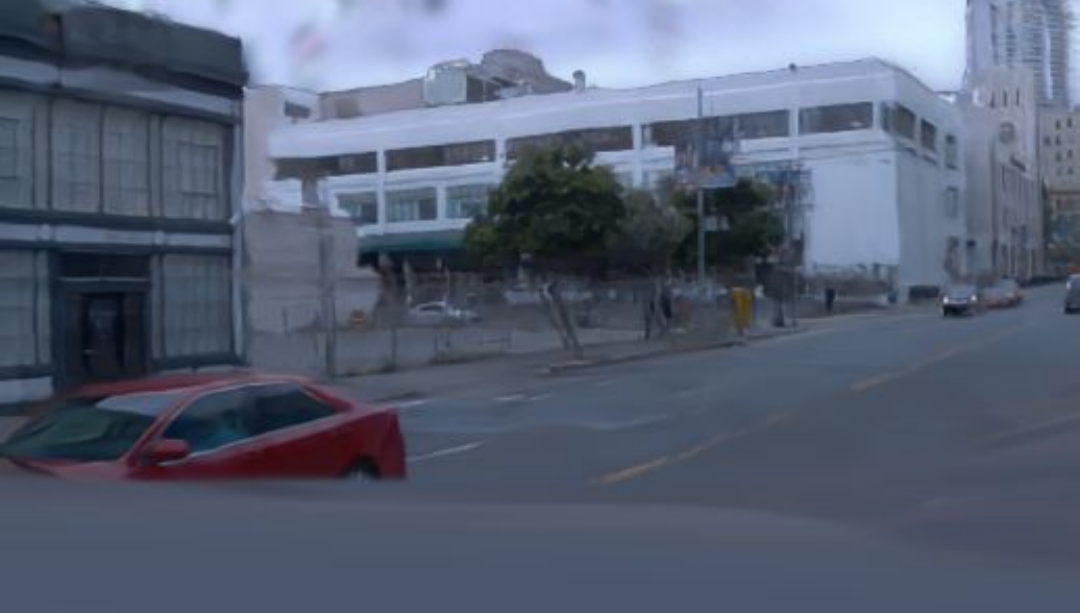} & \includegraphics[width=\ablw]{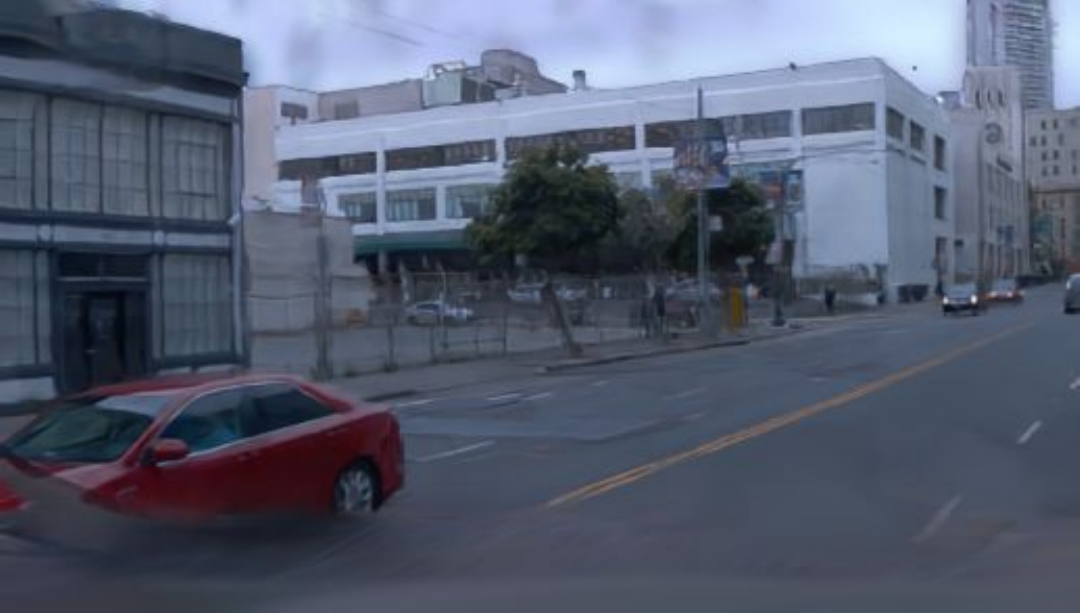} & \includegraphics[width=\ablw]{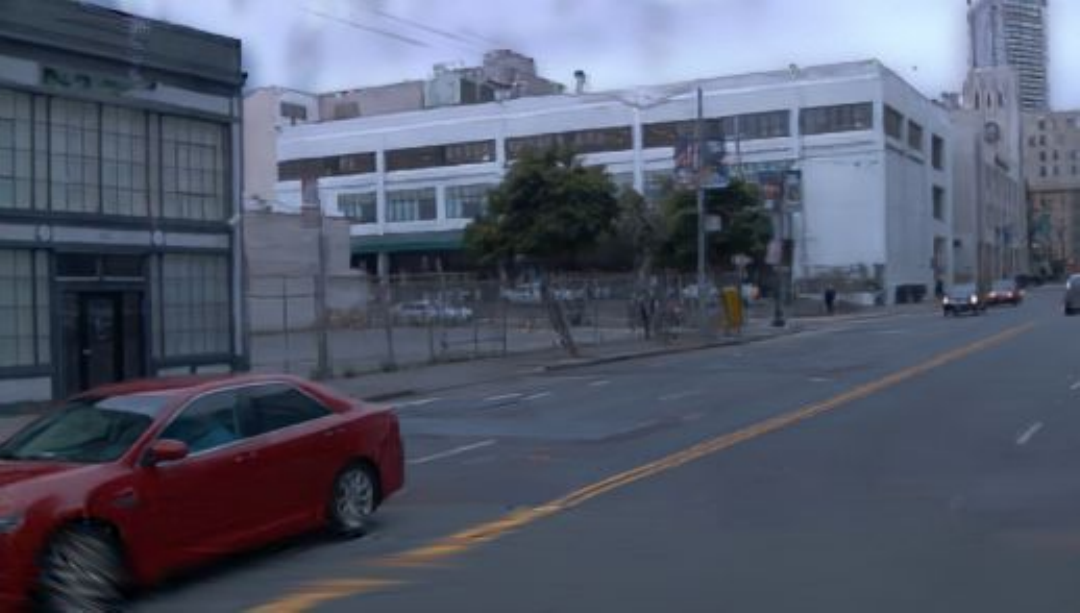} \\
\end{tabular}
\caption{\textbf{Visual ablation} of the model components in \cref{tab:ablation}. Fine-tuning on \dataset alone places Gaussians at wrong positions in the occluded region. Amodal geometry recovery alleviates this problem, and observed appearance reconstruction with generative completion further completes the scene.}
\label{fig:ablation}
\end{figure}
\paragraph{Ablation on Model Components.} We start from the baseline, DGGT fine-tuned on \dataset, and add the components one at a time, as summarized in the lower part of \cref{tab:ablation} and \cref{fig:ablation}. The PSNR differs little across the three rows, and the baseline already reaches 21.57\,dB on the unobserved region, but a high PSNR here does not mean that the scene is recovered well. PSNR measures the average per-pixel error, and the road is nearly uniform in color, so a blob in a color close to the road is enough to obtain a high PSNR. As the second column of \cref{fig:ablation} shows, the baseline outputs exactly such a blob, and its Gaussians are placed at wrong positions, so it covers content that is visible in the input. For example, in the first row, the bottom of the truck on the left is not occluded in the input, but it is covered by the gray blob. The improvement in the perceptual metrics further reflects this gap. Amodal geometry recovery makes depth and cameras under occlusion more accurate, so the Gaussians return to the correct positions, and the content covered by the blob reappears in the third column. Observed appearance reconstruction and generative completion then bring all metrics to their best values. In the fourth column, the blob gives way to sharp and plausible content, such as the complete red car in both rows.

\newcommand{\dlt}[1]{$_{\color{gray}#1}$}
\begin{table}[!htbp]
\caption{\textbf{Results by occlusion severity.} Full-frame metrics on the novel views. The gray subscripts give the performance gap between \method and DGGT~\citep{chen2026dggt}.}
\label{tab:analysis}
\centering
\small
\setlength{\tabcolsep}{0pt}
\begin{tabular*}{\linewidth}{@{\extracolsep{\fill}}l c r@{\extracolsep{0pt}}l@{\extracolsep{\fill}} c r@{\extracolsep{0pt}}l@{\extracolsep{\fill}} c r@{\extracolsep{0pt}}l@{}}
\toprule
\multirow{2}{*}{Occluder area} & \multicolumn{3}{c}{$\le 10\%$} & \multicolumn{3}{c}{$10\%$--$20\%$} & \multicolumn{3}{c}{$> 20\%$} \\
\cmidrule{2-4}\cmidrule{5-7}\cmidrule{8-10}
 & DGGT & \multicolumn{2}{c}{\method} & DGGT & \multicolumn{2}{c}{\method} & DGGT & \multicolumn{2}{c}{\method} \\
\midrule
PSNR$\uparrow$ & 20.58 & \textbf{23.25} & \dlt{+2.67} & 18.86 & \textbf{22.52} & \dlt{+3.66} & 17.02 & \textbf{21.95} & \dlt{+4.93} \\
SSIM$\uparrow$ & 0.656 & \textbf{0.708} & \dlt{+0.05} & 0.596 & \textbf{0.677} & \dlt{+0.08} & 0.555 & \textbf{0.668} & \dlt{+0.11} \\
LPIPS$\downarrow$ & 0.215 & \textbf{0.138} & \dlt{-0.08} & 0.260 & \textbf{0.160} & \dlt{-0.10} & 0.323 & \textbf{0.202} & \dlt{-0.12} \\
AbsRel$\downarrow$ & 0.109 & \textbf{0.095} & \dlt{-0.01} & 0.167 & \textbf{0.110} & \dlt{-0.06} & 0.225 & \textbf{0.148} & \dlt{-0.08} \\
\bottomrule
\end{tabular*}
\end{table}
\paragraph{Occlusion Severity.} We group the test clips into three bins by the share of the frame covered by the occluder and examine how the methods behave as the occlusion becomes heavier, as shown in \cref{tab:analysis}. As the occluder area grows, the quality of DGGT drops quickly. Its PSNR falls by 3.56\,dB from the lightest to the heaviest occlusion, because the occluder is reconstructed as part of the scene and also disturbs the geometry estimation of the other regions. \method is much more stable and loses only 1.30\,dB over the same range, so its lead over DGGT widens from 2.67\,dB to 4.93\,dB. This shows that the heavier the occlusion is, the more \method gains. The remaining drop mainly comes from the unobserved region, which grows with the occluder and whose content can only be generated rather than reconstructed.

\subsection{Closed-Loop Simulation}
\label{sec:closed_loop}
\begin{table}[!htbp]
\caption{\textbf{Consistency of closed-loop simulation with the NuRec reference world.} Deviation is the mean absolute difference of each driving metric from the reference over the policies, in points. Correlation is the Pearson correlation of the per-policy values, where 1 means the policies fully keep their relative standing.}
\label{tab:sim}
\centering
\small
\setlength{\tabcolsep}{0pt}
\begin{tabular*}{\linewidth}{@{\extracolsep{\fill}}l ccc ccc@{}}
\toprule
\multirow{2}{*}{Reconstruction} & \multicolumn{3}{c}{Deviation$\downarrow$} & \multicolumn{3}{c}{Correlation$\uparrow$} \\
\cmidrule{2-4}\cmidrule{5-7}
 & Collision & Off-road & Progress & Collision & Off-road & Progress \\
\midrule
DGGT~\citep{chen2026dggt} & 5.2 & 10.4 & 10.0 & 0.30 & 0.14 & 0.92 \\
\method & \textbf{2.1} & \textbf{5.7} & \textbf{2.4} & \textbf{0.90} & \textbf{0.34} & \textbf{0.99} \\
\bottomrule
\end{tabular*}
\end{table}
We use AlpaSim~\citep{nvidia2025alpasim} to validate the downstream utility and the simulation capability of \method. Five recent driving policies~\citep{bartoccioni2025vavim,zhao2026simwam,xiong2026recogdrive,wang2025alpamayo,chen2026devil} are run in closed loop on 150 scenes, and only the reconstruction that renders the camera is swapped. The reference world is the NuRec reconstruction that AlpaSim uses by default, a production-grade 3DGS-based simulation solution optimized per scene from the clean multi-sensor recordings of the vehicle. \Cref{tab:sim} compares it with the worlds that DGGT and \method reconstruct from the obstructed video of the same scenes. \method is closer to the reference world on every measure.

\FloatBarrier
\section{Conclusion}
\label{sec:conclusion}
We present \method, a feed-forward model for amodal 4D reconstruction of driving scenes, which reconstructs the full 4D scene from obstructed driving videos. It first recovers geometry under obstructed inputs and then reconstructs appearance only in the observed regions, while the unobserved regions are filled by generative completion. \method clearly outperforms existing methods on \dataset and generalizes to other datasets and real in-the-wild driving videos. In closed-loop simulation, its scenes are also more consistent with a clean reference world than those of the baseline method. Night scenes and the tracking of dynamic objects under obstructed inputs remain its limitations. In safety-critical corner cases, traffic participants are often close to the ego vehicle and partly hidden by the hood, and how to reliably recover their motion is left for future work.

\section*{LLM Usage Statement}
\label{sec:llm_statement}
We used Claude Opus 5.5 from Anthropic and GPT-6.1 SOL from OpenAI to help polish the text, to check grammar, and to help write the code that evaluates, analyzes and plots our results. All technical content and data are the authors' own work. All AI-assisted content was reviewed and verified by the authors, who take full responsibility for this paper.

\clearpage
\beginappendix

This appendix is organized as follows.
\Cref{sec:supp_data} describes the construction of \dataset and its statistics.
\Cref{sec:supp_impl} gives the implementation details of \method.
\Cref{sec:supp_eval} describes the evaluation protocol and the baselines, and shows more results on real in-the-wild driving videos.
\Cref{sec:supp_sim} gives the details of the closed-loop simulation.
\Cref{sec:supp_results} reports additional results.

\section{\dataset Details}
\label{sec:supp_data}
This section gives the details of the curation pipeline of \cref{sec:data}. It covers the layer decomposition, the opacity refinement, the quality control and the composition, and ends with statistics of the occluder layers.

\newlength{\sdlab}\setlength{\sdlab}{8pt} %
\newlength{\sdw}\setlength{\sdw}{\dimexpr(\textwidth-\sdlab-12pt)/6\relax} %
\newlength{\sdh}\setlength{\sdh}{\dimexpr\sdw*294/518\relax} %
\newcommand{\sdside}[1]{\makebox[\sdlab]{\rotatebox{90}{\makebox[\sdh][c]{\scriptsize\vphantom{Ay}#1}}}}
\newcommand{\sdspan}[3]{\makebox[\sdlab]{\raisebox{0pt}[0pt][0pt]{\rotatebox{90}{\makebox[\dimexpr#1#2+\dimexpr\arraystretch\dp\strutbox\relax*(#1-1)\relax][c]{\scriptsize\vphantom{Ay}#3}}}}}
\newlength{\sdow}\setlength{\sdow}{0.225\textwidth} %
\newlength{\sdoh}\setlength{\sdoh}{\dimexpr\sdow*294/518\relax}
\newlength{\sdmid}\setlength{\sdmid}{6pt} %
\newlength{\sdcw}\setlength{\sdcw}{\dimexpr(\textwidth-\sdlab-10pt-\sdmid)/6\relax} %
\newlength{\sdch}\setlength{\sdch}{\dimexpr\sdcw*294/518\relax}
\subsection{Layer Decomposition}
\label{sec:supp_data_decomp}
\paragraph{Source Videos.} The source videos are 9{,}768 dashcam videos from MM-AU~\citep{fang2024abductive}, which were collected from the internet. The videos differ in resolution and length. Most of them are $1280\times720$, and the others range from $480\times360$ to $1920\times1080$. A video has between 50 and 897 frames, with a median of 135. Only the layers from daytime videos are kept. A video counts as daytime when both the day or night label of MM-AU and a brightness check on its frames say so.

\begin{figure*}[!htbp]
\centering
\setlength{\tabcolsep}{1pt}
\renewcommand{\arraystretch}{0.5}
\begin{tabular}{@{}c@{\hspace{2pt}}cccccc@{}}
\sdside{Source} & \includegraphics[width=\sdw]{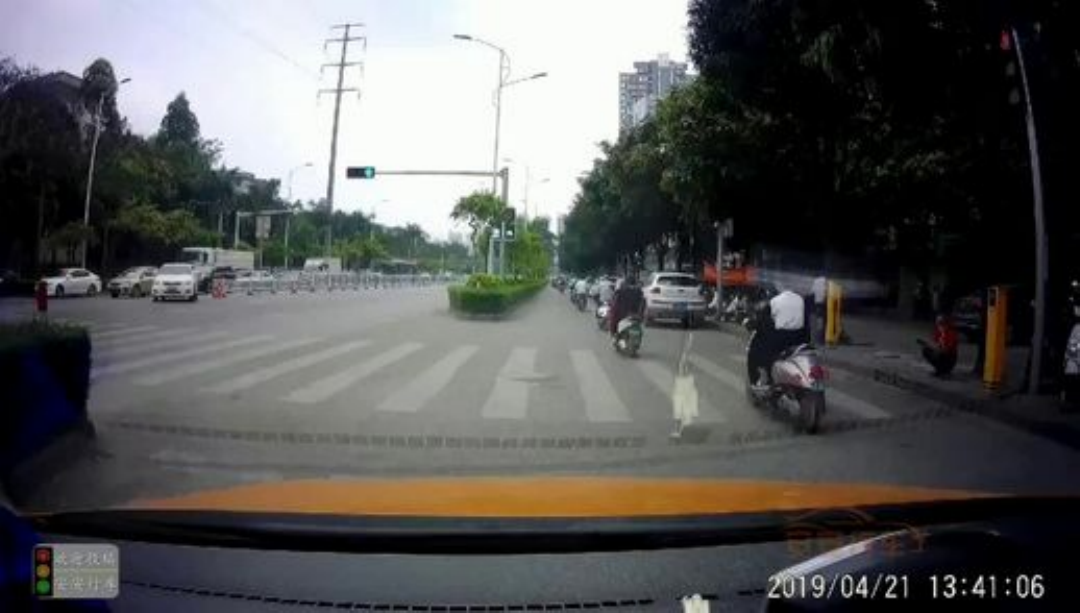} & \includegraphics[width=\sdw]{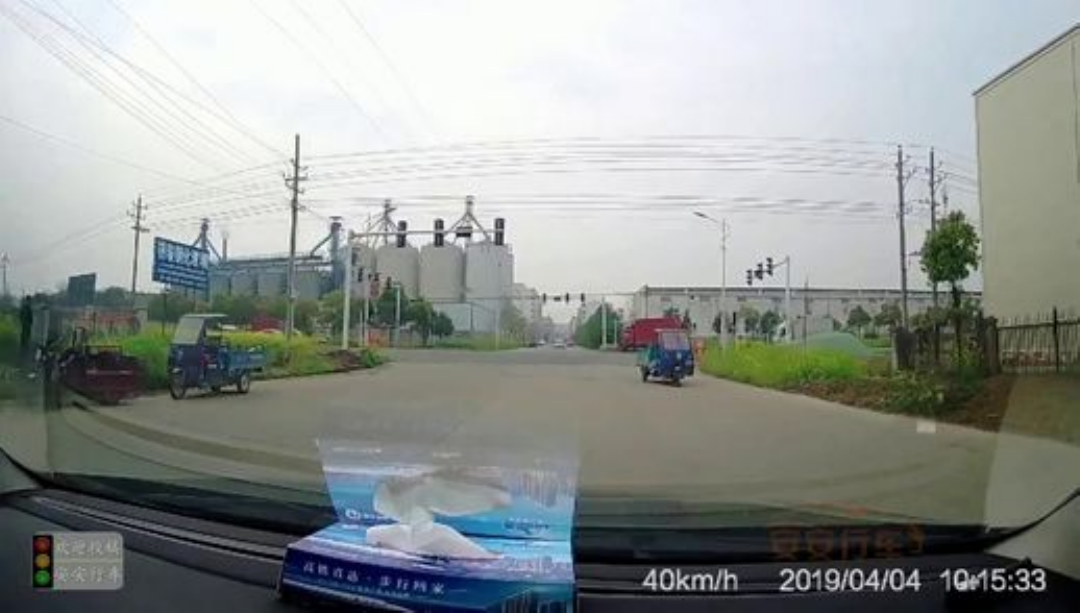} & \includegraphics[width=\sdw]{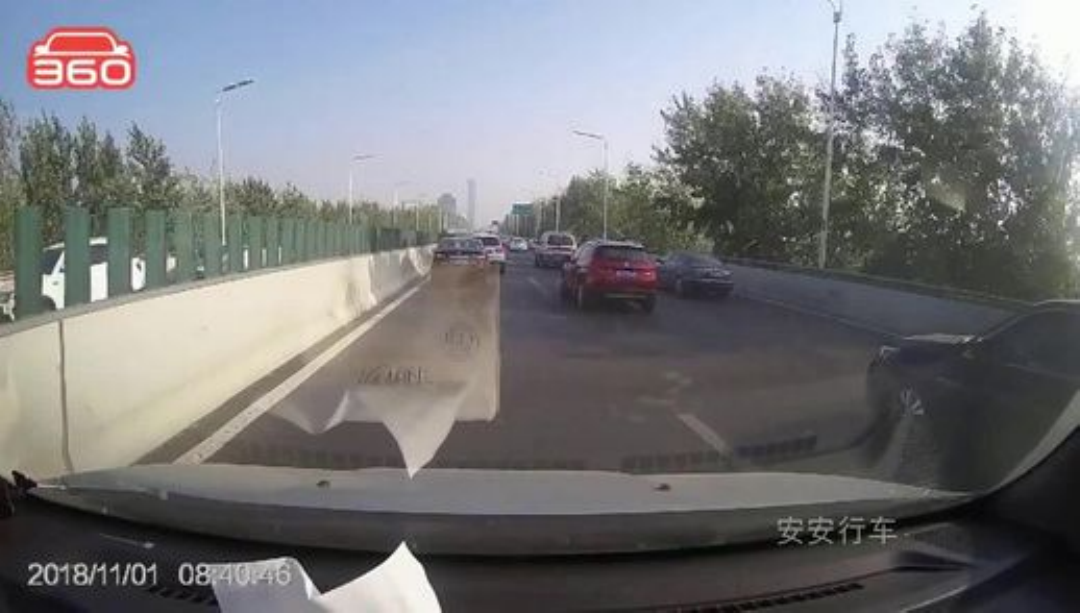} & \includegraphics[width=\sdw]{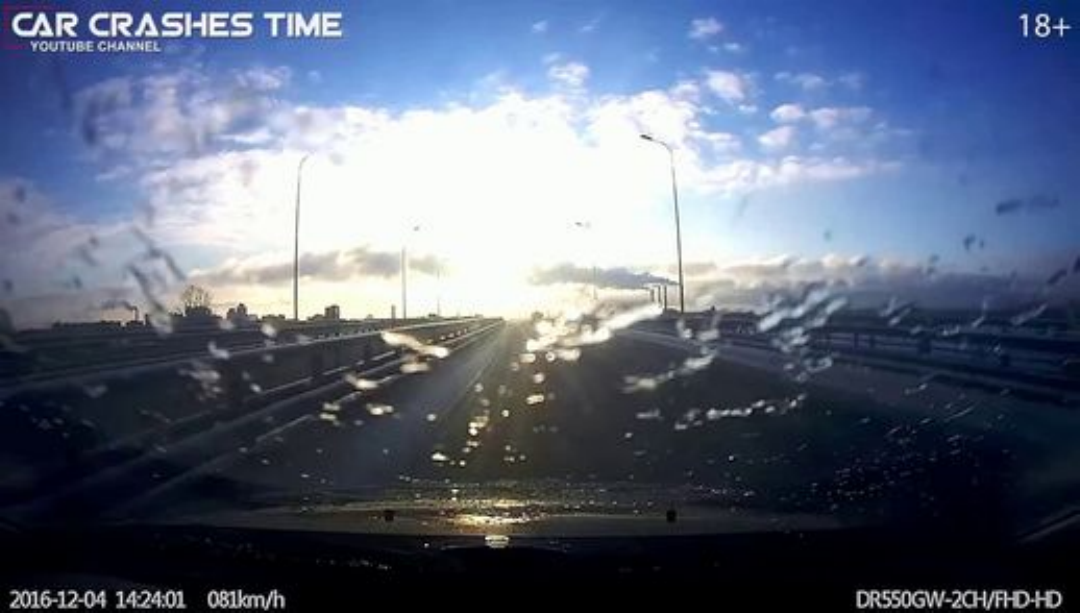} & \includegraphics[width=\sdw]{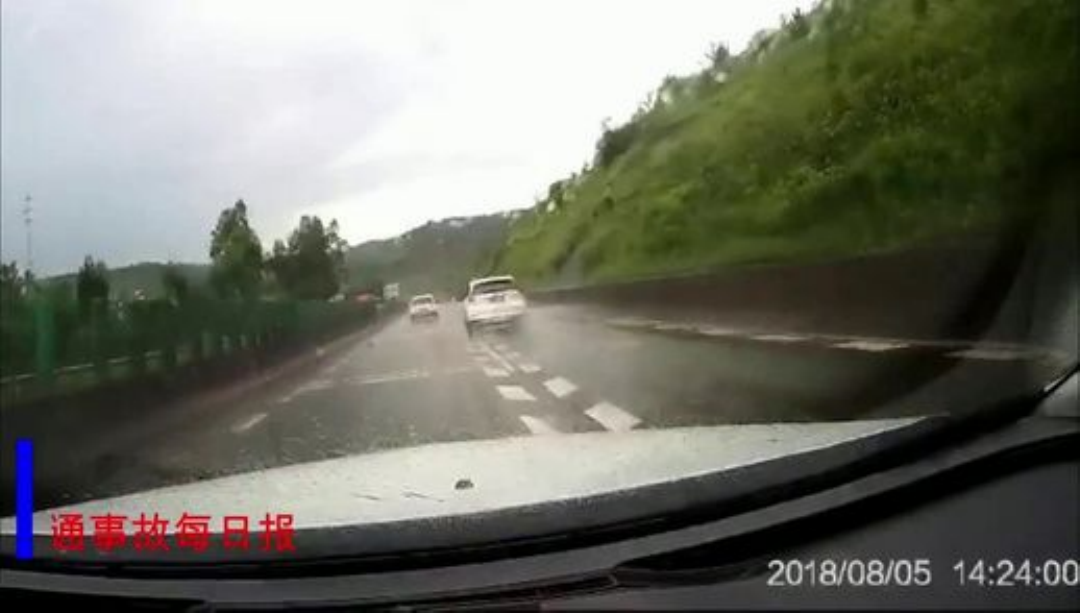} & \includegraphics[width=\sdw]{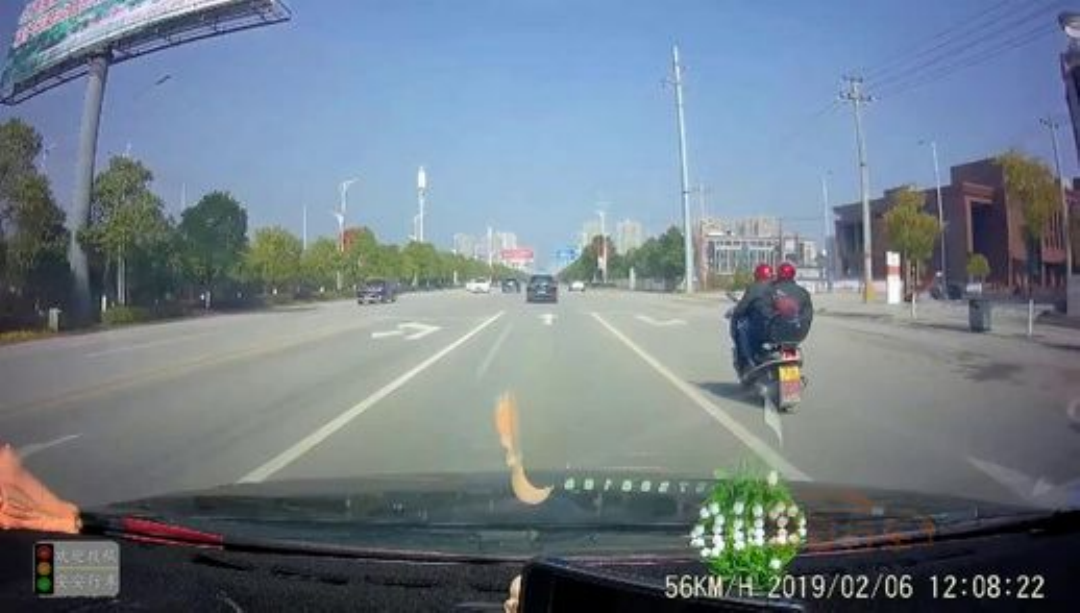} \\
\sdside{Layer} & \includegraphics[width=\sdw]{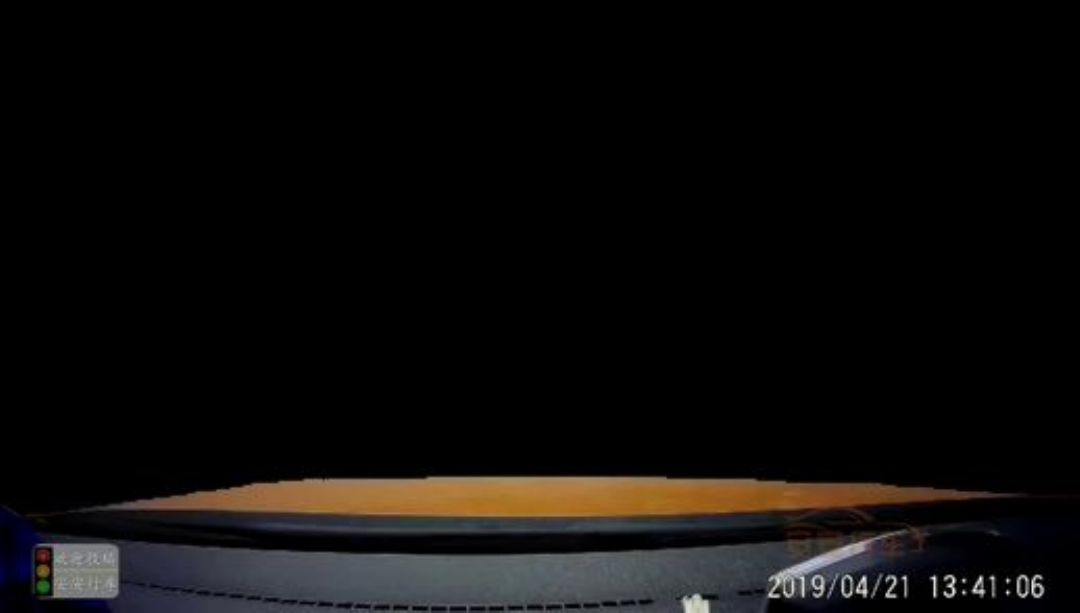} & \includegraphics[width=\sdw]{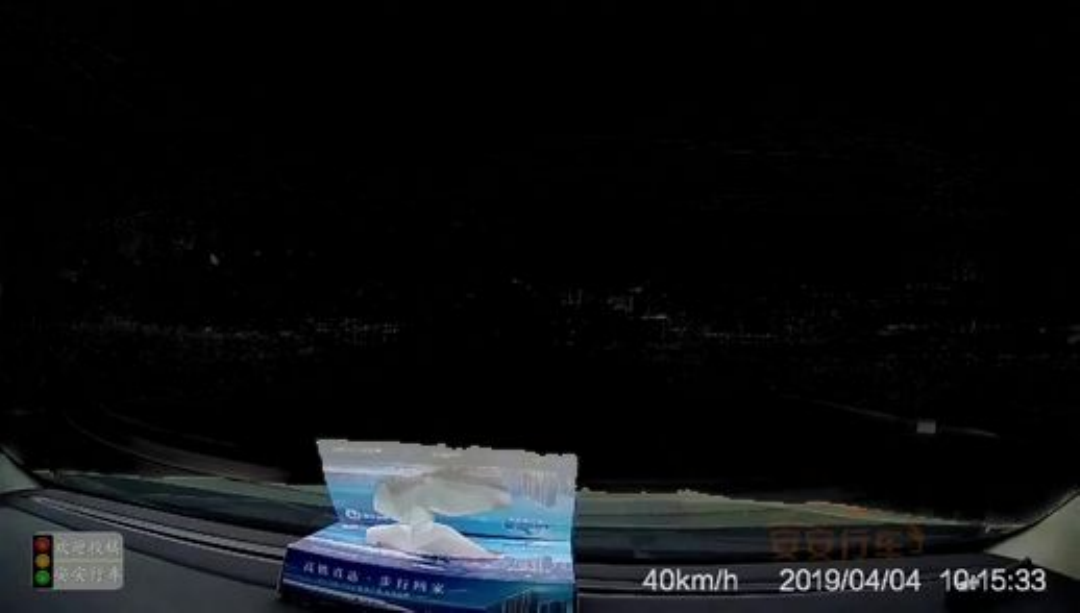} & \includegraphics[width=\sdw]{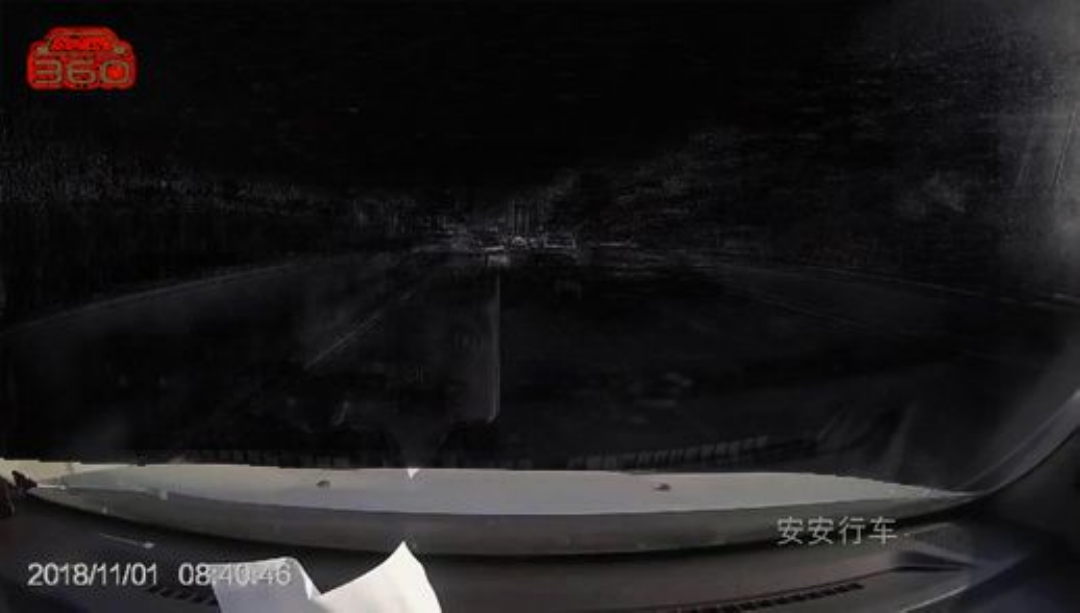} & \includegraphics[width=\sdw]{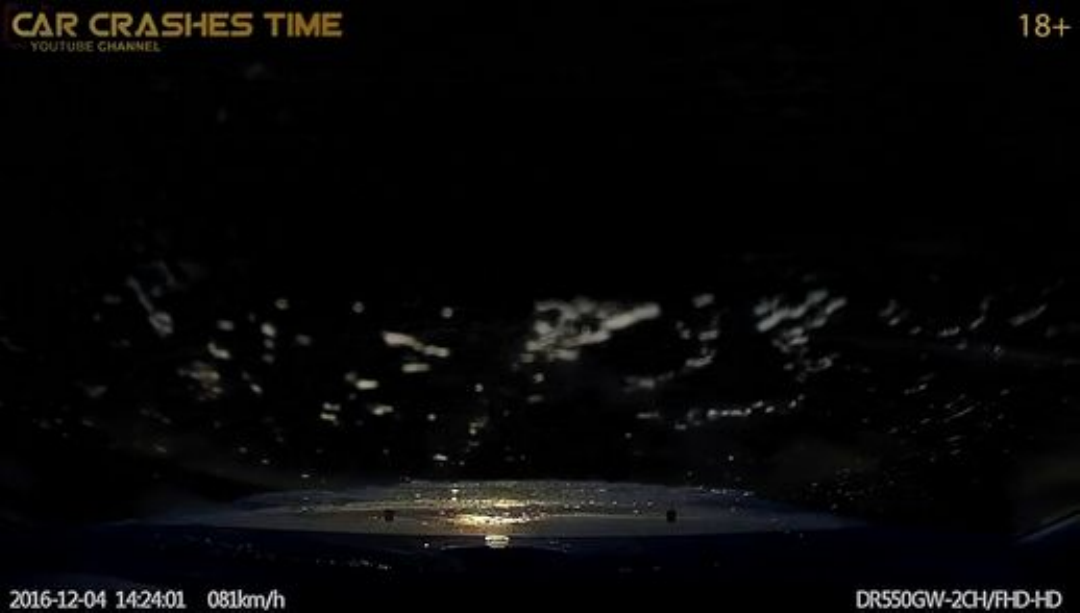} & \includegraphics[width=\sdw]{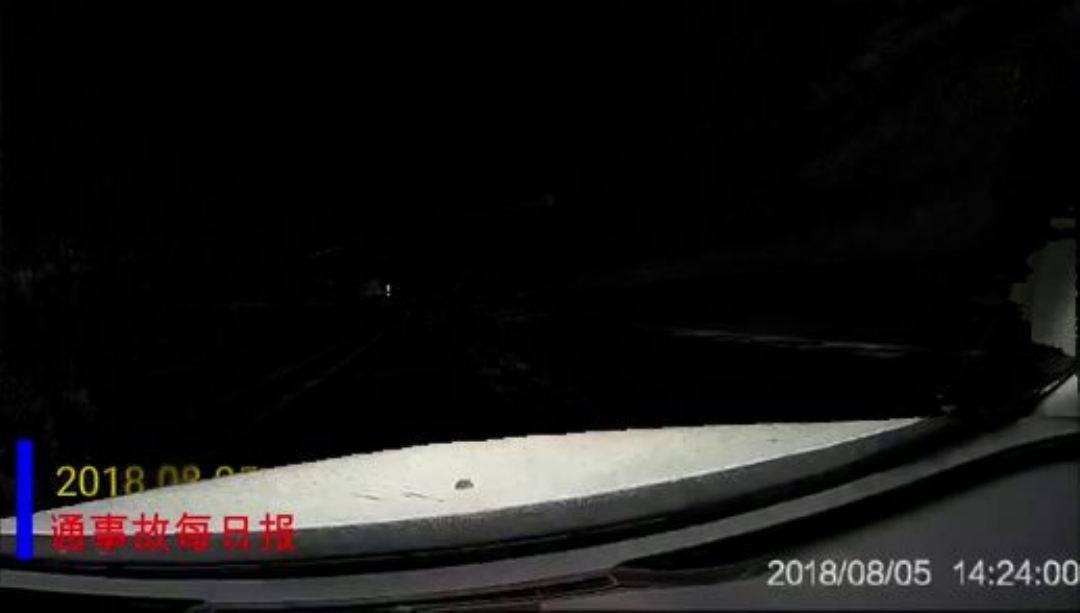} & \includegraphics[width=\sdw]{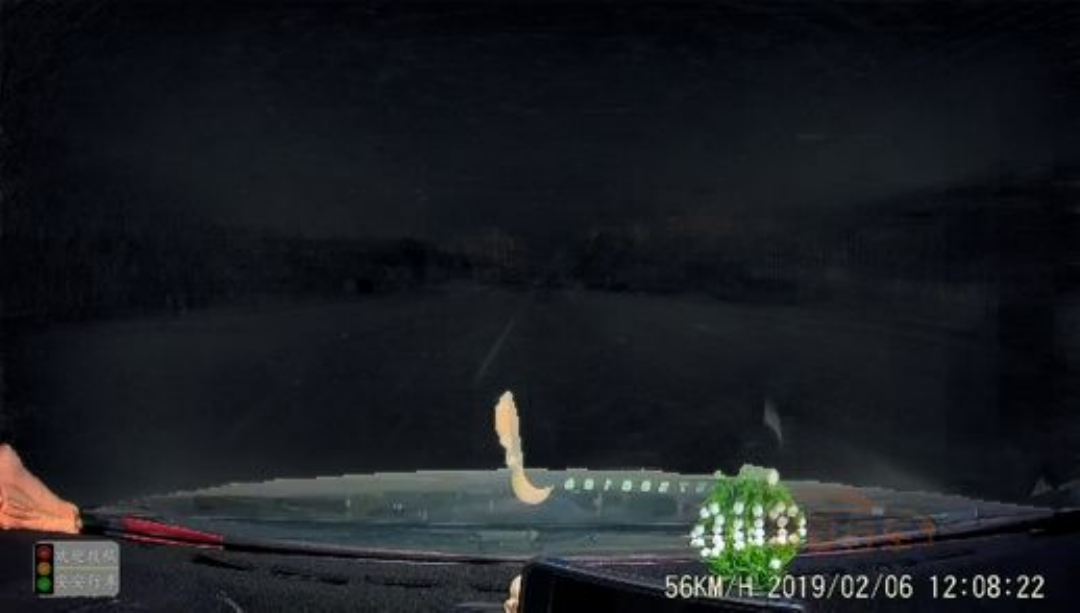} \\[3pt]
\sdside{Source} & \includegraphics[width=\sdw]{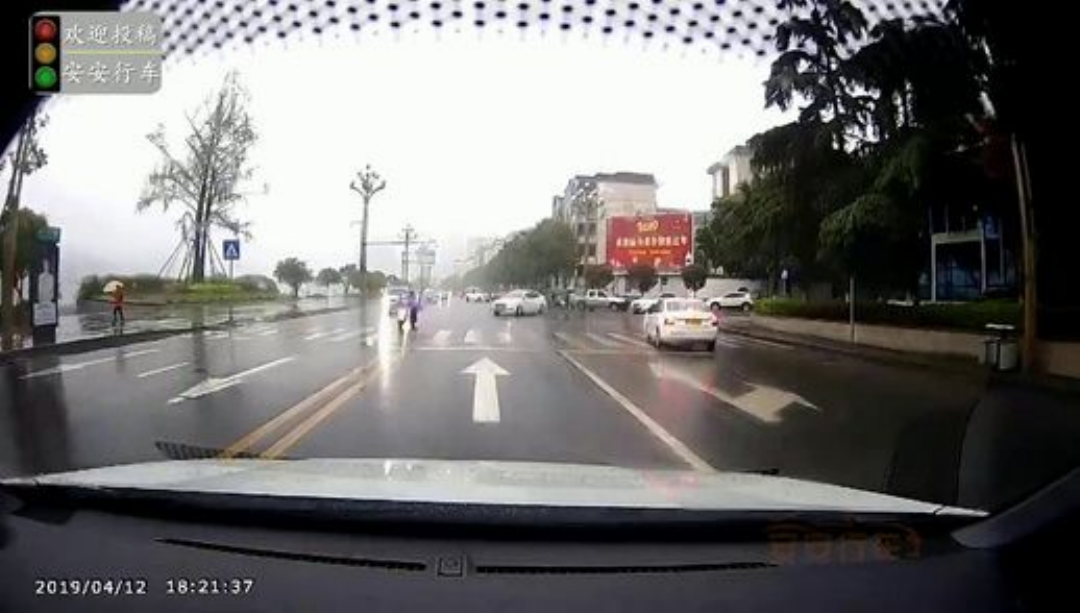} & \includegraphics[width=\sdw]{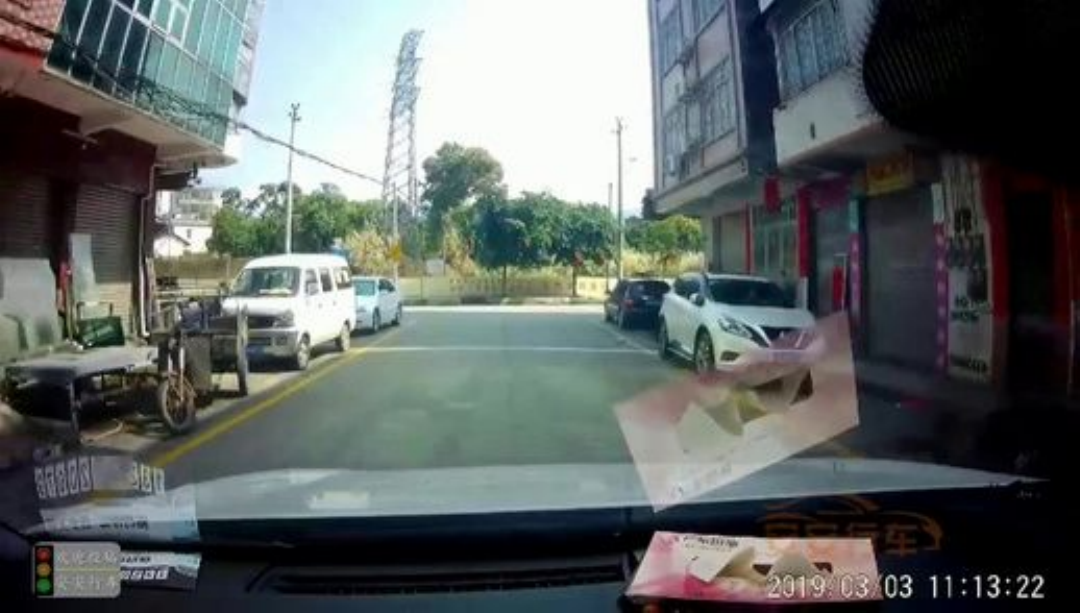} & \includegraphics[width=\sdw]{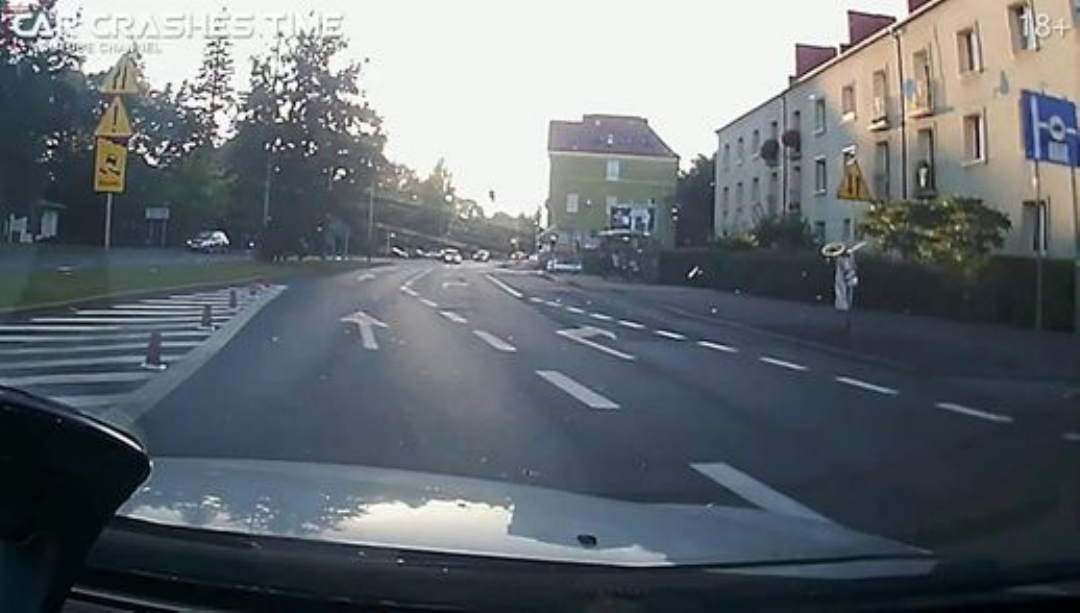} & \includegraphics[width=\sdw]{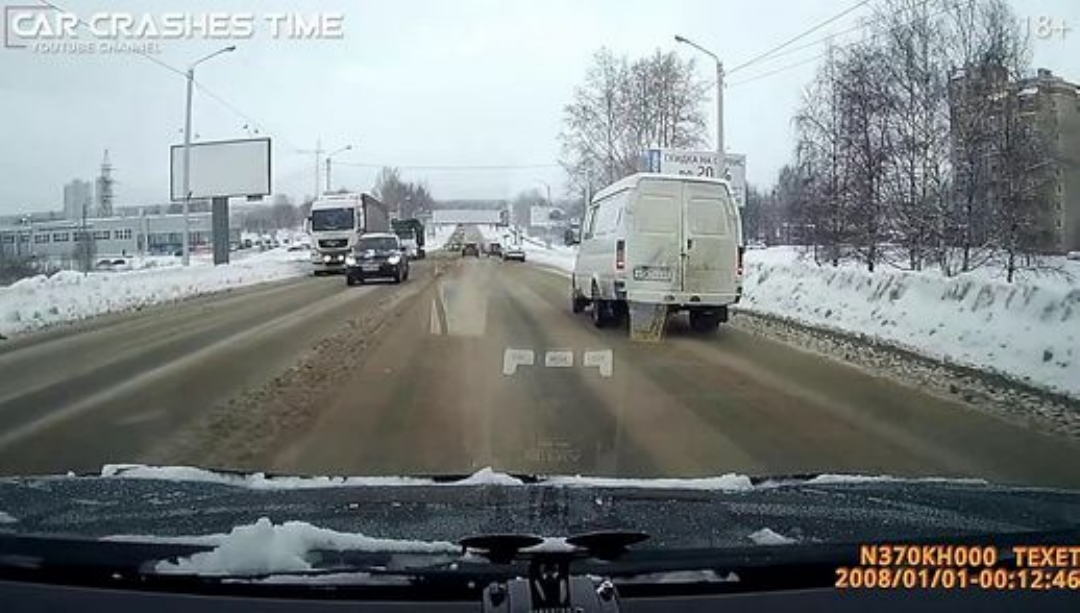} & \includegraphics[width=\sdw]{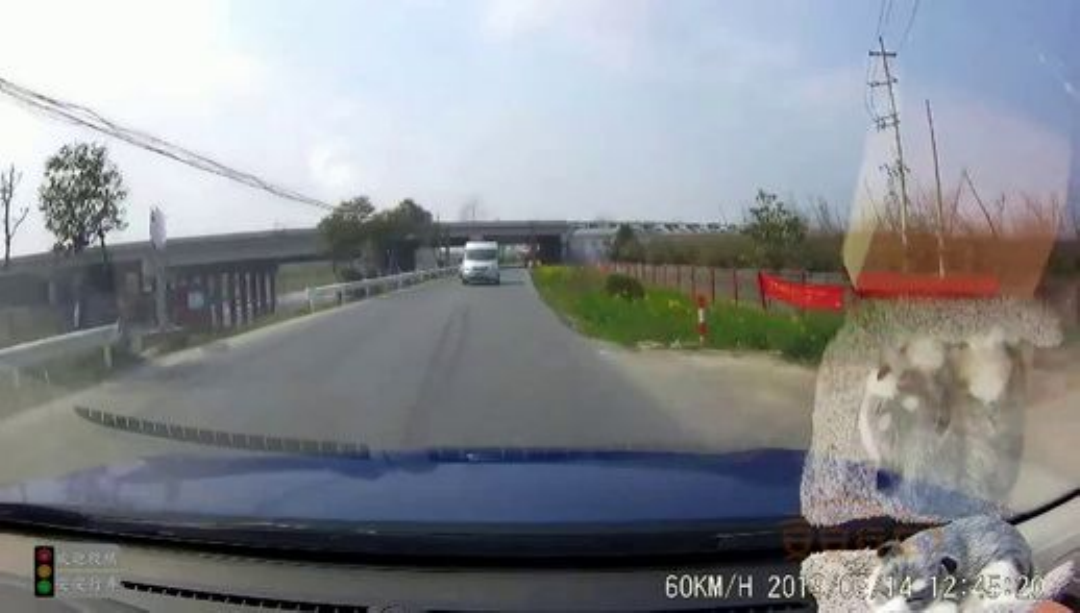} & \includegraphics[width=\sdw]{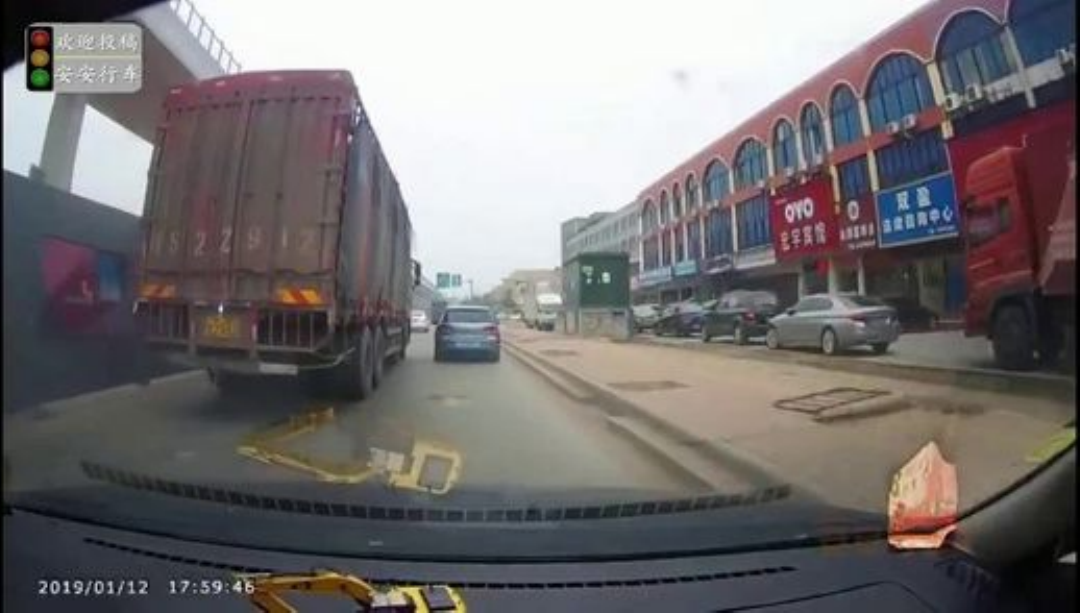} \\
\sdside{Layer} & \includegraphics[width=\sdw]{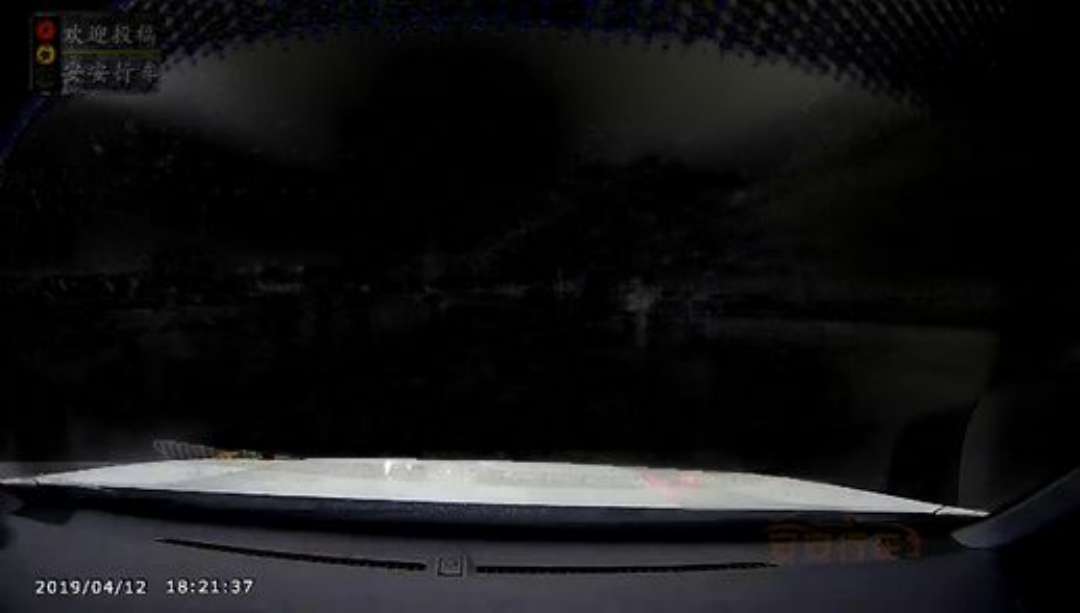} & \includegraphics[width=\sdw]{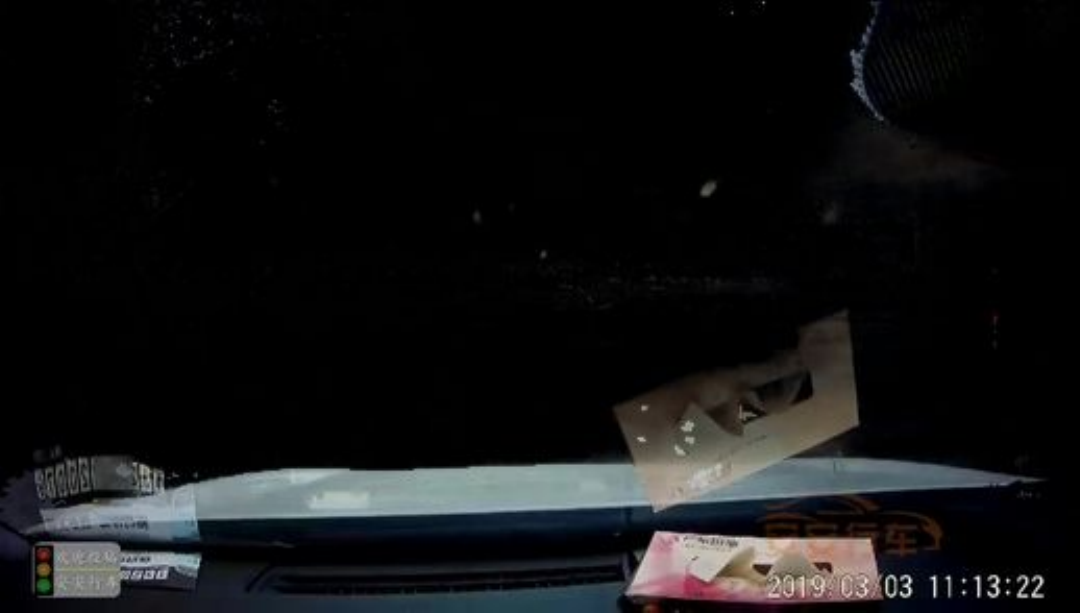} & \includegraphics[width=\sdw]{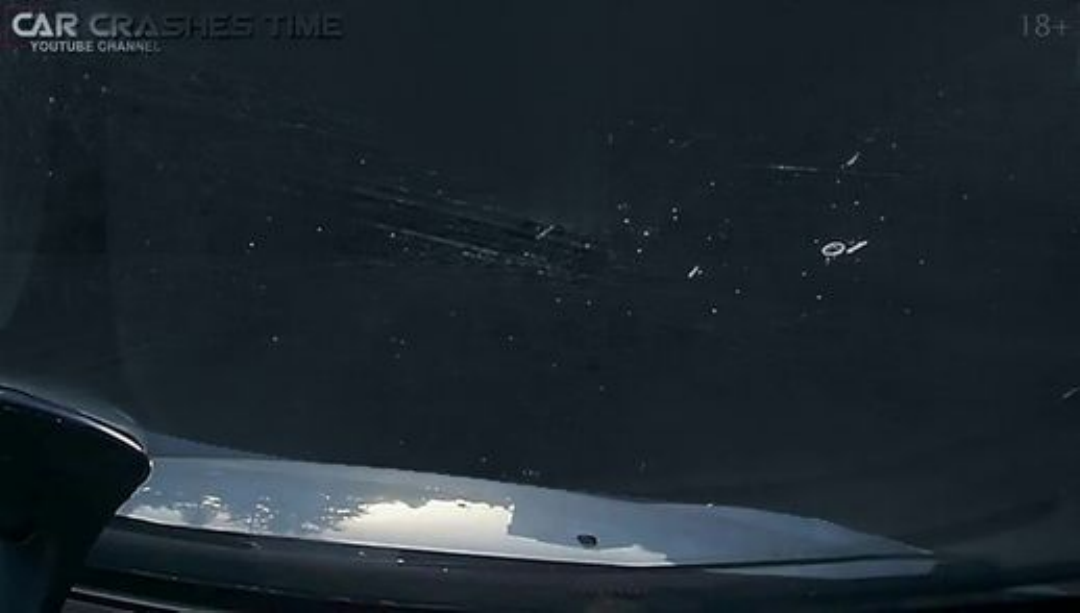} & \includegraphics[width=\sdw]{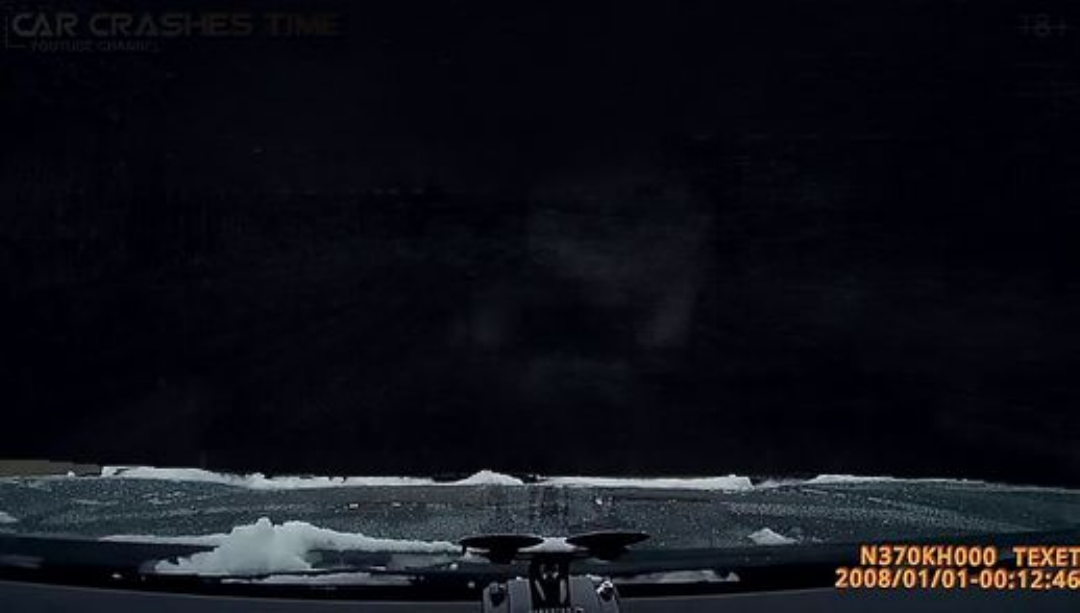} & \includegraphics[width=\sdw]{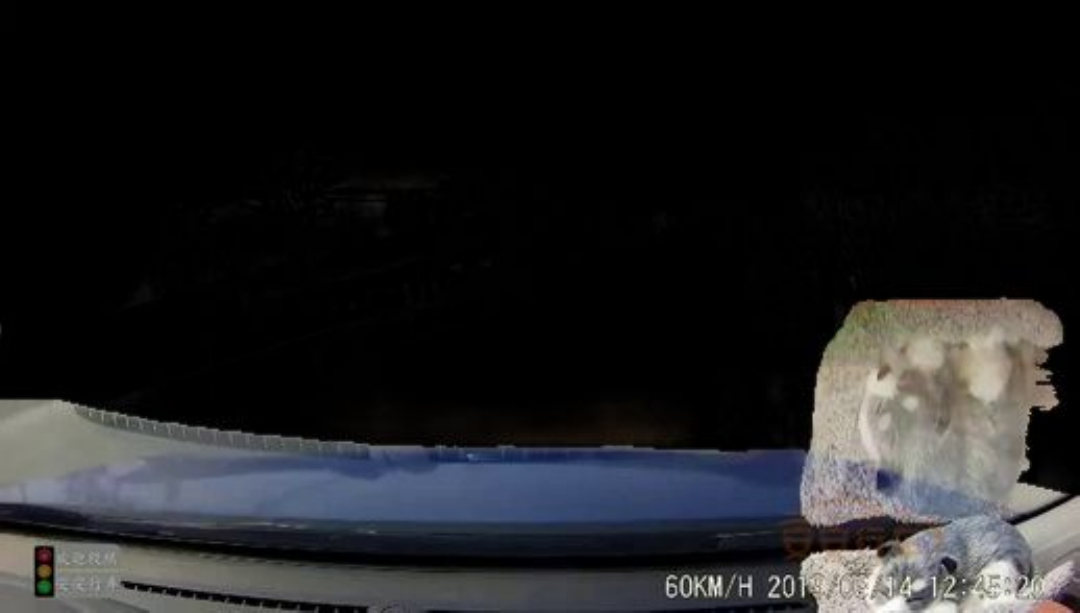} & \includegraphics[width=\sdw]{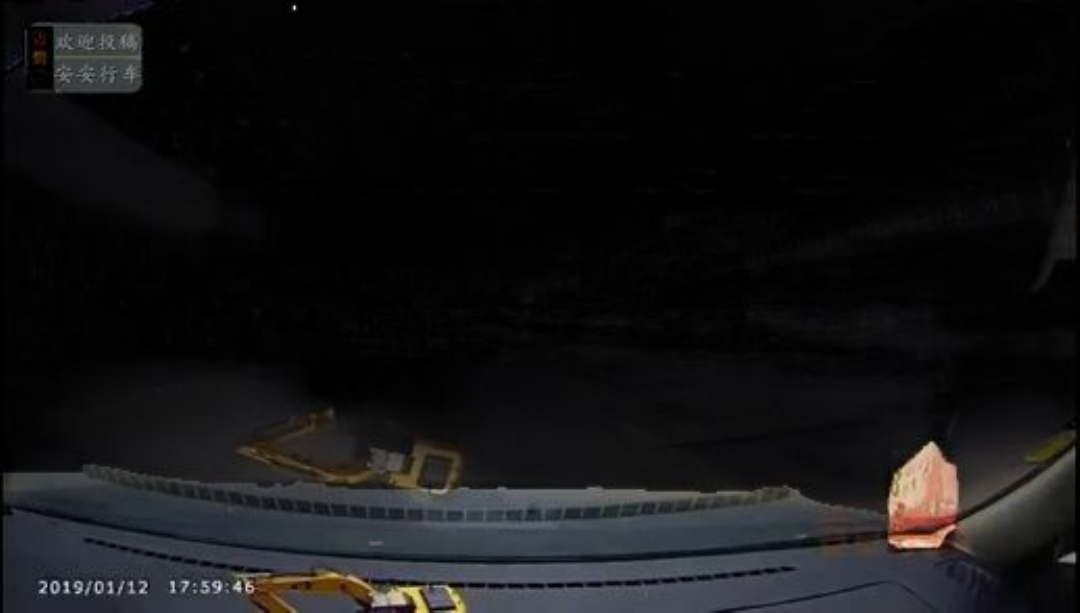} \\[3pt]
\sdside{Source} & \includegraphics[width=\sdw]{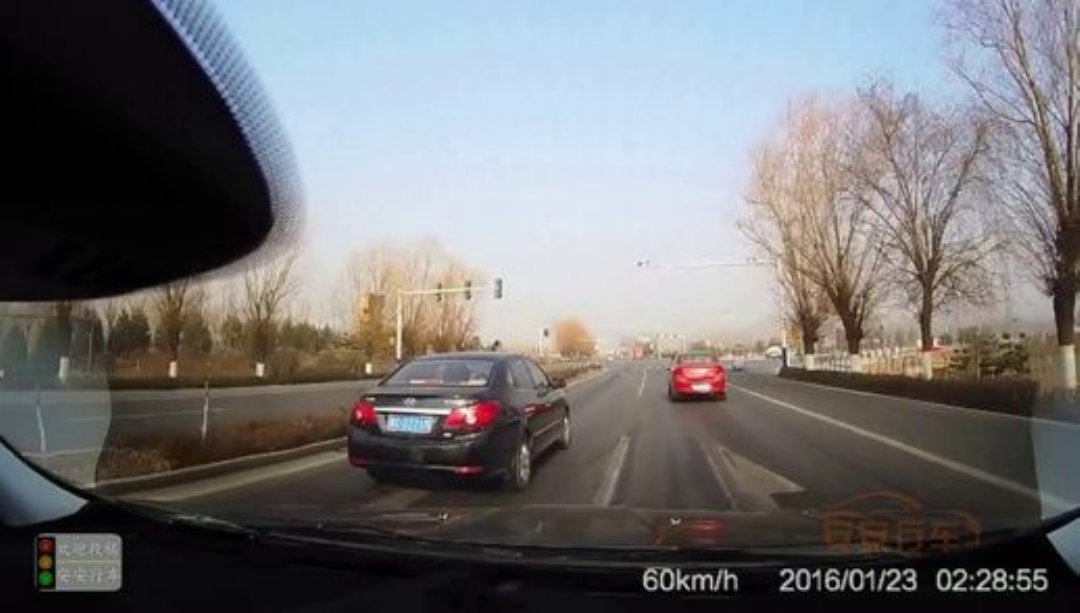} & \includegraphics[width=\sdw]{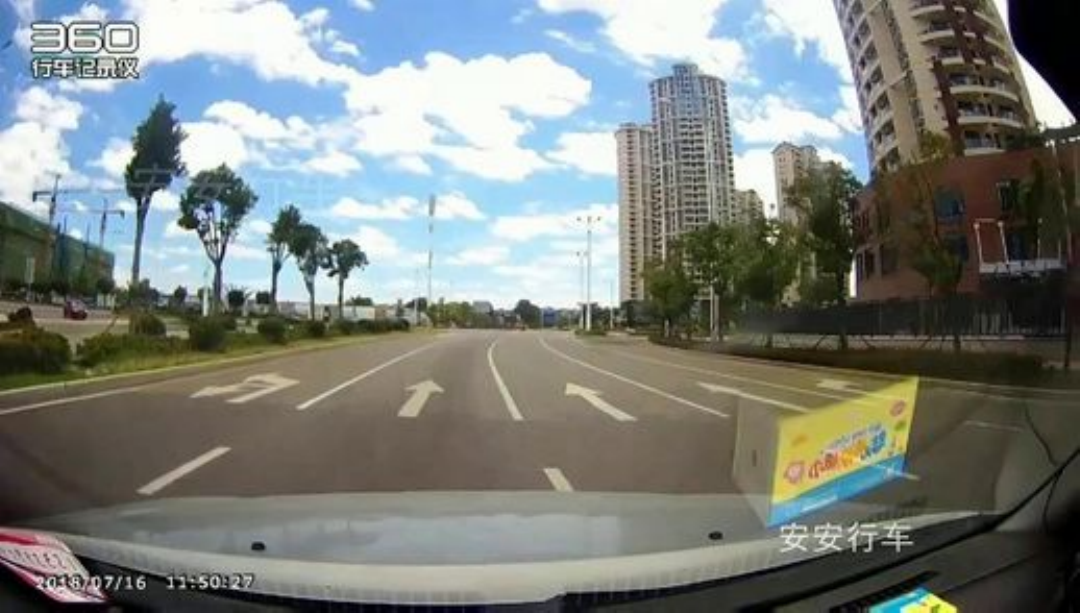} & \includegraphics[width=\sdw]{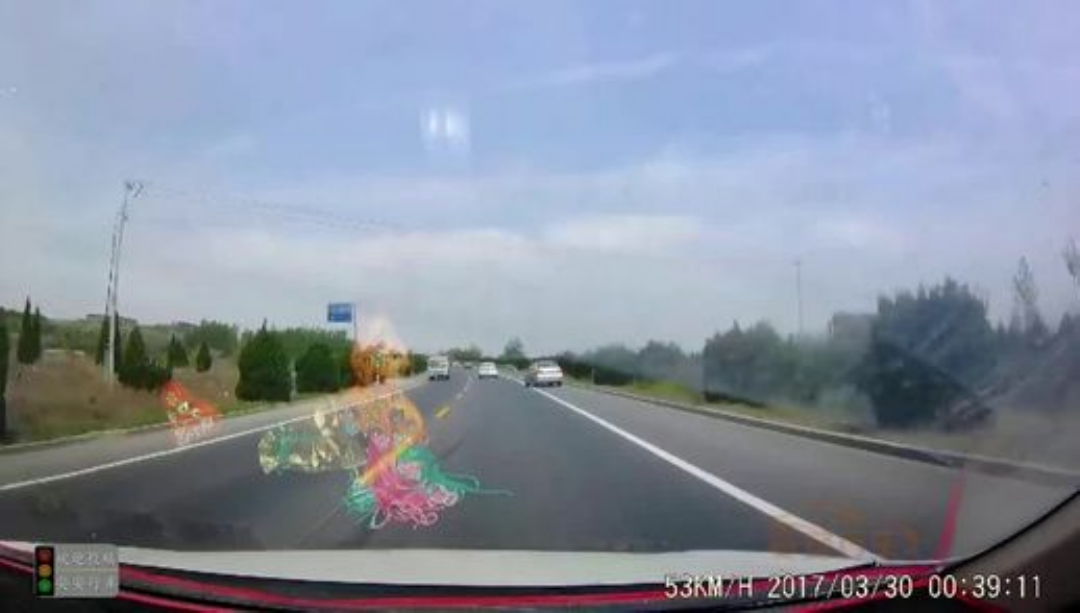} & \includegraphics[width=\sdw]{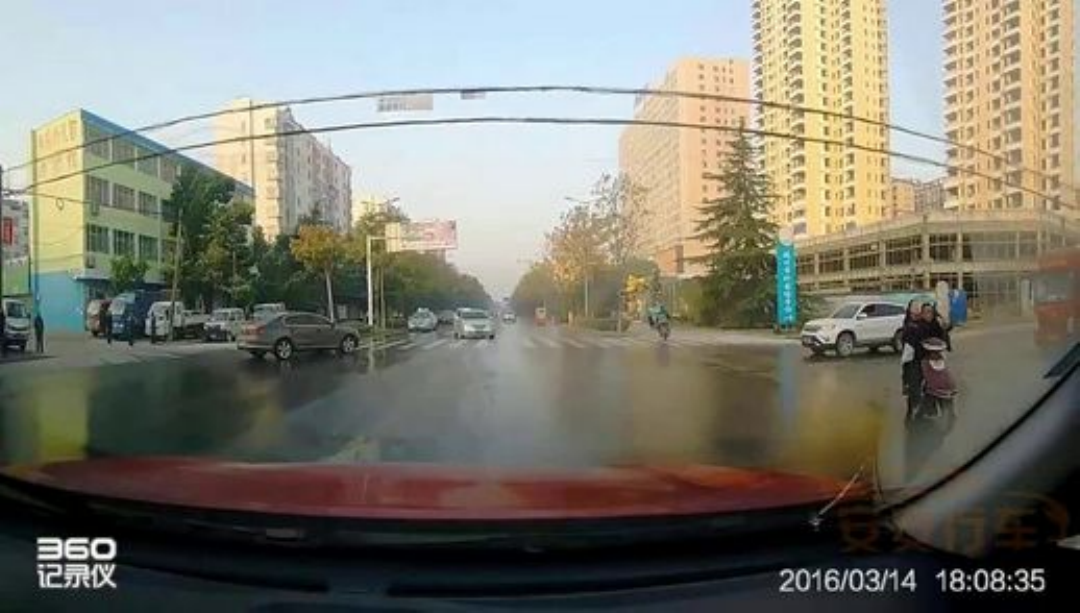} & \includegraphics[width=\sdw]{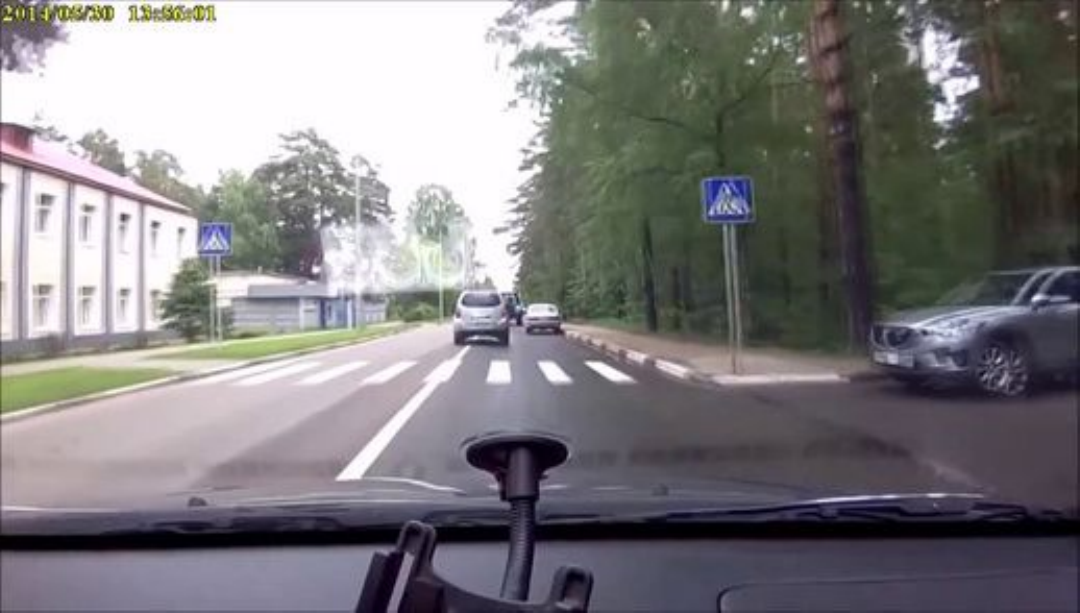} & \includegraphics[width=\sdw]{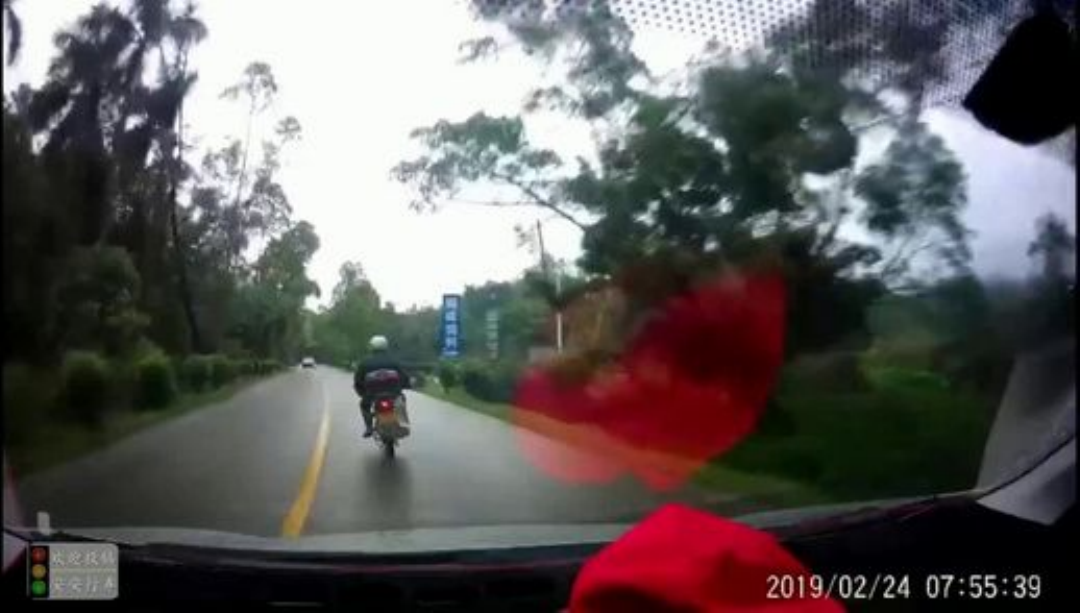} \\
\sdside{Layer} & \includegraphics[width=\sdw]{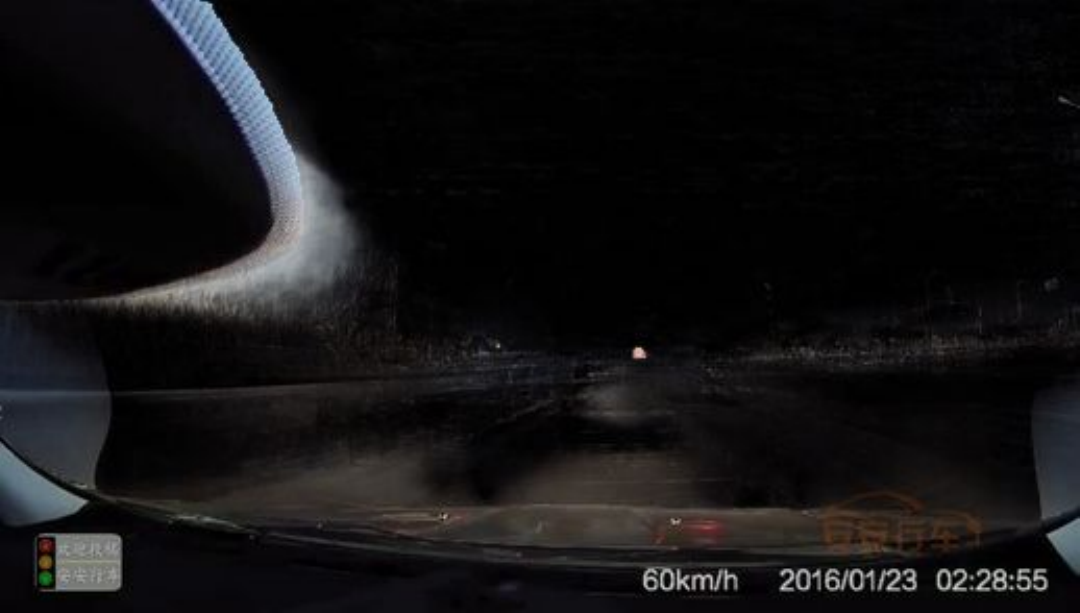} & \includegraphics[width=\sdw]{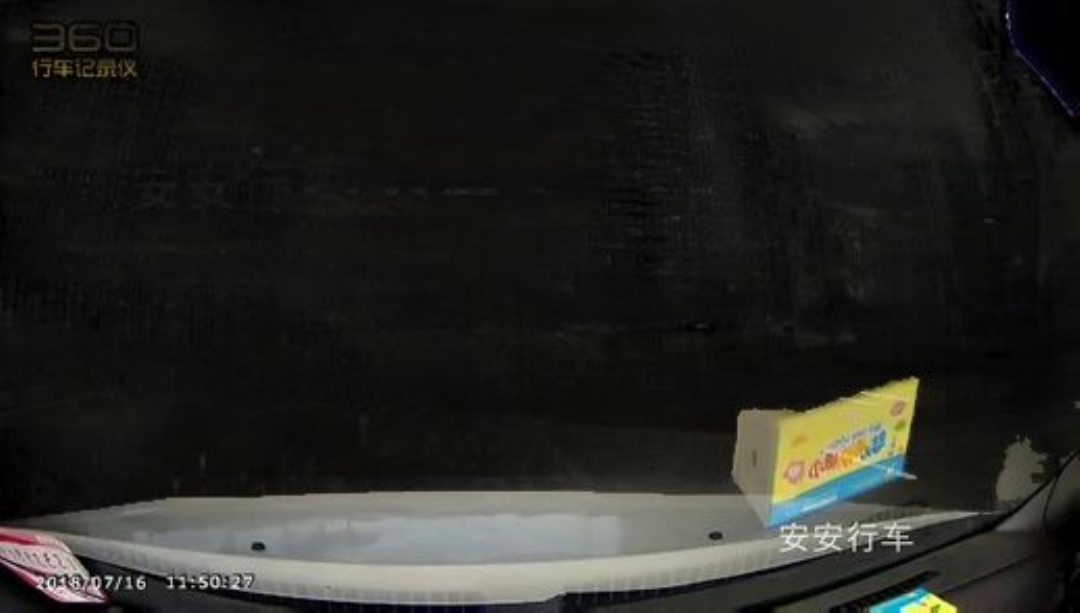} & \includegraphics[width=\sdw]{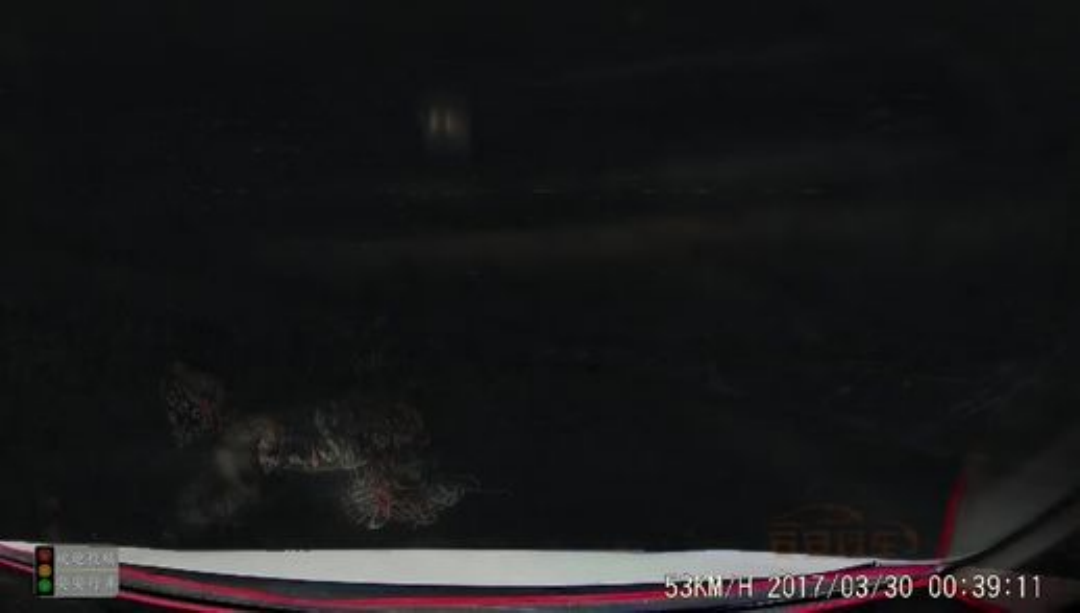} & \includegraphics[width=\sdw]{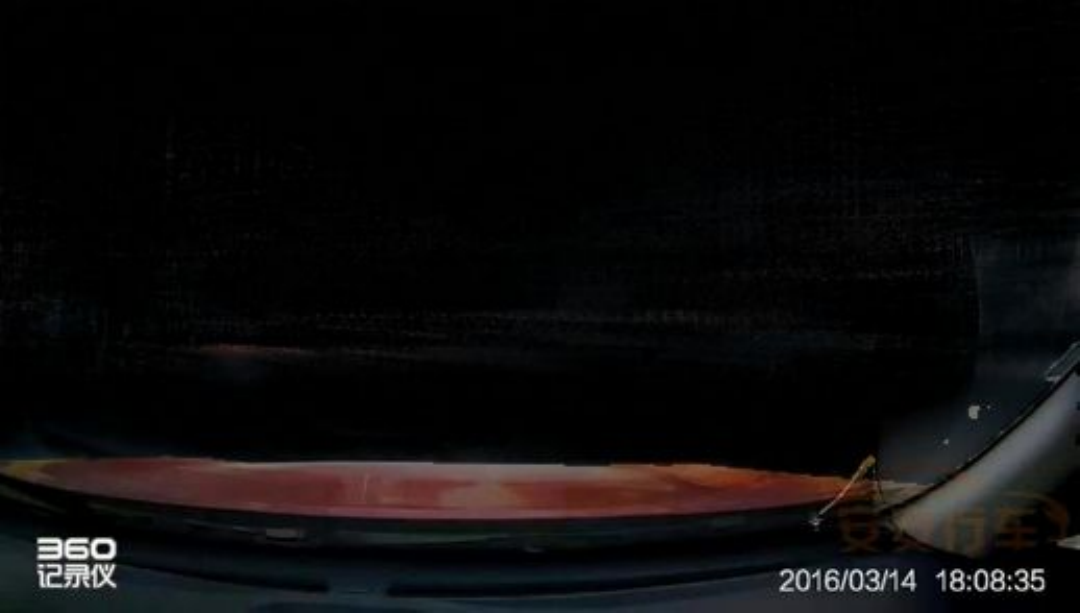} & \includegraphics[width=\sdw]{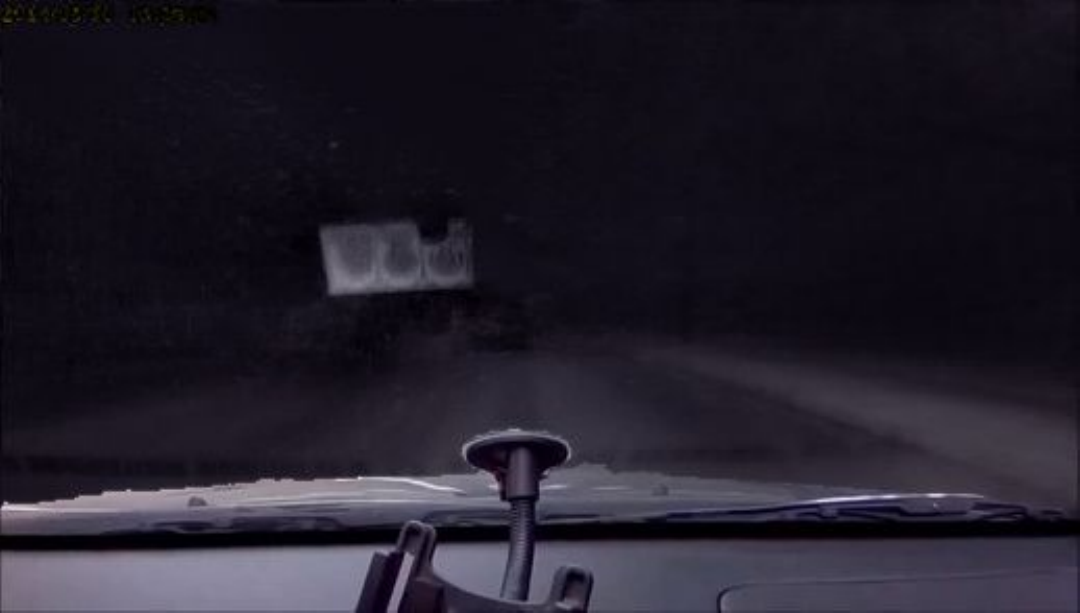} & \includegraphics[width=\sdw]{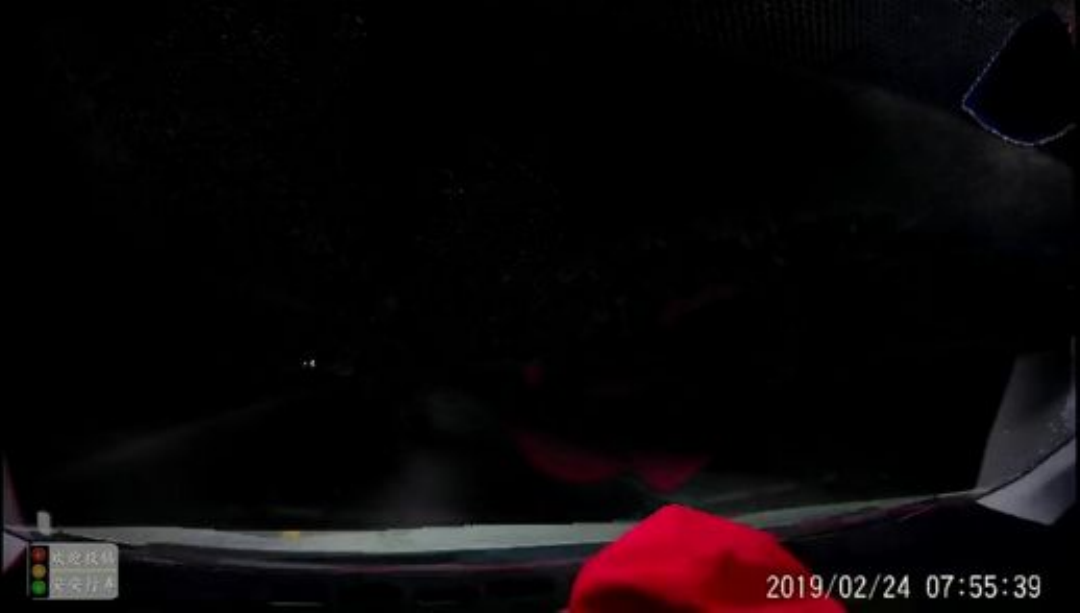} \\[3pt]
\sdside{Source} & \includegraphics[width=\sdw]{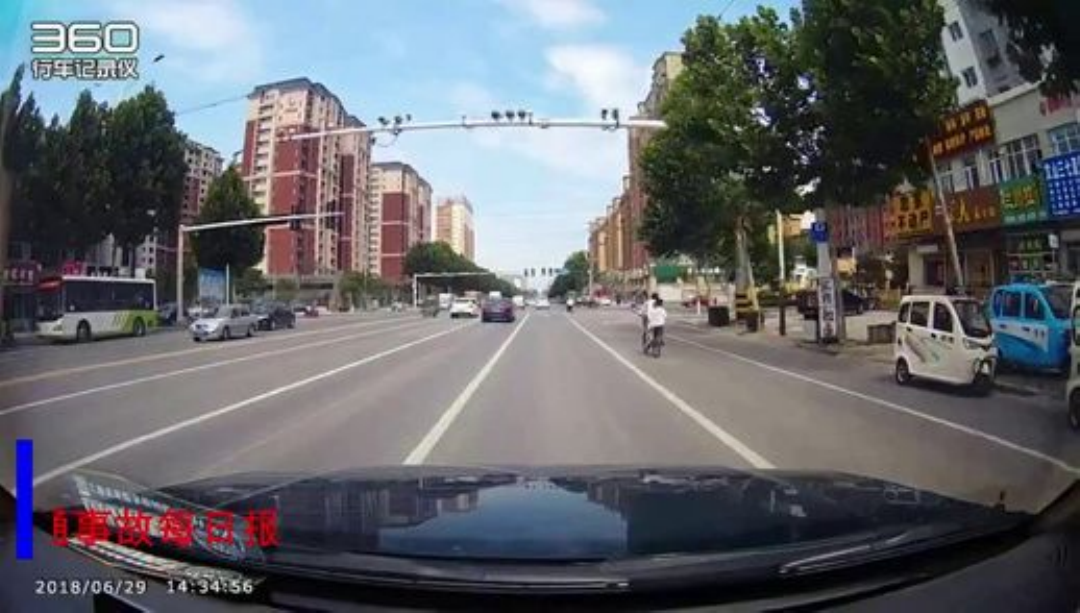} & \includegraphics[width=\sdw]{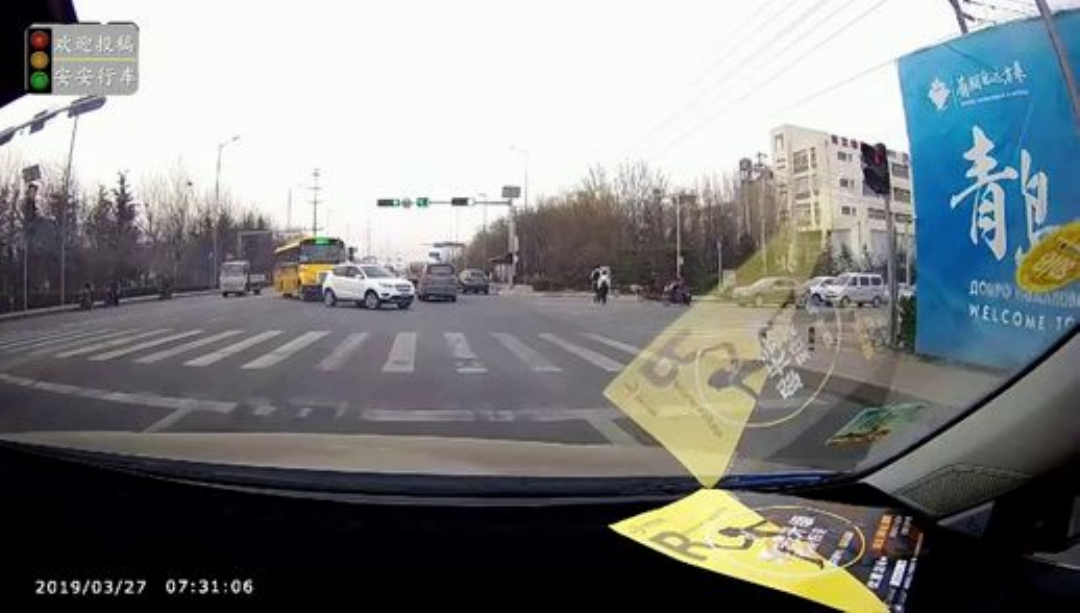} & \includegraphics[width=\sdw]{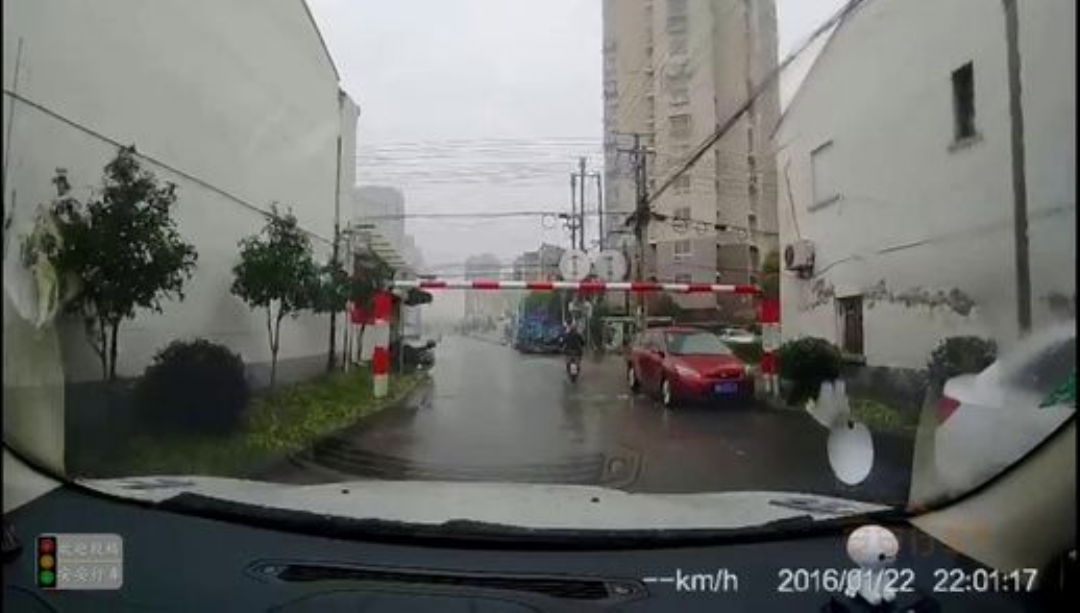} & \includegraphics[width=\sdw]{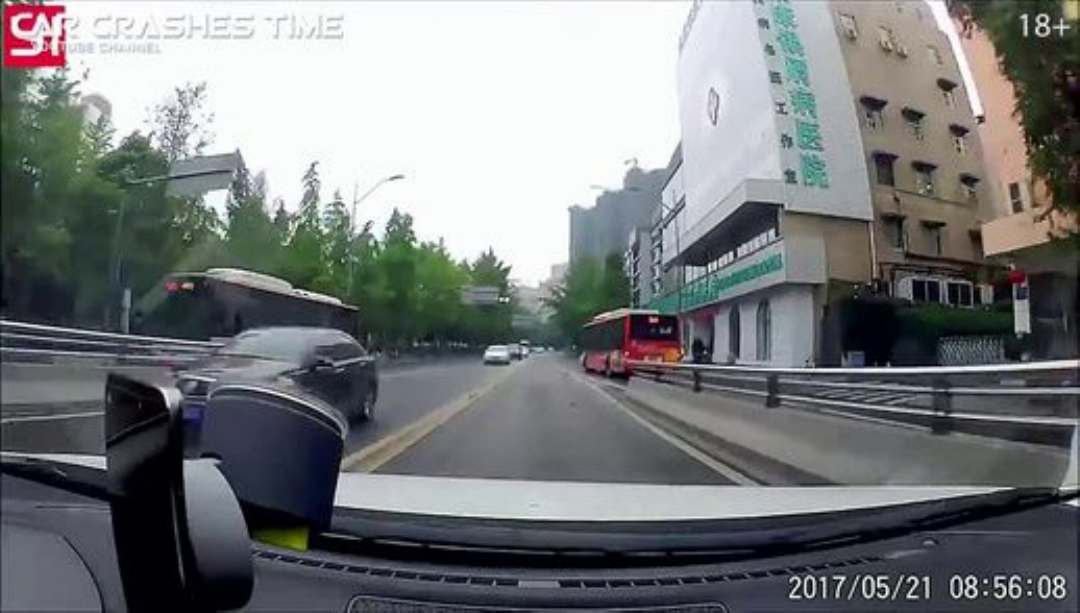} & \includegraphics[width=\sdw]{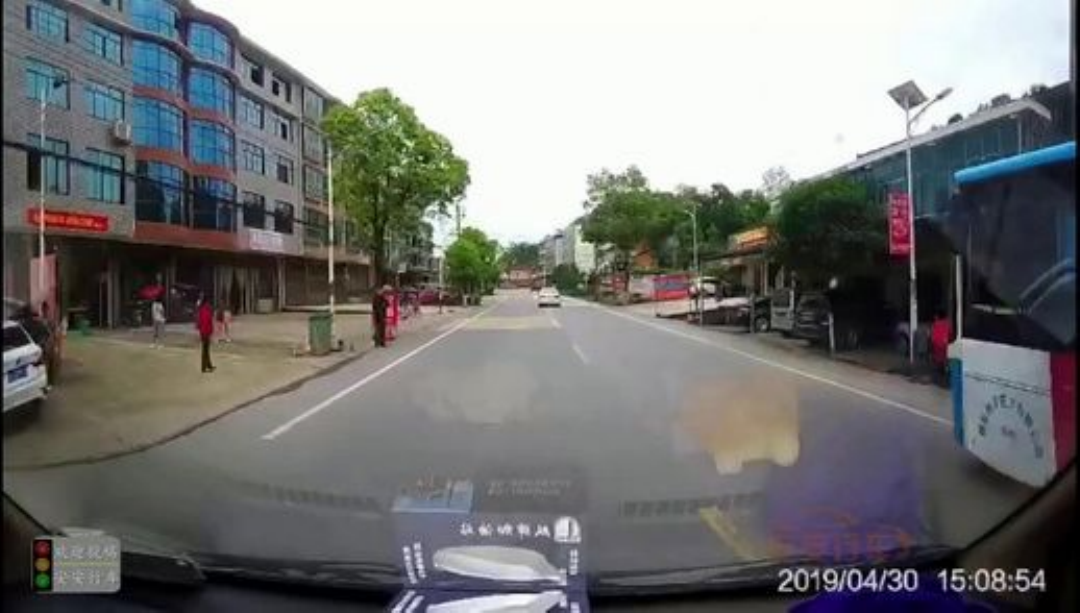} & \includegraphics[width=\sdw]{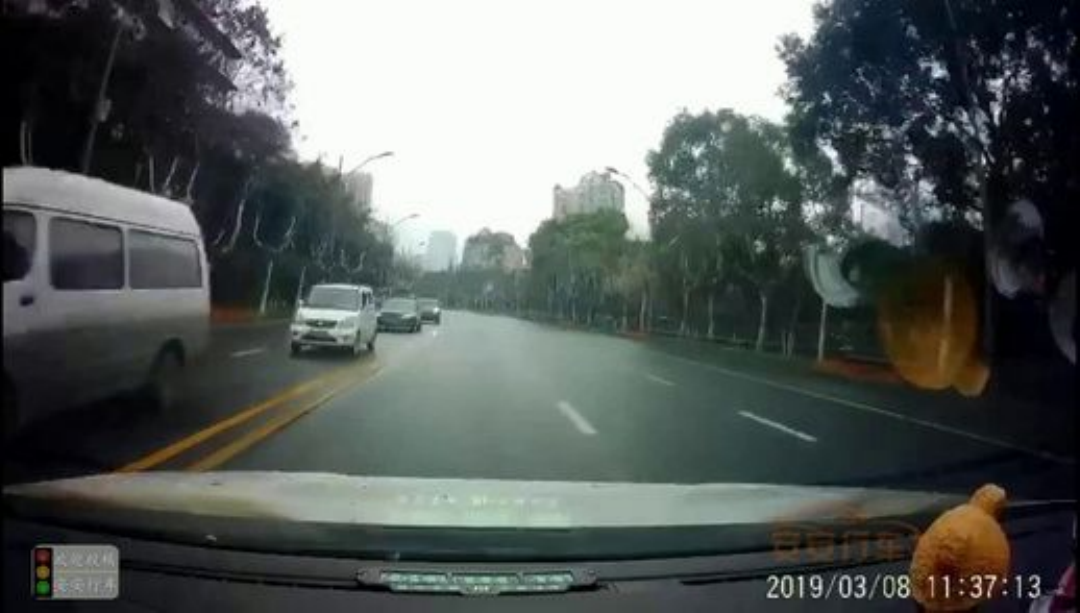} \\
\sdside{Layer} & \includegraphics[width=\sdw]{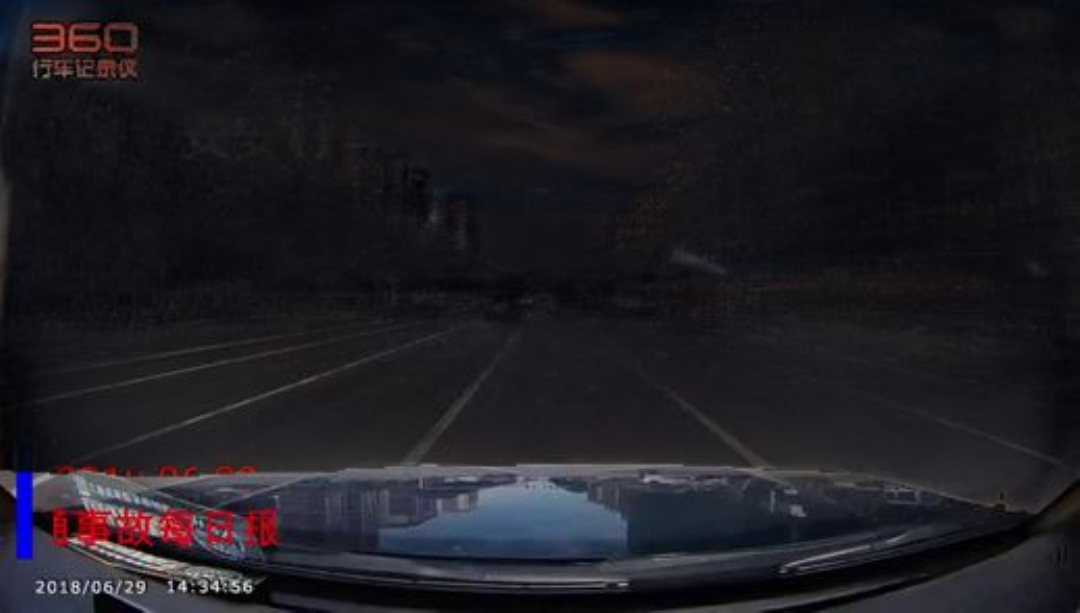} & \includegraphics[width=\sdw]{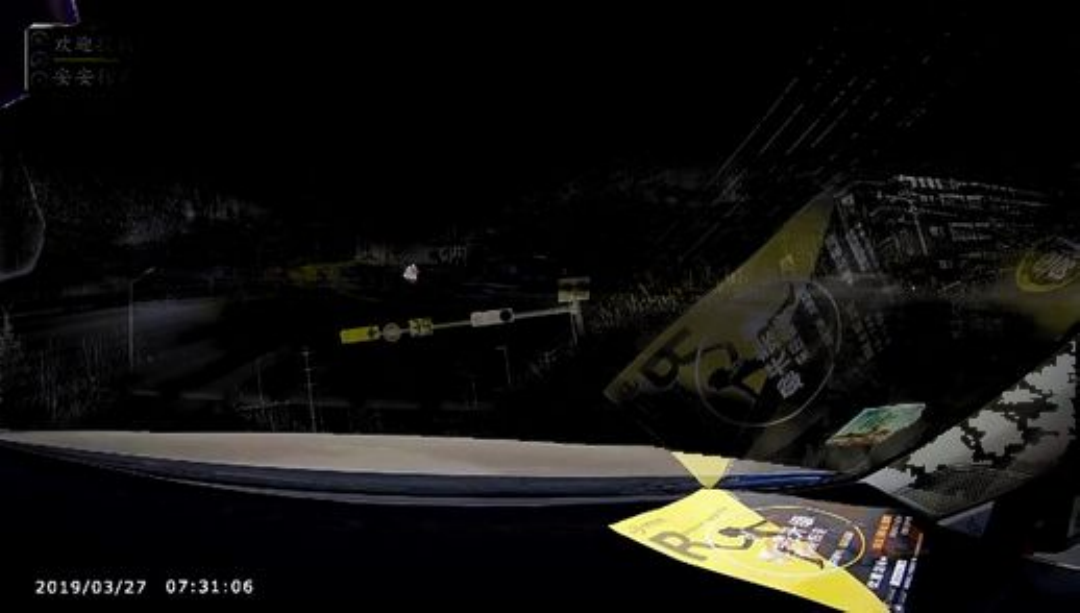} & \includegraphics[width=\sdw]{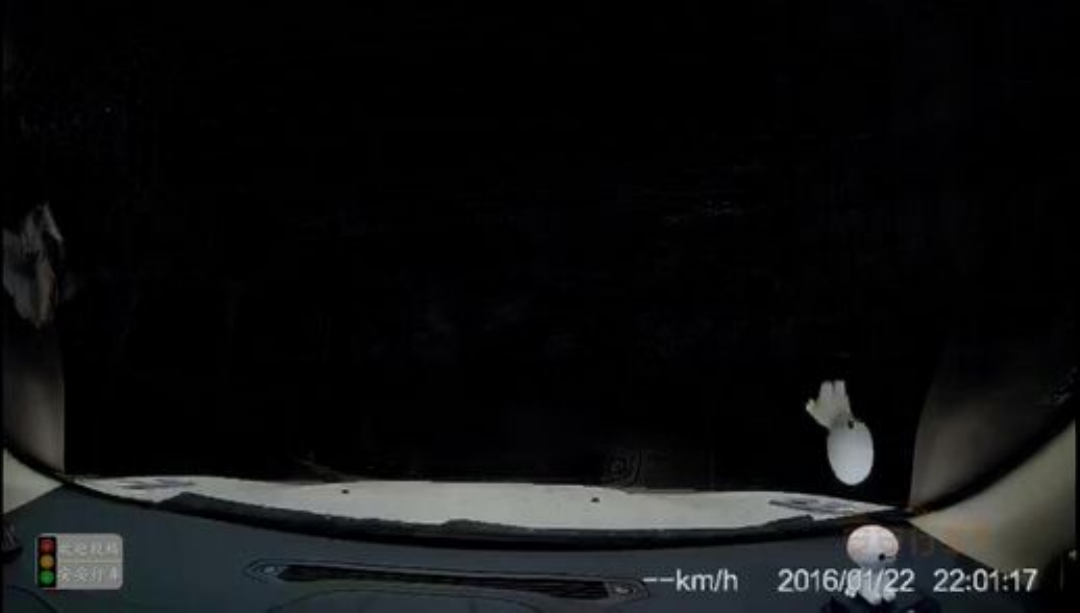} & \includegraphics[width=\sdw]{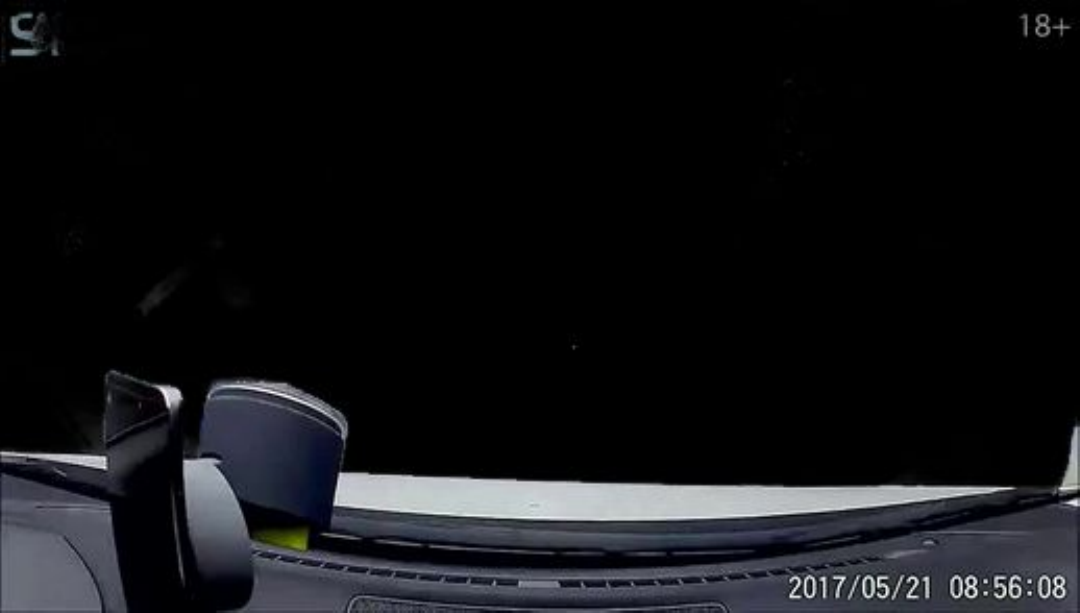} & \includegraphics[width=\sdw]{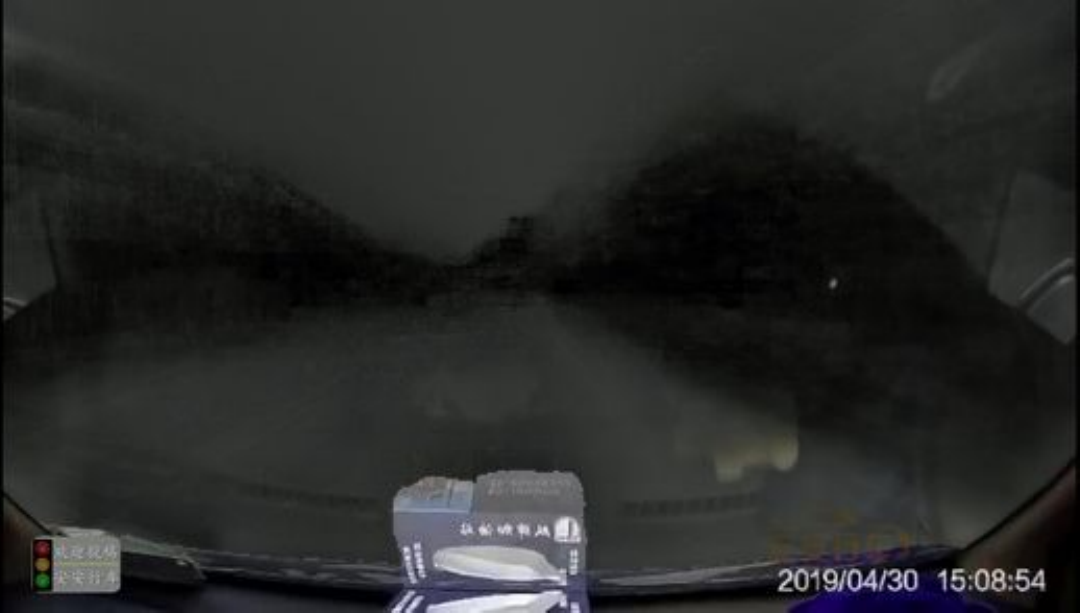} & \includegraphics[width=\sdw]{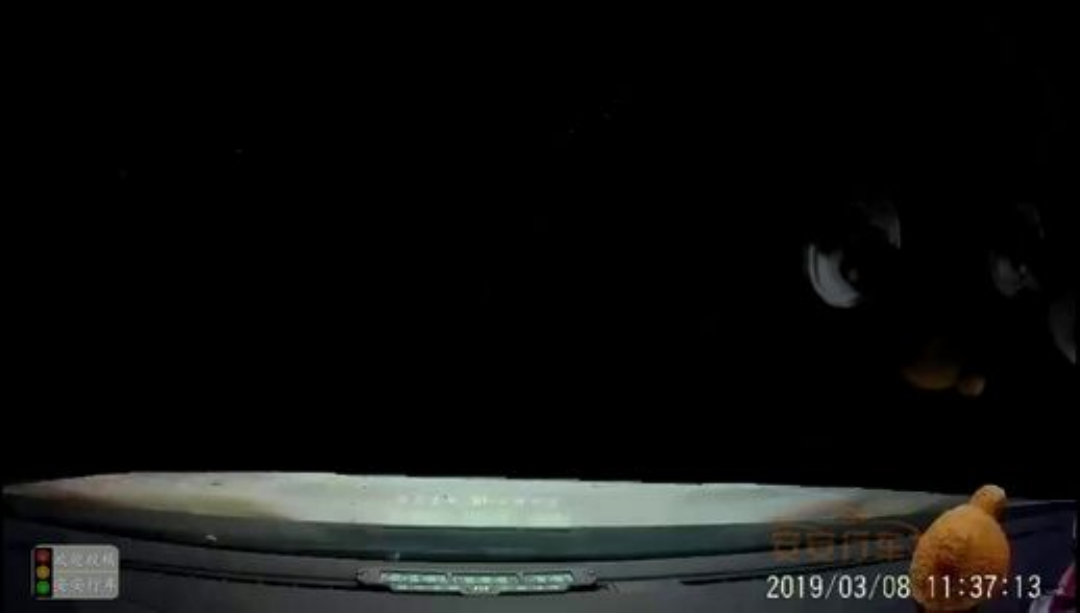} \\
\end{tabular}
\caption{\textbf{Layer decomposition.} Each pair of rows shows frames of source dashcam videos on top and the occluder layers separated from them below. The layers are drawn over a black background.}
\label{fig:supp_decomp}
\end{figure*}

\paragraph{Decomposition.} Following the optimization of \cref{eq:layer_model}, we sample up to 60 frames evenly over each video and use them at their original resolution. The camera poses and the initial point cloud come from VGGT~\citep{wang2025vggt} followed by bundle adjustment. The optimization runs for 7{,}000 iterations. Processing one video takes about 8.5 minutes on one NVIDIA H200 GPU. \Cref{fig:supp_decomp} shows source frames and the layers separated from them.

\subsection{Opacity Refinement}
\label{sec:supp_data_opacity}
\begin{figure*}[!htbp]
\centering
\setlength{\tabcolsep}{1pt}
\renewcommand{\arraystretch}{0.5}
\begin{tabular}{@{}c@{\hspace{2pt}}cccccc@{}}
\sdside{Clean} & \includegraphics[width=\sdw]{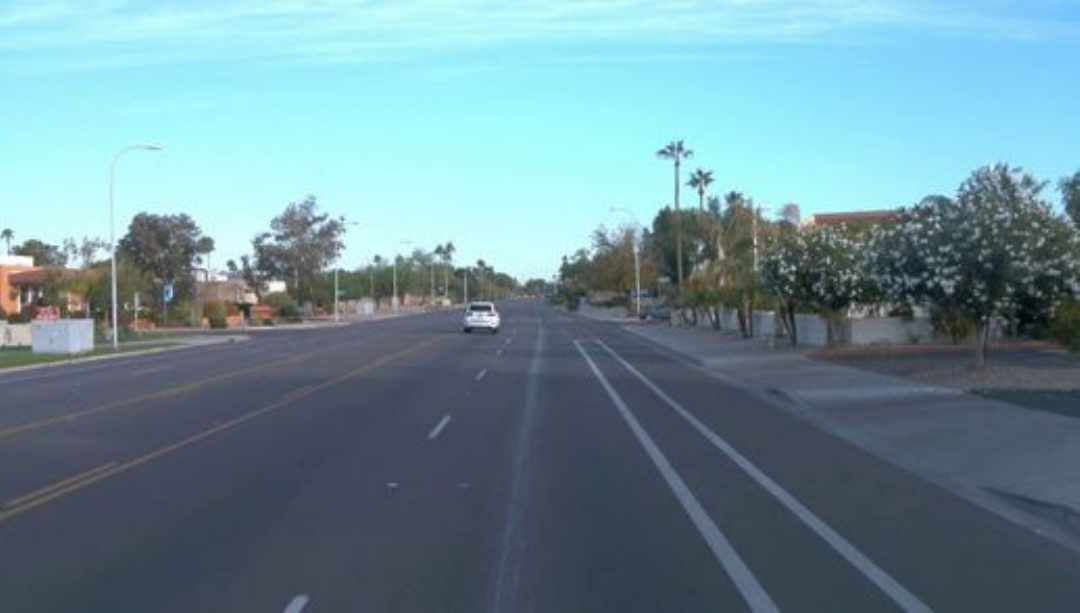} & \includegraphics[width=\sdw]{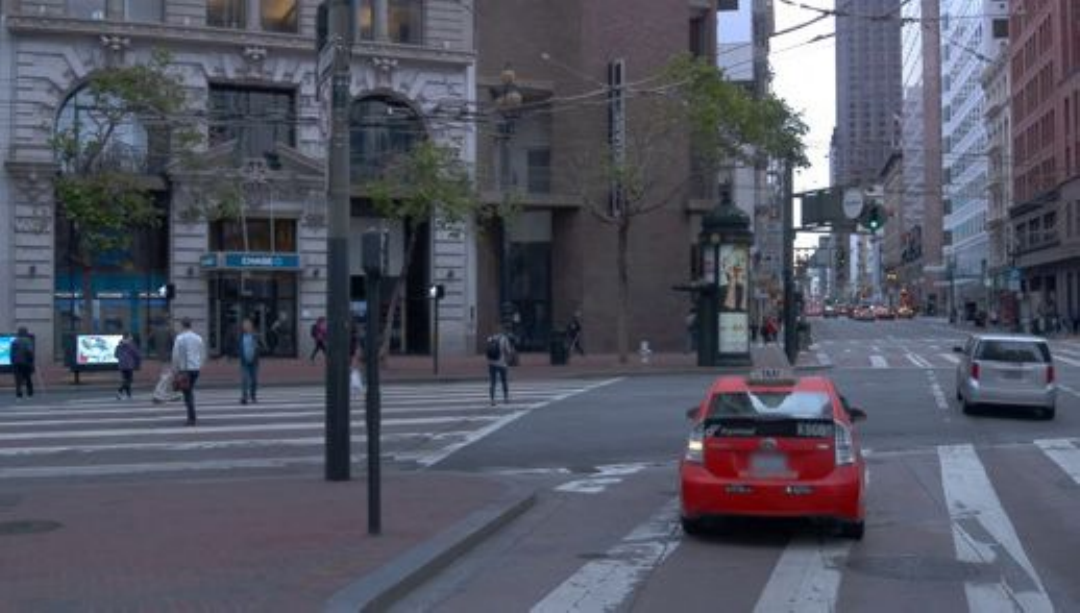} & \includegraphics[width=\sdw]{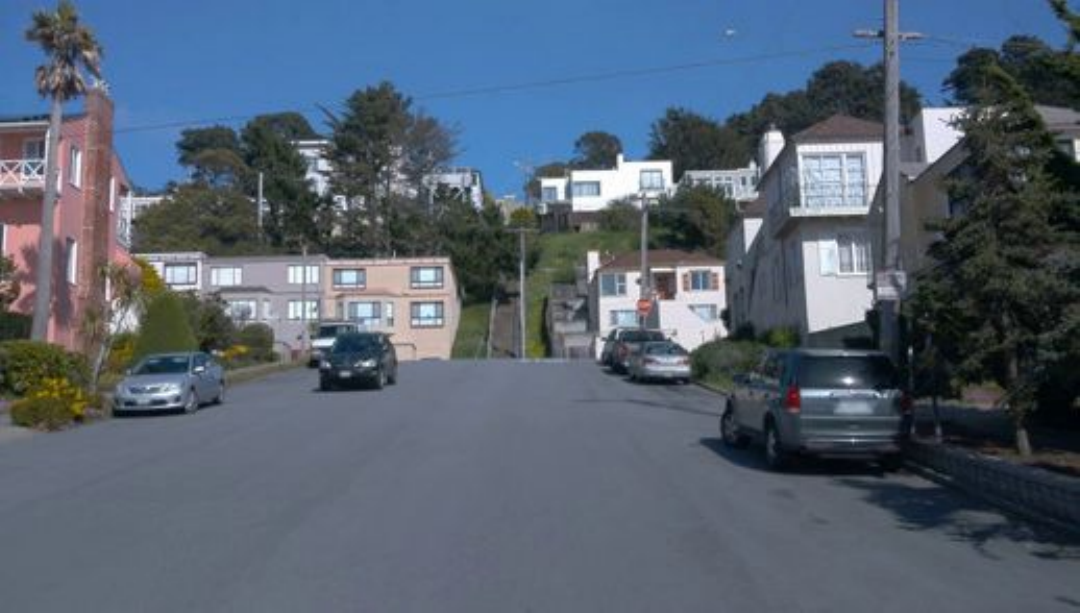} & \includegraphics[width=\sdw]{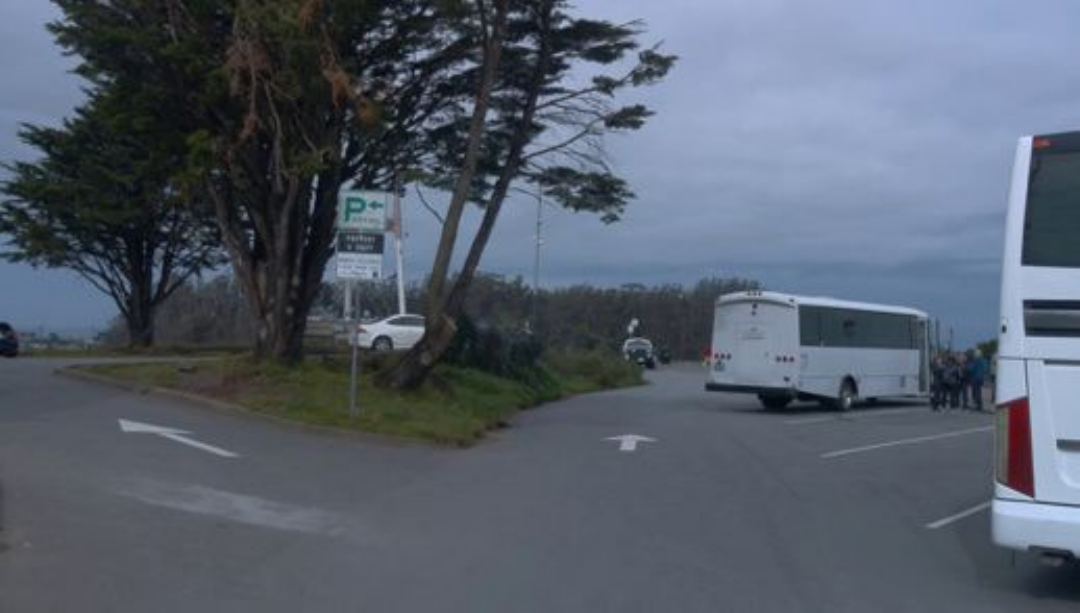} & \includegraphics[width=\sdw]{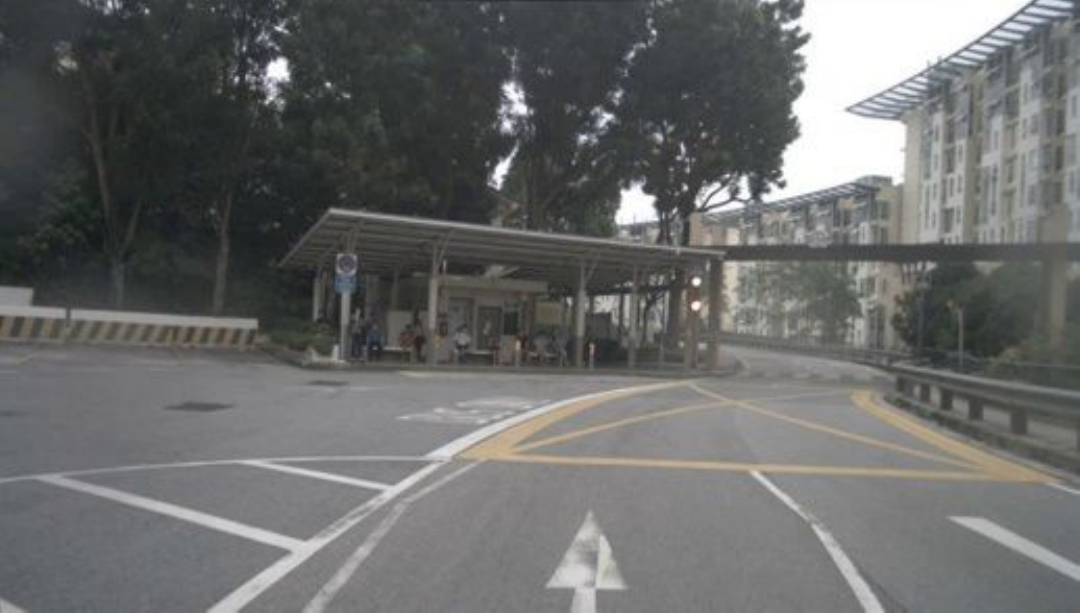} & \includegraphics[width=\sdw]{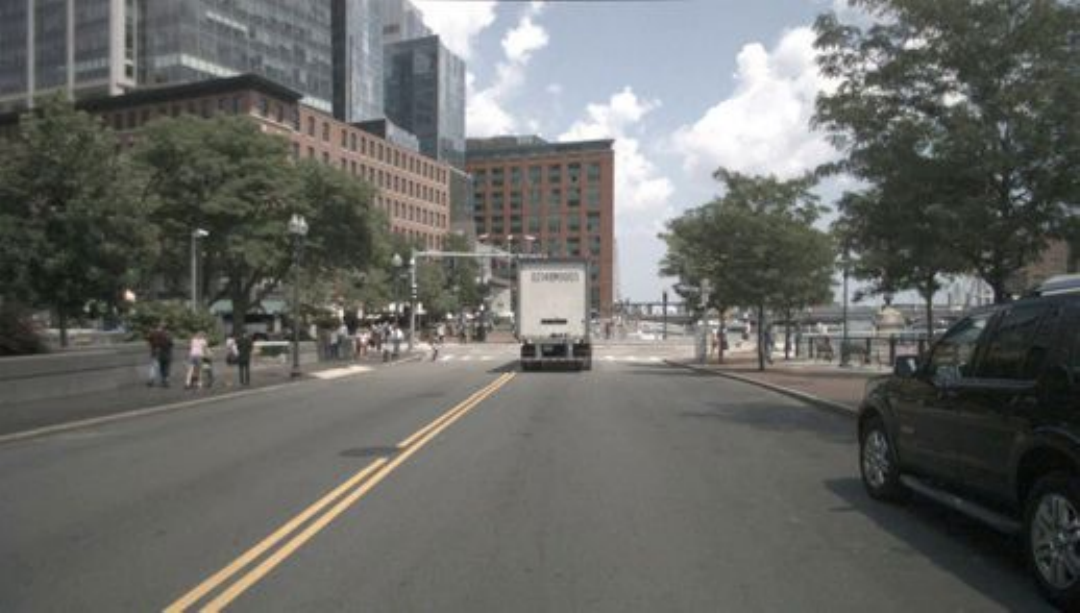} \\
\sdside{Estimated} & \includegraphics[width=\sdw]{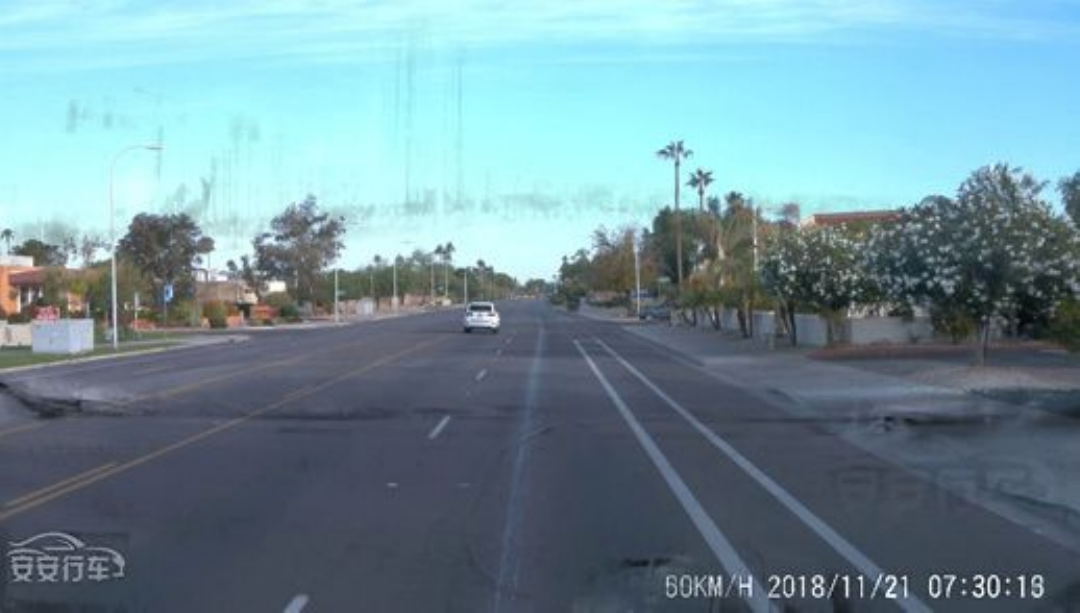} & \includegraphics[width=\sdw]{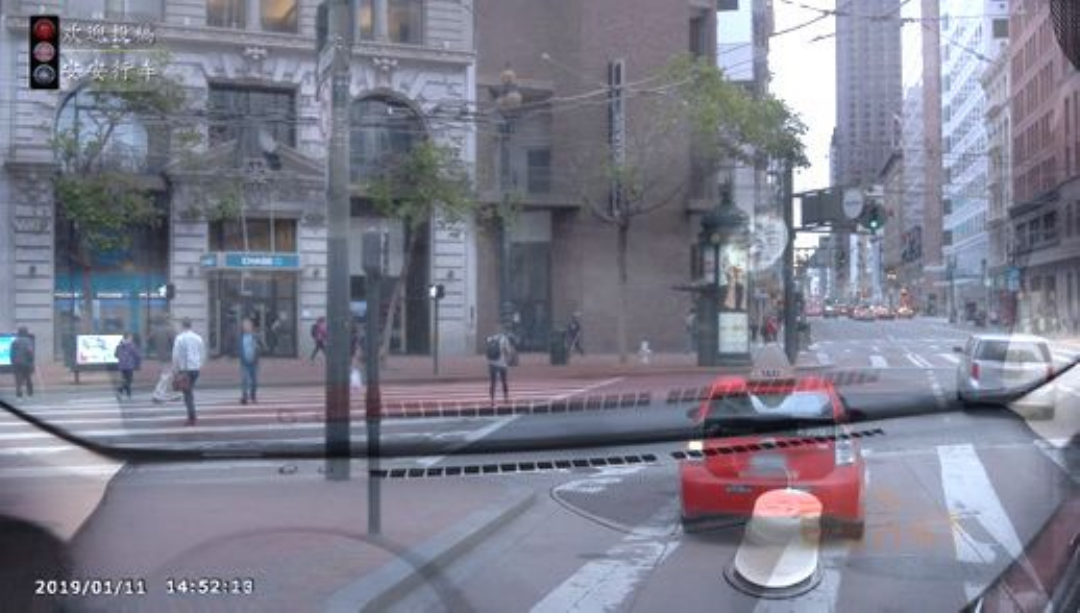} & \includegraphics[width=\sdw]{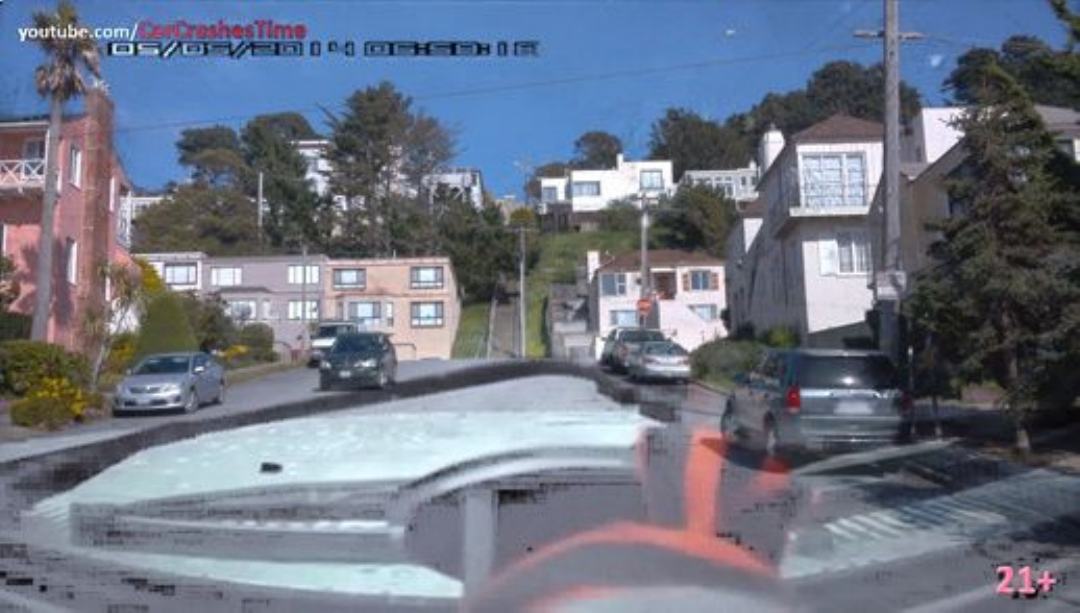} & \includegraphics[width=\sdw]{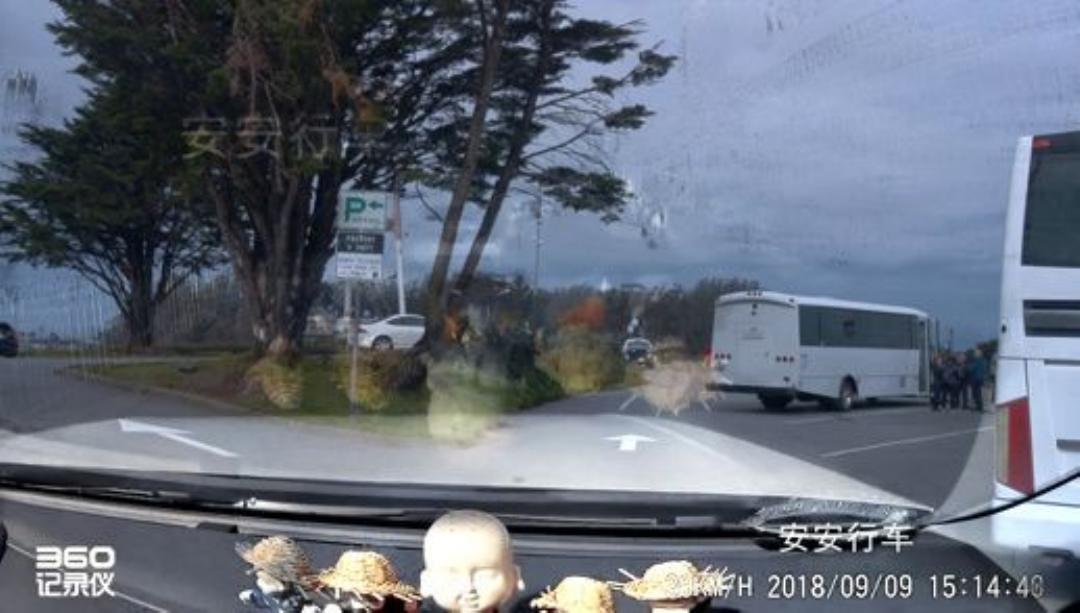} & \includegraphics[width=\sdw]{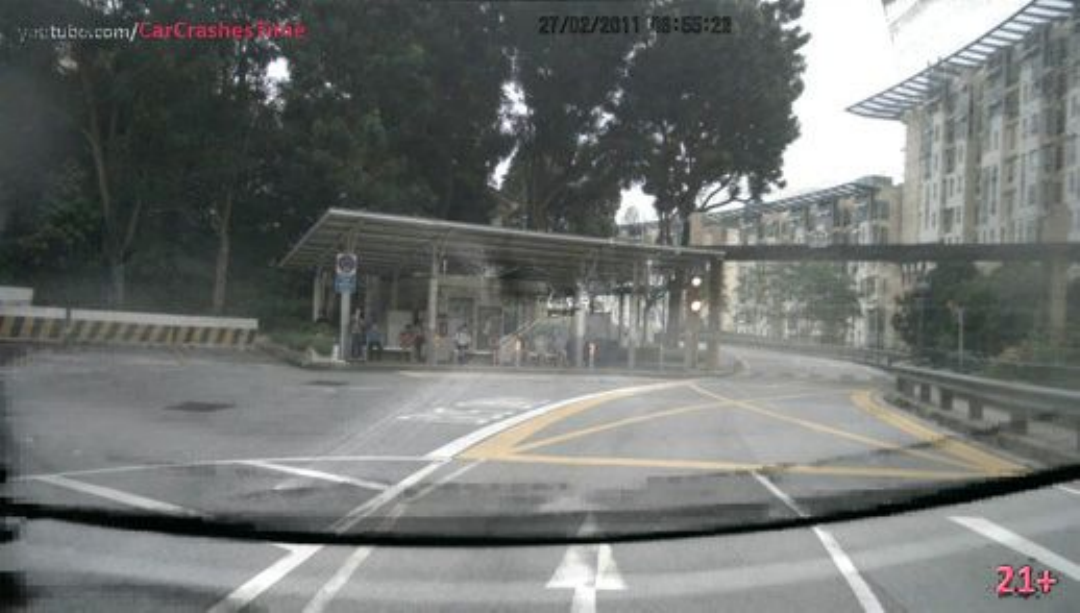} & \includegraphics[width=\sdw]{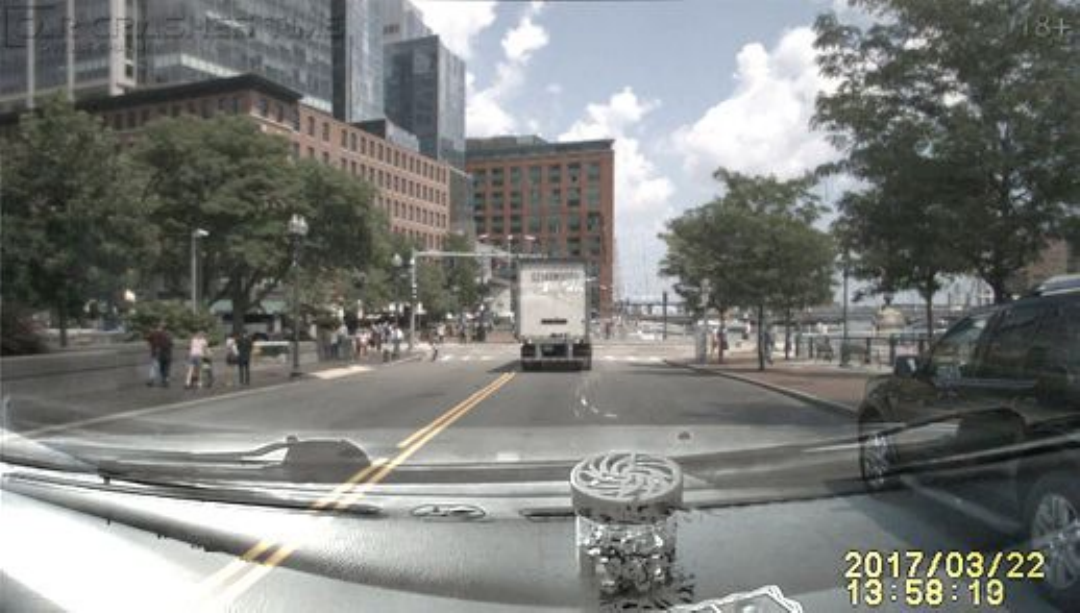} \\
\sdside{Refined} & \includegraphics[width=\sdw]{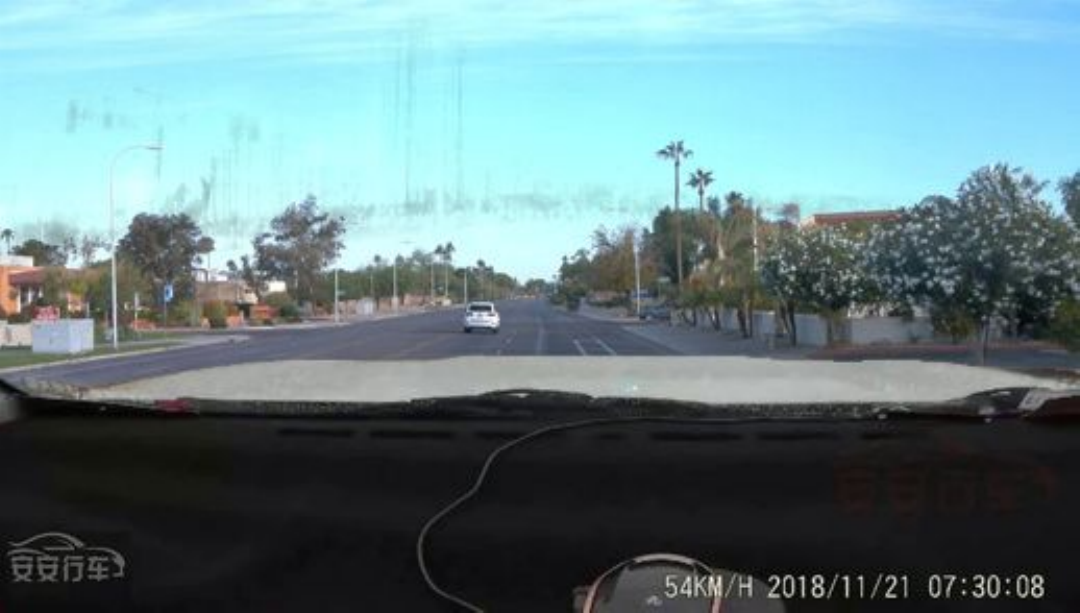} & \includegraphics[width=\sdw]{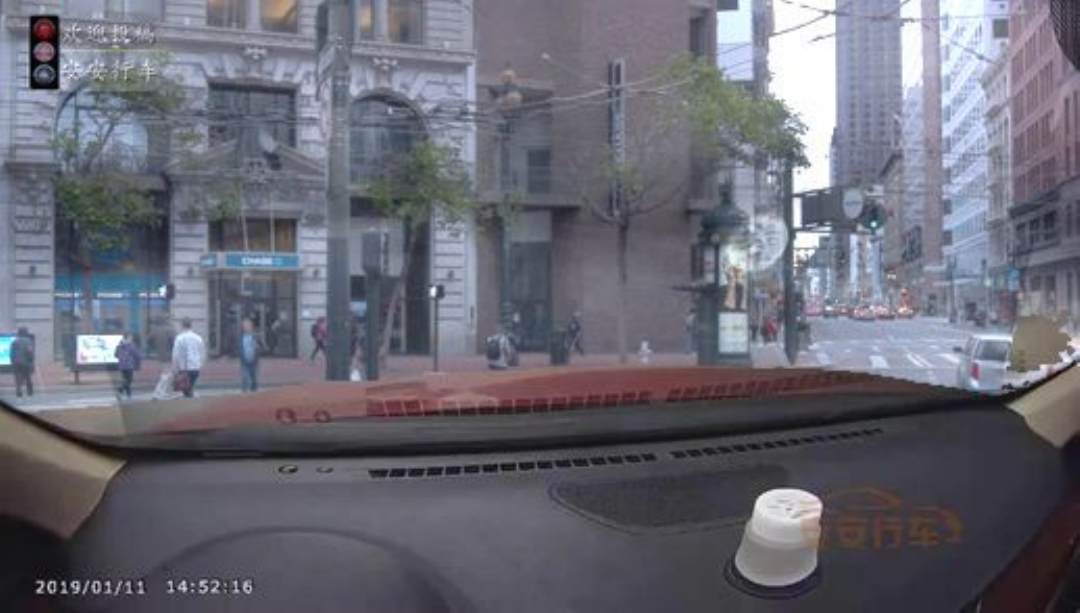} & \includegraphics[width=\sdw]{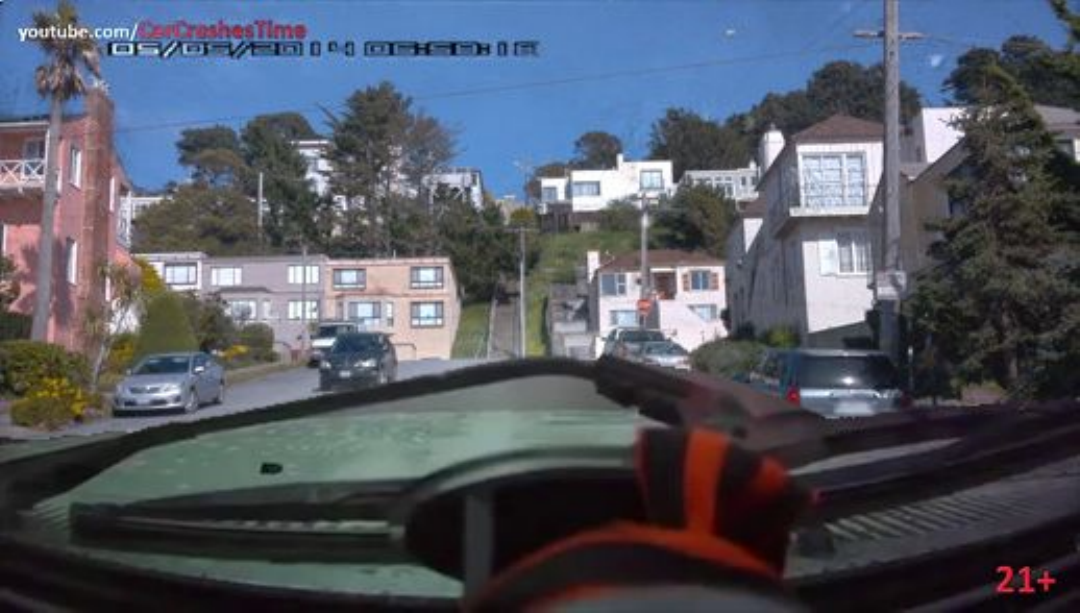} & \includegraphics[width=\sdw]{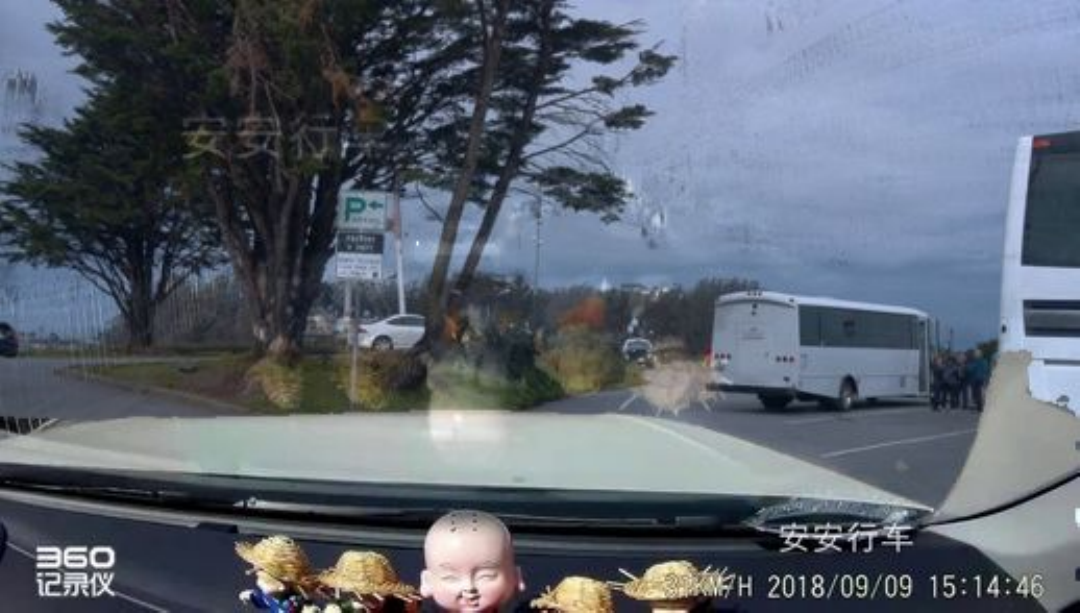} & \includegraphics[width=\sdw]{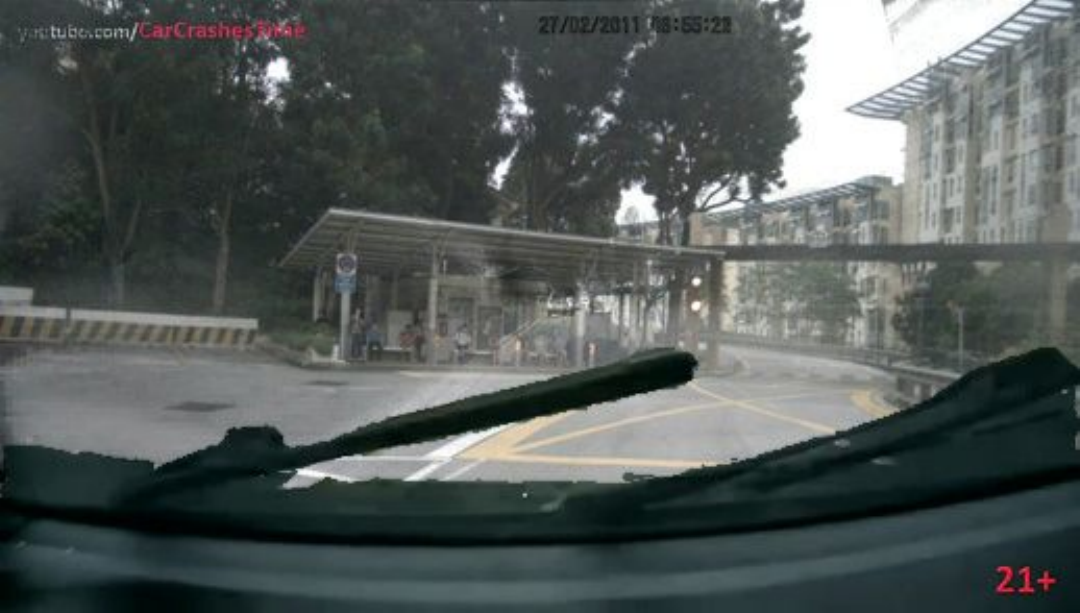} & \includegraphics[width=\sdw]{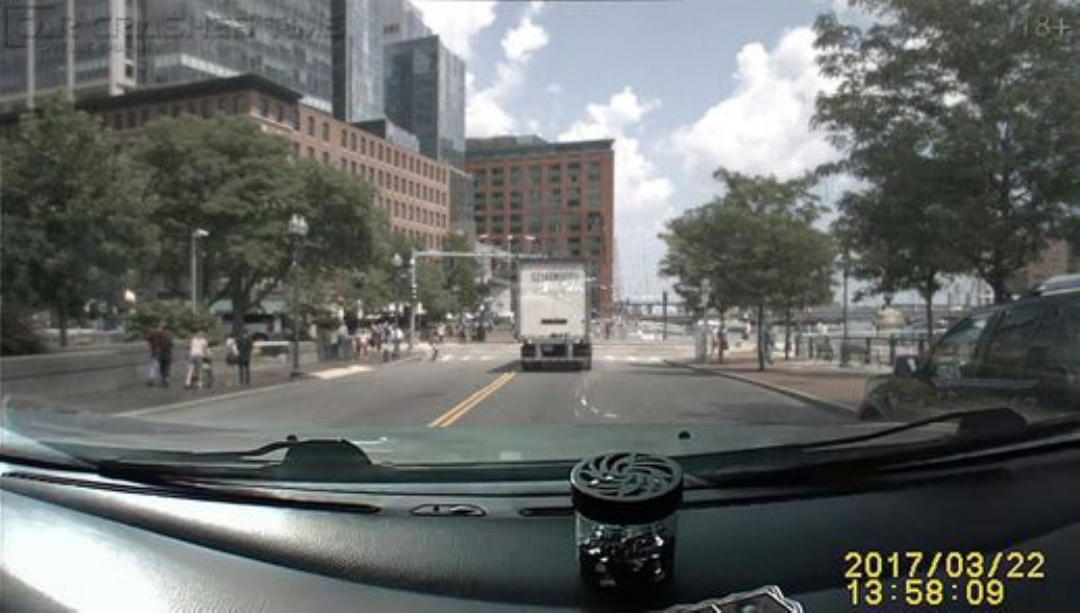} \\[3pt]
\sdside{Clean} & \includegraphics[width=\sdw]{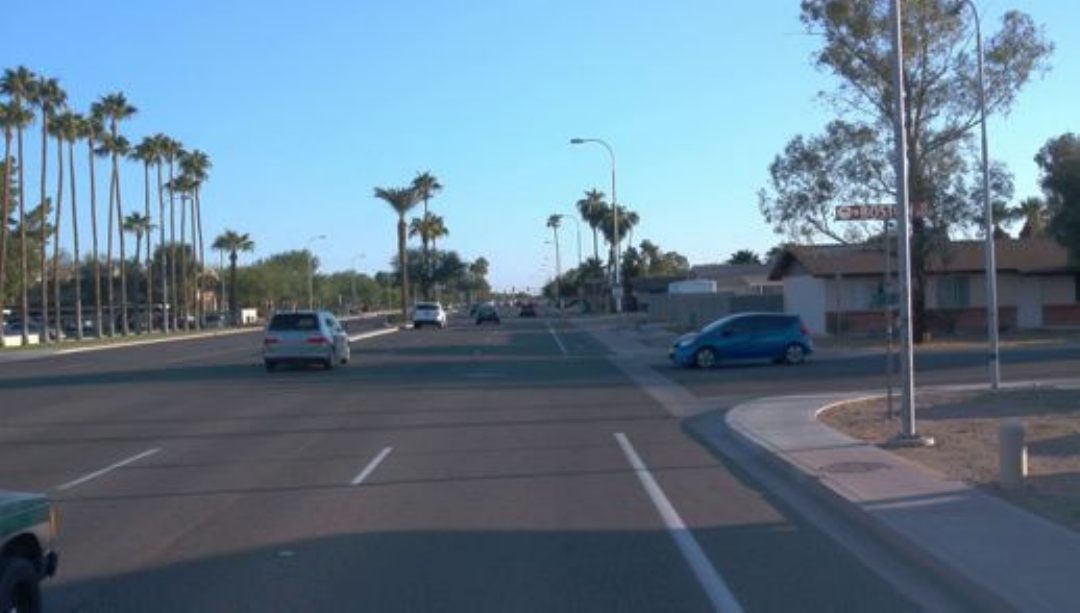} & \includegraphics[width=\sdw]{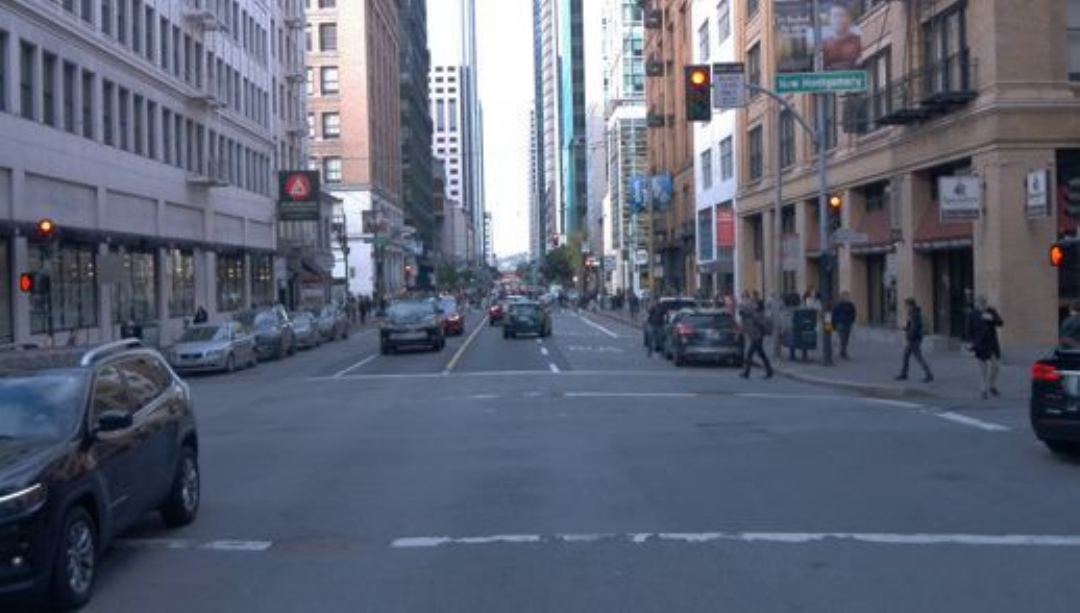} & \includegraphics[width=\sdw]{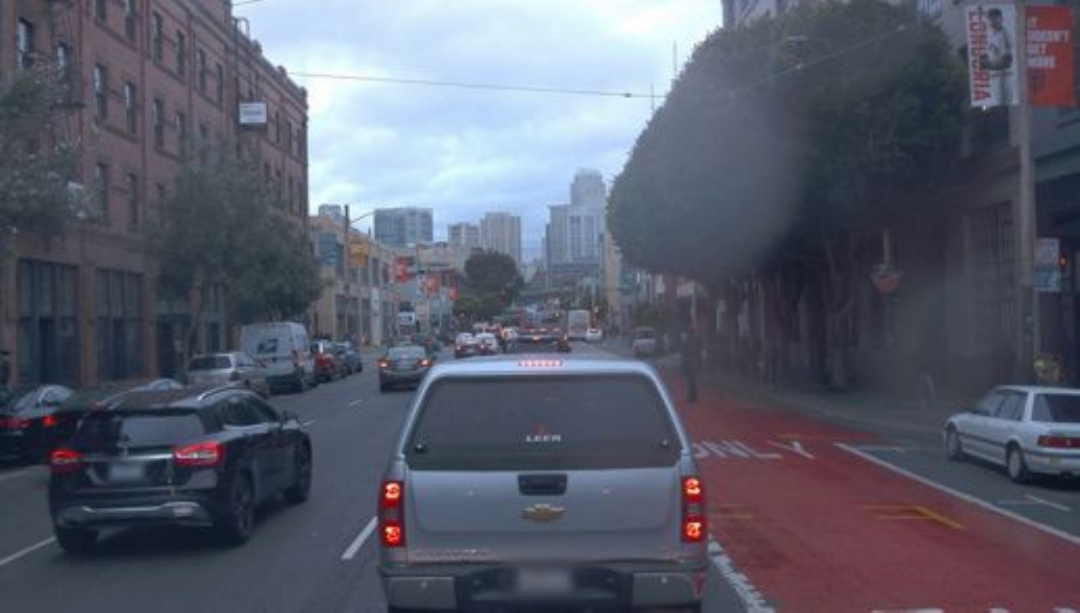} & \includegraphics[width=\sdw]{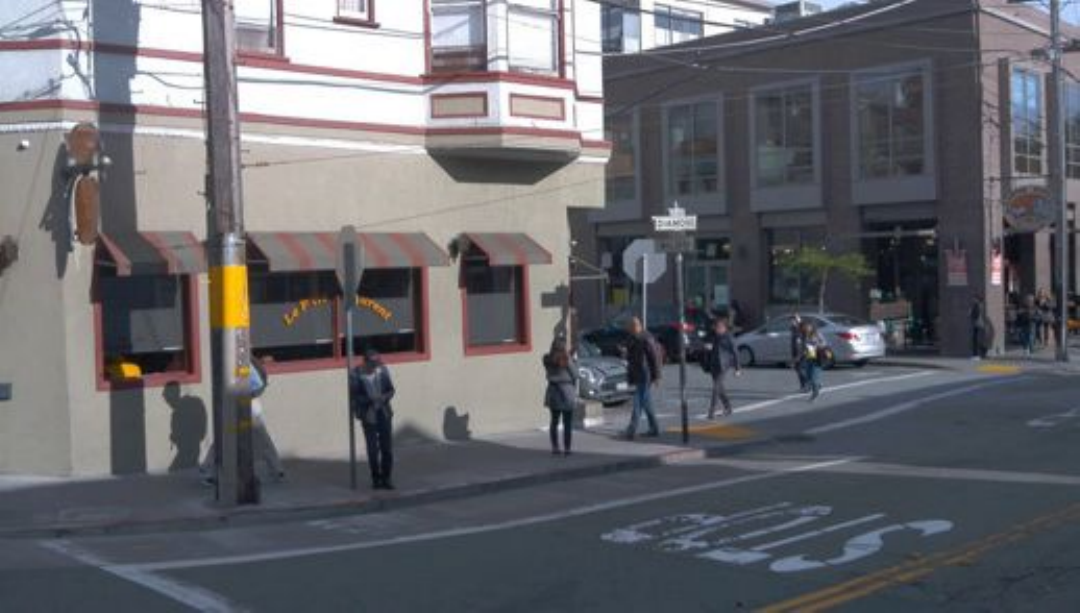} & \includegraphics[width=\sdw]{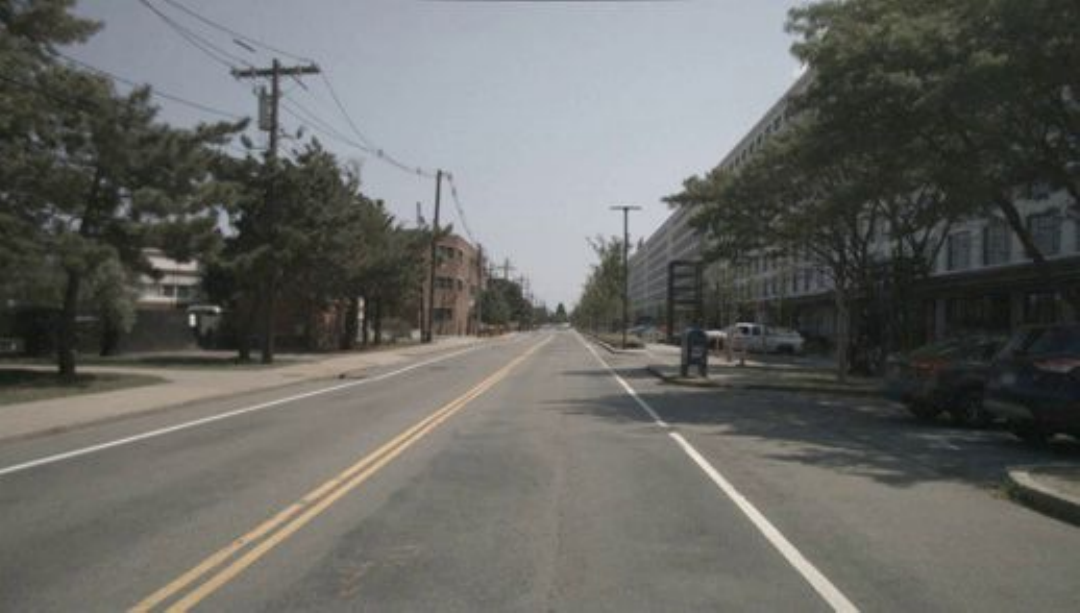} & \includegraphics[width=\sdw]{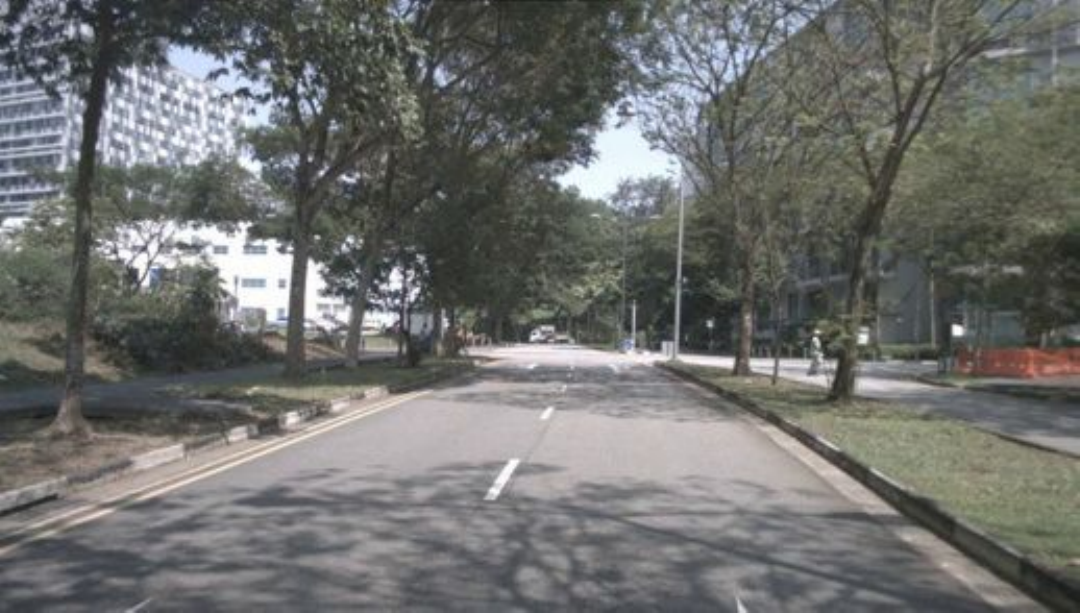} \\
\sdside{Estimated} & \includegraphics[width=\sdw]{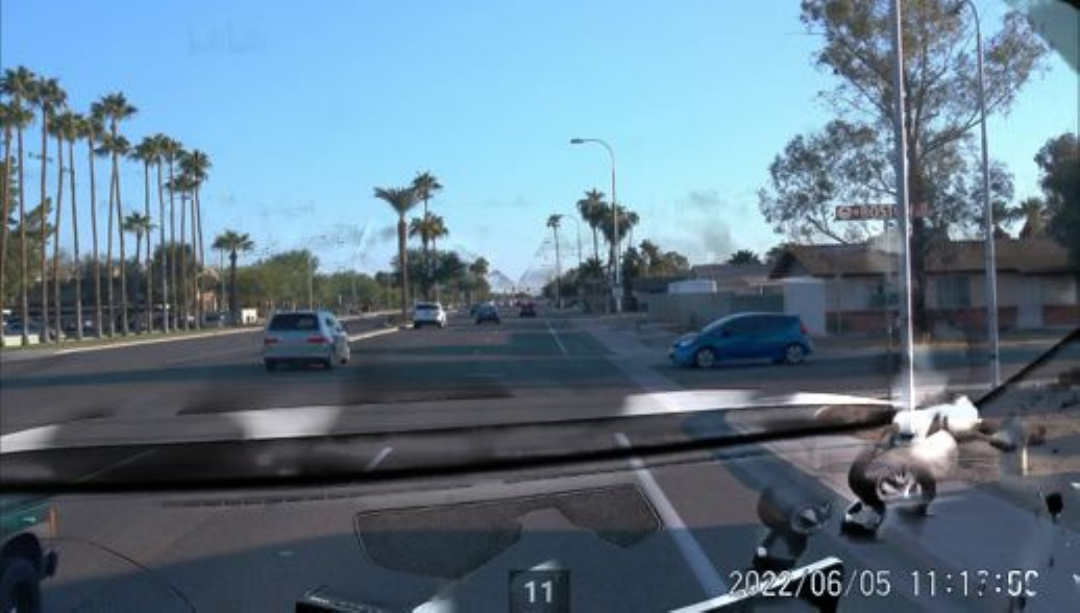} & \includegraphics[width=\sdw]{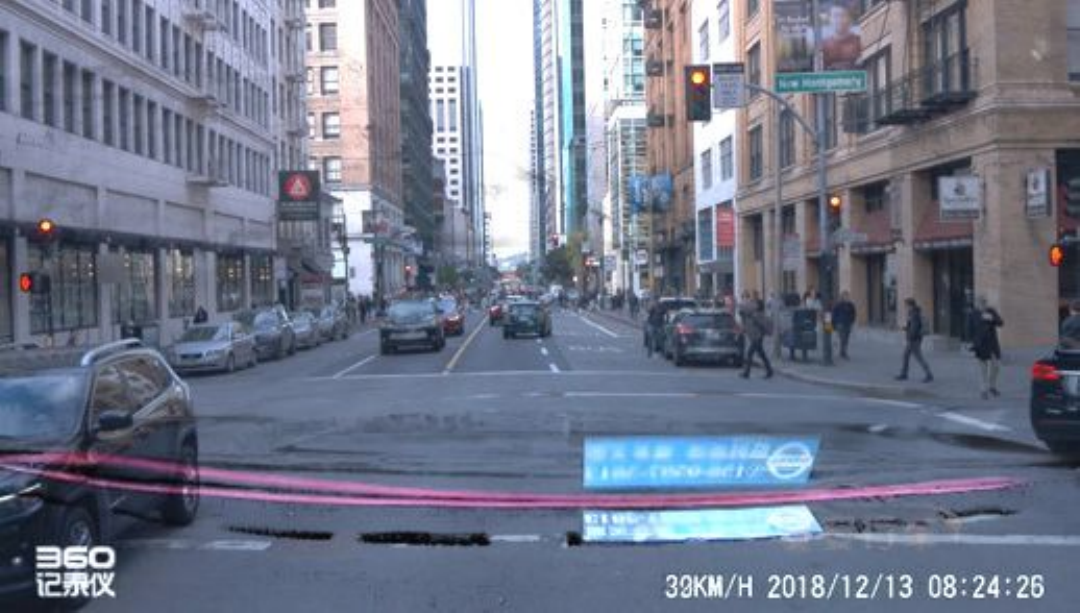} & \includegraphics[width=\sdw]{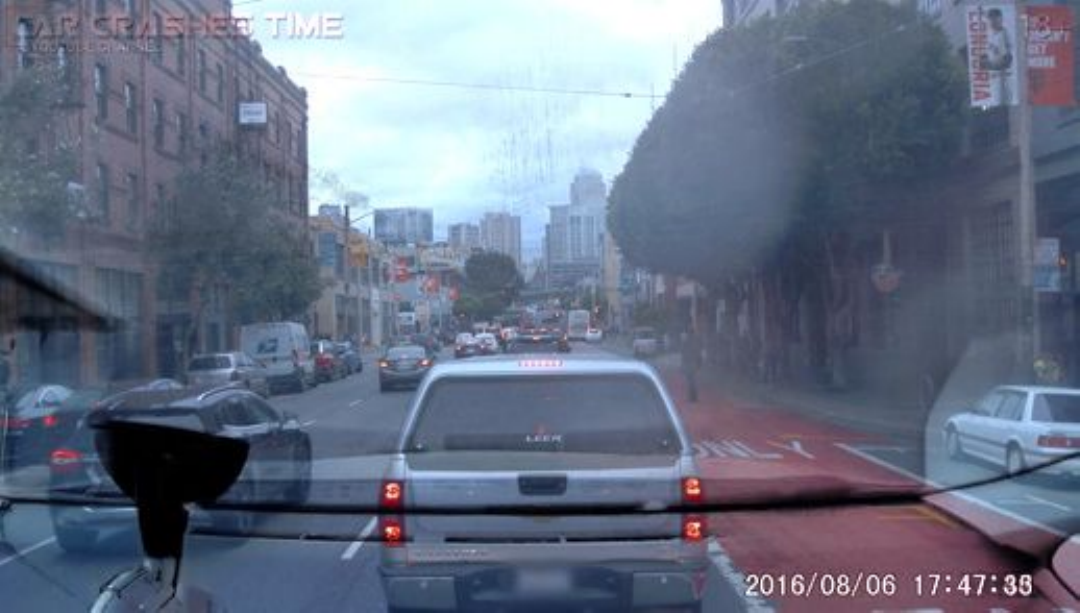} & \includegraphics[width=\sdw]{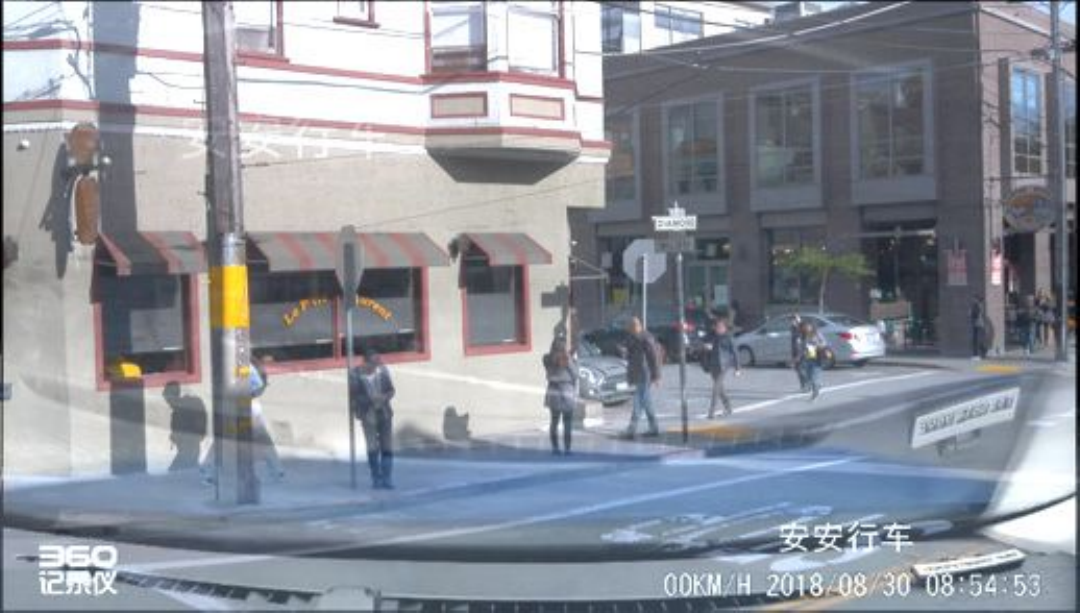} & \includegraphics[width=\sdw]{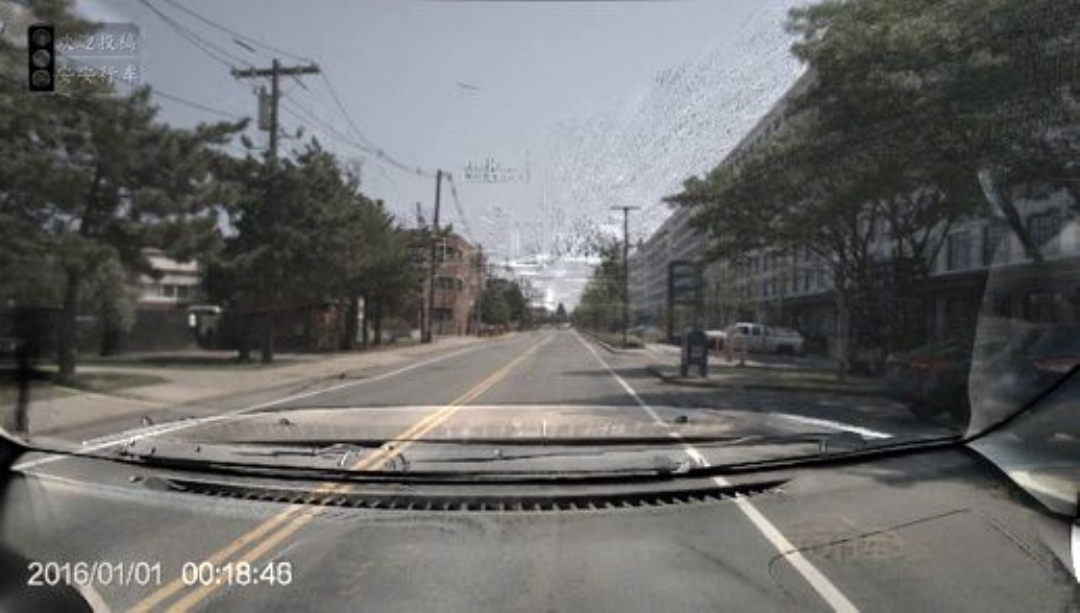} & \includegraphics[width=\sdw]{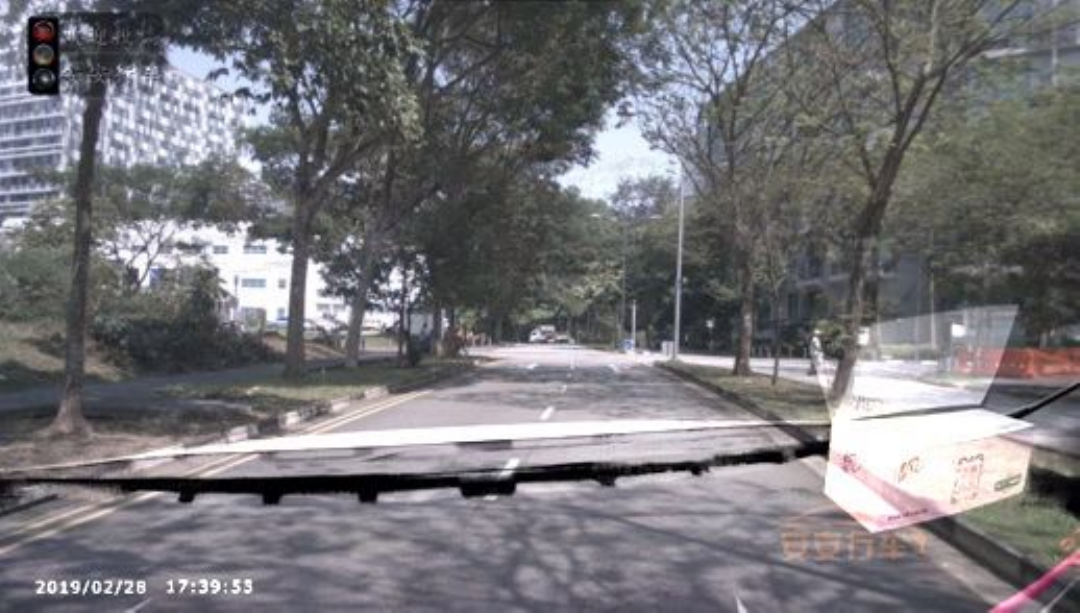} \\
\sdside{Refined} & \includegraphics[width=\sdw]{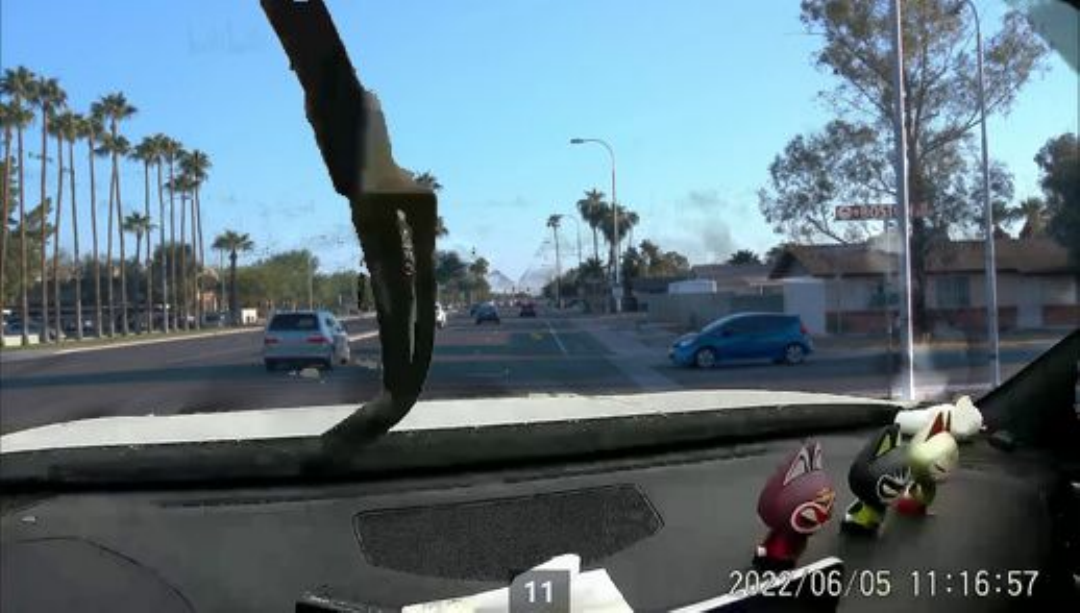} & \includegraphics[width=\sdw]{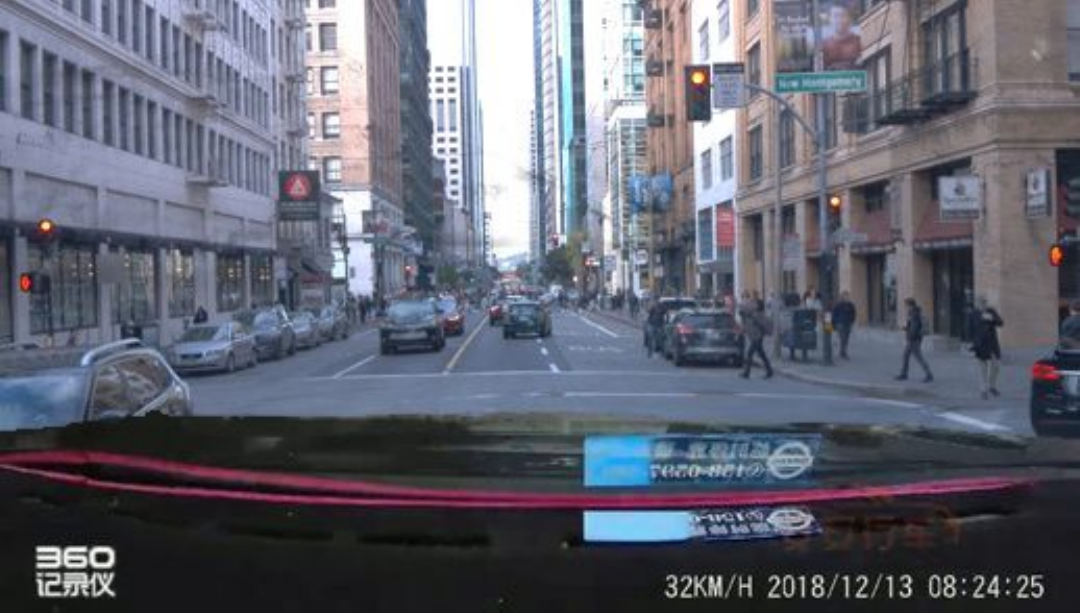} & \includegraphics[width=\sdw]{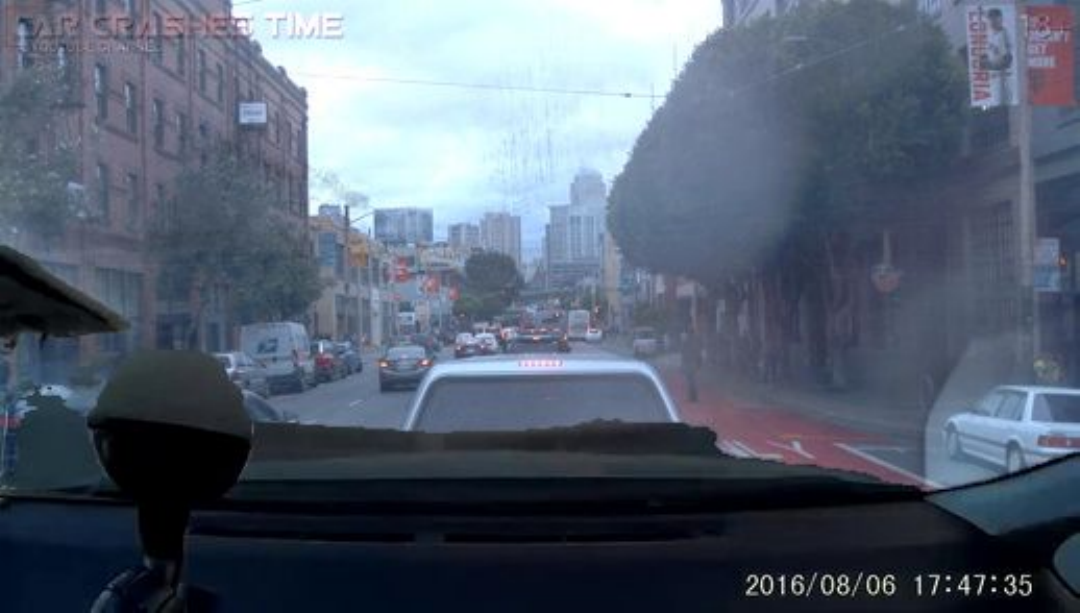} & \includegraphics[width=\sdw]{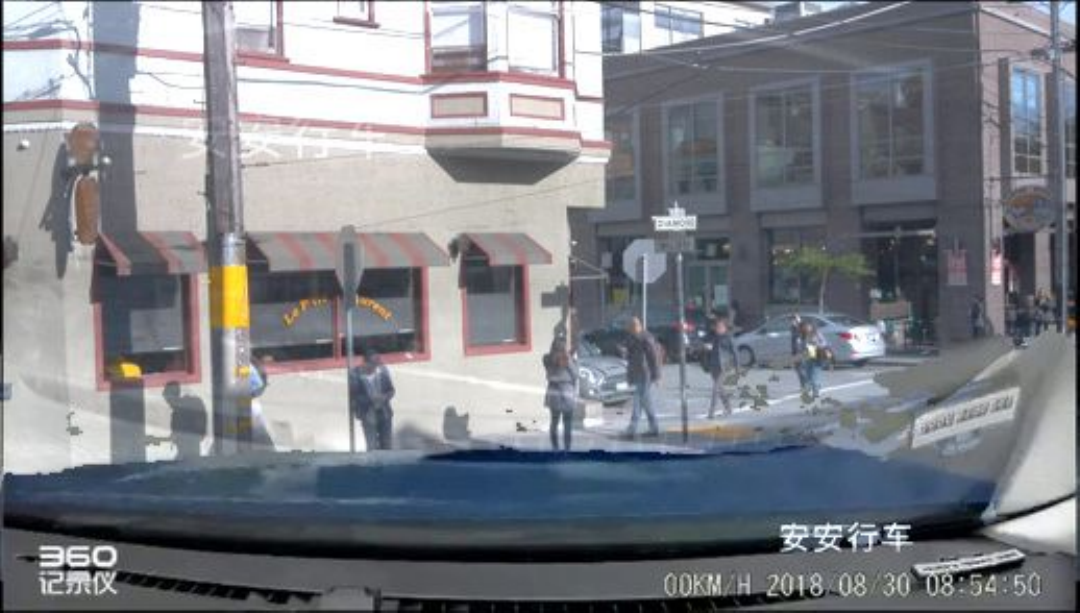} & \includegraphics[width=\sdw]{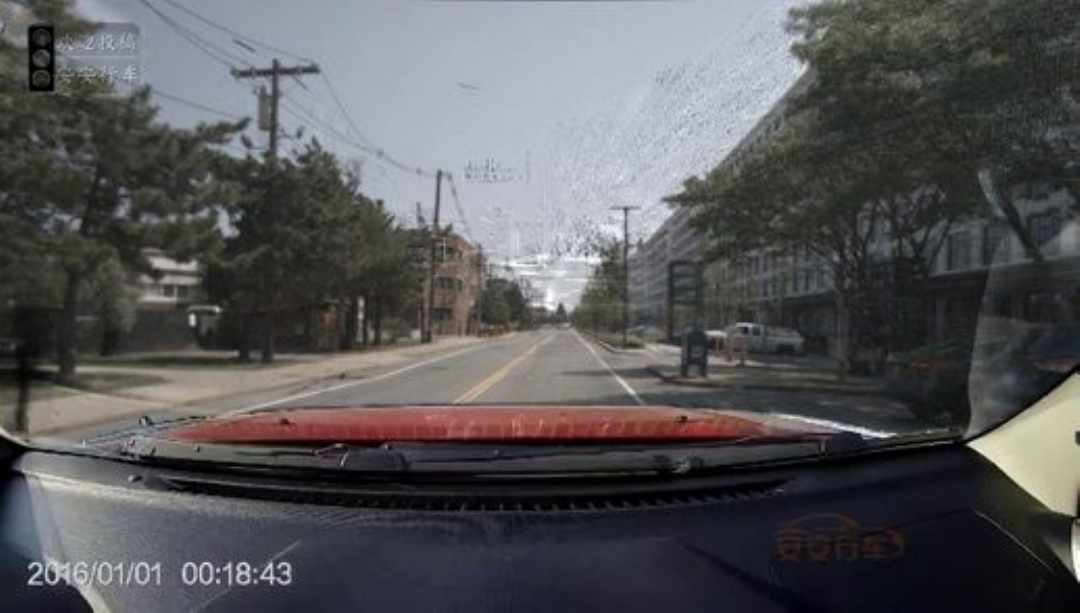} & \includegraphics[width=\sdw]{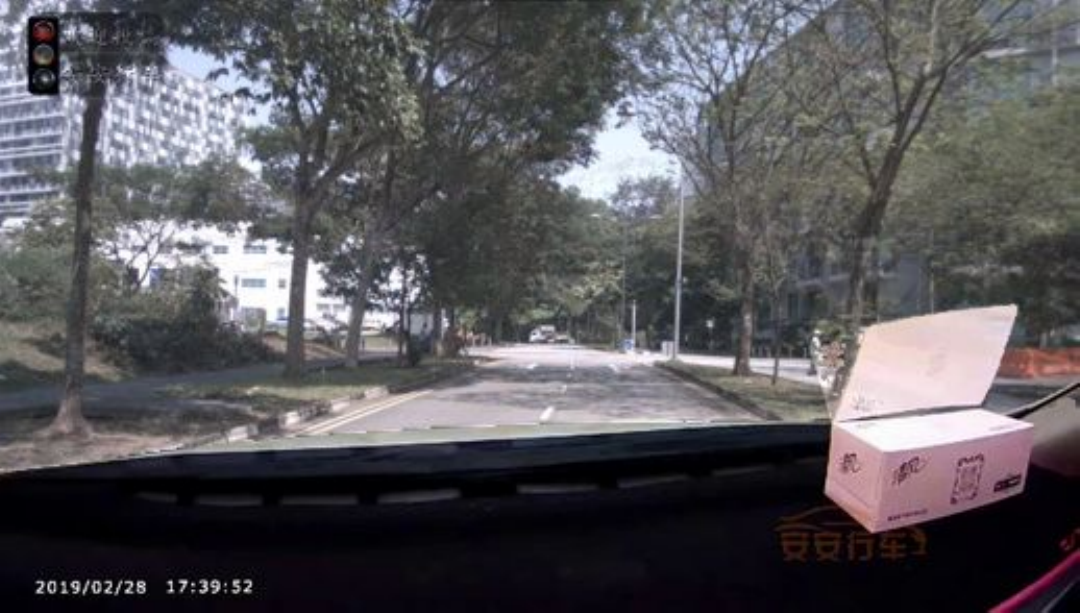} \\
\end{tabular}
\caption{\textbf{Opacity refinement.} Each group of three rows shows the clean frame, the same frame composed with the layer as estimated by the decomposition, and the same frame composed with the refined layer. Every column is a different scene and layer.}
\label{fig:supp_refine}
\end{figure*}

The concept segmenter is SAM~3~\citep{ICLR2026_e0982cbc}. It runs on one frame of the source video with the 25 text phrases listed in \cref{tab:supp_prompts} and proposes candidate regions. The vision-language verifier then receives this frame together with all candidates. Following the prompt in \cref{tab:supp_prompts}, it answers yes, no or uncertain for every candidate. Only the candidates with the answer yes are kept as opaque regions. \Cref{fig:supp_refine} compares the composition with the estimated layer and with the refined layer.

\begin{table*}[!htbp]
\caption{\textbf{Text prompts of the opacity refinement.} Top: the concept phrases given to SAM~3, grouped by the kind of occluder. Bottom: the prompt of the vision-language verifier.}
\label{tab:supp_prompts}
\centering
\small
\renewcommand{\arraystretch}{1.15}
\begin{tabular}{@{}p{\dimexpr\textwidth-2pt\relax}@{}}
\toprule
\textbf{Concept phrases} \\
\midrule
\textit{Dashboard:} car dashboard; instrument panel of a car seen from inside; dashboard; the dashboard of the car; dashboard below the windshield; top of the dashboard; car interior dashboard. \\
\textit{Hood:} car hood; car bonnet seen through the windshield. \\
\textit{Pillar:} windshield pillar; A-pillar of a car interior. \\
\textit{Other objects:} rearview mirror; dashboard ornament; figurine on the dashboard; toy on the dashboard; phone mount on the windshield; device mounted on the windshield; tissue box on the dashboard; box on the dashboard; windshield wiper; sun visor; paper on the dashboard; card on the dashboard; sticker on the windshield; cloth on the dashboard. \\
\midrule
\textbf{Verifier prompt} \\
\midrule
You are the candidate-region verifier for dashcam templates. Look only at the attached images and return the requested JSON. Do not read other files, do not run segmentation, and never output coordinates. \\
The first attachment is the original, unannotated RGB source frame; use it to understand the whole scene. The remaining attachments are candidate sheets with at most 6 cells each, one cell per candidate. A cell's header gives the candidate number (written like \#0, \#1, ...), the phrase that proposed it together with its segmentation score, the position of its centre within the frame, and whether it touches the bottom edge of the frame. The left part of the cell is a thumbnail of the whole frame in which only that candidate is tinted and boxed, so you can see where it sits. The right part is an enlarged view of the candidate's surroundings with the candidate outlined and lightly tinted. The phrase and the score are only bookkeeping from the proposal stage, not conclusions; judge independently. \\
Task: for every candidate number, decide whether it is a physically opaque part of the ego car, or a physical object attached to the ego car, that is, something that fully hides the background in a real driving video and does not change with the scene outside. Examples that qualify: the dashboard, the visible hood of the ego car, A-pillars and the roof lining, the rearview mirror, ornaments fixed on the dashboard or the windshield, devices and mounts, tissue boxes, cards and tickets, cloth, a resting wiper arm, sun visors. Examples that do not qualify: the road, the sky, other vehicles, pedestrians, trees and buildings, reflections or glare on the windshield (for example the dashboard mirrored in the glass, or a translucent ghost image), the fine dotted sun-shade band at the top of the windshield, and any region that only covers the see-through part of the glass. \\
Judge from the image content itself: is the thing inside the car, does it have solid edges and thickness, is it occluded by anything outside the car (nothing outside the car can occlude an object inside it), does it look translucent and superimposed on the outside scene like a reflection. The ego hood and dashboard are cut off by the bottom edge of the frame and span most of the frame width; no wheels, lights or windows are visible on them. Other vehicles are surrounded by road, show wheels, lights, plates or windows, and sit higher and farther away in the frame; their hoods are not parts of the ego car, answer no. If a candidate outline covers both a real object and a large see-through or reflective area of the glass, answer no or uncertain and say in the reason what it mixes in. Do not call something an object merely because it looks stationary. Do not guess; when evidence is insufficient, answer uncertain. \\
For every candidate give: opaque\_hard (yes / no / uncertain), category (one of dashboard, hood, pillar, mirror, ornament, device, wiper, paper, cloth, visor, other; for no or uncertain still give the closest category or other), and reason (one sentence naming the visual evidence). The candidate numbers must match the attachments exactly, each number exactly once, none added or dropped. Do not output points, boxes or any pixel coordinates. \\
\bottomrule
\end{tabular}
\end{table*}

\subsection{Quality Control}
\label{sec:supp_data_qc}
\paragraph{Stationary Camera.} Before the decomposition, we remove the videos whose camera does not move. We track corner points with Lucas--Kanade optical flow on a $6\times4$ grid of cells over the central part of the frame, between frames that are 3 and 15 frames apart. At an image width of 640 pixels, a pair of frames counts as moving when at least 65\% of the cells have a median displacement of at least 1.75 pixels for the short interval and 2.5 pixels for the long interval. A video is kept when at least three consecutive pairs are moving, or when at least four pairs and 8\% of all pairs are moving. Of the 9{,}768 videos, 9{,}013 pass this screen.

\paragraph{Decomposition.} We run the decomposition on 4{,}121 of these videos, and it succeeds for 2{,}940. All failures occur in the camera pose estimation, before the layer is optimized. After the layers from night videos are removed, 2{,}601 layers remain.

\begin{figure*}[!htbp]
\centering
\setlength{\tabcolsep}{1pt}
\renewcommand{\arraystretch}{0.5}
\begin{tabular}{@{}c@{\hspace{2pt}}cccccc@{}}
\sdside{Discarded} & \includegraphics[width=\sdw]{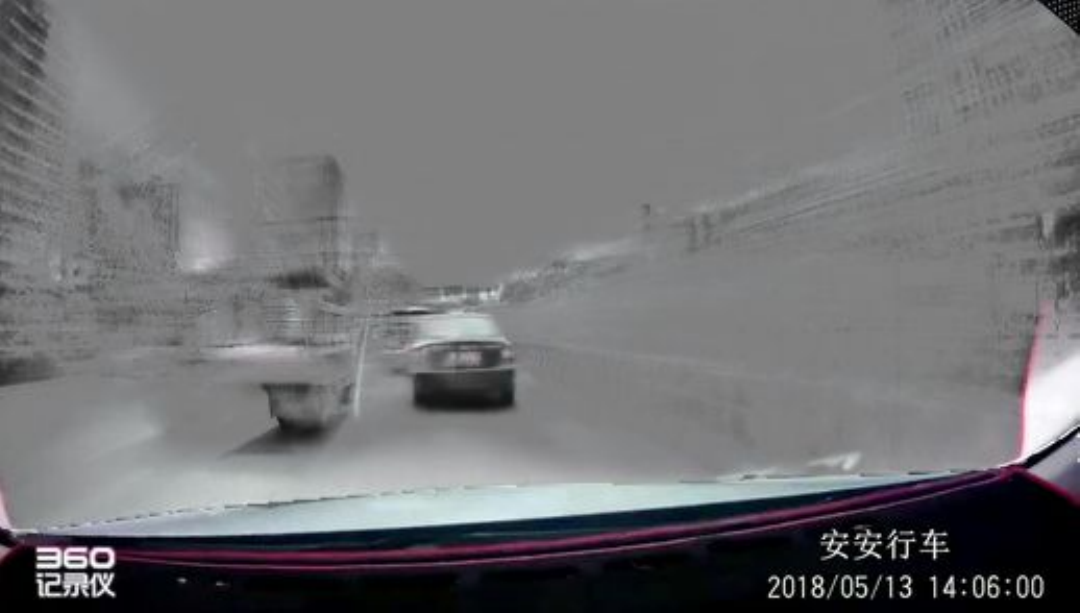} & \includegraphics[width=\sdw]{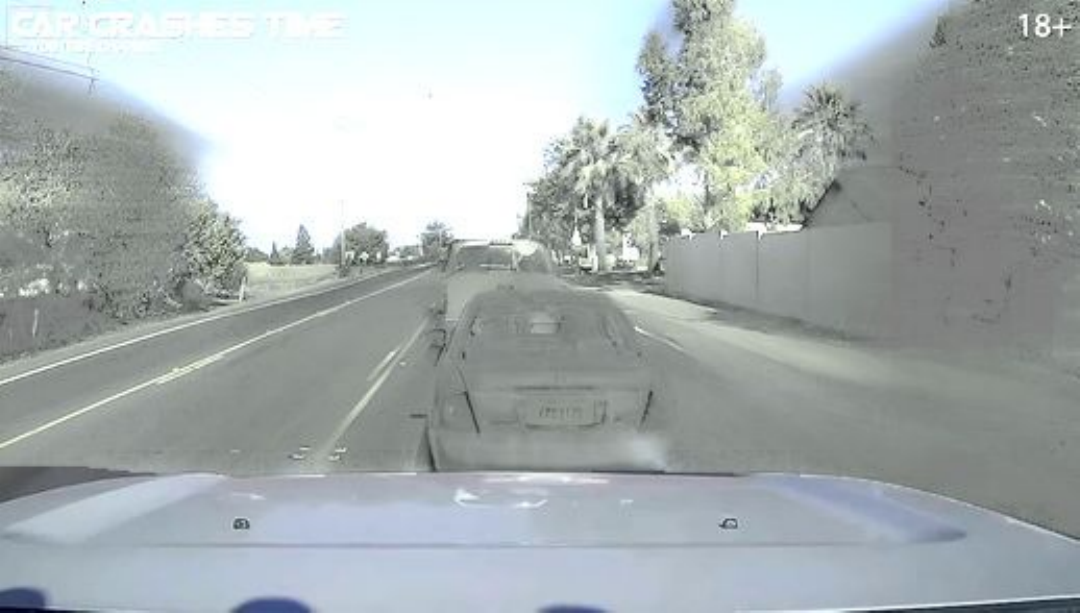} & \includegraphics[width=\sdw]{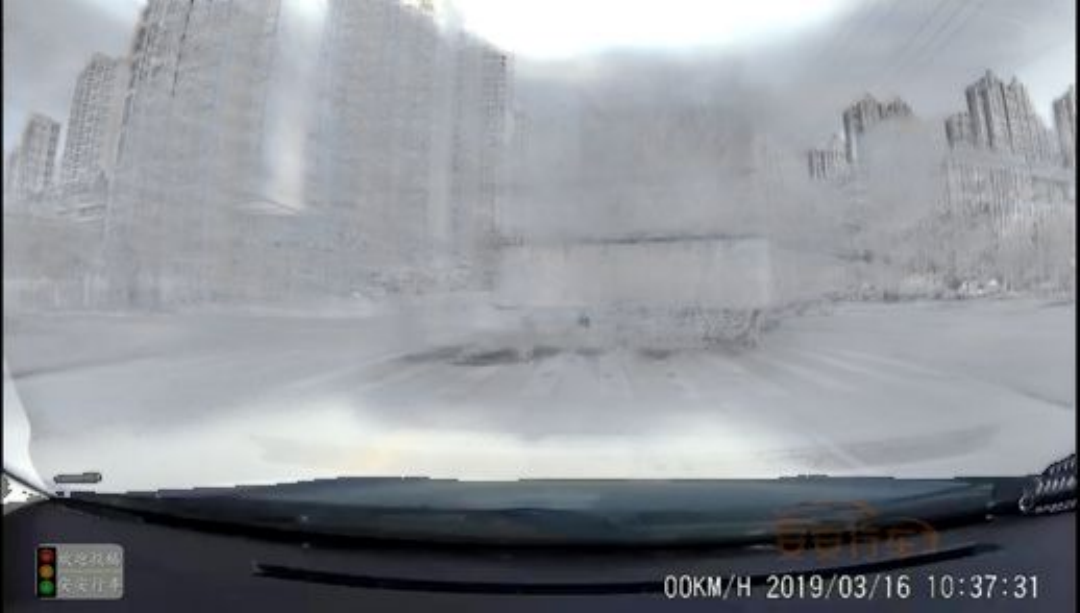} & \includegraphics[width=\sdw]{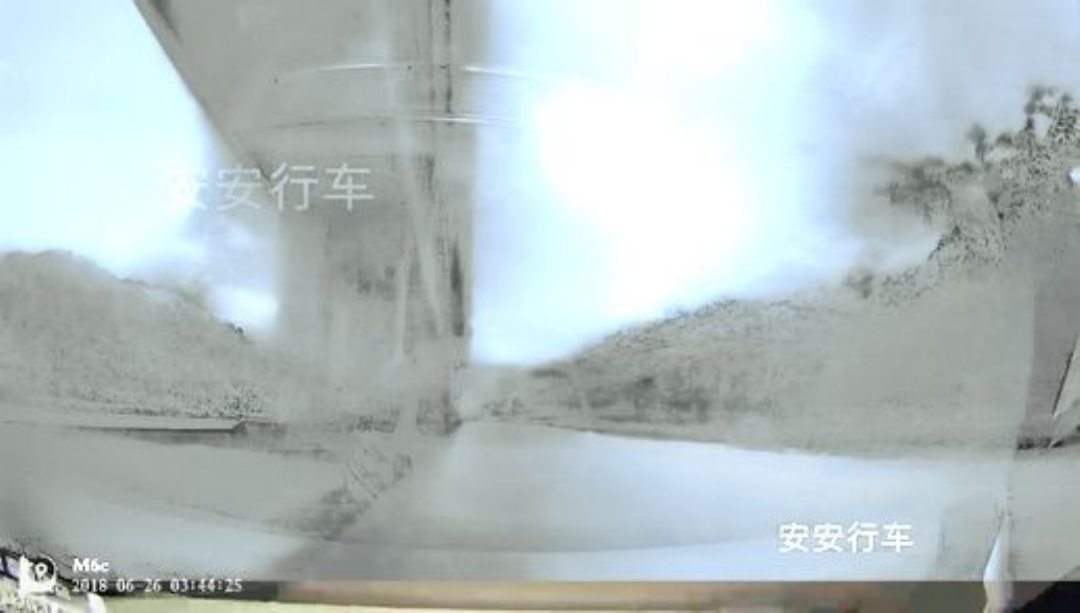} & \includegraphics[width=\sdw]{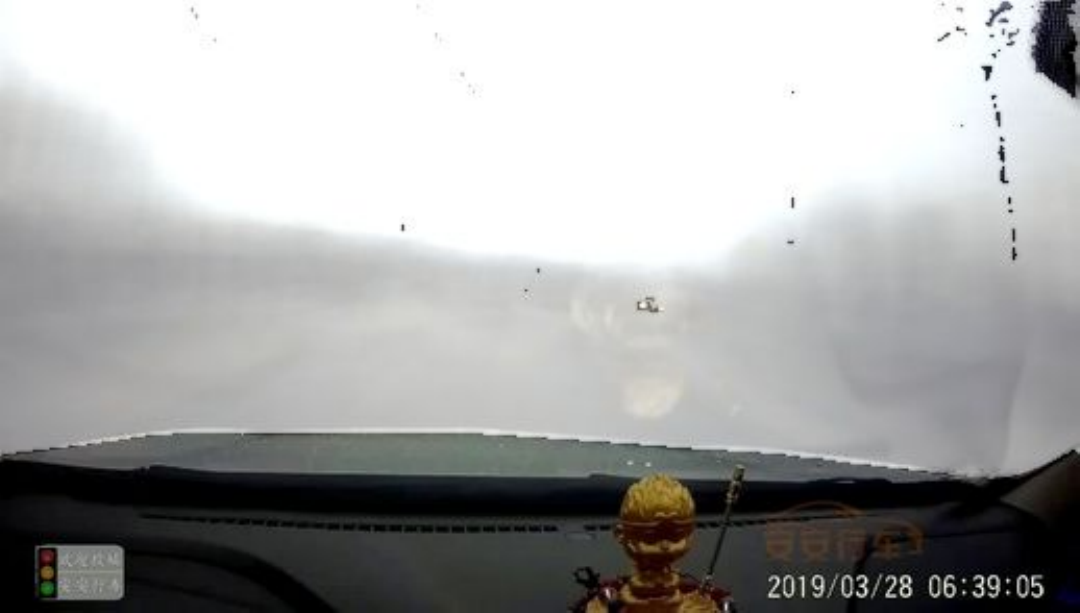} & \includegraphics[width=\sdw]{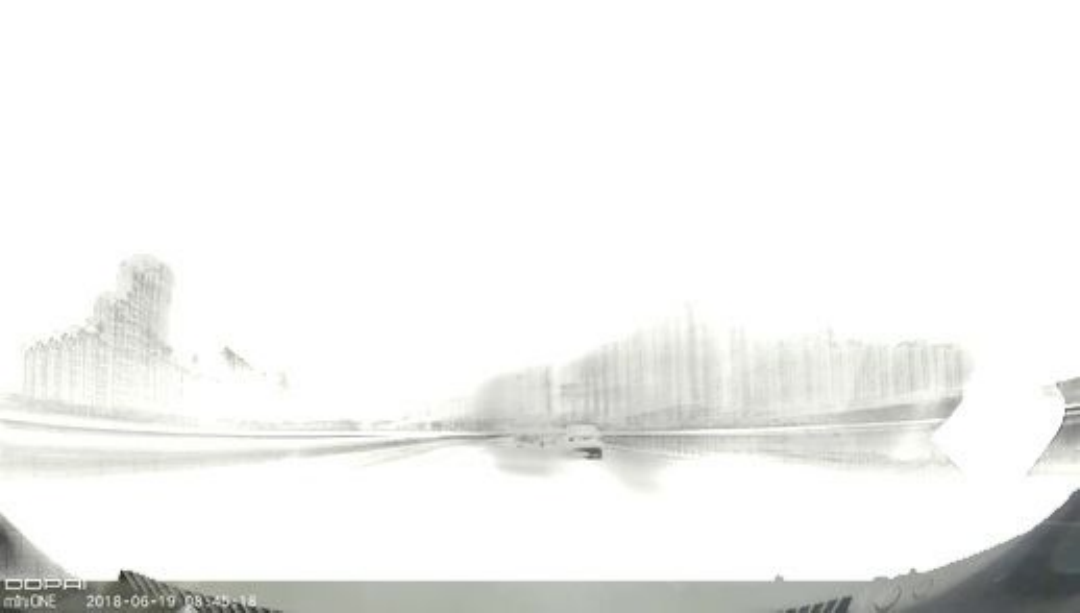} \\
\sdside{Accepted} & \includegraphics[width=\sdw]{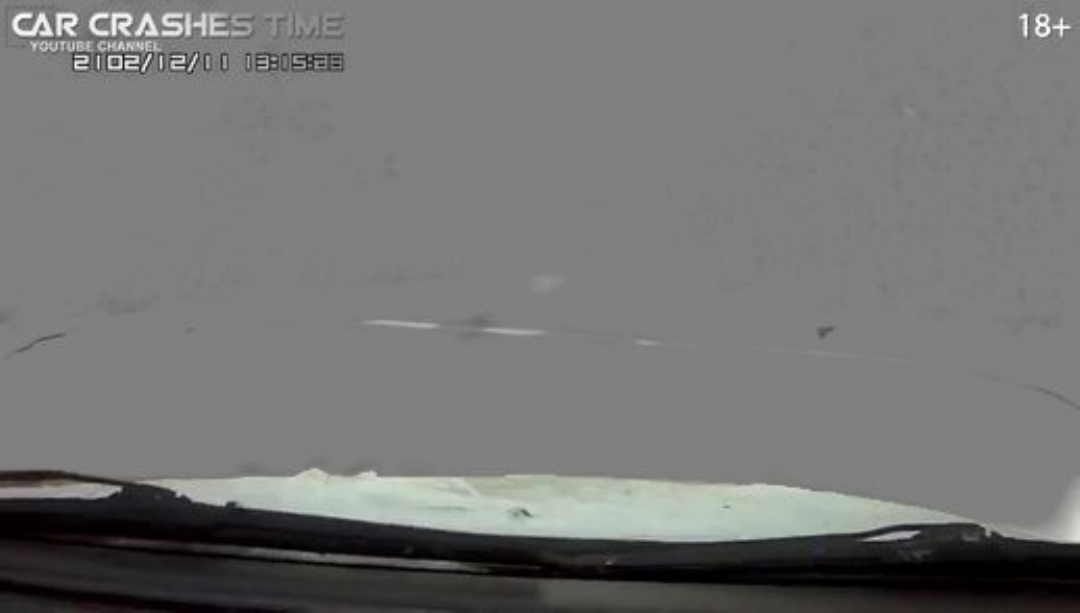} & \includegraphics[width=\sdw]{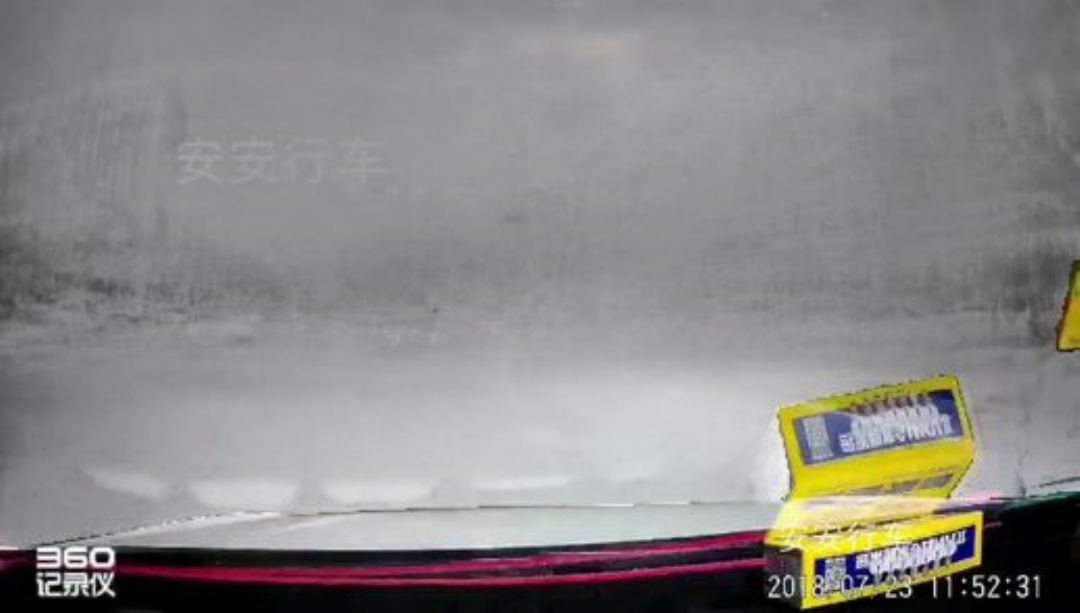} & \includegraphics[width=\sdw]{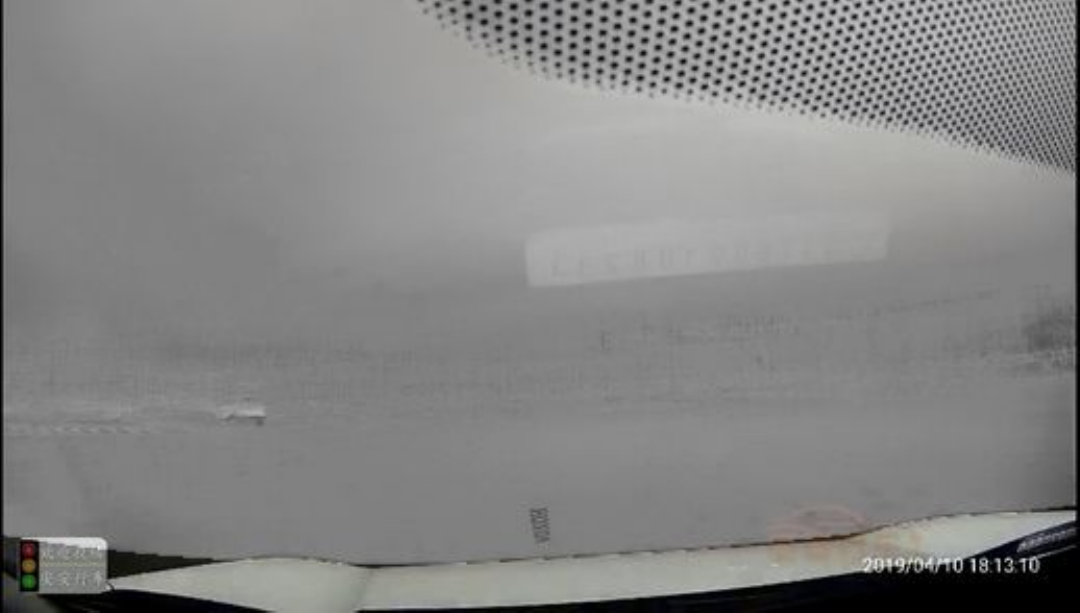} & \includegraphics[width=\sdw]{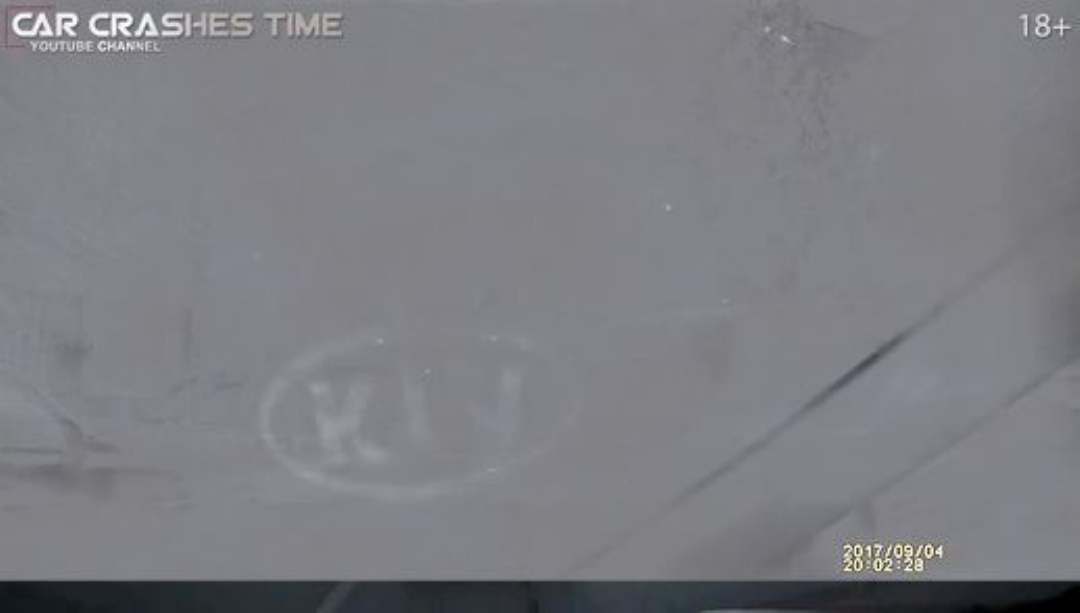} & \includegraphics[width=\sdw]{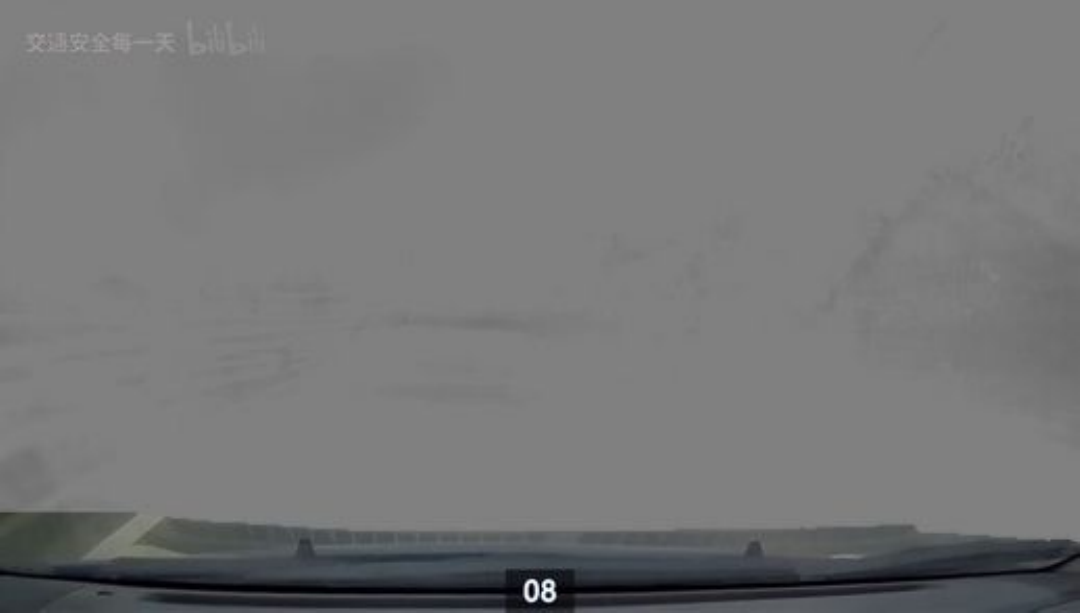} & \includegraphics[width=\sdw]{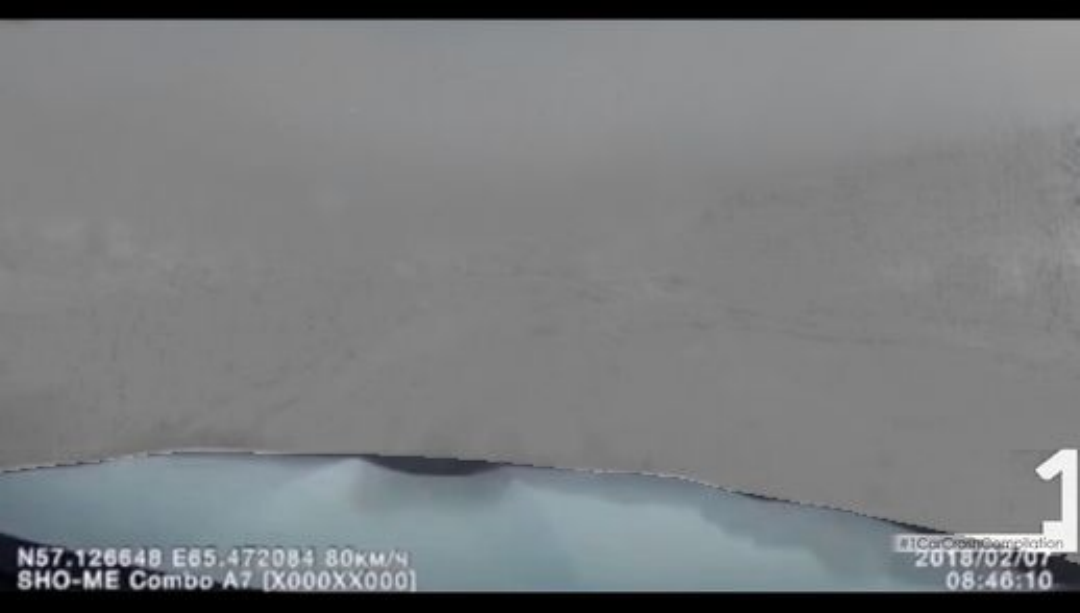} \\
\end{tabular}
\caption{\textbf{Quality control.} Each layer is composited onto a gray background. Top: discarded layers. During the optimization, scene content is absorbed into the occluder layer, so the layer cannot be used. Bottom: accepted layers. Apart from the hood and the reflections, an accepted layer is almost fully transparent, and no scene content is visible in it.}
\label{fig:supp_qc}
\end{figure*}

\paragraph{Layer Quality.} After the opacity refinement, a layer is discarded when the verifier confirms neither a hood nor a dashboard in it, which leaves 2{,}359 layers. We then inspect the remaining layers and discard the low-quality ones, which leaves 1{,}178 layers. \Cref{fig:supp_qc} shows discarded and accepted layers.

\subsection{Composition}
\label{sec:supp_data_compose}
\paragraph{Day Scenes.} Each scene receives one layer, which stays fixed over all its frames. The layers are drawn at random without replacement inside each split, so that a training scene only receives a training layer. The layer keeps its position in the frame, for example a hood stays at the bottom. The composed frame then follows the composition equation of \cref{sec:data_compose}, as in the refined rows of \cref{fig:supp_refine}.

\begin{figure*}[!htbp]
\centering
\setlength{\tabcolsep}{1pt}
\renewcommand{\arraystretch}{0.5}
\begin{tabular}{@{}c@{\hspace{2pt}}cccccc@{}}
\sdside{Clean} & \includegraphics[width=\sdw]{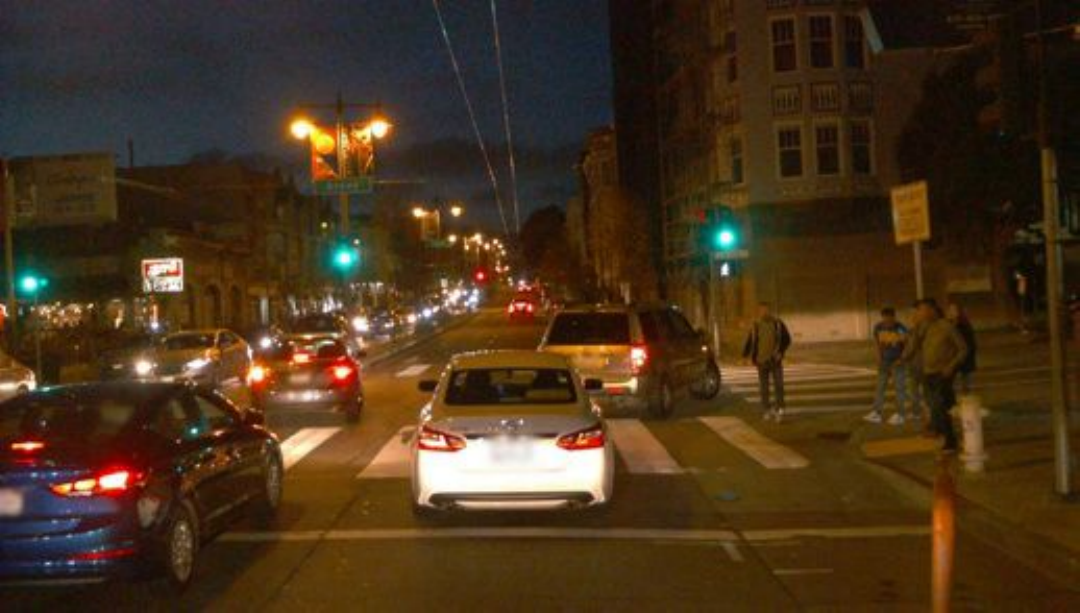} & \includegraphics[width=\sdw]{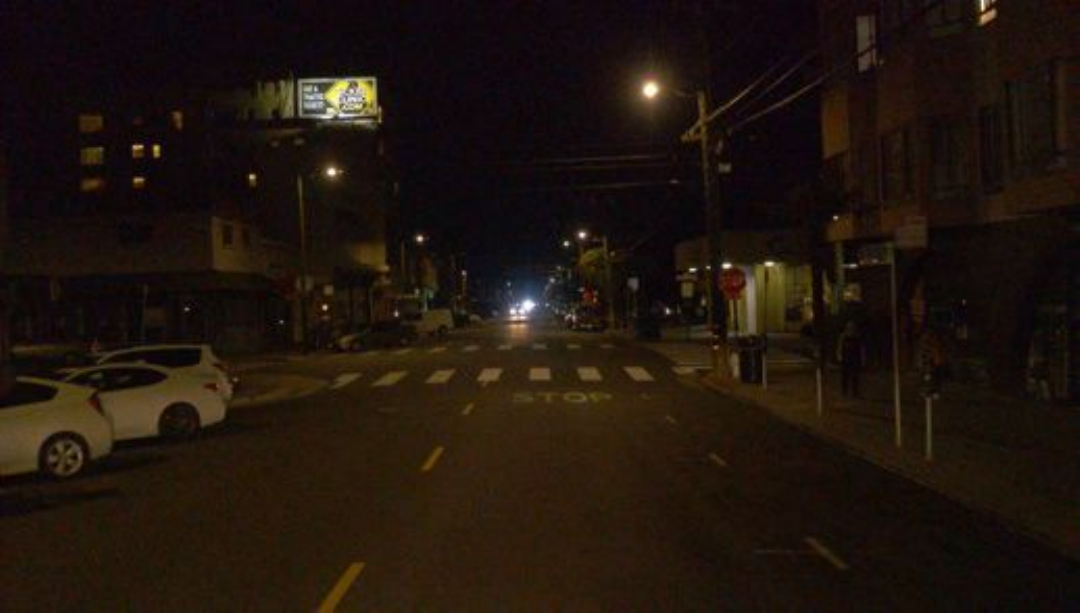} & \includegraphics[width=\sdw]{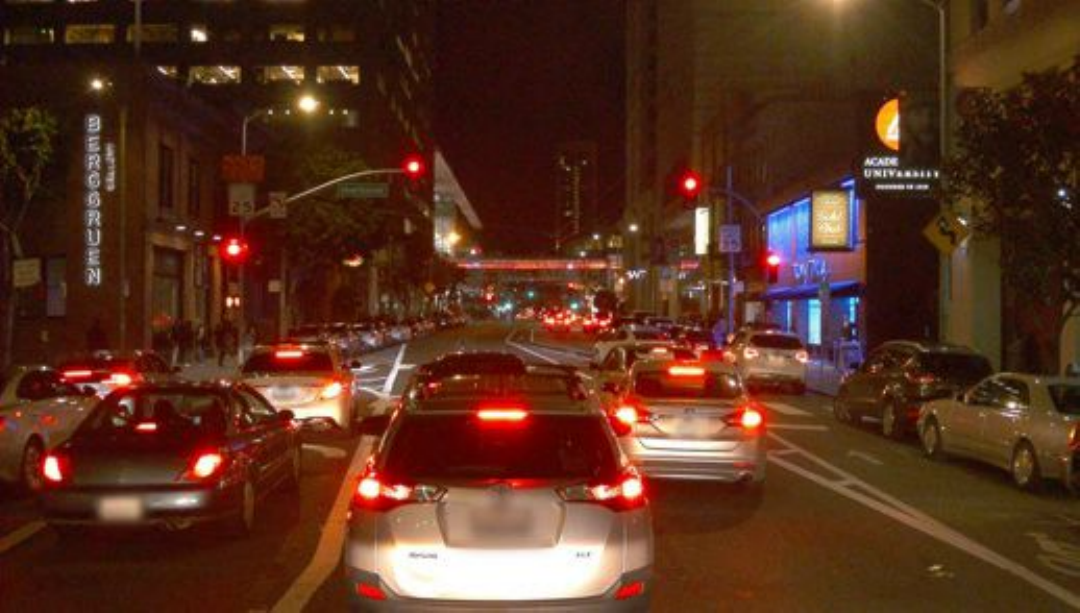} & \includegraphics[width=\sdw]{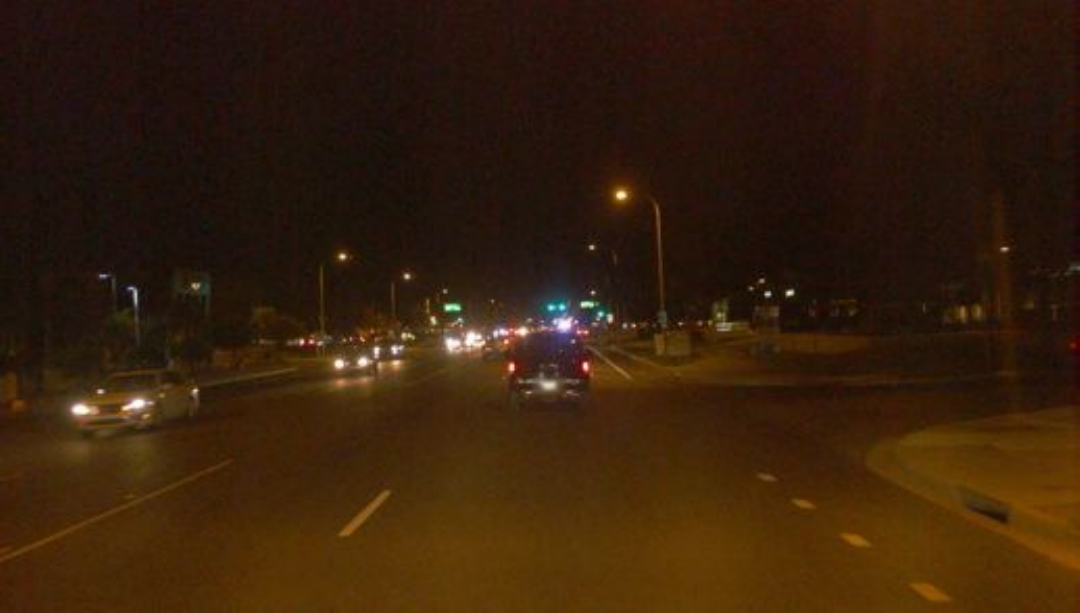} & \includegraphics[width=\sdw]{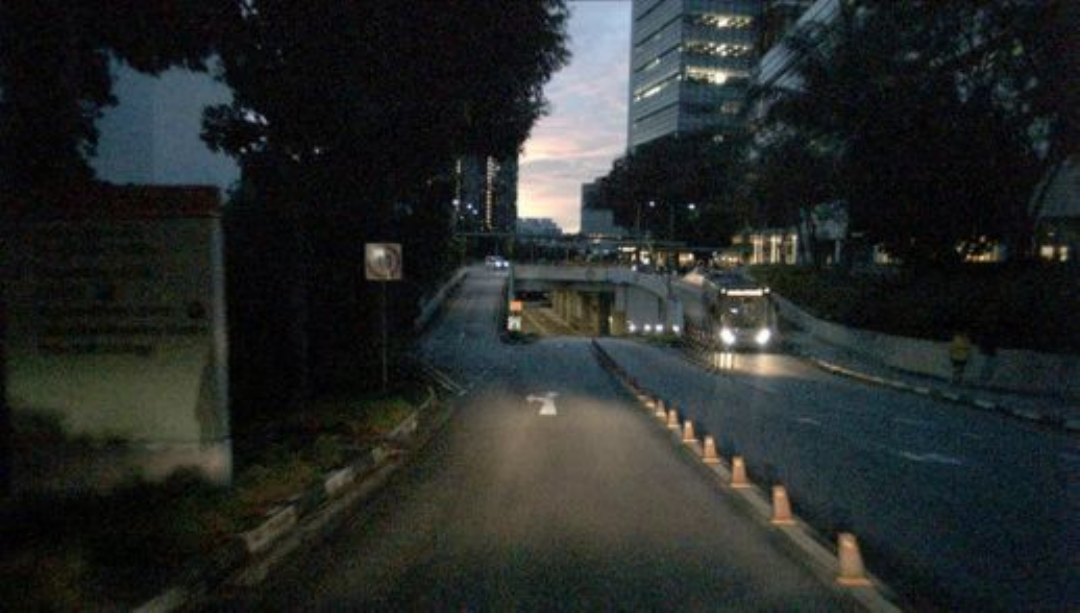} & \includegraphics[width=\sdw]{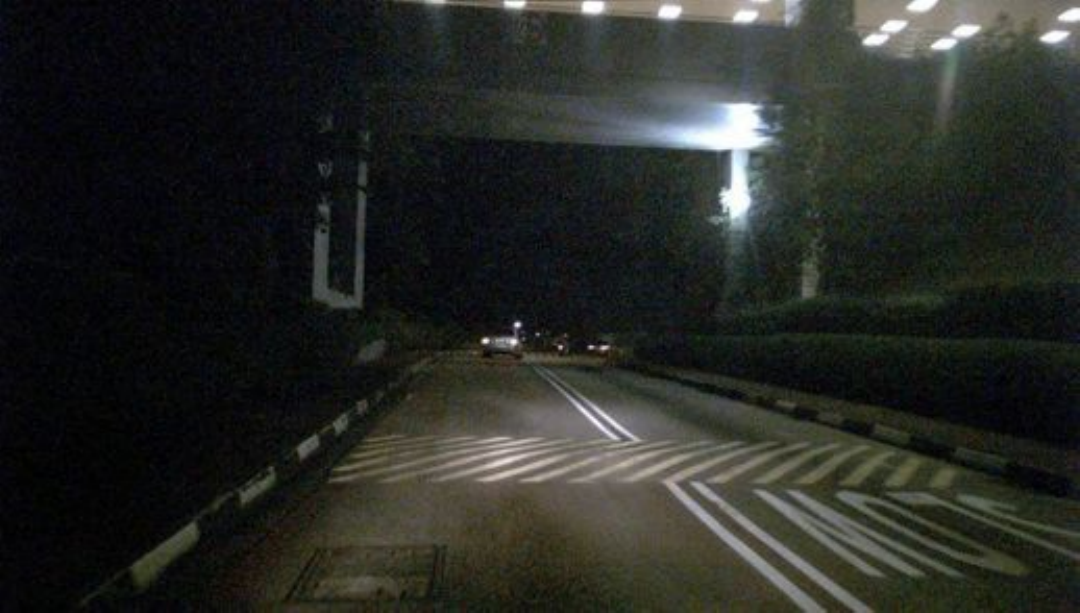} \\
\sdside{As is} & \includegraphics[width=\sdw]{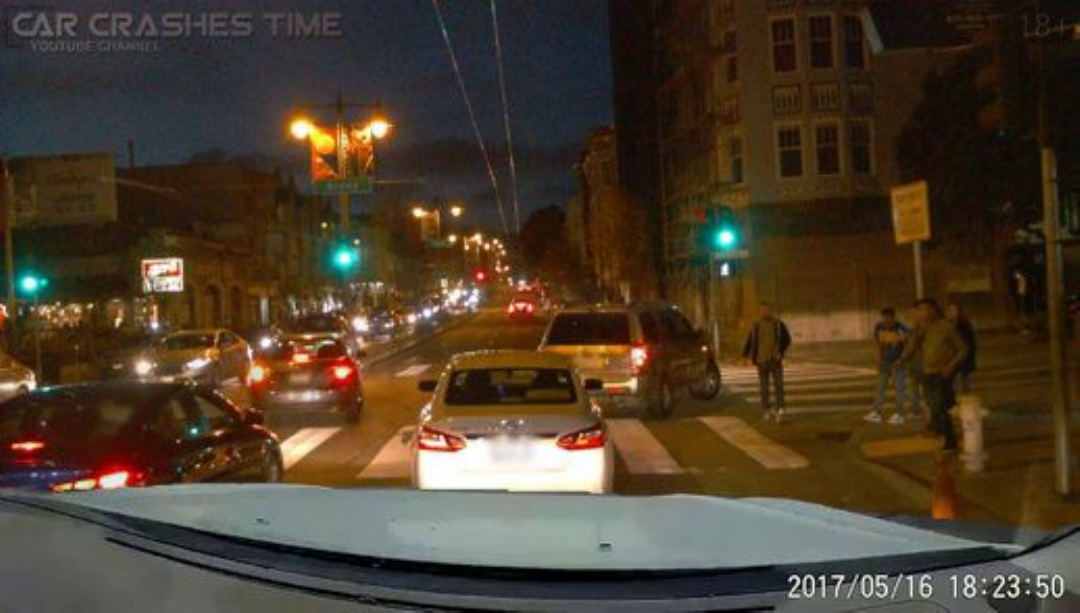} & \includegraphics[width=\sdw]{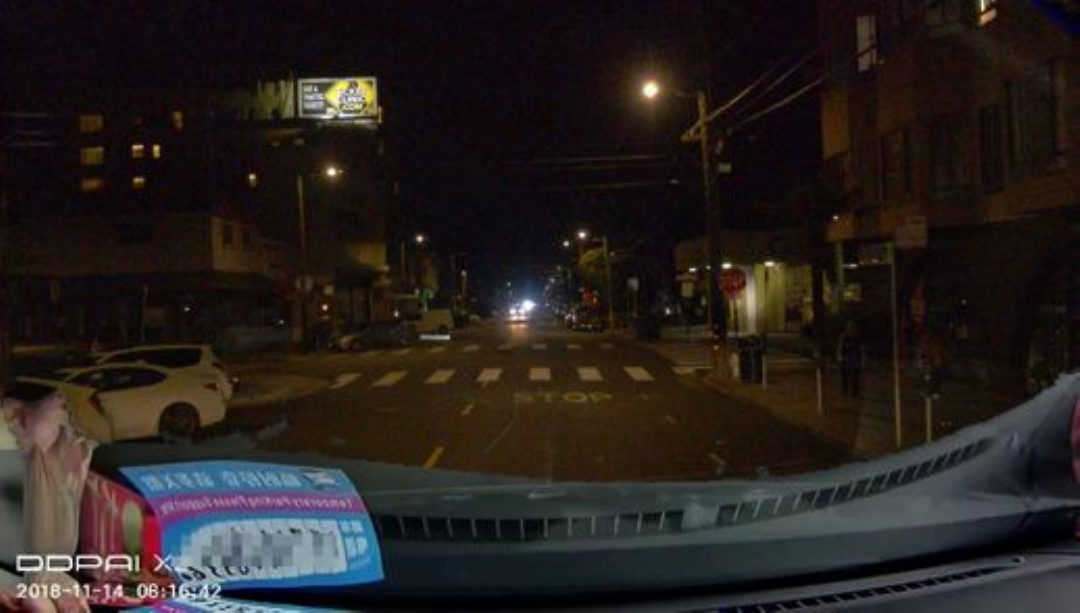} & \includegraphics[width=\sdw]{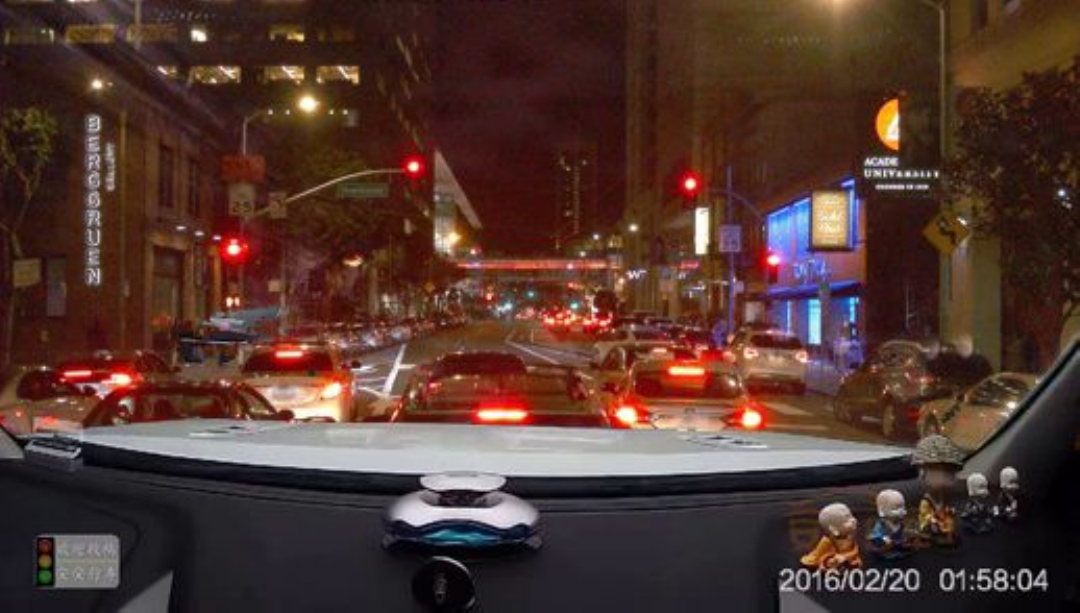} & \includegraphics[width=\sdw]{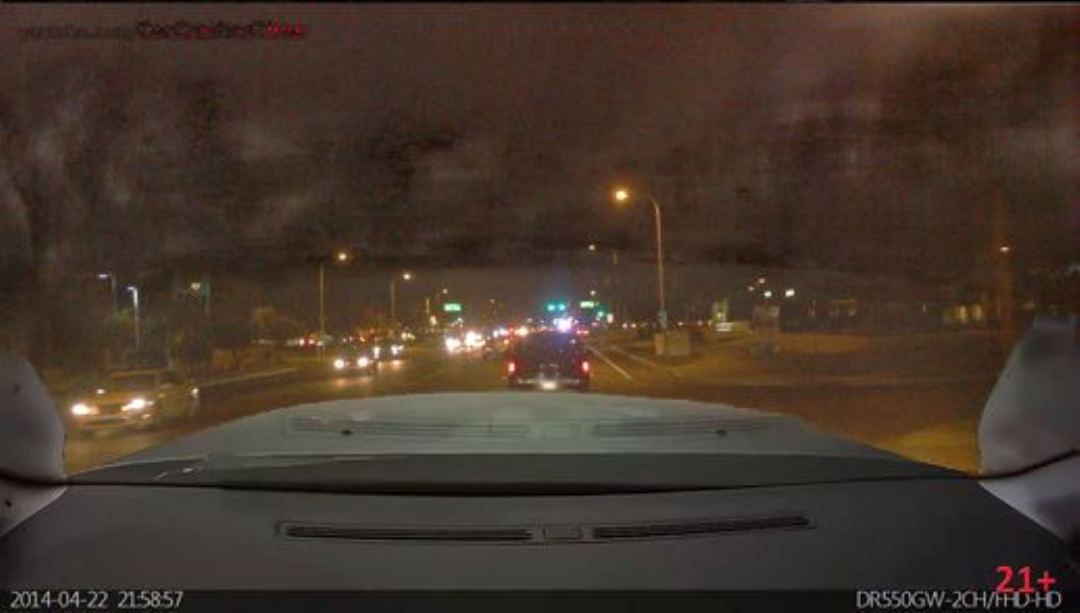} & \includegraphics[width=\sdw]{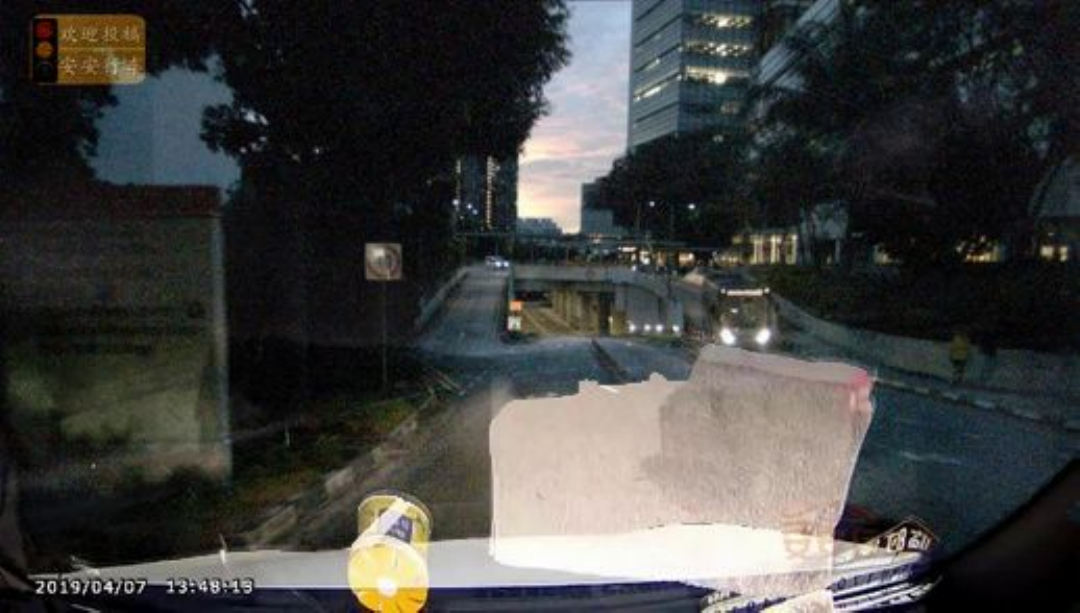} & \includegraphics[width=\sdw]{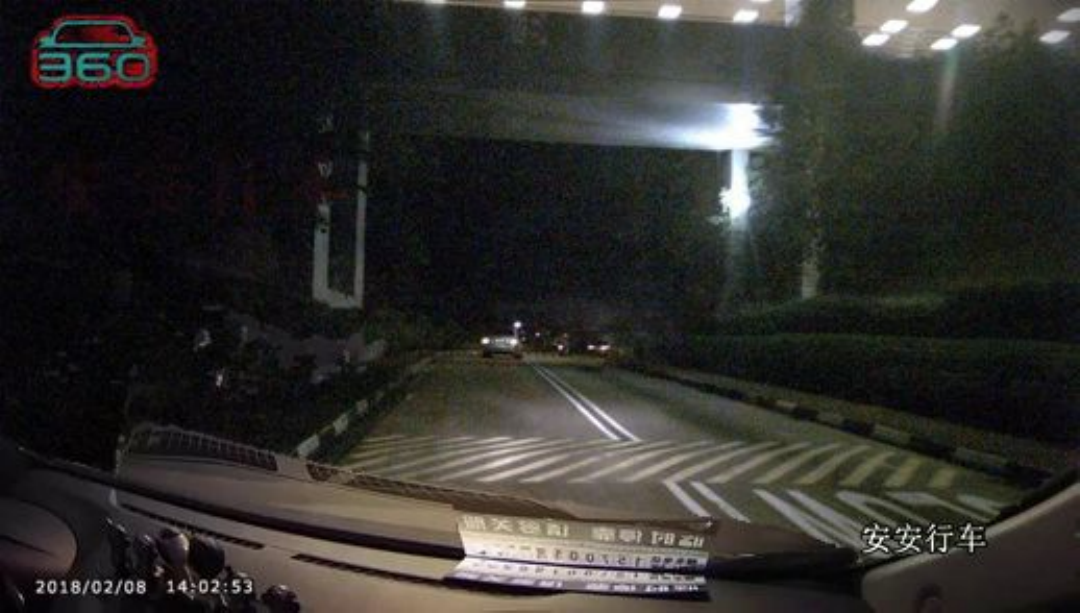} \\
\sdside{Adapted} & \includegraphics[width=\sdw]{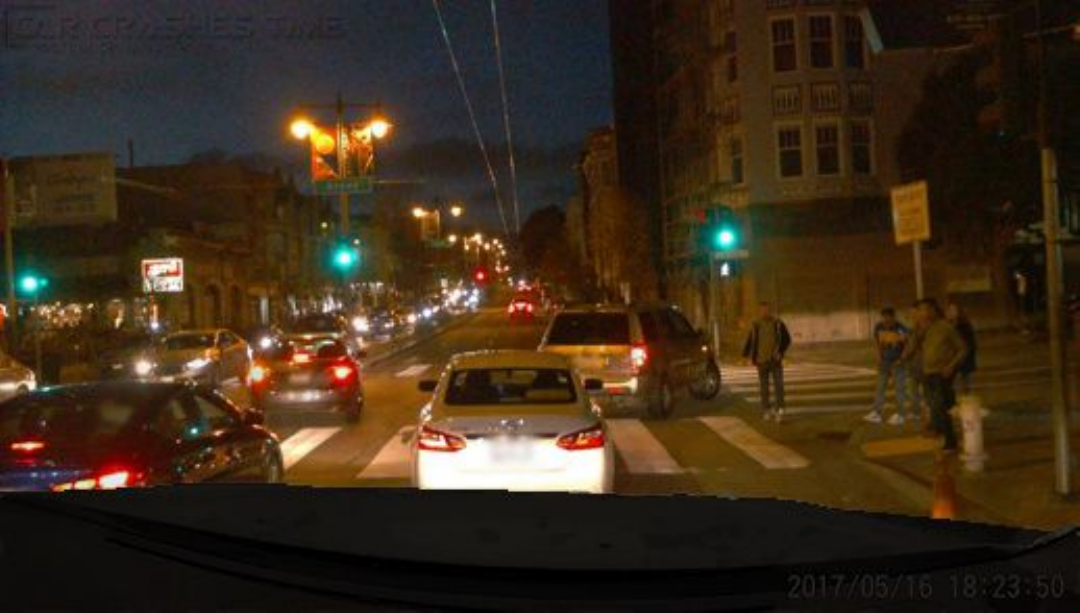} & \includegraphics[width=\sdw]{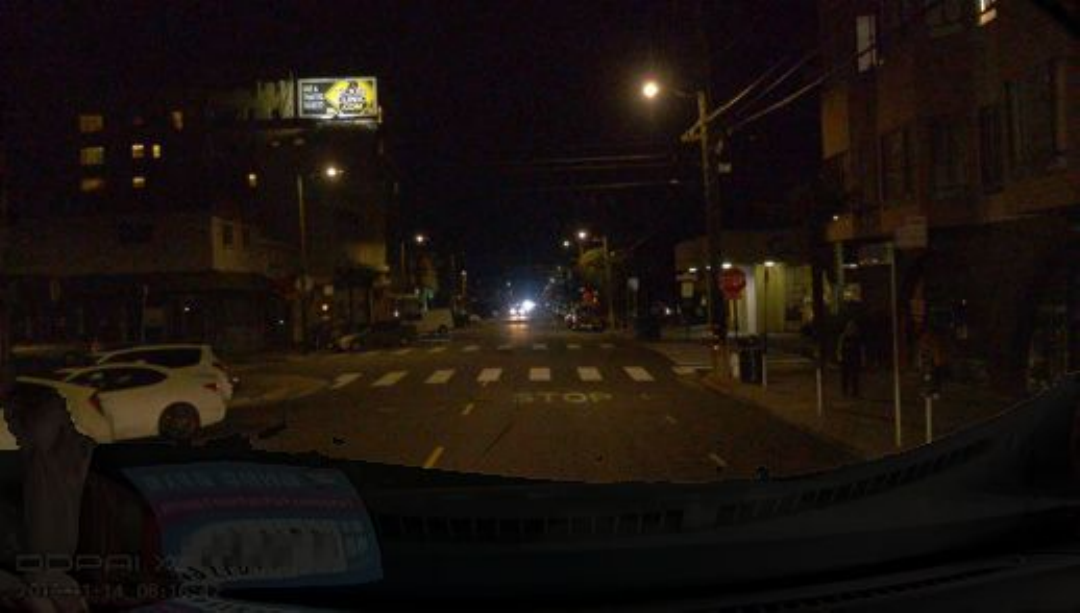} & \includegraphics[width=\sdw]{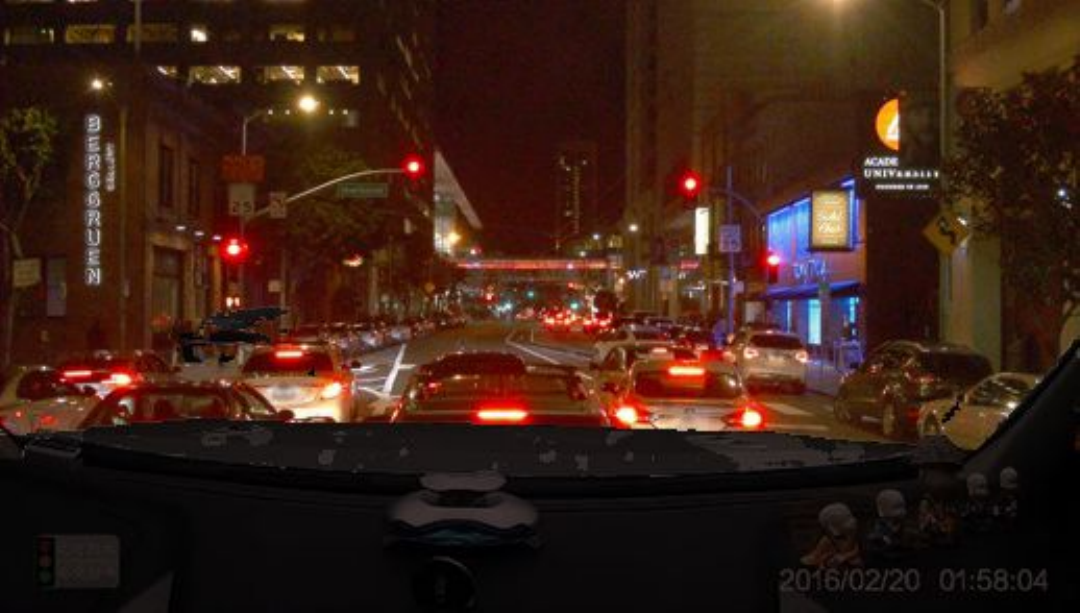} & \includegraphics[width=\sdw]{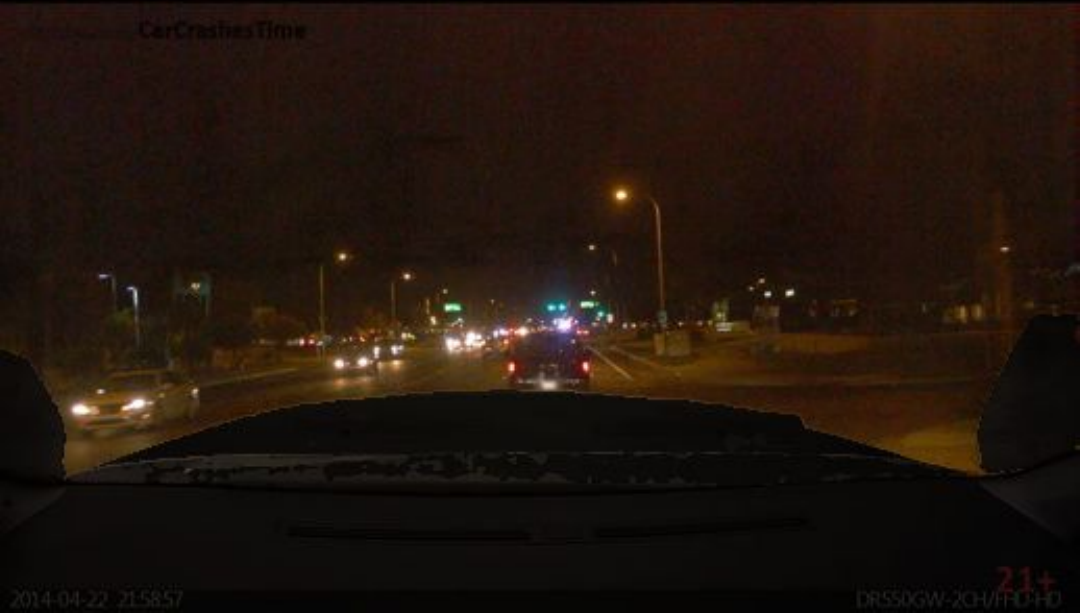} & \includegraphics[width=\sdw]{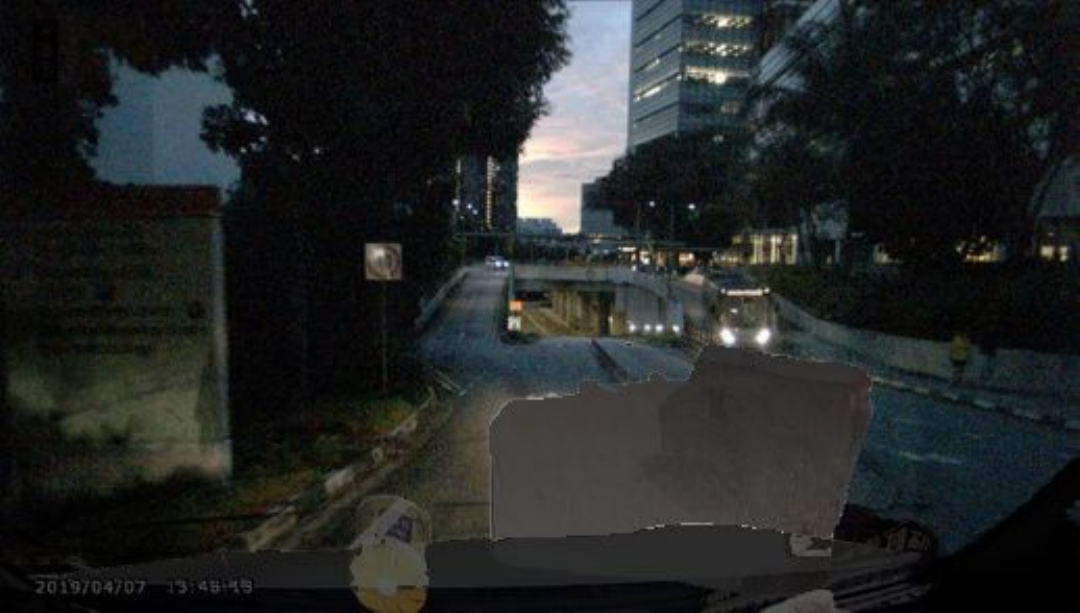} & \includegraphics[width=\sdw]{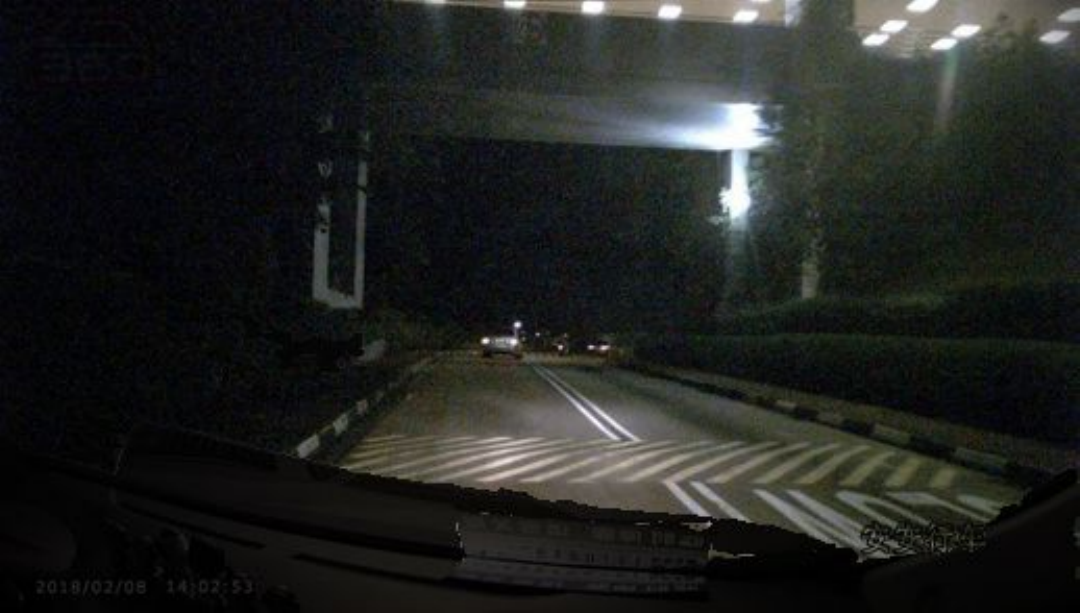} \\
\end{tabular}
\caption{\textbf{Composition on night scenes.} Top: clean night frames. Middle: the layer pasted as is. Bottom: the layer after the night adaptation, which is the composed frame of \dataset.}
\label{fig:supp_night}
\end{figure*}

\paragraph{Night Scenes.} A scene counts as night according to the time-of-day annotation of its source dataset, or according to its mean brightness where no annotation exists. For a night scene, we first measure the mean luminance $\bar L_s$ and the white balance of the scene on 24 frames, in linear light and on the upper 60\% of the frame. Each opaque part of the layer with mean luminance $\bar L_o$ is then scaled by the gain
\begin{equation}
g=\min\bigl(1,\,\max\bigl(0.01,\;k\,\bar L_s/\bar L_o\bigr)\bigr),
\label{eq:supp_night_gain}
\end{equation}
with $k=0.06$ for the hood, the dashboard and the pillars, and $k=0.35$ for the other objects. After the scaling, the colors are desaturated by 20\% and moved halfway toward the white balance of the scene. In the translucent regions, the reflected color $O$ is multiplied by 0.05 and the opacity is unchanged. The adapted layer is computed once per scene and is the same in all frames. \Cref{fig:supp_night} compares the layer pasted as is and after this adaptation.

\subsection{Dataset Statistics}
\label{sec:supp_data_stats}
\Cref{tab:supp_stats} reports the occluder layers of \dataset. Of the 1{,}178 layers that pass the quality control, 1{,}030 layers are used: 855 for training, 25 for validation and 150 for testing. No layer and no recording is shared between the splits. We group the layers by their opaque area, which is the share of the frame covered by the opaque mask of the refined layer. The opaque area ranges from 5.1\% to 44.8\% of the frame, with a median of 17.3\%. When the translucent regions are included, which we count as the pixels with a refined opacity above 0.05, the median covered area rises to 25.8\%.

\begin{table}[!htbp]
\caption{\textbf{Occluder layers of \dataset by opaque area.} Number of layers in each split, grouped by the share of the frame that the opaque part of the layer covers.}
\label{tab:supp_stats}
\centering
\small
\setlength{\tabcolsep}{0pt}
\begin{tabular*}{\linewidth}{@{\extracolsep{\fill}}l rrrr@{}}
\toprule
Opaque area & Train & Val & Test & Total \\
\midrule
5--10\% & 185 & 6 & 42 & 233 \\
10--15\% & 167 & 5 & 23 & 195 \\
15--20\% & 174 & 9 & 29 & 212 \\
20--30\% & 264 & 5 & 47 & 316 \\
30--40\% & 62 & 0 & 8 & 70 \\
$\geq$40\% & 3 & 0 & 1 & 4 \\
\midrule
All & 855 & 25 & 150 & 1{,}030 \\
\bottomrule
\end{tabular*}
\end{table}

\section{Implementation Details}
\label{sec:supp_impl}
This section gives the implementation details of \method. It covers the training settings in \cref{sec:supp_impl_train}, the loss terms in \cref{sec:supp_impl_loss}, the observability propagation in \cref{sec:supp_impl_obs} and the generative completion in \cref{sec:supp_impl_gen}.

\subsection{Training}
\label{sec:supp_impl_train}
Both stages are trained on the 798 Waymo training scenes of \dataset at a resolution of $518\times294$. Each training clip has between 4 and 8 input frames, which are sampled at random within 1.9 seconds. We use AdamW with a weight decay of $10^{-4}$, cosine learning-rate decay, and a batch size of 8 clips. For amodal geometry recovery, the backbone and the corresponding prediction heads are initialized from the weights of DGGT~\citep{chen2026dggt}. The learning rate is $10^{-5}$ for the backbone, the camera head and the depth head, and $4\times10^{-5}$ for the dynamic head. This stage is trained for 1{,}400 steps. For observed appearance reconstruction, the backbone of the model is initialized from the first stage. The Gaussian head and the sky model are initialized from the weights of the corresponding parts of DGGT. The learning rate is $4\times10^{-5}$ for the Gaussian head and $10^{-4}$ for the sky model. For each clip, we render the input frames and up to $2N$ held-out frames between the first and the last input frame, where $N$ is the number of input frames. This stage is trained for 3{,}600 steps.

\subsection{Loss Terms}
\label{sec:supp_impl_loss}
In the first stage, $\mathcal{L}_\text{geo}$ and $\mathcal{L}_\text{dyn}$ have the same weight. The camera parameters $\Pi$ in $\mathcal{L}_\text{geo}$ are the translation, the rotation quaternion and the field of view of each frame. In the second stage, the weight of the LPIPS term is $\lambda=0.2$, and LPIPS uses the AlexNet backbone.

The sky loss keeps the Gaussians transparent on sky pixels:
\begin{equation}
\mathcal{L}_\text{sky}=\frac{1}{|\Omega|}\sum_{p\in\Omega}A(p)\,s(p),
\label{eq:supp_sky}
\end{equation}
where $A(p)$ is the accumulated opacity of the Gaussians at pixel $p$ and $s(p)\in[0,1]$ is the sky label of \dataset. The loss is averaged over all rendered frames.

As in DGGT~\citep{chen2026dggt}, each Gaussian has a lifespan $\gamma$. A Gaussian created at time $t_i$ is rendered at time $t$ with its opacity multiplied by $0.1^{(t-t_i)^2/\gamma^2}$, so its opacity falls to 10\% when the time difference equals $\gamma$. The lifespan regularizer penalizes short lifespans:
\begin{equation}
\mathcal{L}_\text{life}=\frac{1}{G}\sum_{i=1}^{G}\frac{1}{\gamma_i},
\label{eq:supp_life}
\end{equation}
where $G$ is the number of Gaussians. In the total loss, $\mathcal{L}_\text{life}$ has a weight of 0.01.

\subsection{Observability Propagation}
\label{sec:supp_impl_obs}
\begin{figure*}[!htbp]
\centering
\setlength{\tabcolsep}{1pt}
\renewcommand{\arraystretch}{0.5}
\begin{tabular}{@{}c@{\hspace{2pt}}cccc@{}}
 & \scriptsize Input frame 1 & \scriptsize Input frame 2 & \scriptsize Input frame 3 & \scriptsize Input frame 4 \\[2pt]
 & \includegraphics[width=\sdow]{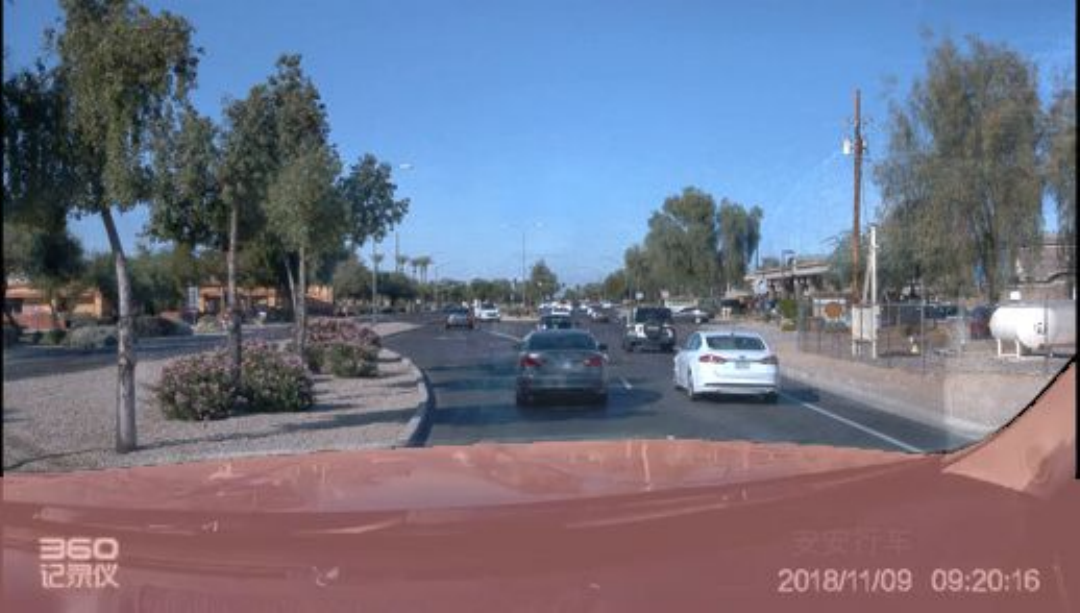} & \includegraphics[width=\sdow]{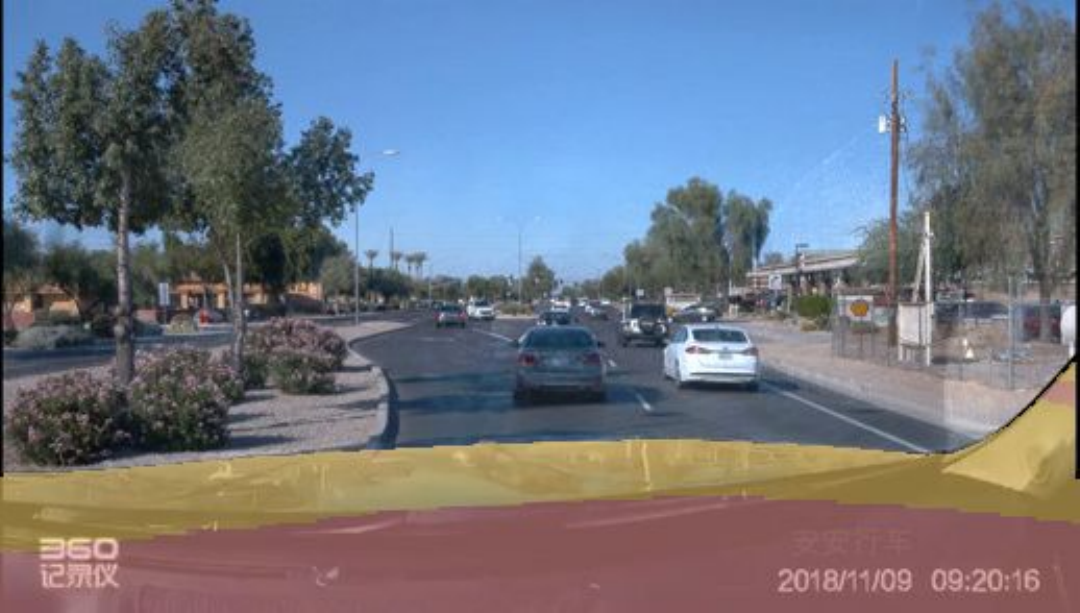} & \includegraphics[width=\sdow]{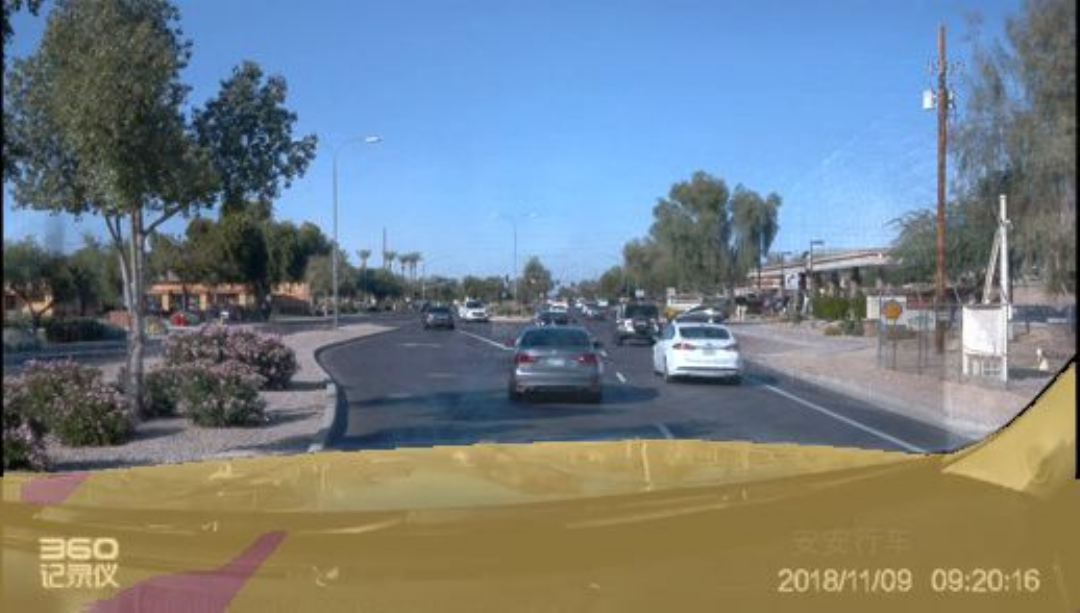} & \includegraphics[width=\sdow]{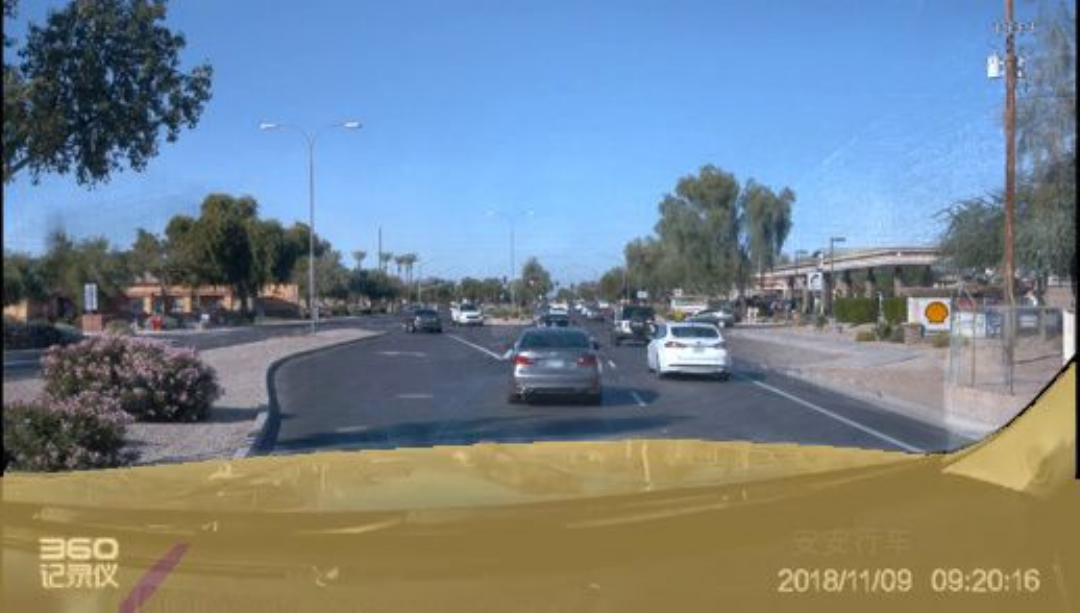} \\
 & \includegraphics[width=\sdow]{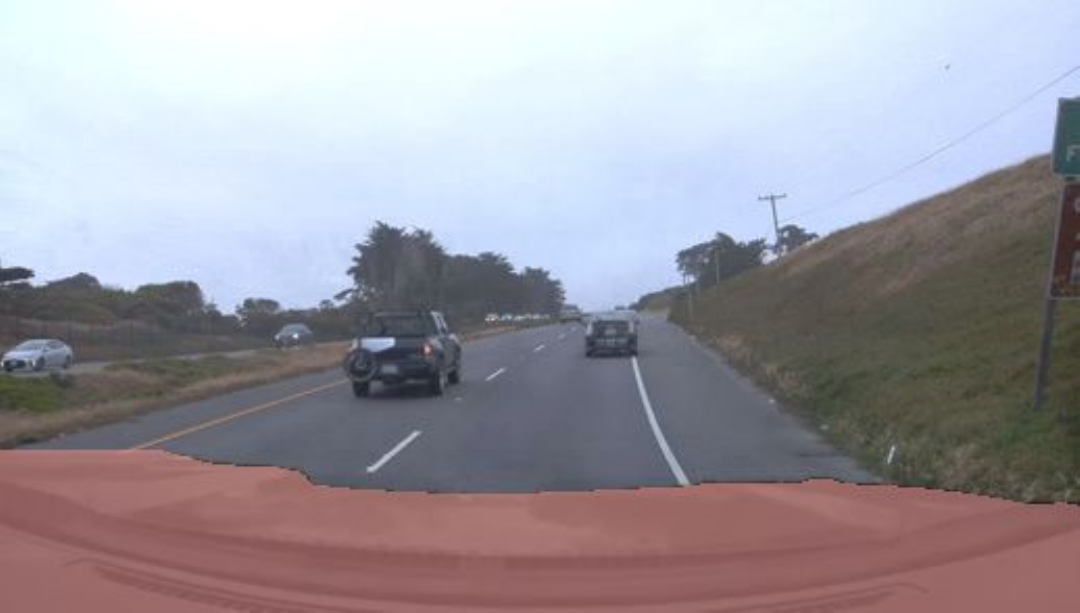} & \includegraphics[width=\sdow]{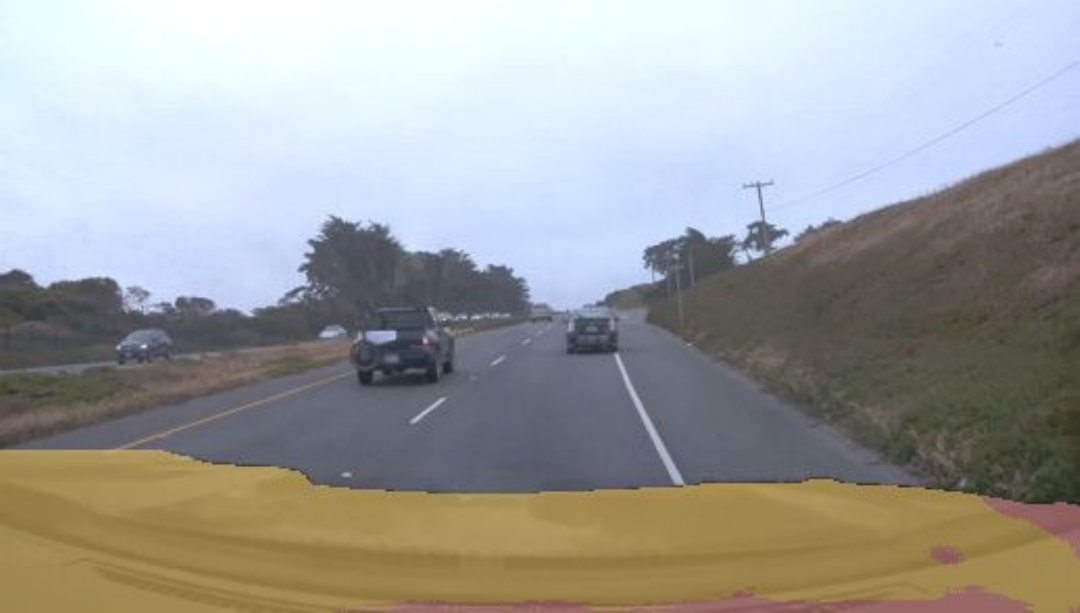} & \includegraphics[width=\sdow]{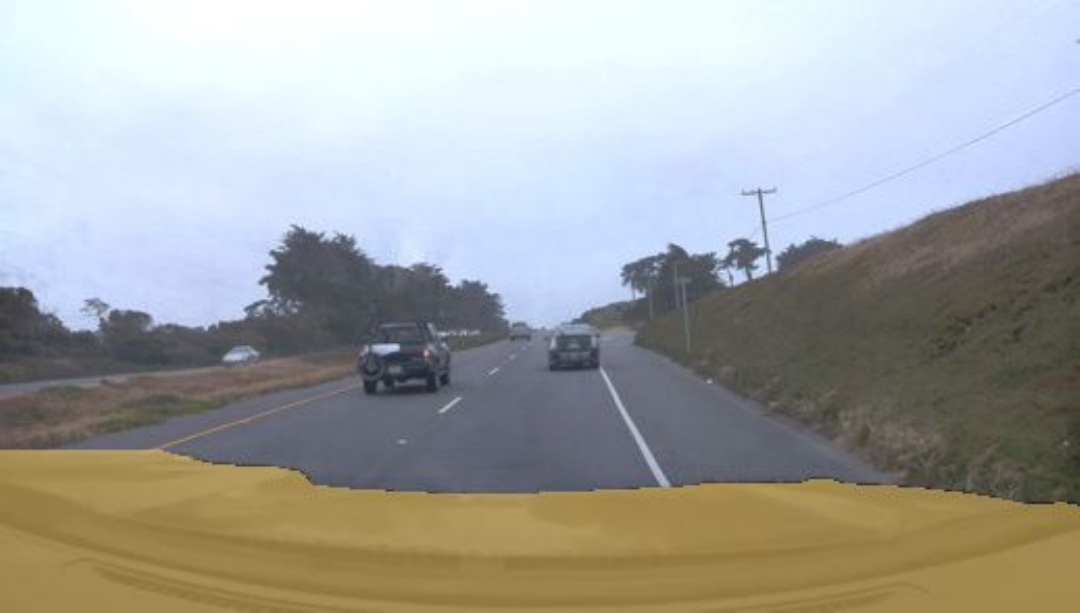} & \includegraphics[width=\sdow]{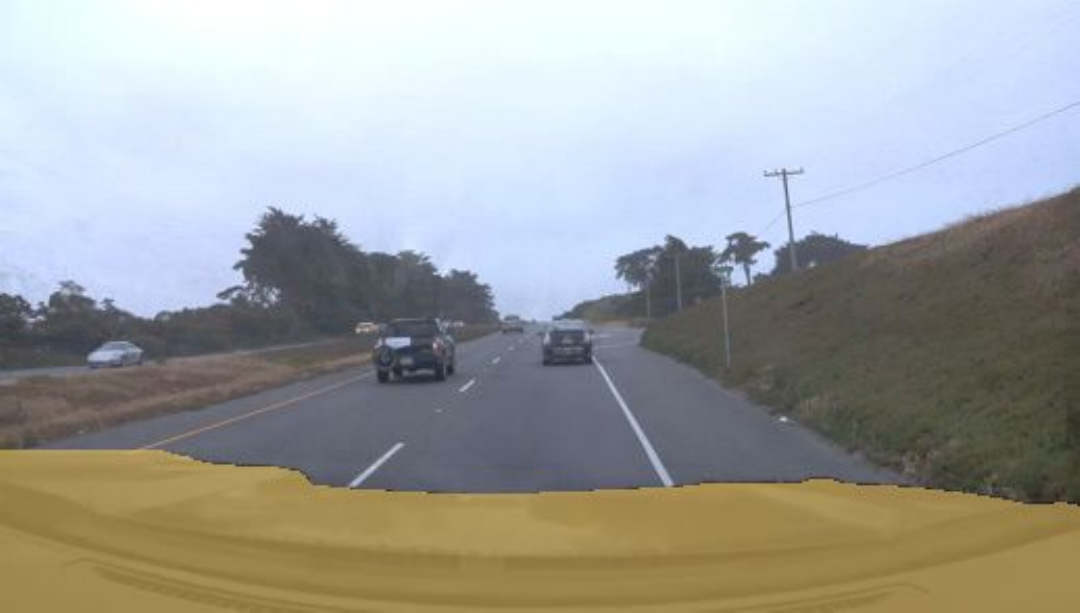} \\
\sdspan{3}{\sdoh}{AmodalDrive} & \includegraphics[width=\sdow]{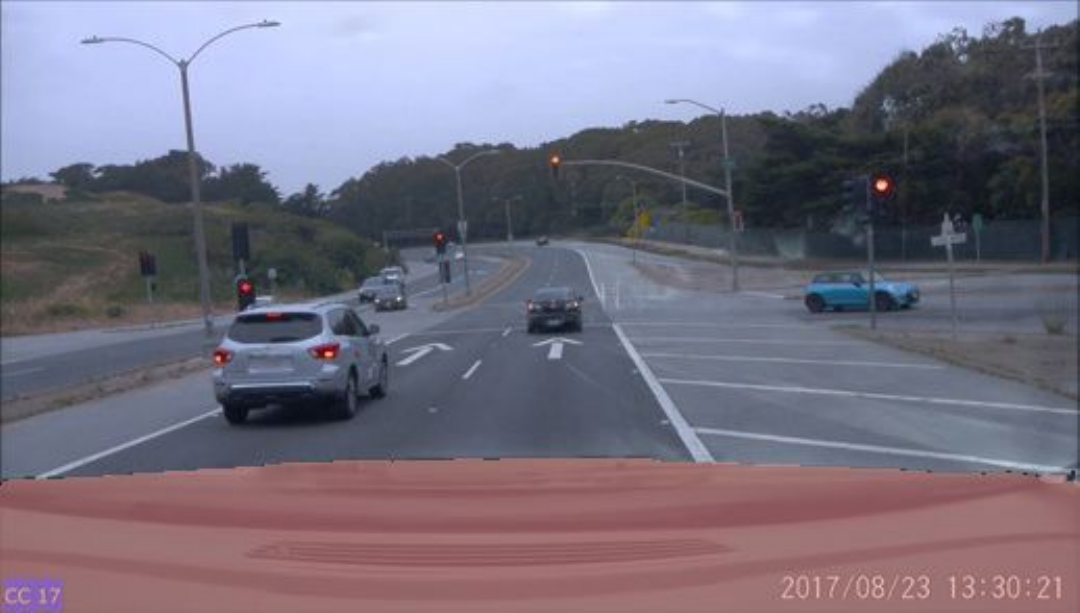} & \includegraphics[width=\sdow]{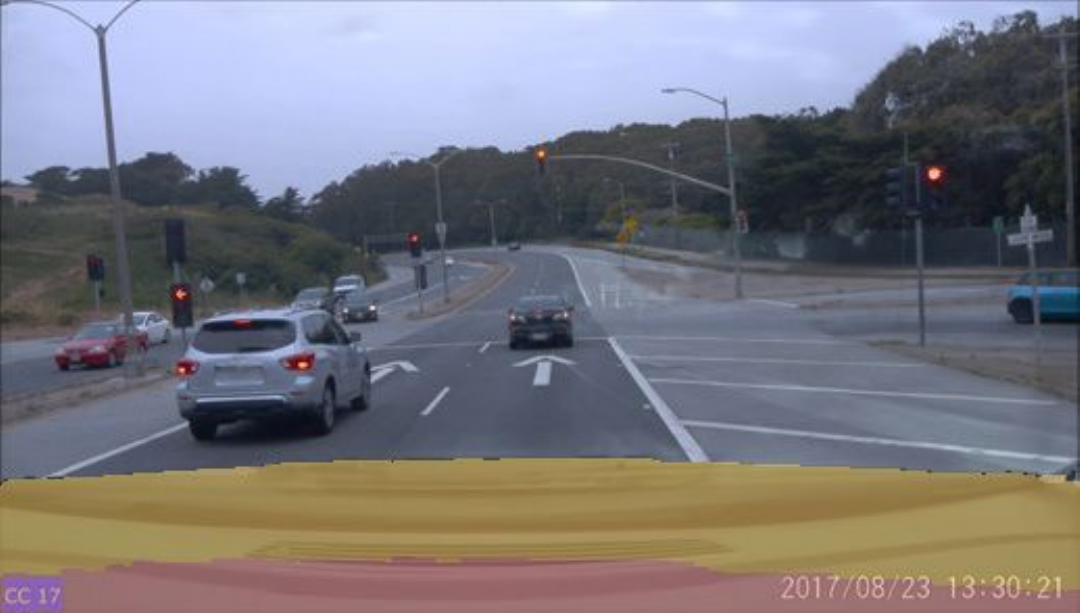} & \includegraphics[width=\sdow]{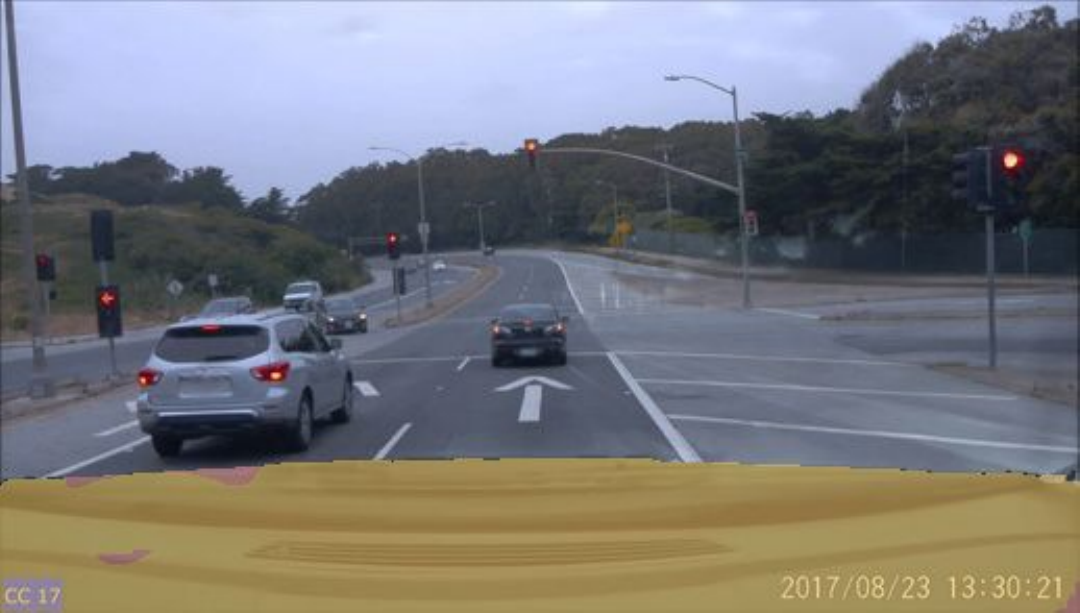} & \includegraphics[width=\sdow]{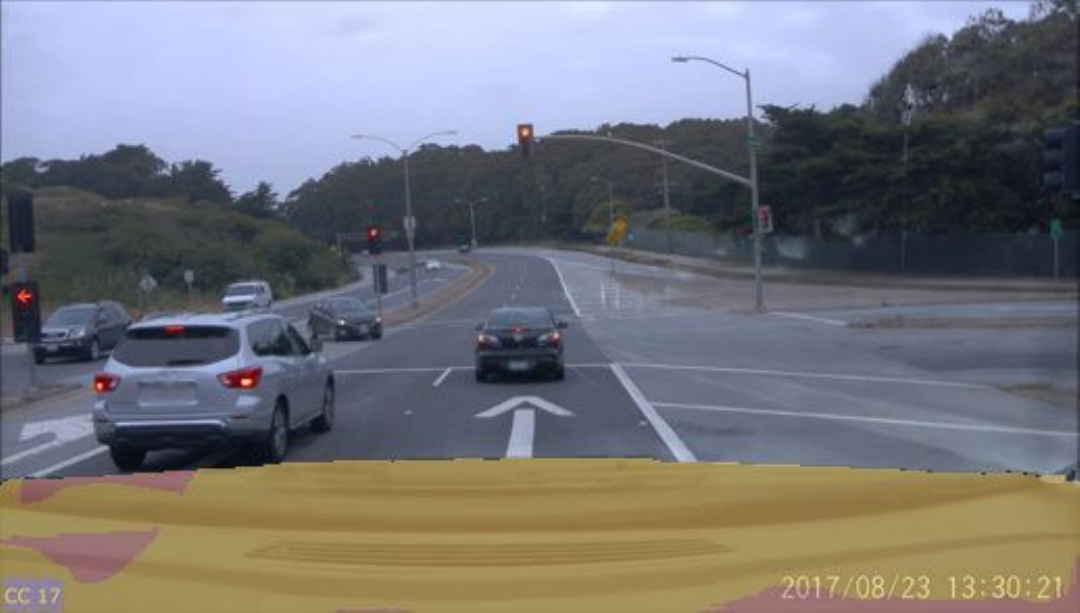} \\
\sdspan{1}{\sdoh}{Real video} & \includegraphics[width=\sdow]{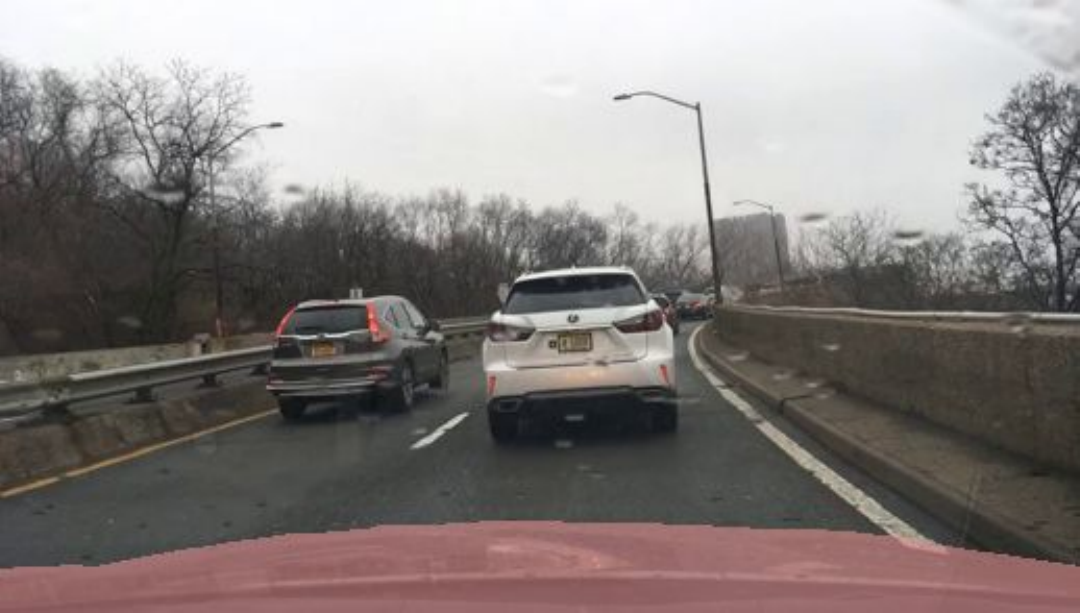} & \includegraphics[width=\sdow]{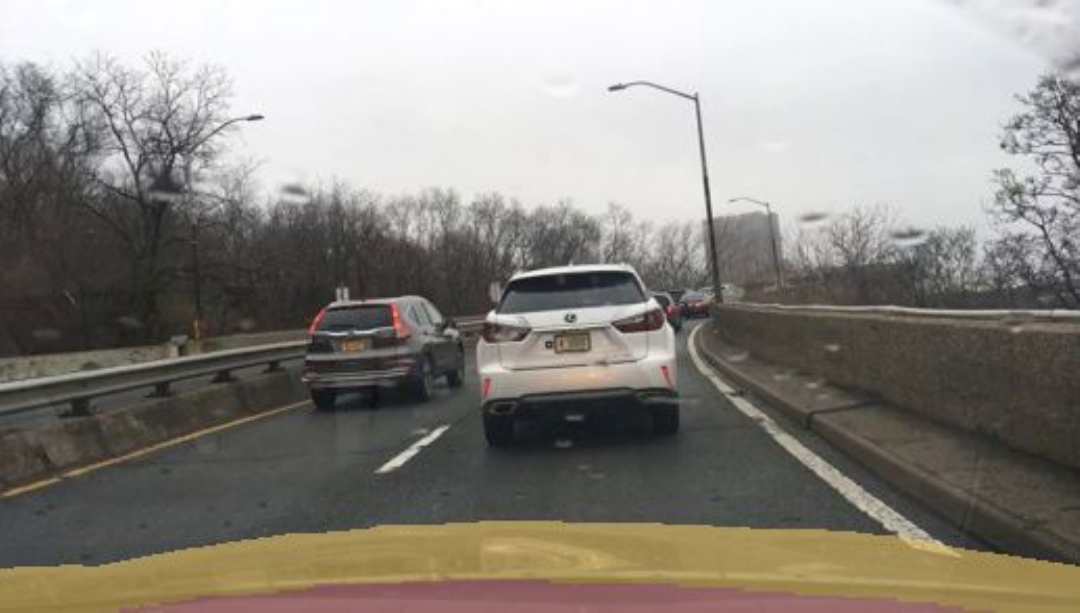} & \includegraphics[width=\sdow]{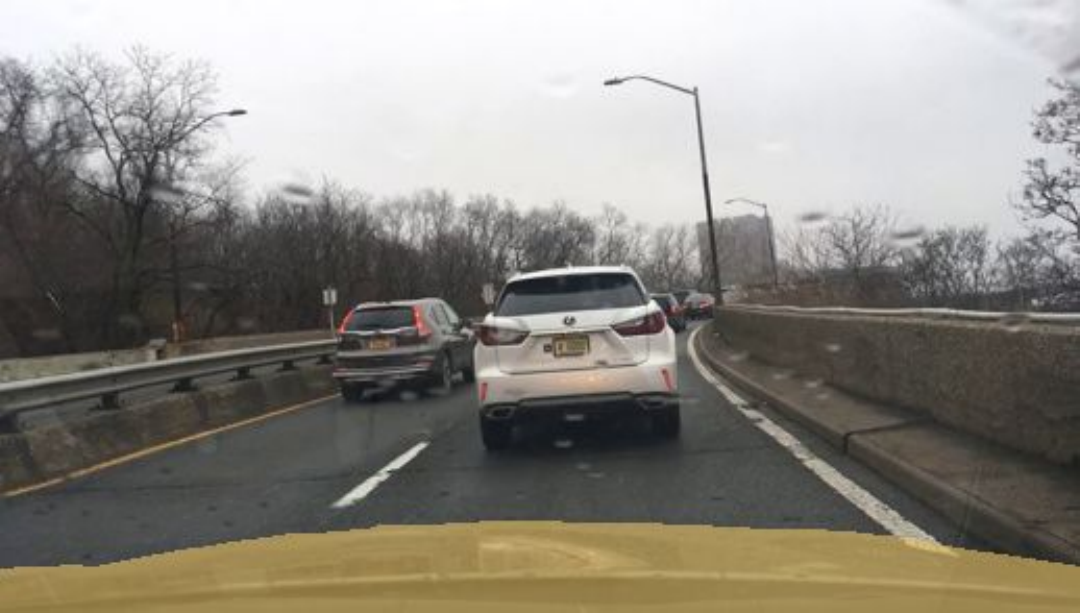} & \includegraphics[width=\sdow]{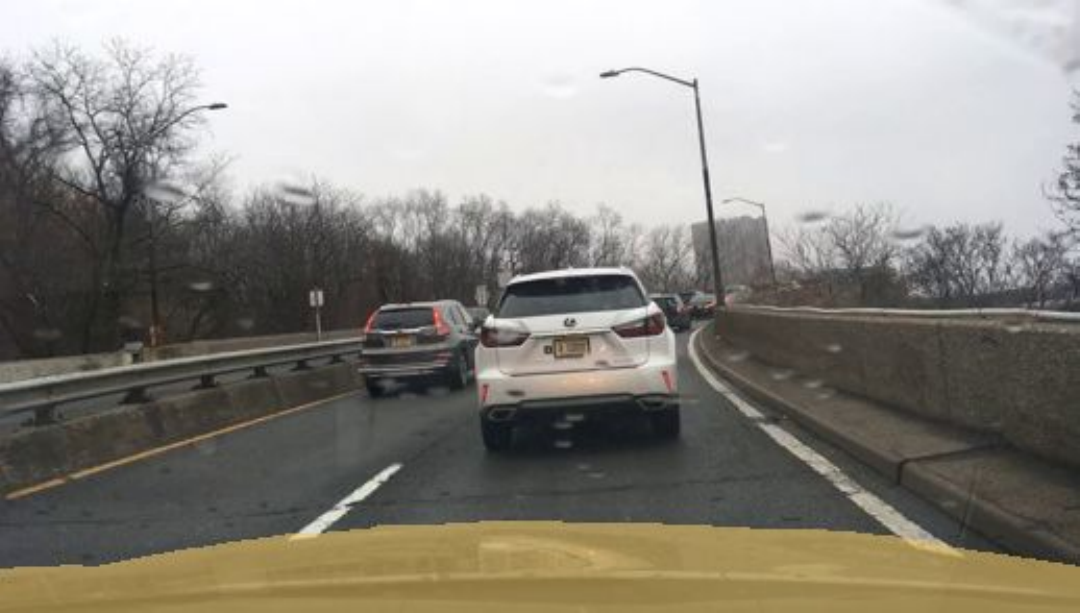} \\
\end{tabular}
\caption{\textbf{Observability at inference.} Each row is a clip and each column is one of its four input frames. Inside the occluder mask, yellow marks the pixels whose scene point is observed in another input frame, and red marks the pixels that no input frame observes. The last row is a real dashcam video.}
\label{fig:supp_obs}
\end{figure*}

We give the exact test behind \cref{eq:observability}. A pixel $p$ of frame $t$ inside $M$ is lifted to a 3D point with its depth and camera, and projected into another input frame $t'$, where it lands at pixel $p'$ with depth $z'$. Frame $t'$ observes the point if three conditions hold. First, $p'$ lies inside the image. Second, $p'$ lies outside $M$. Third, the depth agrees with the depth map of frame $t'$:
\begin{equation}
\frac{\bigl|z'-D_{t'}(p')\bigr|}{z'}<0.05.
\label{eq:supp_depth_test}
\end{equation}
A pixel without a valid depth counts as unobserved. The test runs at the full resolution of $518\times294$, and the mask is not dilated. The held-out frames that are rendered in training also need an observability map for the loss. For a pixel of a held-out frame, we apply the same test, and the pixel counts as observed if at least one input frame observes its point. \Cref{fig:supp_obs} shows observability maps computed at inference.

\subsection{Generative Completion}
\label{sec:supp_impl_gen}
\begin{figure*}[!htbp]
\centering
\setlength{\tabcolsep}{1pt}
\renewcommand{\arraystretch}{0.5}
\begin{tabular}{@{}c@{\hspace{2pt}}cccccc@{}}
\sdside{Before} & \includegraphics[width=\sdw]{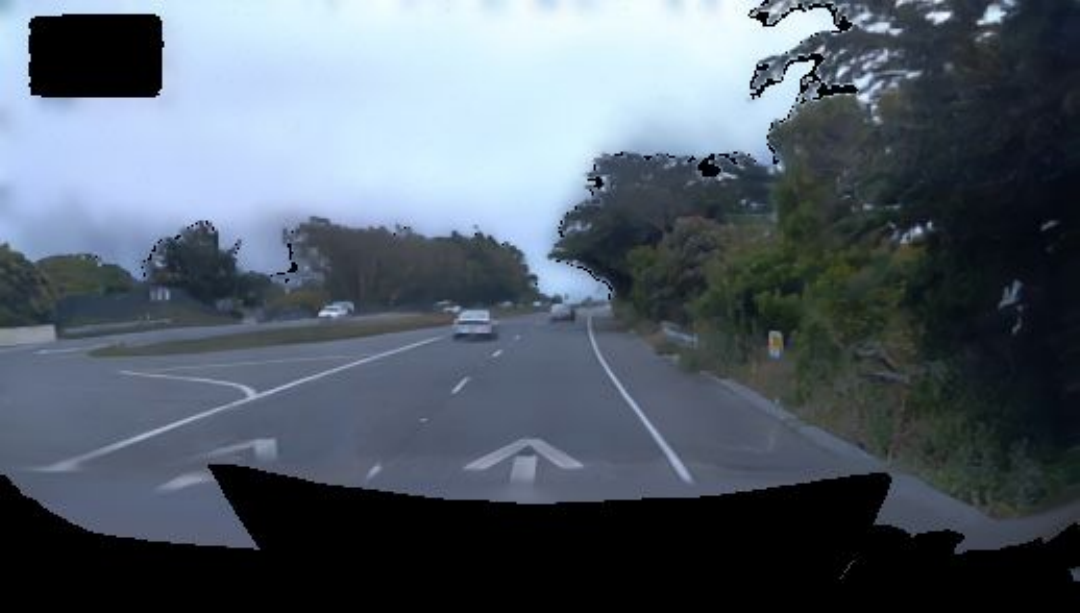} & \includegraphics[width=\sdw]{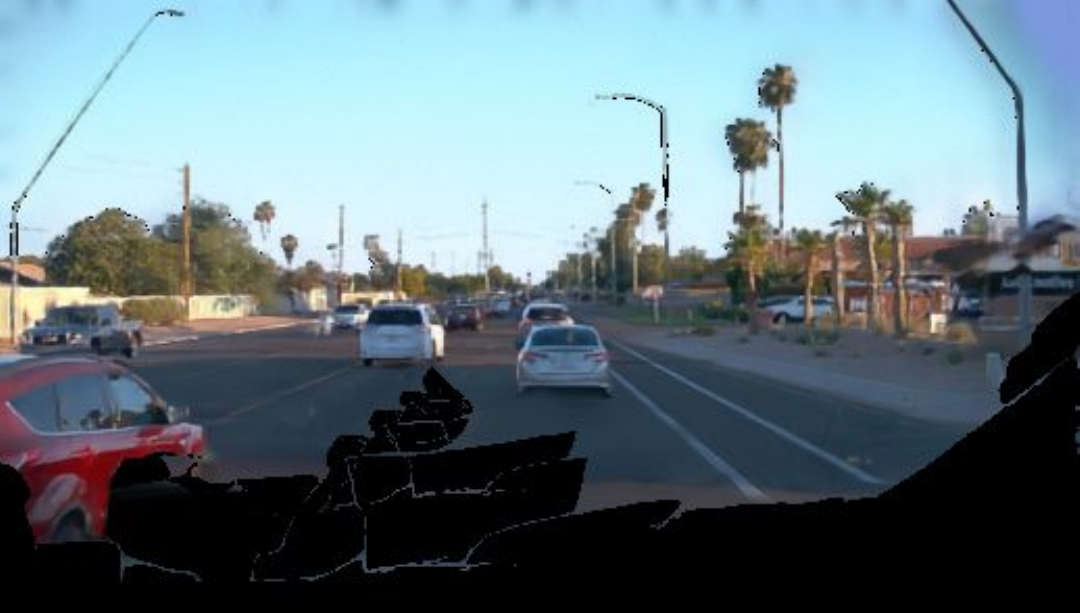} & \includegraphics[width=\sdw]{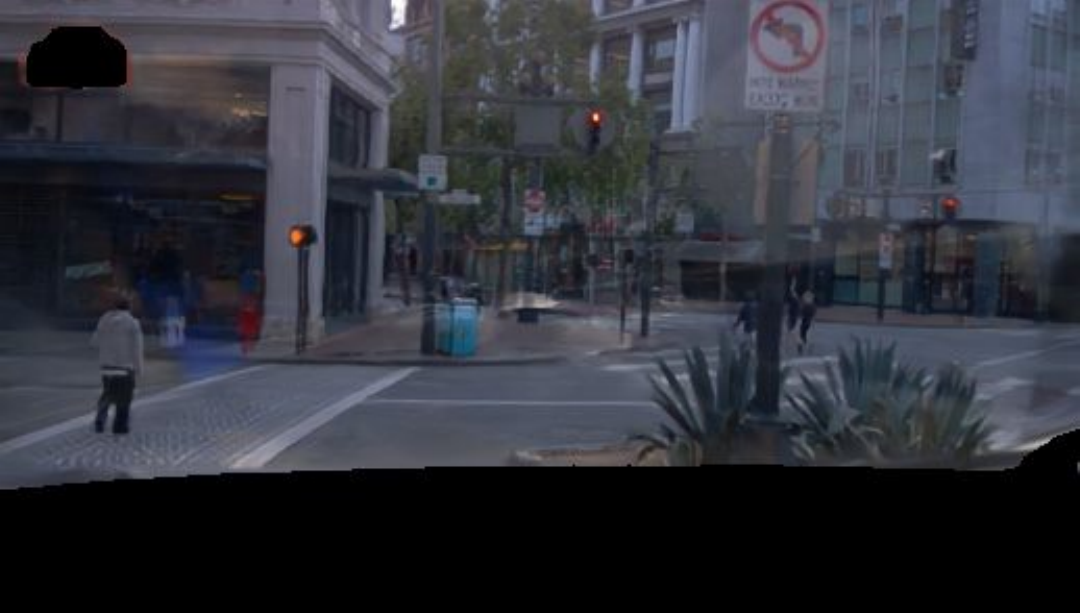} & \includegraphics[width=\sdw]{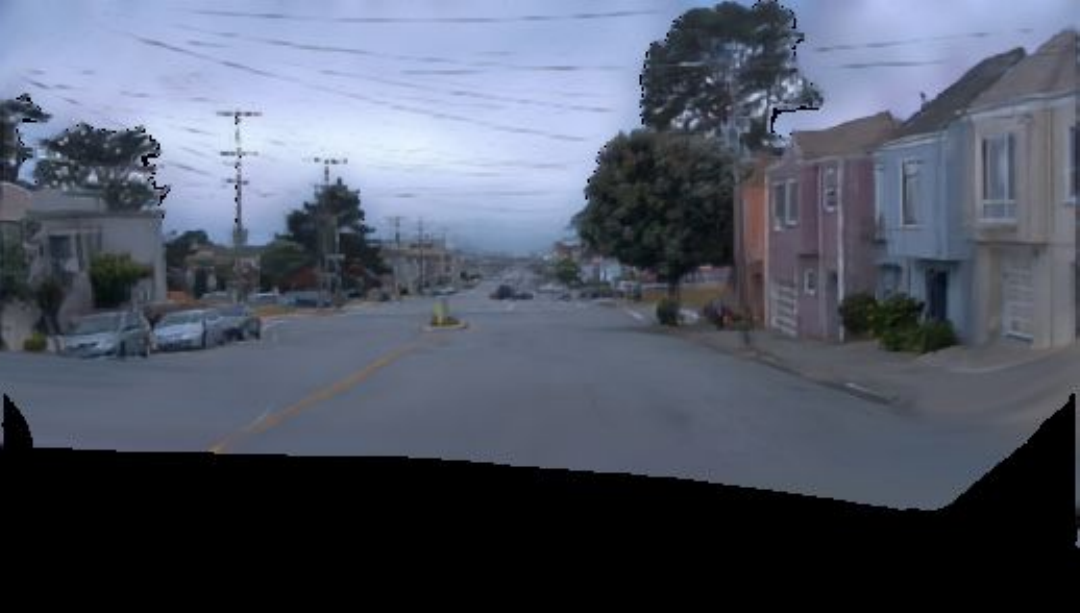} & \includegraphics[width=\sdw]{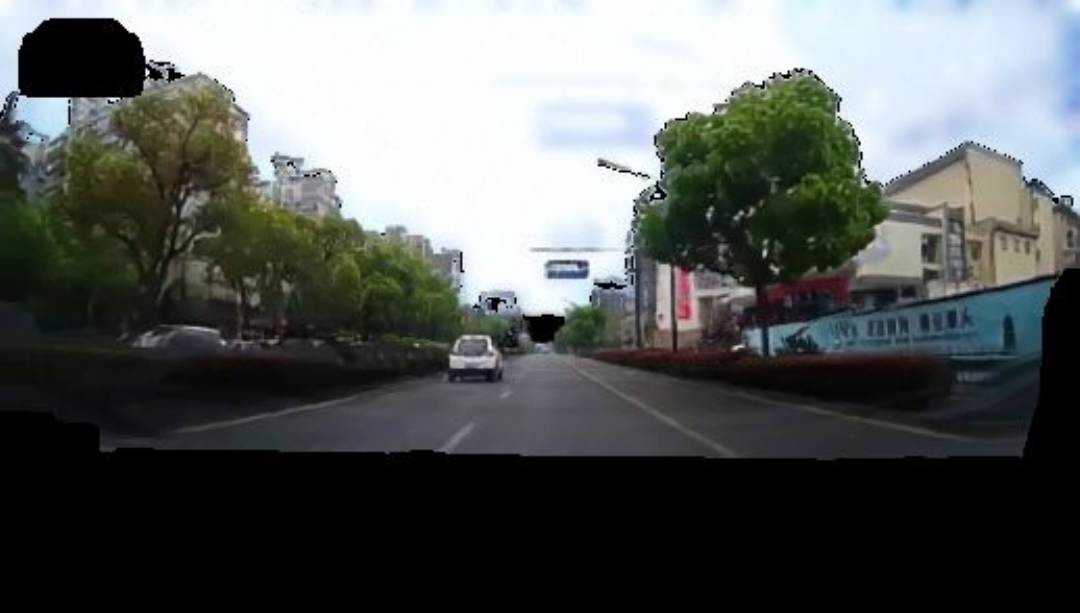} & \includegraphics[width=\sdw]{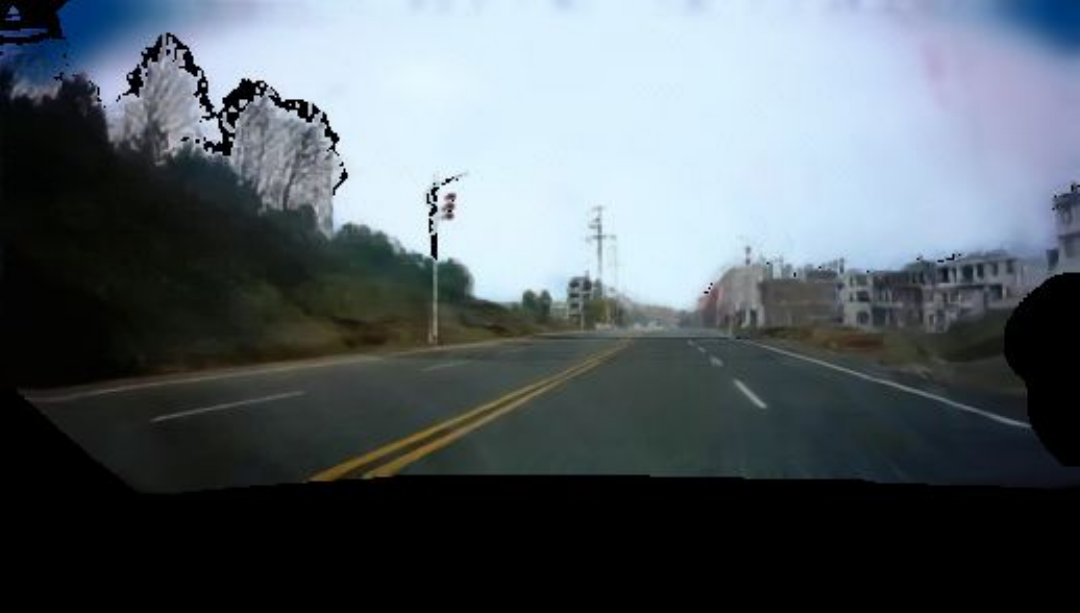} \\
\sdside{Completed} & \includegraphics[width=\sdw]{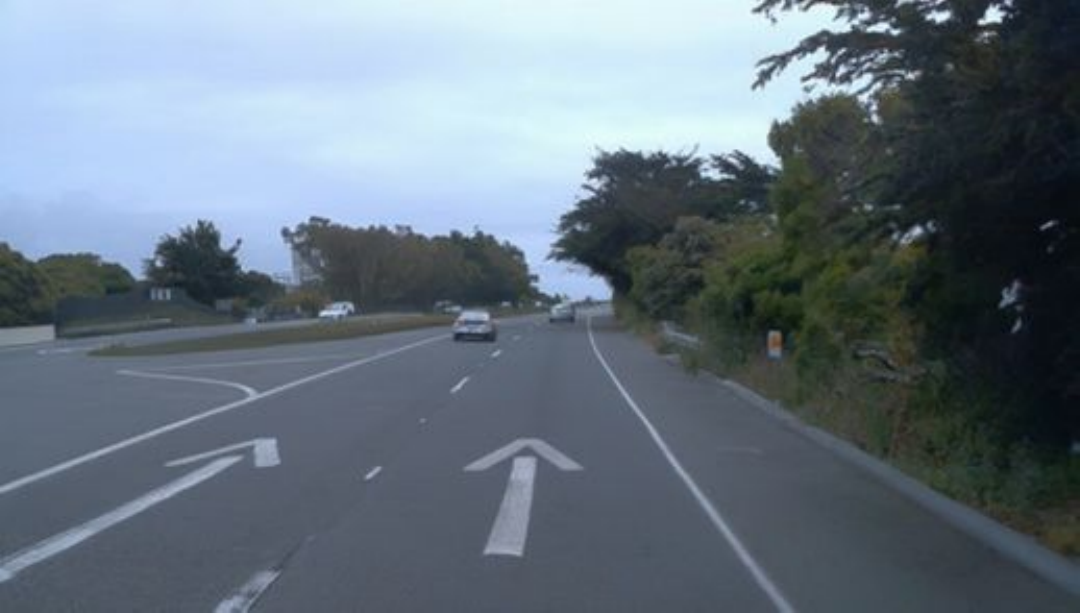} & \includegraphics[width=\sdw]{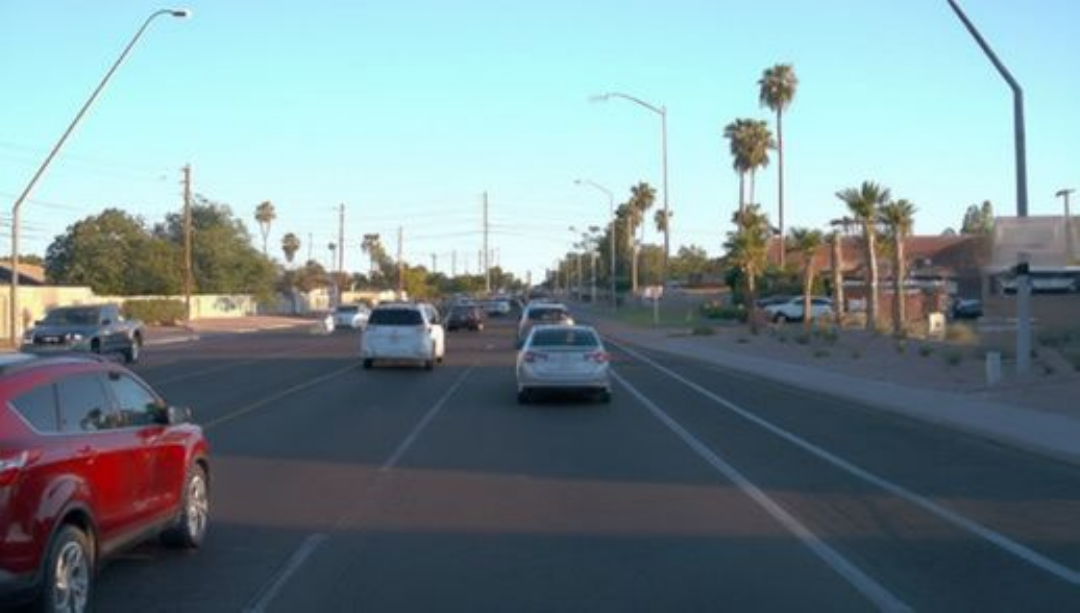} & \includegraphics[width=\sdw]{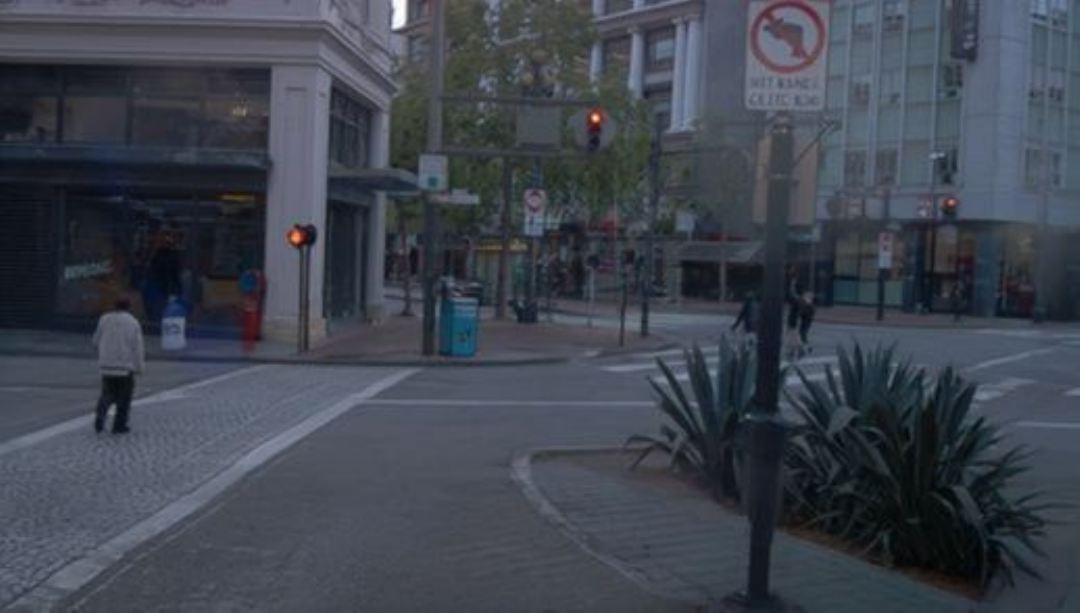} & \includegraphics[width=\sdw]{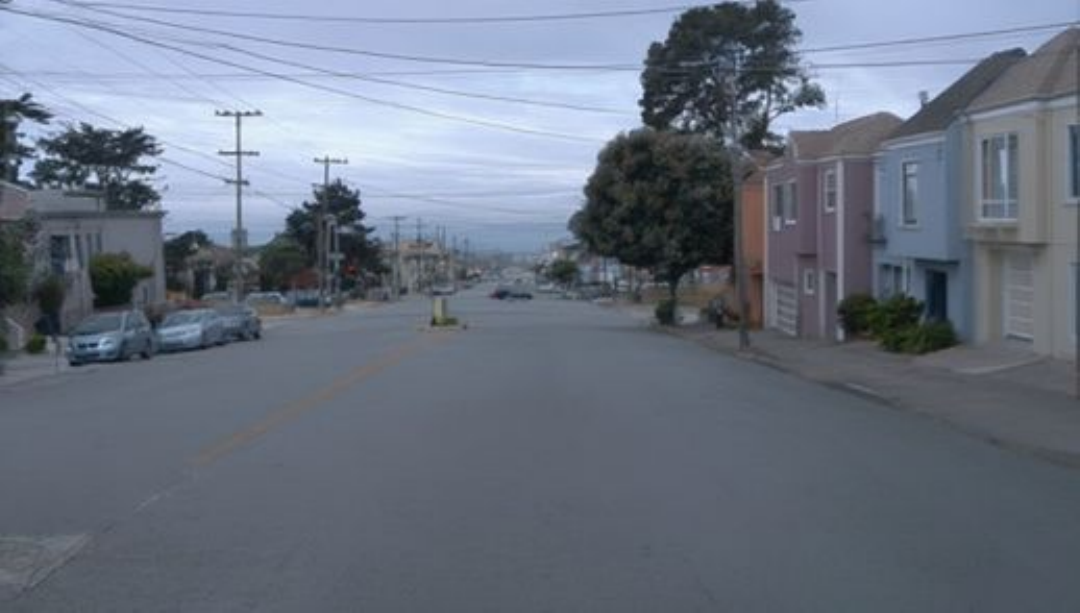} & \includegraphics[width=\sdw]{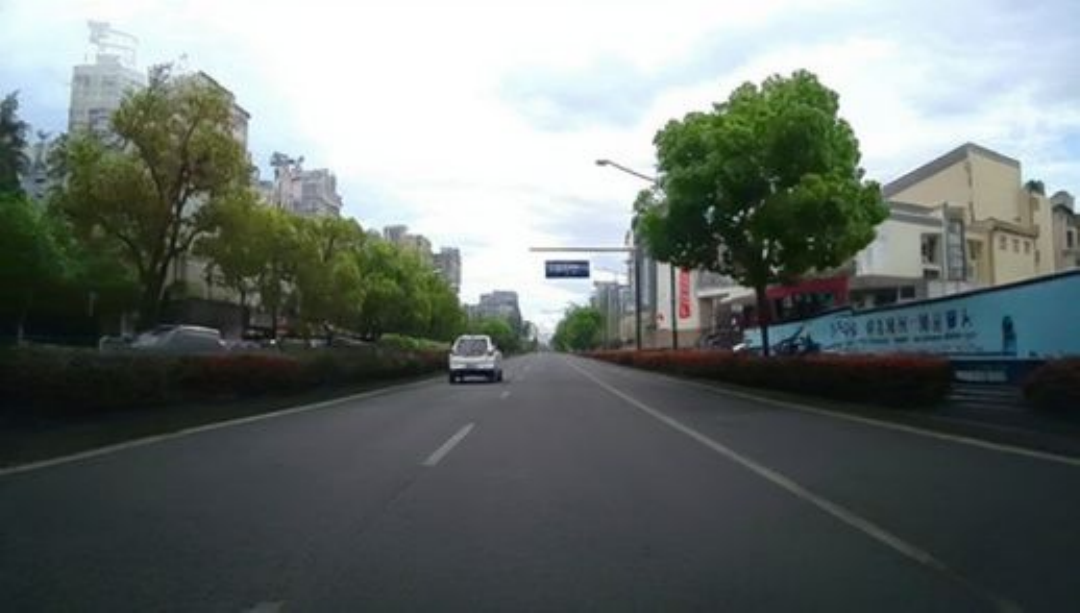} & \includegraphics[width=\sdw]{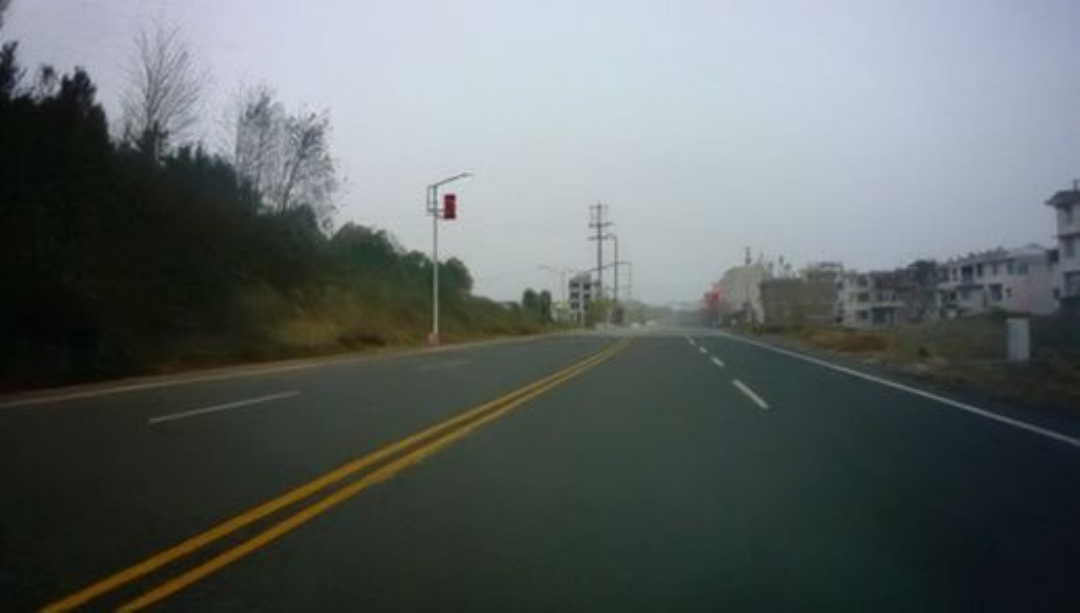} \\
\sdside{Final} & \includegraphics[width=\sdw]{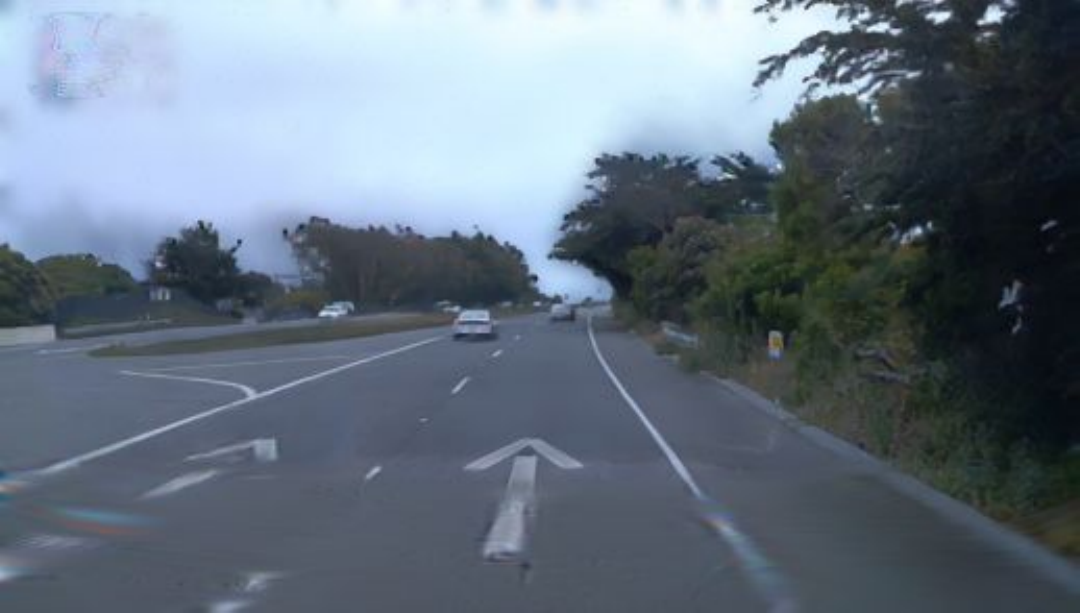} & \includegraphics[width=\sdw]{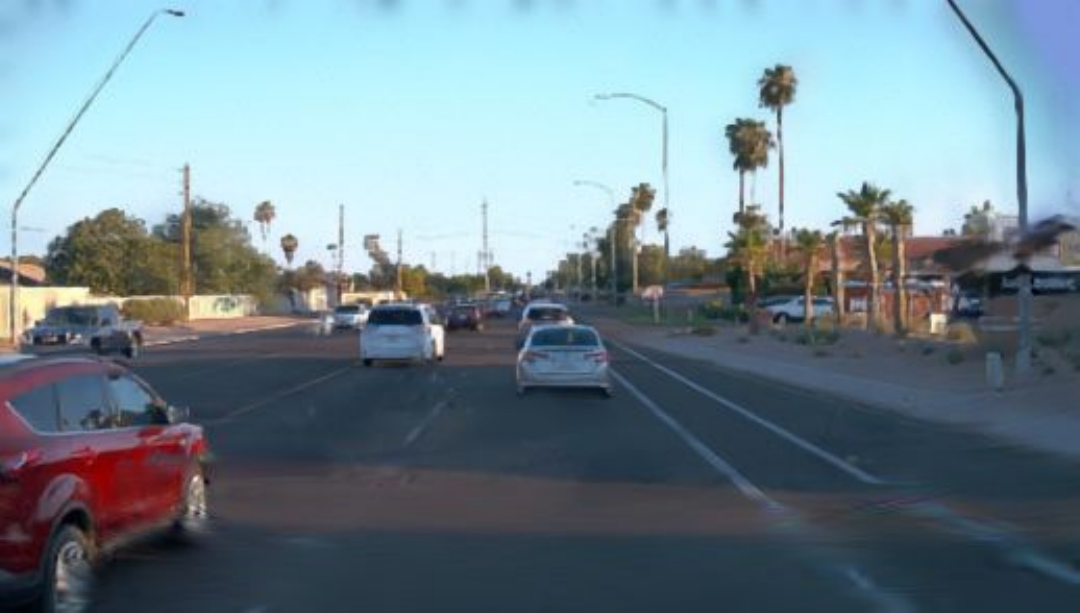} & \includegraphics[width=\sdw]{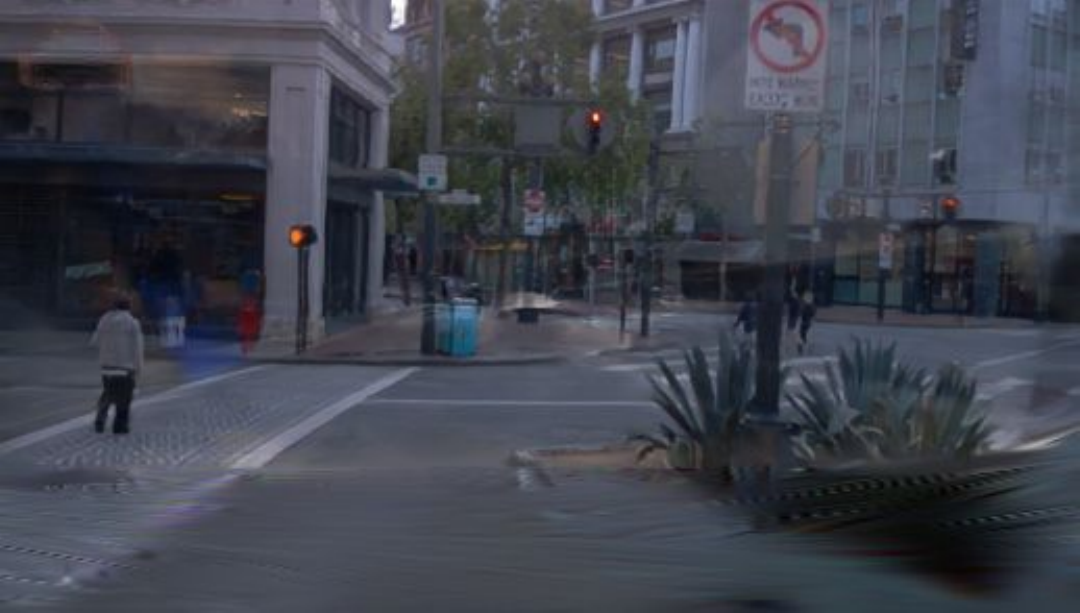} & \includegraphics[width=\sdw]{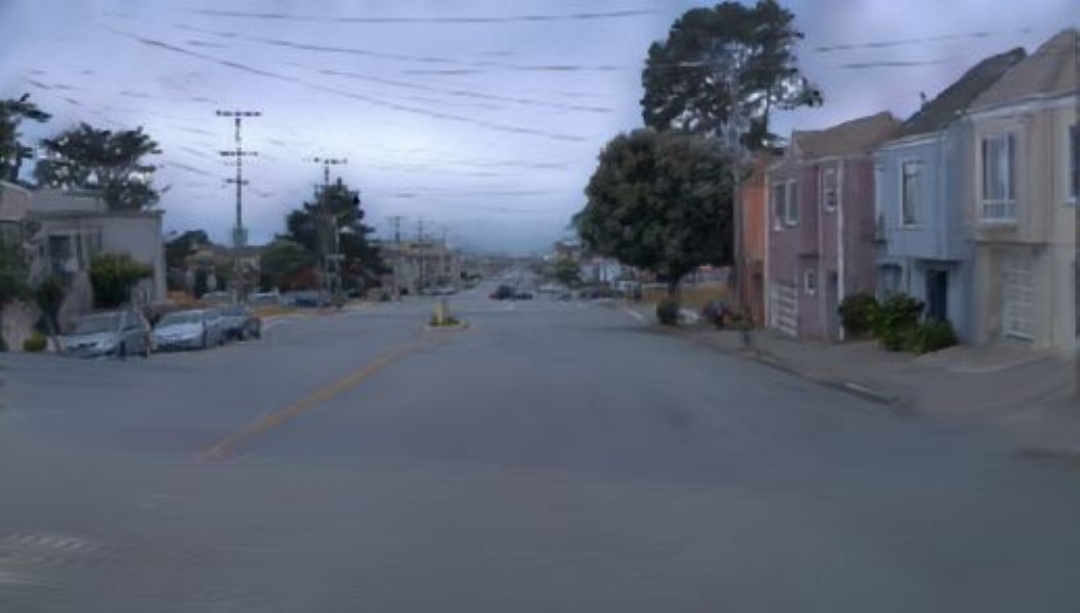} & \includegraphics[width=\sdw]{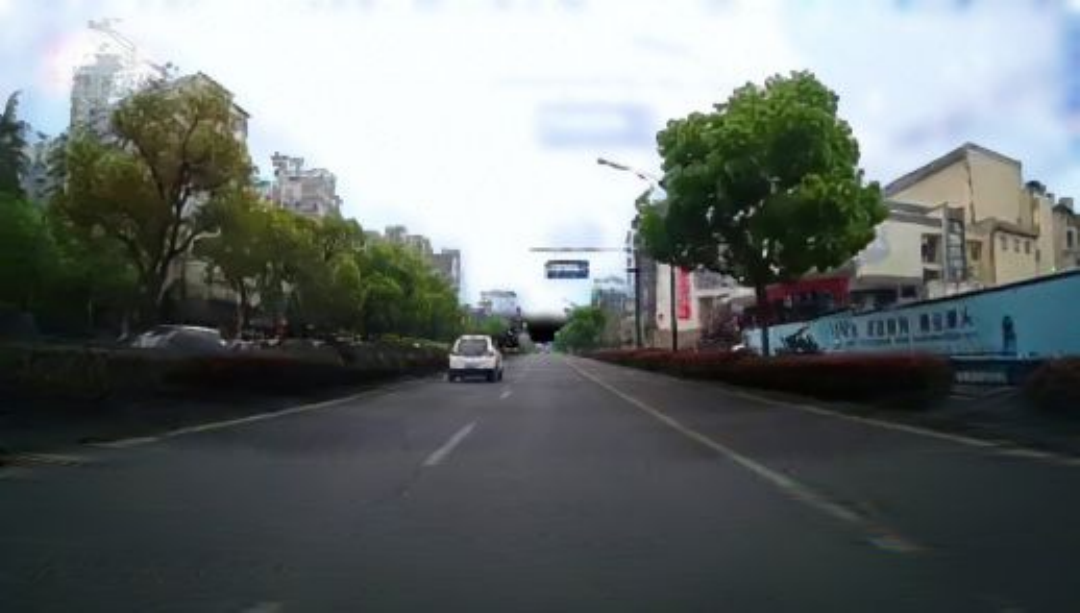} & \includegraphics[width=\sdw]{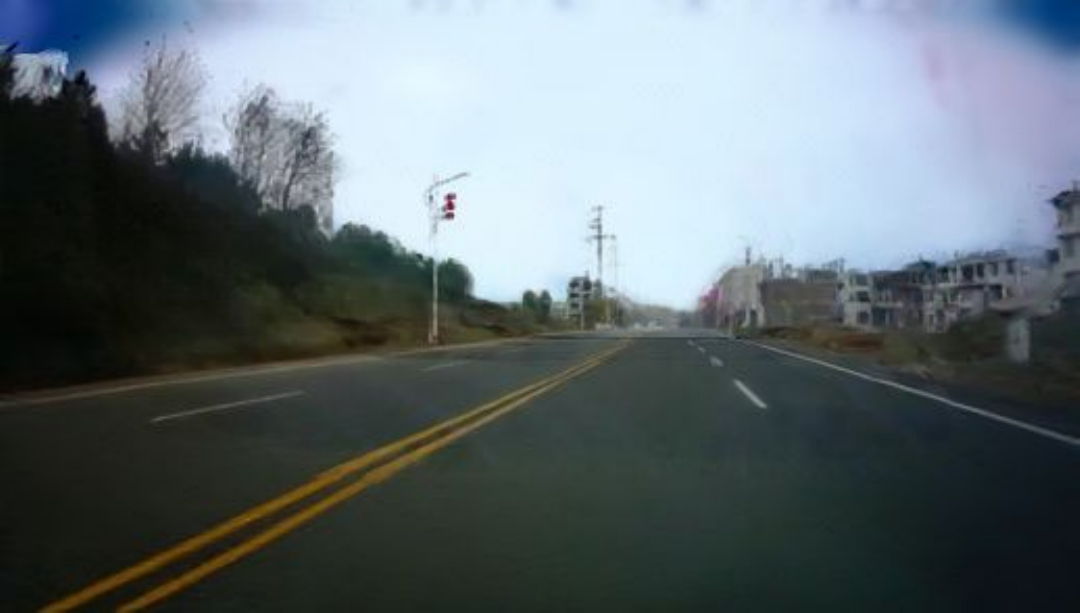} \\
\end{tabular}
\caption{\textbf{Generative completion.} Top: the render before completion, where the hole is shown in black. Middle: the same view completed by the image diffusion model. Bottom: the render of the scene after the completion is written into the Gaussians. The last two columns are real dashcam videos.}
\label{fig:supp_completion}
\end{figure*}

\paragraph{Render Completion.} We use the dev variant of FLUX.1 Fill~\citep{flux2024}. The render $R_1$ is upsampled by a factor of two to $1036\times588$ and padded to $1040\times592$ before it enters the model, and the output is resized back. We sample with 50 steps and a guidance scale of 30, and the text prompt is ``a dashcam video of a street, realistic, consistent with the surrounding frames''. For the LoRA fine-tuning, we build 8{,}781 training pairs from the training split of \dataset. The input of a pair is a render of \method without completion at an input frame together with the mask of its hole, and the target is the corresponding clean frame. The LoRA has a rank of 64 and is trained with the flow-matching loss of FLUX for 2{,}500 steps, with AdamW, a learning rate of $10^{-4}$ and a batch size of 8. \Cref{fig:supp_completion} shows the render before completion, the completed render and the final render.

\paragraph{Scene Optimization.} We optimize only the color and the opacity of the Gaussians, and all other parameters are frozen. The Gaussians whose opacity was set to zero are enabled again, with their color initialized from $\hat{C}_1$ and their opacity initialized to 0.1. Let $R'_t$ be the render at frame $t$ during the optimization and $R_t$ the render before it. The objective is
\begin{equation}
\begin{aligned}
\mathcal{L}_\text{opt}=\frac{1}{T}\Bigl[\,&\mathcal{L}_{1}\bigl(R'_1,\hat{C}_1\bigr)+0.2\,\mathcal{L}_\text{LPIPS}\bigl(R'_1,\hat{C}_1\bigr)\\
&+\sum_{t=2}^{T}\mathcal{L}_{1}^{\obs_t}\bigl(R'_t,R_t\bigr)\Bigr],
\end{aligned}
\label{eq:supp_opt}
\end{equation}
where $T=16$ is the number of rendered frames of the clip, which are the 4 input frames and the 12 held-out frames. The last term is the preservation term, an $L_1$ loss averaged over the observed region $\obs_t$ of frame $t$. We run Adam for 300 steps with a learning rate of 0.05 for the opacity and 0.007 for the color.

\section{Evaluation Protocol and Baselines}
\label{sec:supp_eval}
This section gives the settings behind \cref{sec:setup} and \cref{tab:main}. It covers the evaluation protocol in \cref{sec:supp_eval_protocol}, the baselines in \cref{sec:supp_eval_baselines} and the real in-the-wild driving videos in \cref{sec:supp_eval_real}.

\subsection{Evaluation Protocol}
\label{sec:supp_eval_protocol}
\paragraph{Test Clips.} The Waymo test split of \dataset has 150 scenes. Each scene is about 20 seconds long and is cut into consecutive clips of 2 seconds, which gives 1{,}352 clips. We remove the 49 clips in which the recording drops a camera frame, and 1{,}303 clips remain. A clip has 20 frames at 10\,Hz from the front camera, at a resolution of $518\times294$. The 1st, 6th, 11th and 16th frames are the input, and the 12 frames between them are held out. Each test scene has one occluder layer from the test layers, which share no recording with the training layers. The zero-shot test sets are built in the same way. They have 1{,}206 clips from 150 scenes of nuScenes and 1{,}083 clips from 150 scenes of Argoverse2.

\paragraph{Regions.} The regions used for scoring are computed once from the clean clip and are the same for all methods. We use the occluder mask $M$ of the dataset, the ground-truth cameras, and the depth predicted on the clean frames, which is scaled to the LiDAR depth. A pixel belongs to $\unobs$ if it lies inside $M$ and none of the four input frames sees its point outside $M$. All other pixels belong to $\obs$. Pixels within 3 pixels of the boundary of $M$ are excluded from both regions.

\paragraph{Metrics.} On the full frame, PSNR, SSIM and LPIPS are computed per frame and averaged over the 12 held-out frames of a clip, and then over the clips. LPIPS uses the AlexNet backbone. Inside a region, PSNR is computed from the squared error of all pixels of the region in the clip. SSIM and LPIPS are computed as per-pixel maps and averaged over the pixels of the region. DISTS has no per-pixel map, so we compute it on the bounding box of each connected part of $\unobs$ and average over the boxes. Depth is evaluated on the depth map rendered from the Gaussian scene at the held-out frames.

\subsection{Baselines}
\label{sec:supp_eval_baselines}
\begin{figure*}[!htbp]
\centering
\setlength{\tabcolsep}{1pt}
\renewcommand{\arraystretch}{0.5}
\begin{tabular}{@{}c@{\hspace{2pt}}cccccc@{}}
\makebox[\sdlab]{} & \scriptsize Input & \scriptsize PVG & \scriptsize STORM & \scriptsize DGGT & \scriptsize Instant NuRec & \scriptsize \textbf{\method} \\[2pt]
 & \includegraphics[width=\sdw]{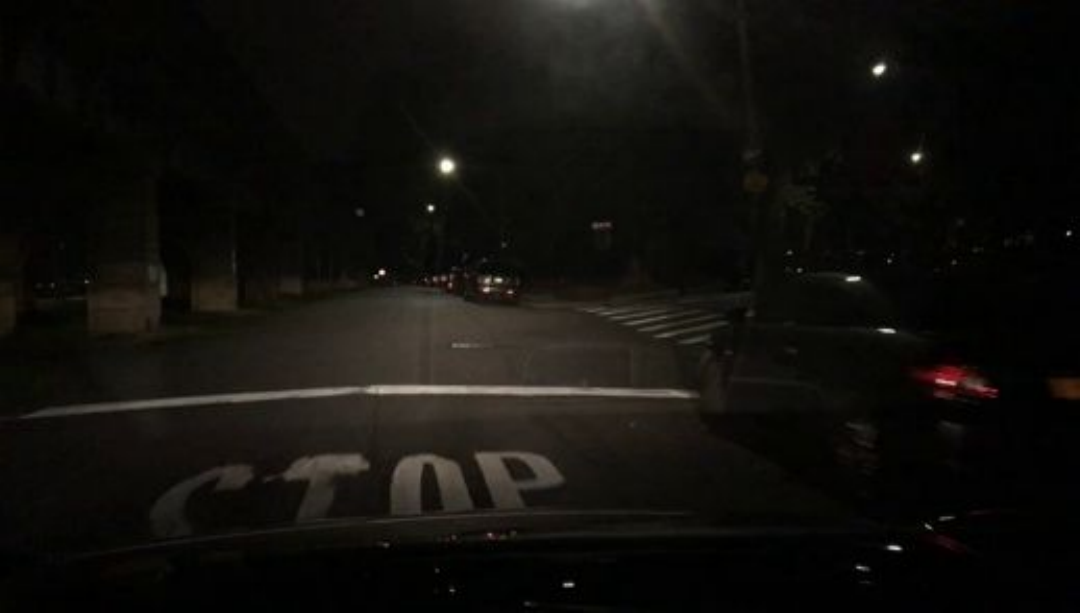} & \includegraphics[width=\sdw]{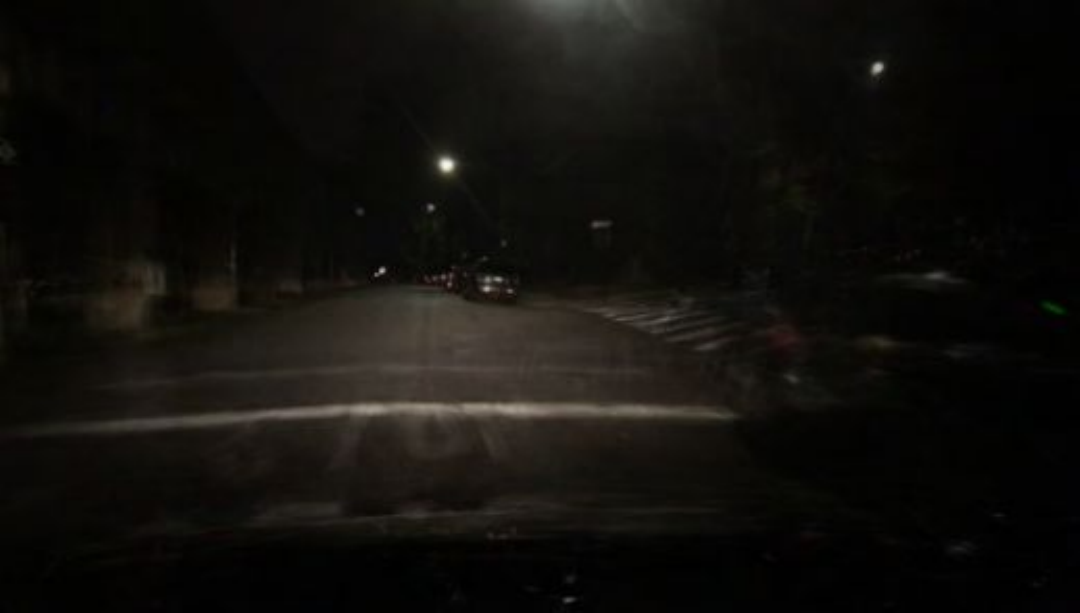} & \includegraphics[width=\sdw]{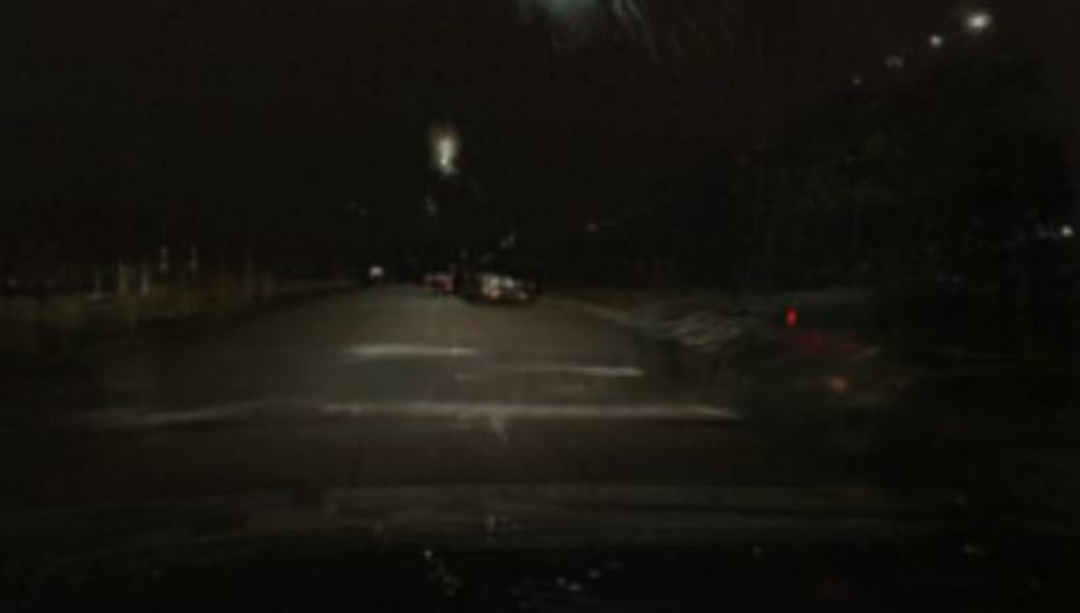} & \includegraphics[width=\sdw]{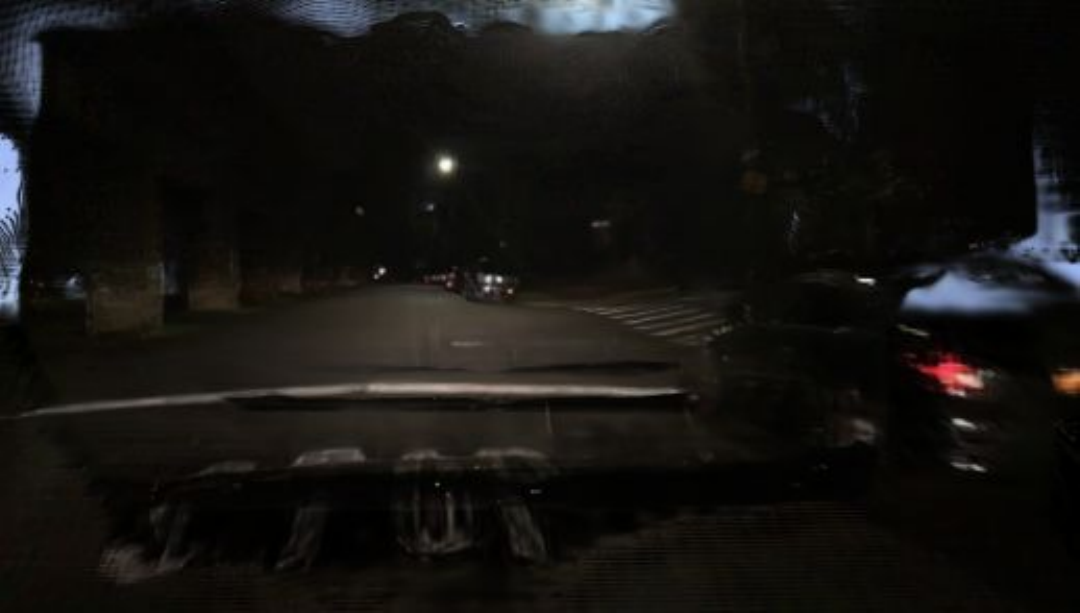} & \includegraphics[width=\sdw]{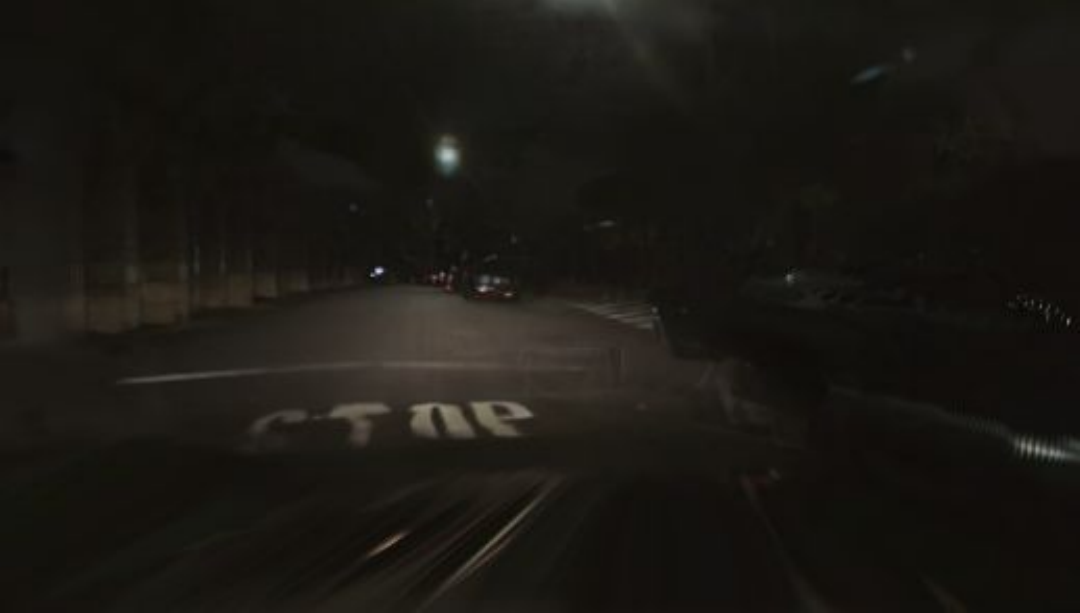} & \includegraphics[width=\sdw]{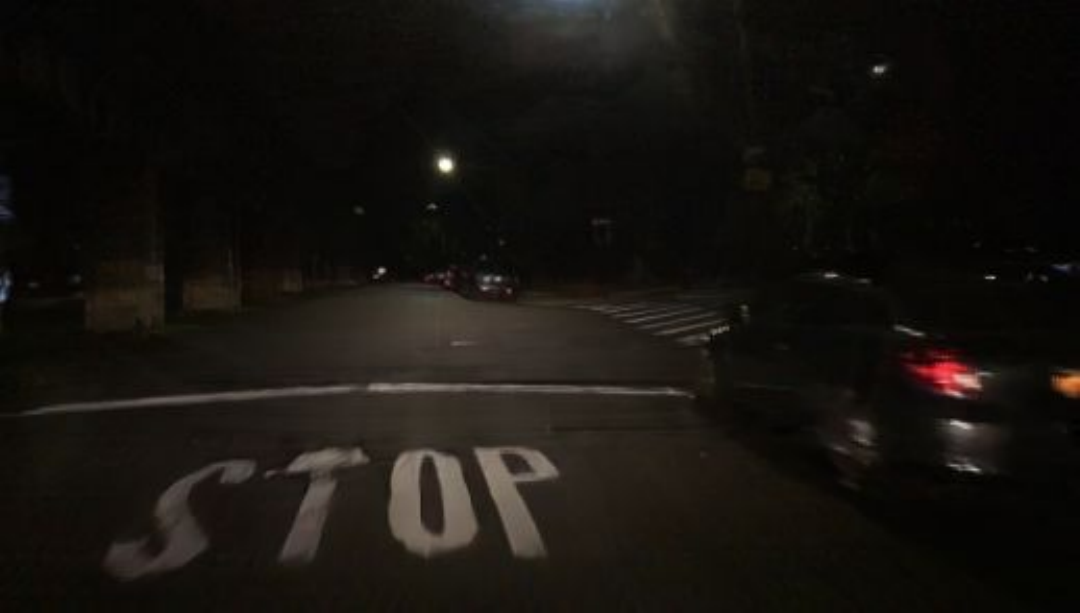} \\
 & \includegraphics[width=\sdw]{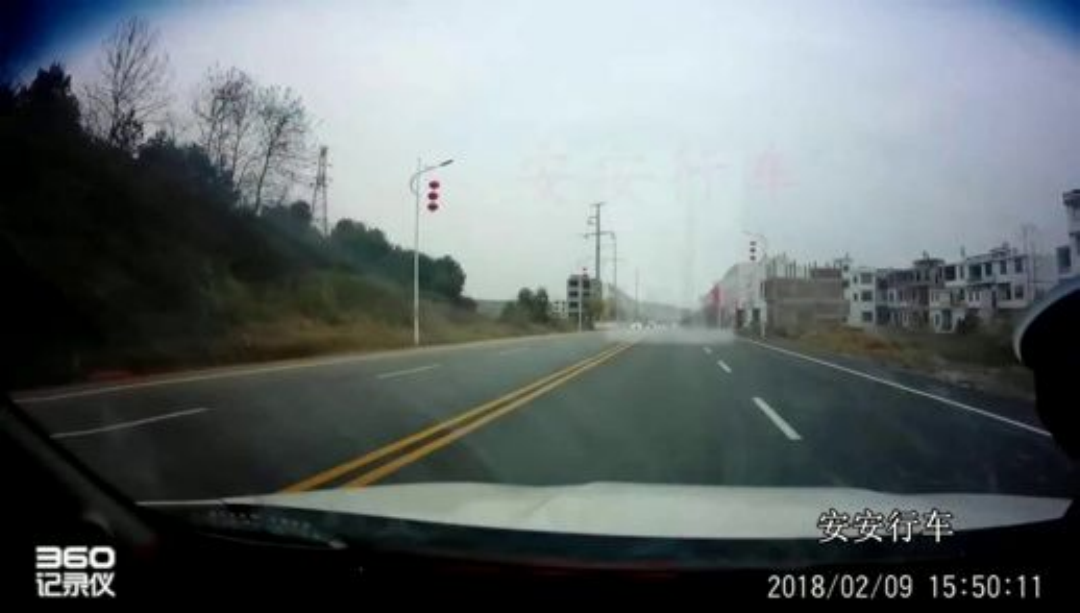} & \includegraphics[width=\sdw]{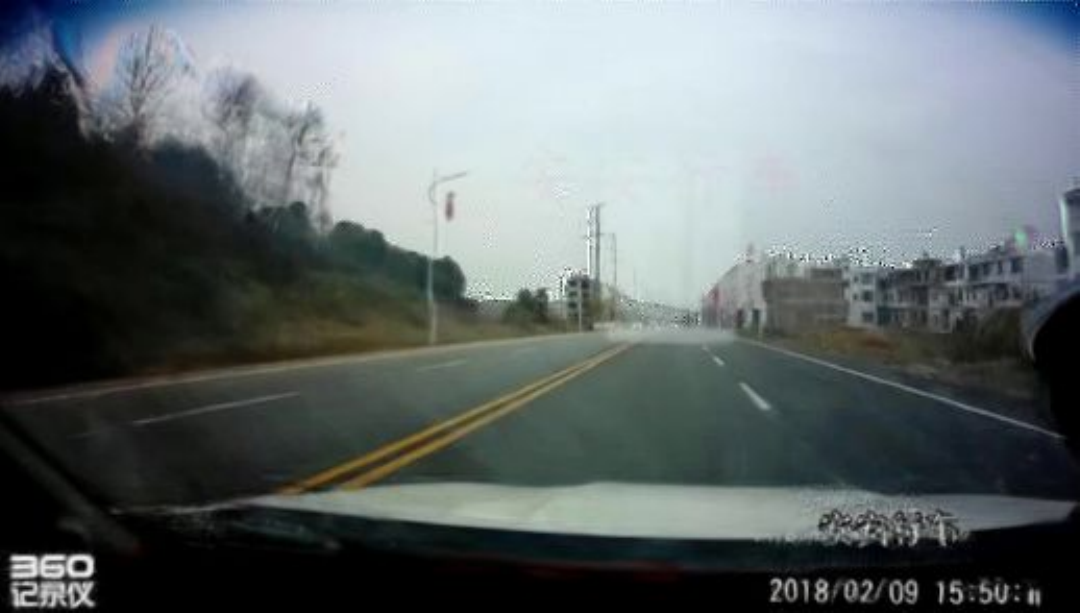} & \includegraphics[width=\sdw]{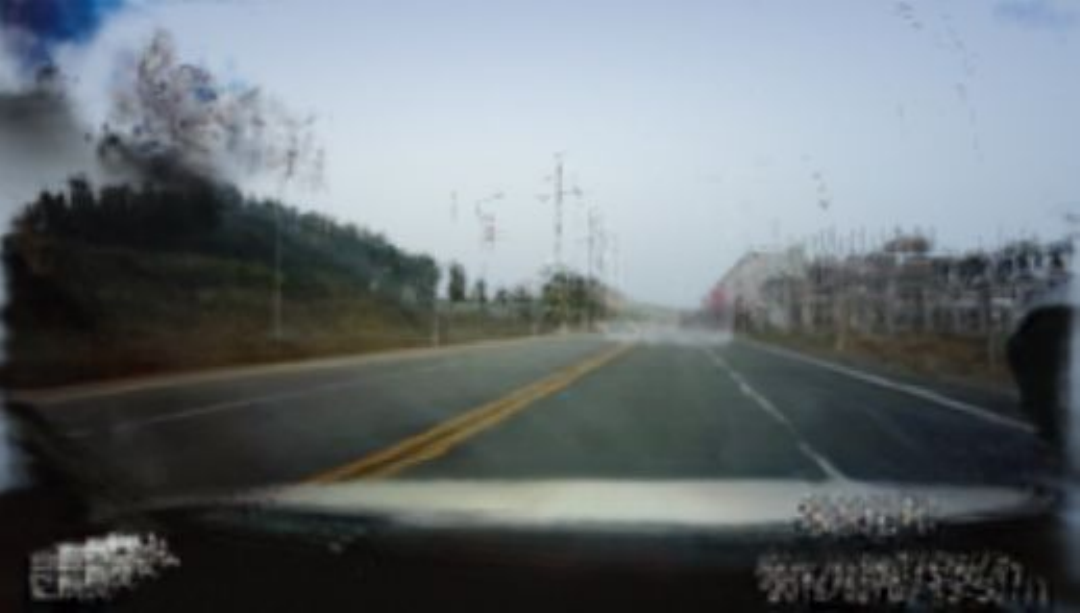} & \includegraphics[width=\sdw]{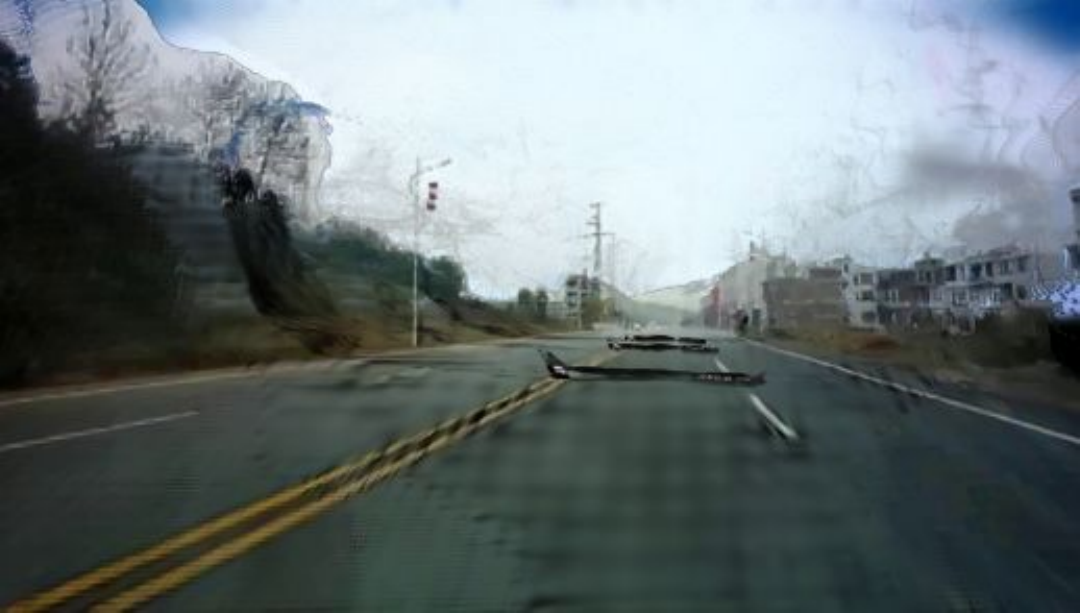} & \includegraphics[width=\sdw]{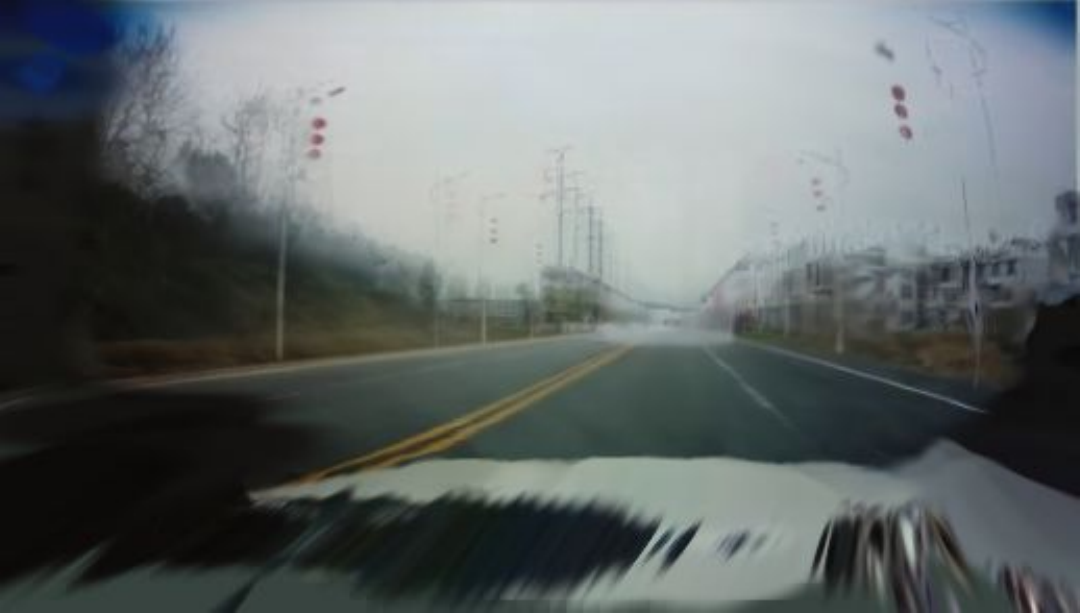} & \includegraphics[width=\sdw]{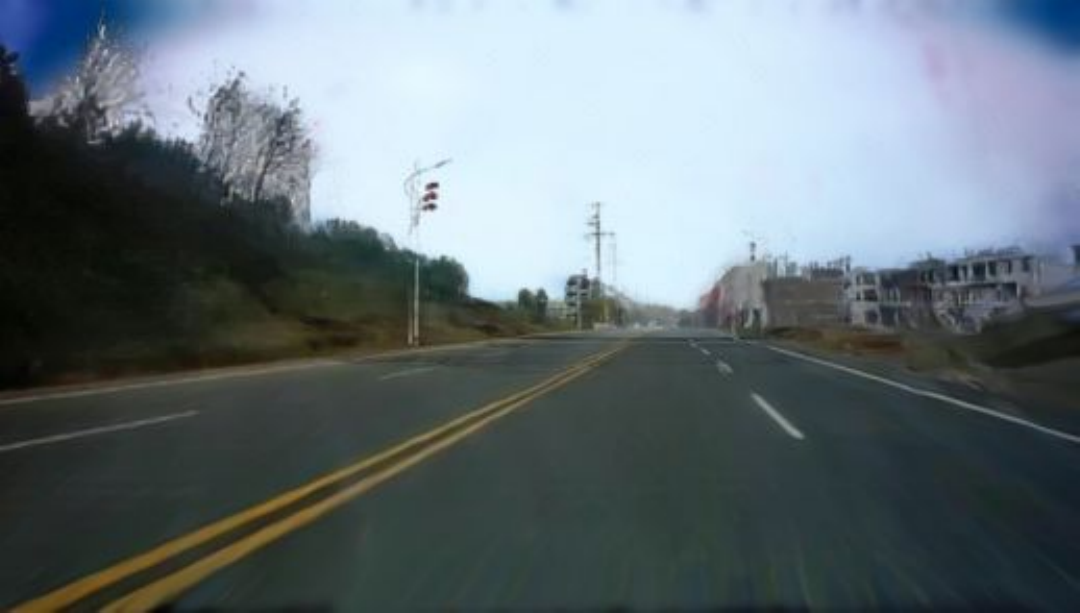} \\
 & \includegraphics[width=\sdw]{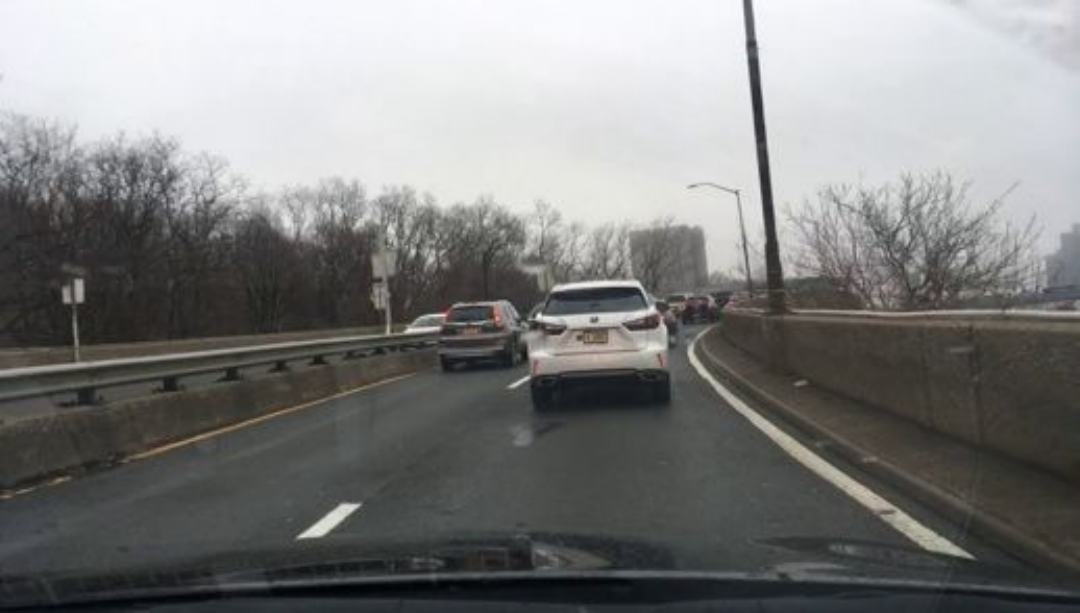} & \includegraphics[width=\sdw]{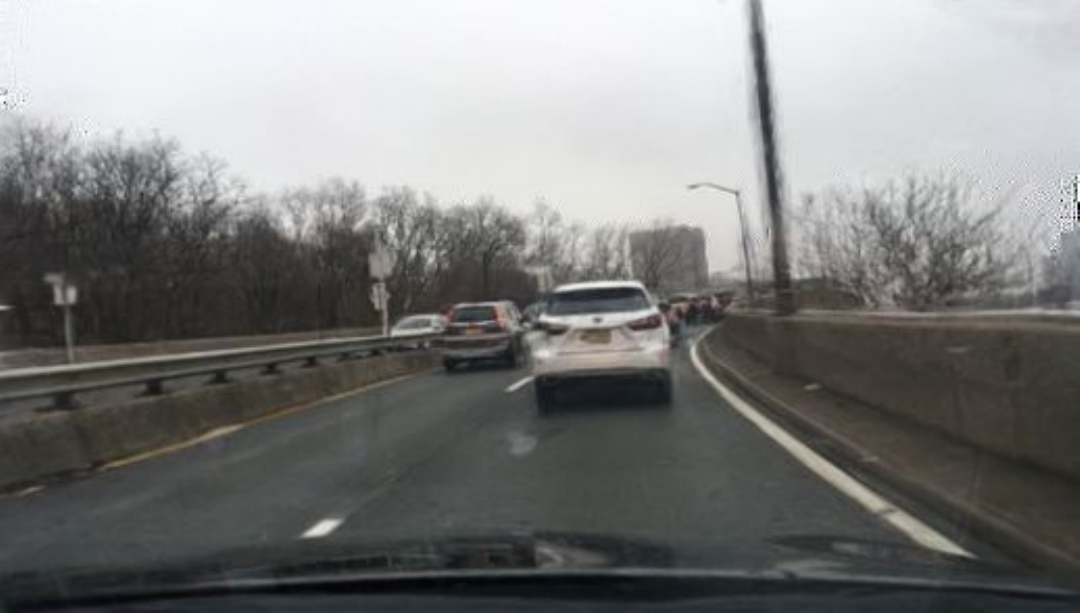} & \includegraphics[width=\sdw]{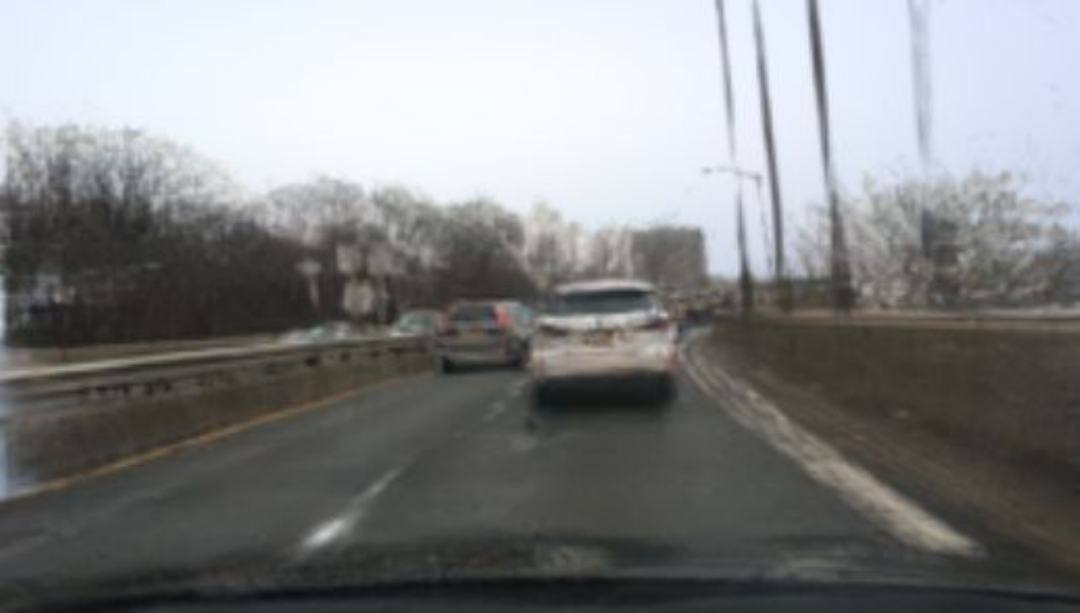} & \includegraphics[width=\sdw]{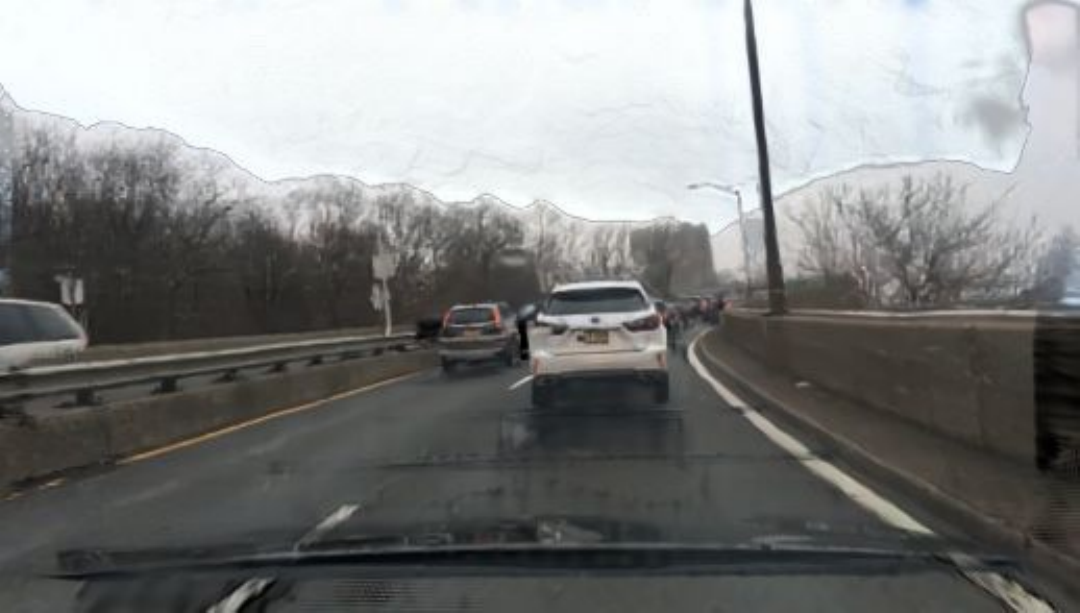} & \includegraphics[width=\sdw]{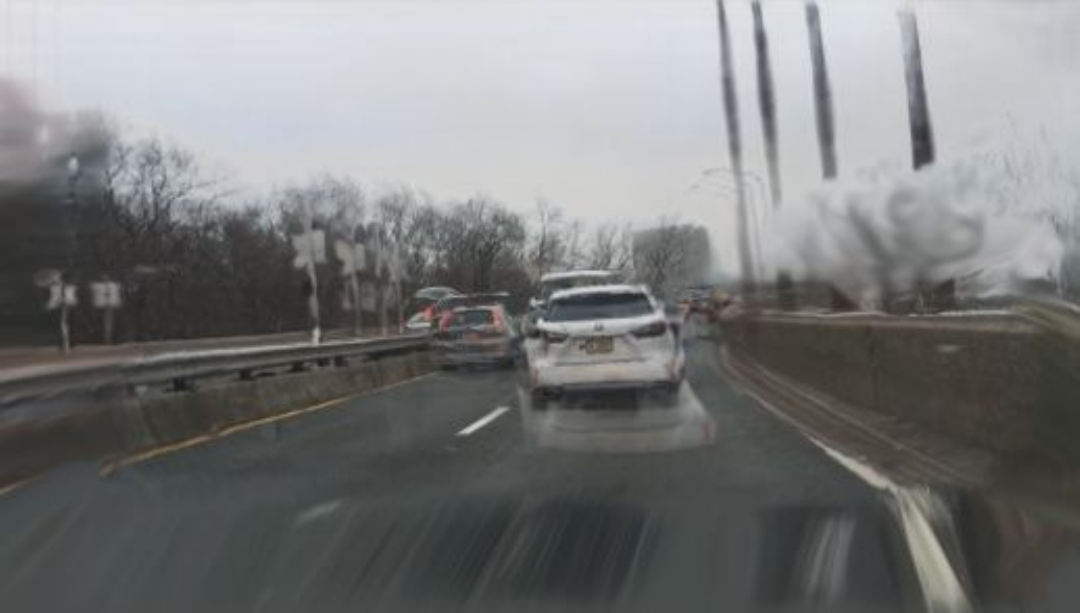} & \includegraphics[width=\sdw]{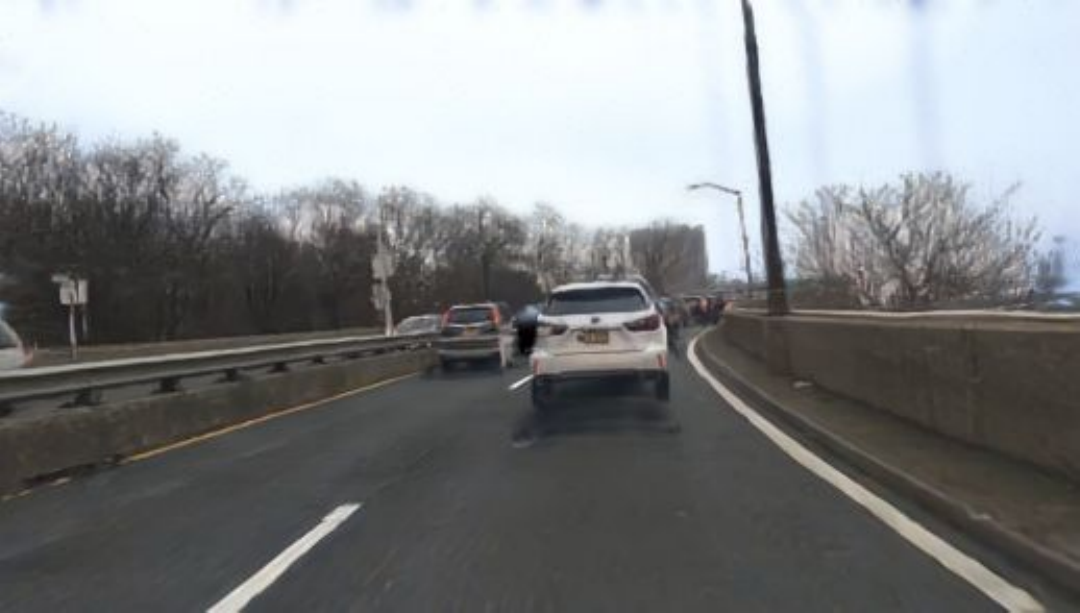} \\
 & \includegraphics[width=\sdw]{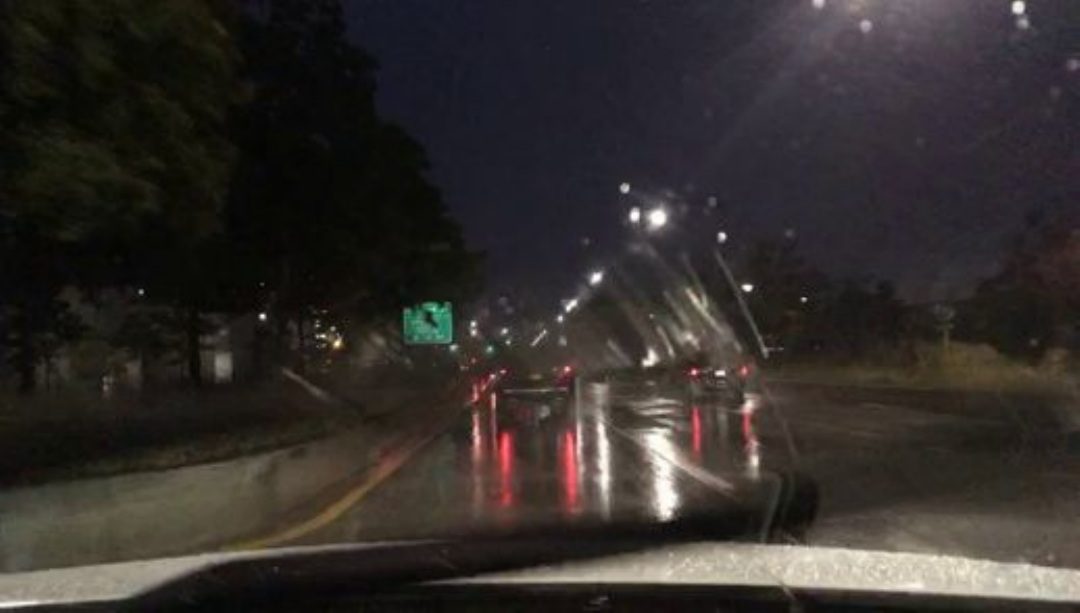} & \includegraphics[width=\sdw]{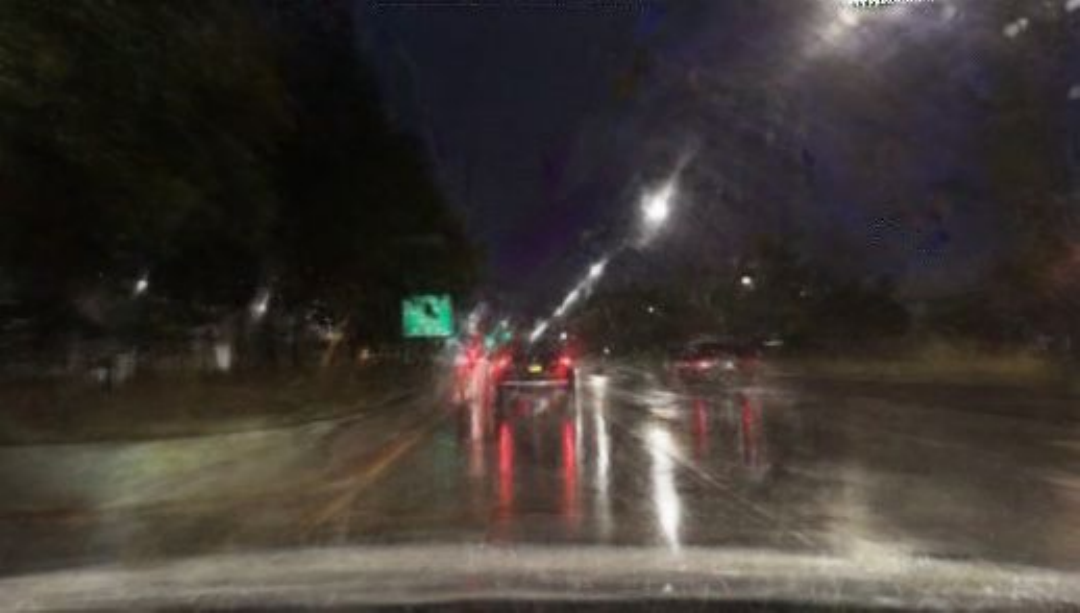} & \includegraphics[width=\sdw]{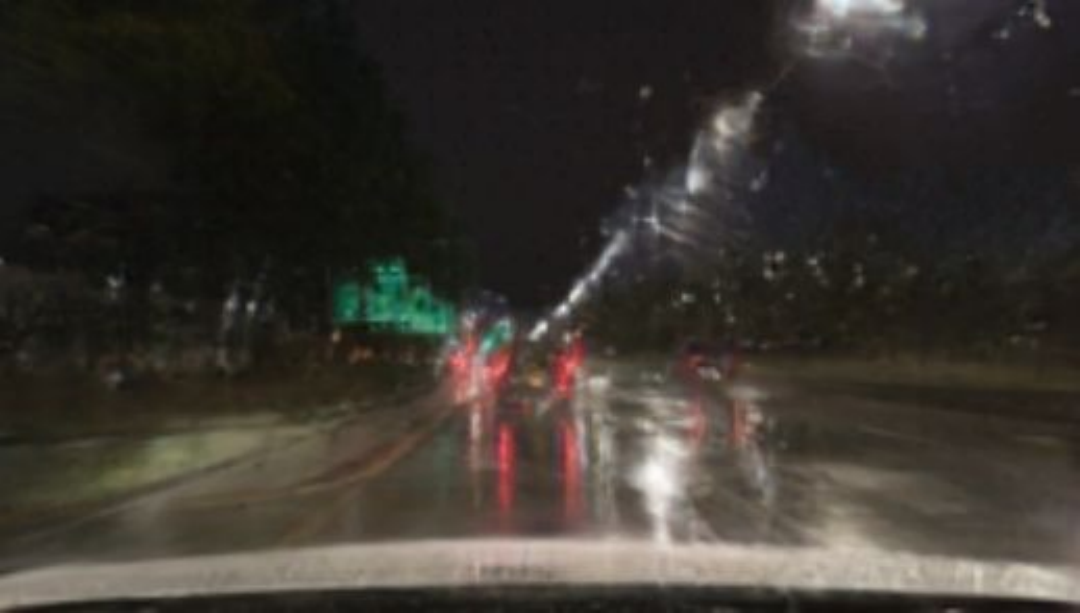} & \includegraphics[width=\sdw]{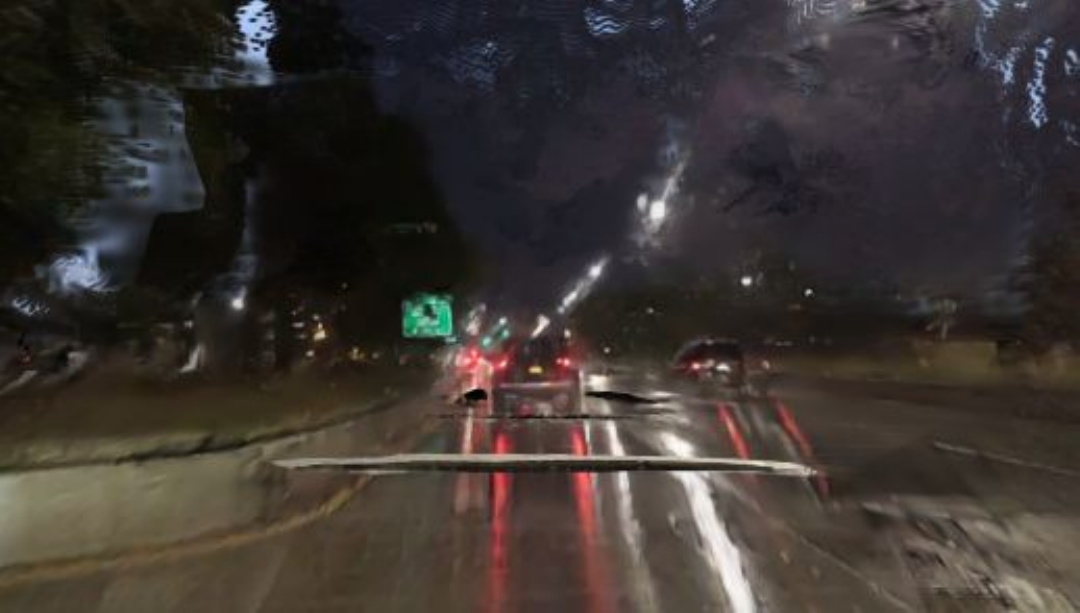} & \includegraphics[width=\sdw]{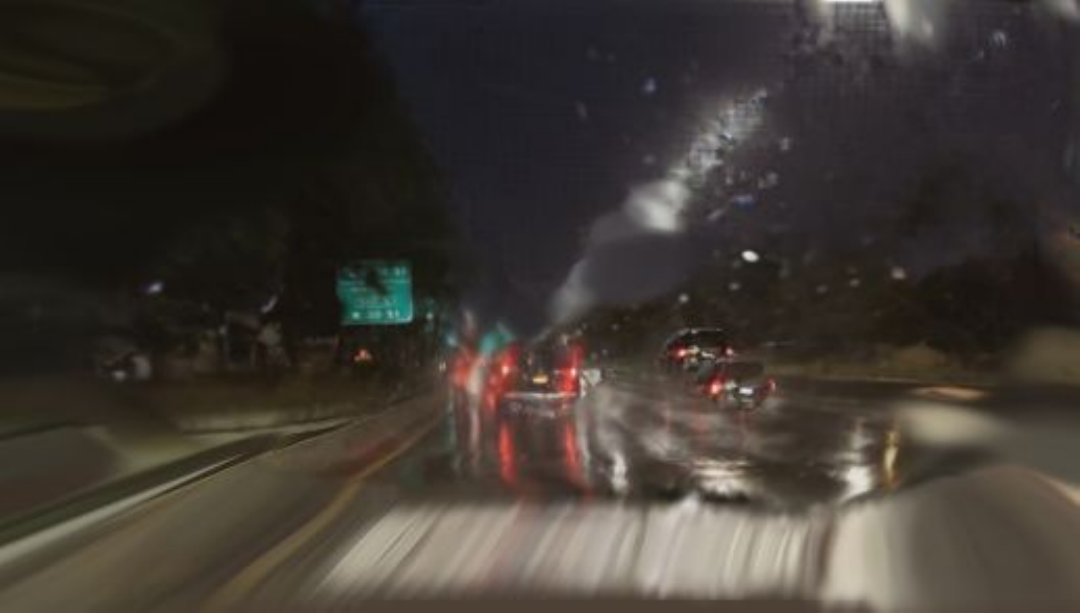} & \includegraphics[width=\sdw]{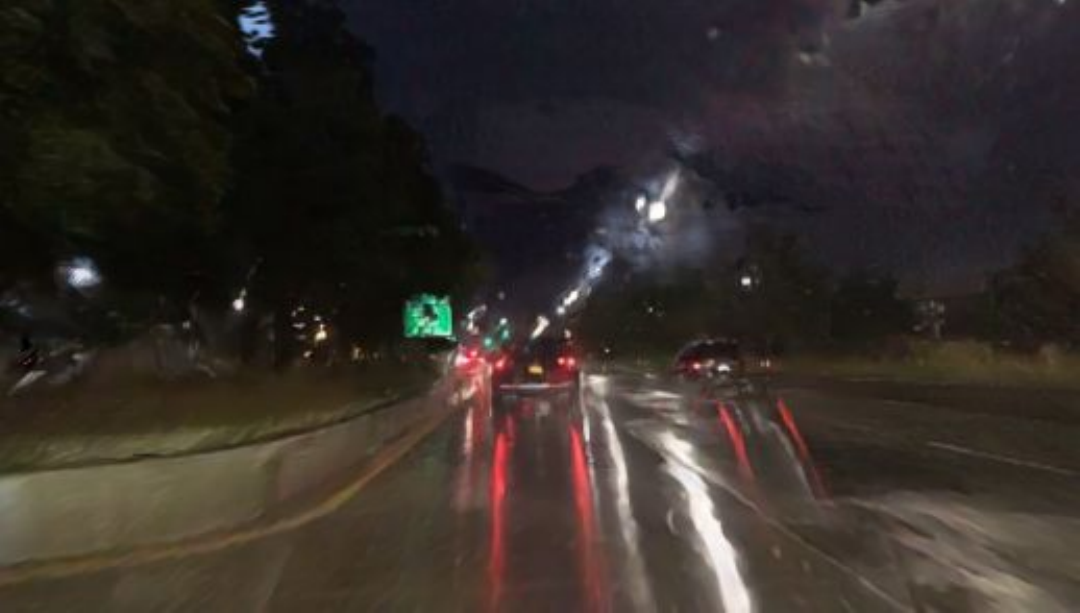} \\
 & \includegraphics[width=\sdw]{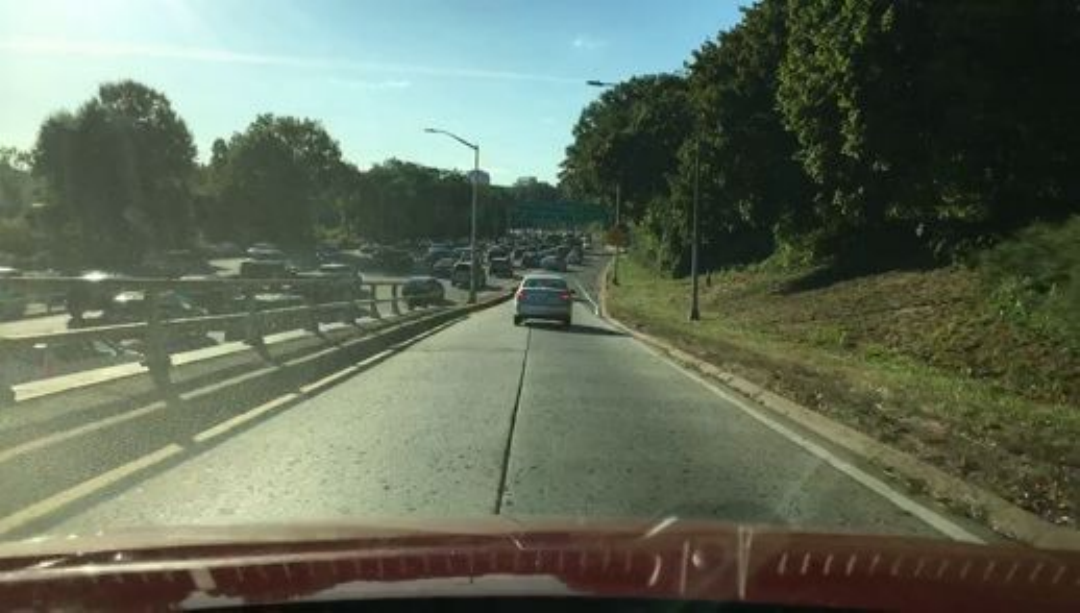} & \includegraphics[width=\sdw]{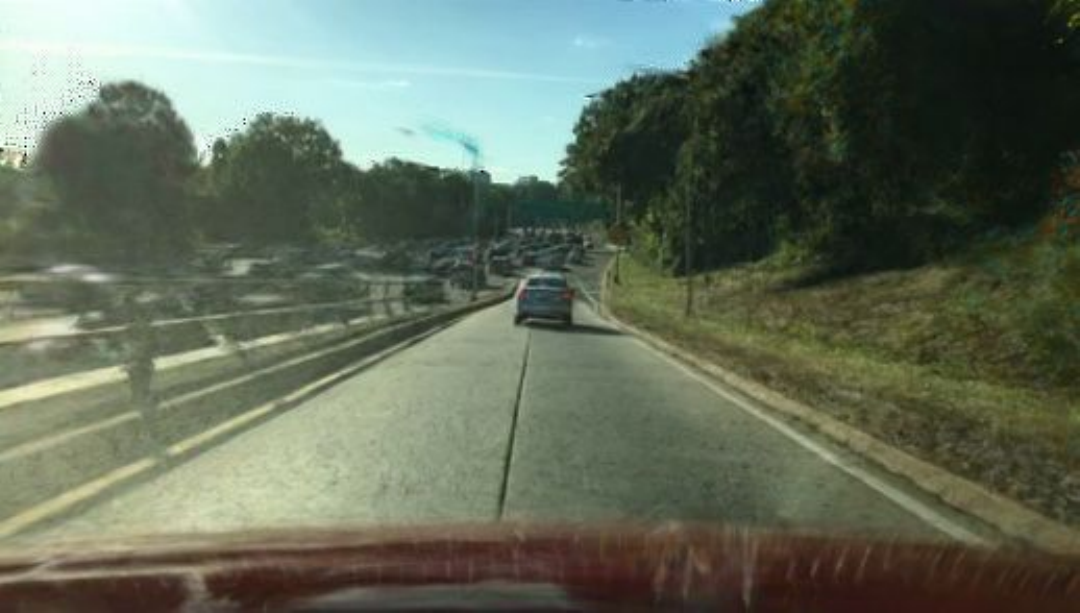} & \includegraphics[width=\sdw]{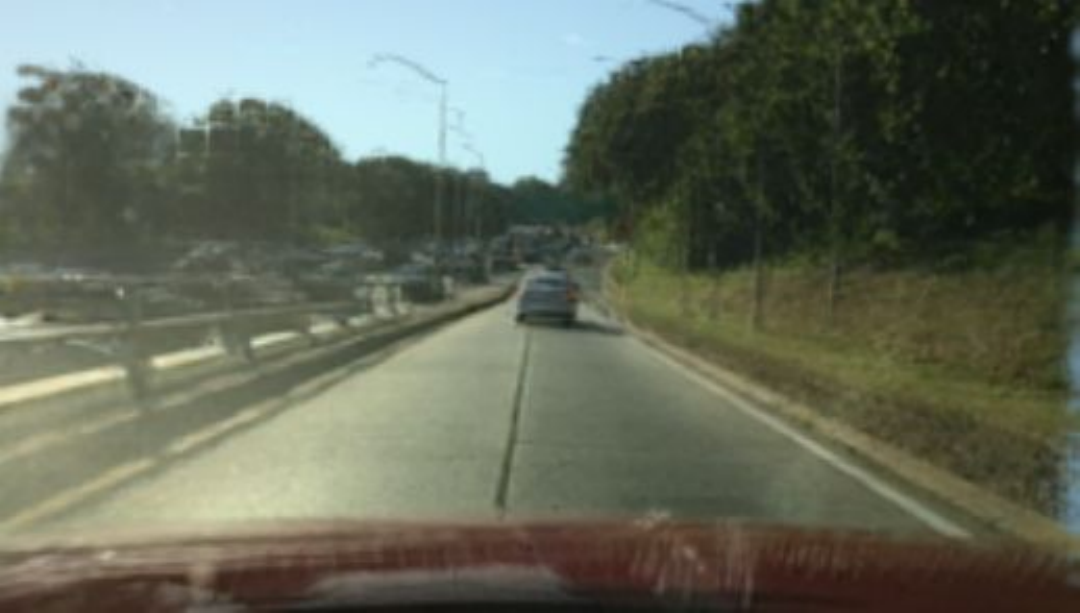} & \includegraphics[width=\sdw]{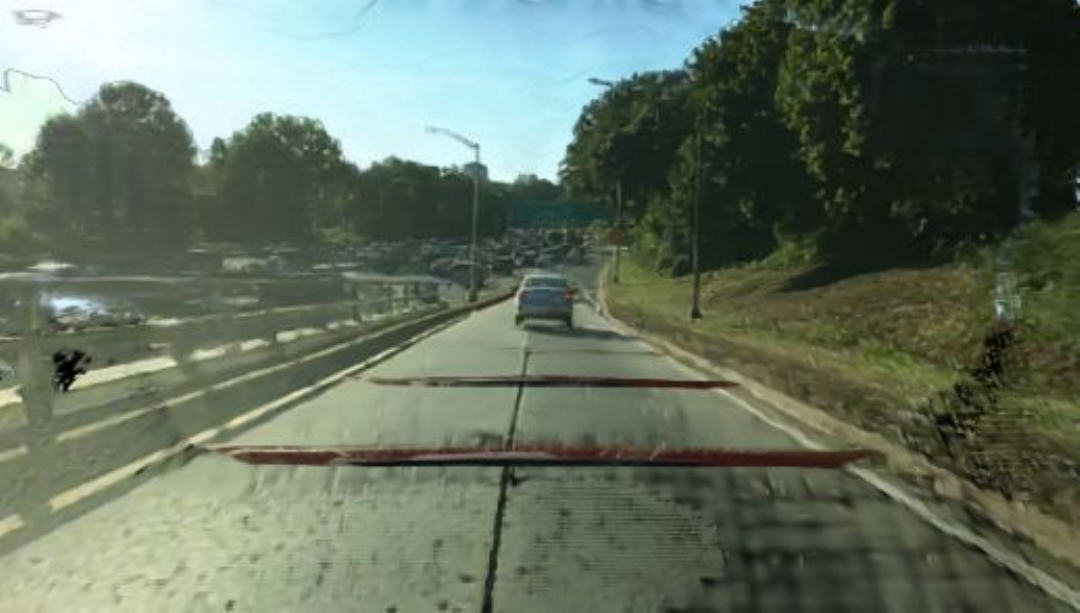} & \includegraphics[width=\sdw]{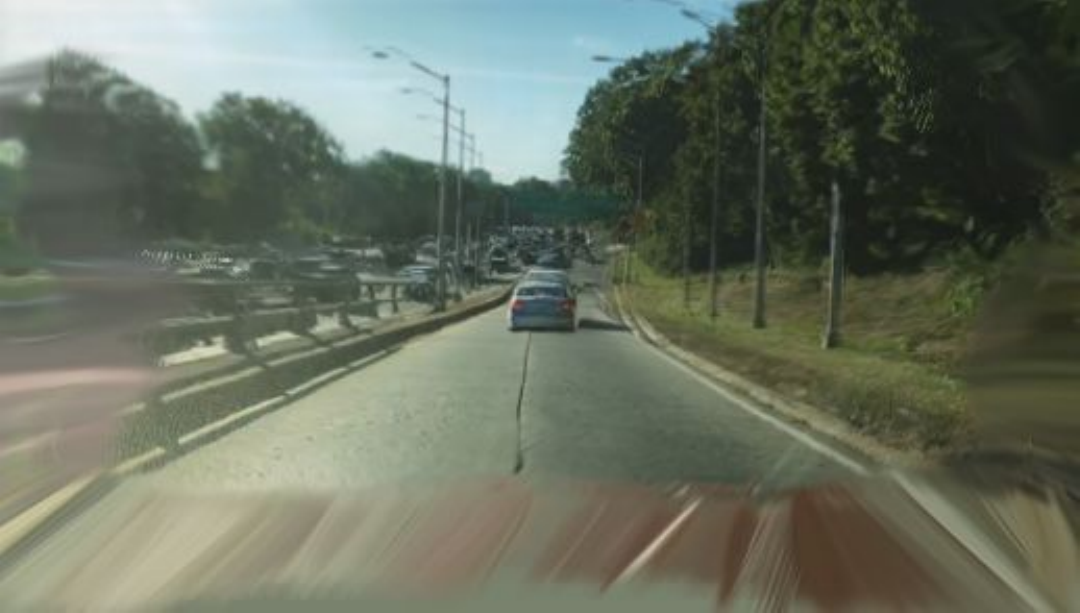} & \includegraphics[width=\sdw]{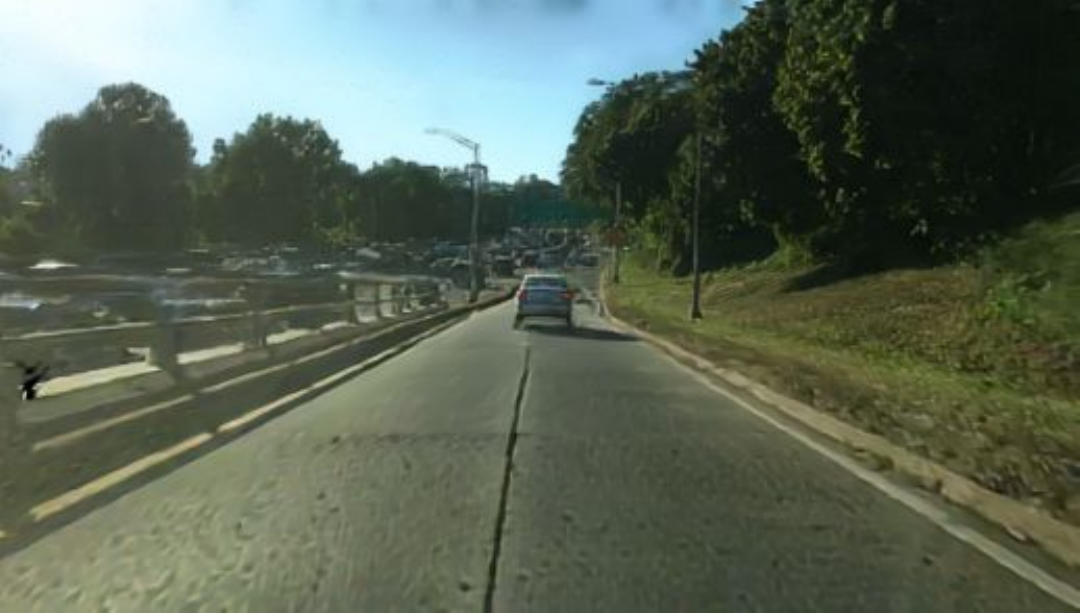} \\
 & \includegraphics[width=\sdw]{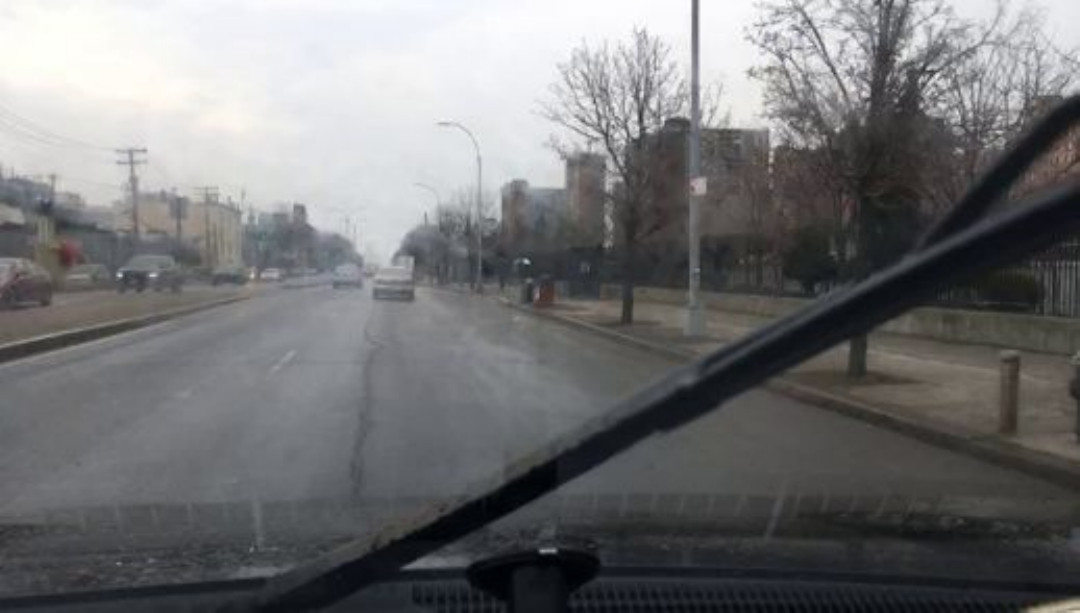} & \includegraphics[width=\sdw]{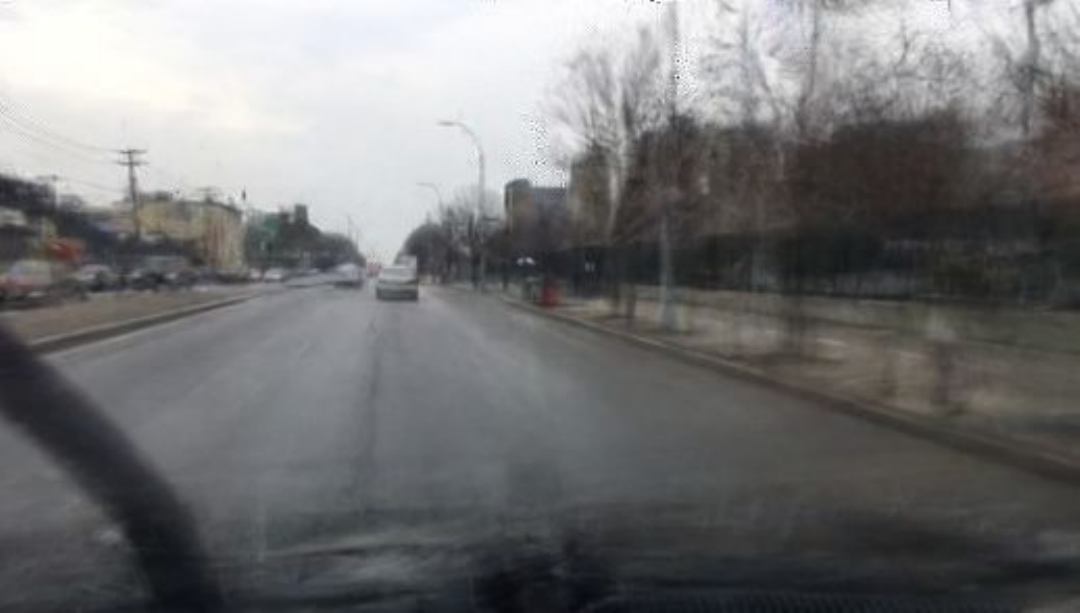} & \includegraphics[width=\sdw]{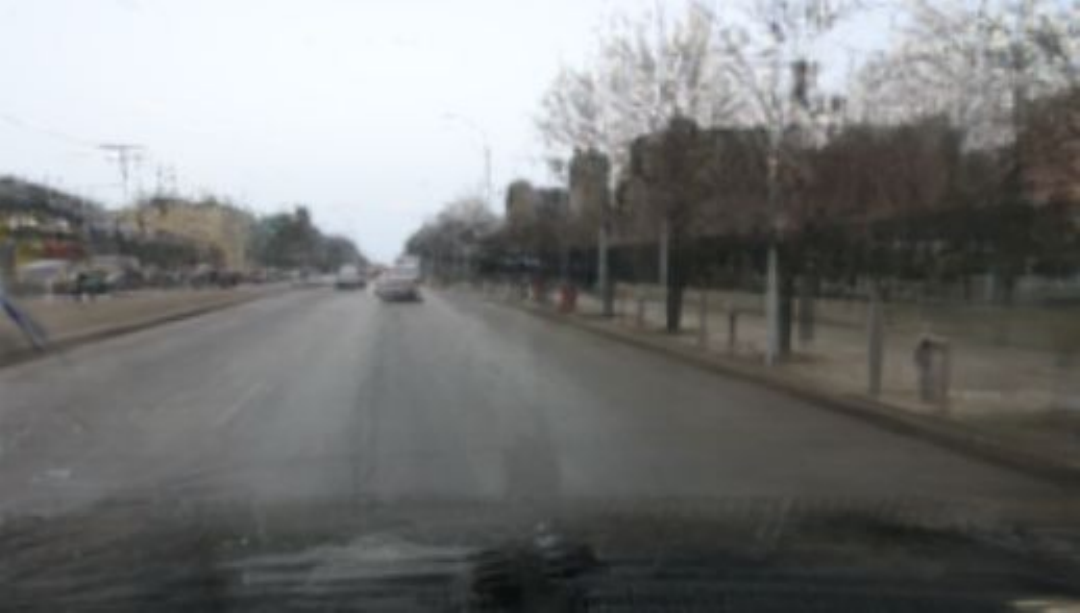} & \includegraphics[width=\sdw]{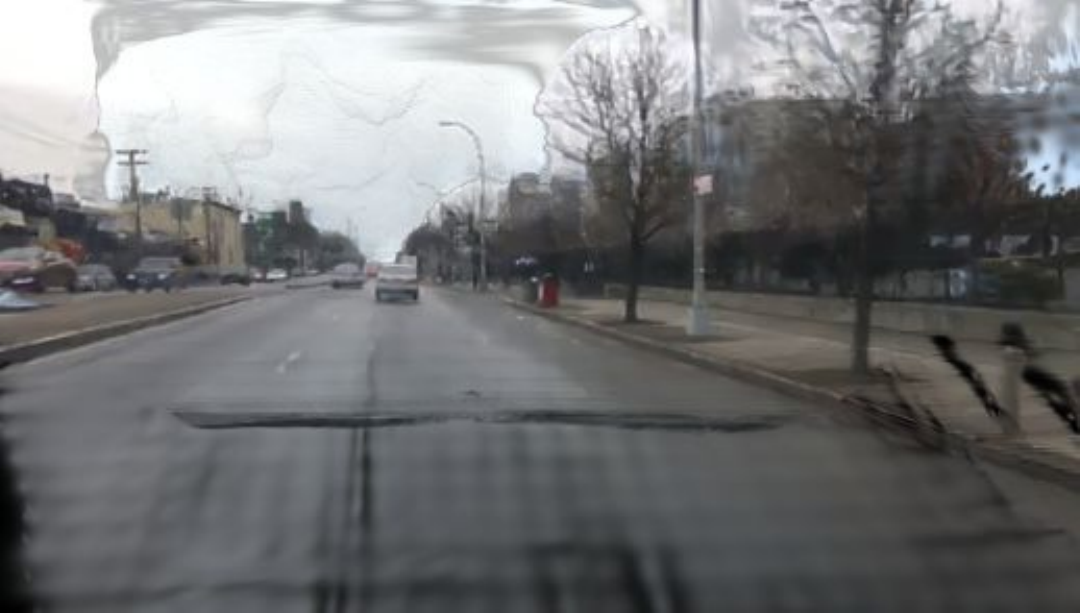} & \includegraphics[width=\sdw]{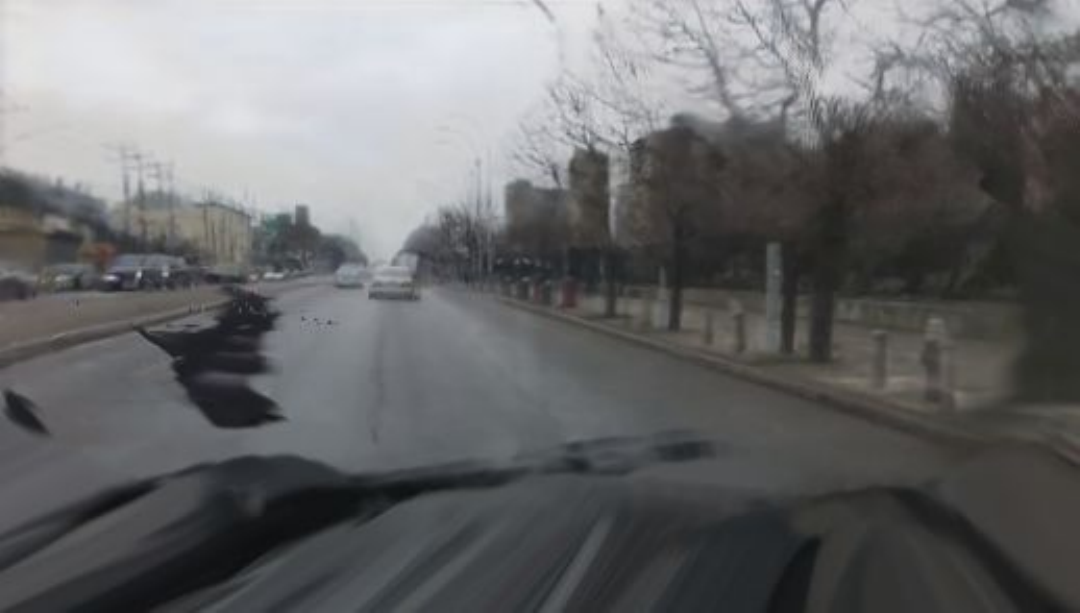} & \includegraphics[width=\sdw]{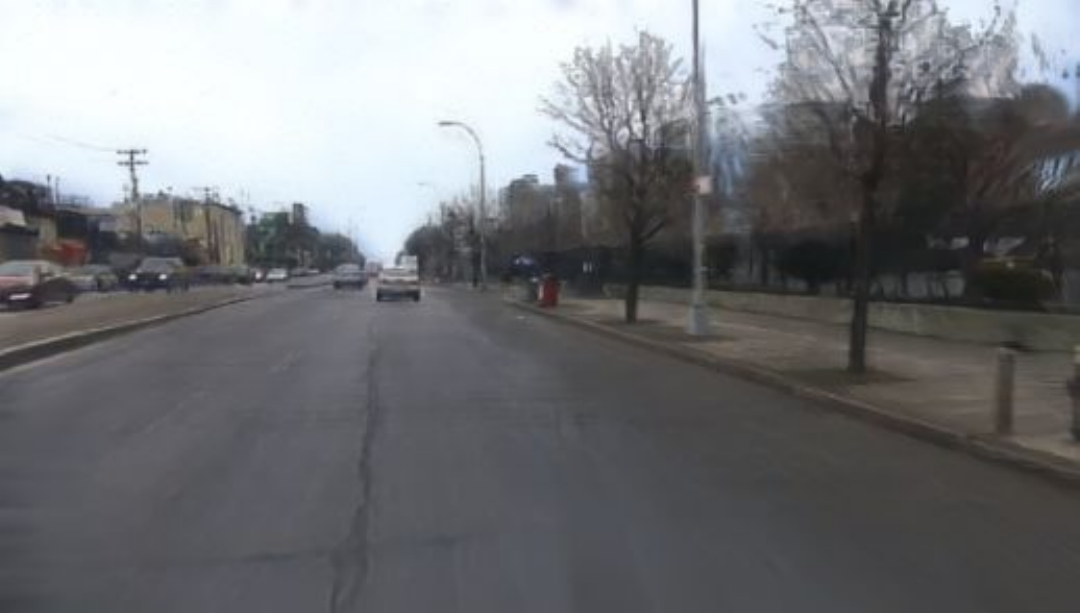} \\
\end{tabular}
\caption{\textbf{More results on real in-the-wild driving videos.} Each row is a real dashcam clip. These videos have no ground truth.}
\label{fig:supp_real}
\end{figure*}
All baselines receive the same four obstructed input frames of a clip and are evaluated on the same held-out frames. The methods that require camera poses are given the camera poses and intrinsics estimated by VGGT~\citep{wang2025vggt}.

\paragraph{General Per-Scene Optimization Methods.} 3DGS~\citep{kerbl20233d}, PVG~\citep{chen2026periodic} and Deformable-GS~\citep{yang2024deformable} are run with DriveStudio~\citep{chen2025omnire}, following the configuration that STORM~\citep{yang2025storm} uses to evaluate per-scene optimization methods.

\paragraph{Obstruction-Aware Per-Scene Methods.} DC-Gaussian~\citep{wang2024dc} and RIDE-Splat~\citep{hayes2026ride} follow the same configuration. Both methods model the obstruction as a separate layer, and we evaluate the render of the scene without this layer.

\paragraph{Feed-Forward Methods.} DGGT~\citep{chen2026dggt} uses its released Waymo checkpoint and renders the held-out frames at cameras interpolated from its predicted poses. STORM~\citep{yang2025storm} uses its released checkpoint at its own input resolution of $288\times160$. Depth Anything~3~\citep{lin2025depth} uses the DA3-Giant~1.1 checkpoint, and its novel views are rendered from the Gaussians that it predicts. Instant NuRec~\citep{huang2026instant} uses its released front-camera checkpoint at an input resolution of $784\times448$.

\subsection{Real In-the-Wild Driving Videos}
\label{sec:supp_eval_real}
The real videos are 20 clips, 10 from the validation videos of BDD100K~\citep{yu2020bdd100k} and 10 from MM-AU~\citep{fang2024abductive}, each with 6 day clips and 4 night clips. They cover hoods, dashboards, windshield reflections, etc. A clip follows the test protocol: 2 seconds, 20 frames at 10\,Hz and four input frames, at a resolution of $518\times294$. The occluder mask is predicted on the input frames by the concept segmenter and the vision-language verifier of \cref{sec:supp_data_opacity}. None of these videos contributes a layer to \dataset. \Cref{fig:supp_real} shows more clips from the same videos.

\section{Closed-Loop Simulation Details}
\label{sec:supp_sim}
This section gives the details of the closed-loop simulation of \cref{sec:closed_loop}, and the per-policy results behind \cref{tab:sim} are listed in \cref{tab:supp_sim}.

\paragraph{Setup.} We use AlpaSim~\citep{nvidia2025alpasim} with the NuRec scenes that it is released with. Each scene is about 20 seconds long. The traffic is replayed from the recording. Each policy receives a single front camera with a resolution of $1280\times720$ and replans every 0.5 seconds, except Alpamayo~1.5, which runs at 10\,Hz. The five policies are VaVAM~\citep{bartoccioni2025vavim}, SimWAM~\citep{zhao2026simwam}, ReCogDrive~\citep{xiong2026recogdrive}, Alpamayo~1.5~\citep{wang2025alpamayo} and Curious-VLA~\citep{chen2026devil}, all with their released weights.

For the worlds of DGGT and \method, the clean frames of a scene are first composed with its occluder layer as in \dataset. The model then takes 40 of these obstructed frames, sampled evenly over the whole scene, as input and reconstructs the scene in one forward pass. At every simulation step, the world is rendered at the camera pose that the simulator requests, which follows the trajectory of the policy.

\paragraph{Metrics.} Collision is the share of rollouts in which the ego-vehicle collides with another object. Off-road is the share of rollouts in which the ego-vehicle leaves the road. Progress is the share of the recorded route that the ego-vehicle covers before a collision, an off-road event or a deviation of more than 4\,m from the recorded route. All three are reported in percent. For a policy $p$ and a world $w$, let $m_p^{w}$ be the mean of a metric over all scenes and rollouts, and let $\delta_p^{w}=m_p^{w}-\bar m^{w}$ be its difference from the mean $\bar m^{w}$ over the policies. The deviation and the correlation of \cref{tab:sim} are
\begin{equation}
\operatorname{Dev}(w)=\frac{1}{P}\sum_{p=1}^{P}\bigl|m_p^{w}-m_p^{\text{ref}}\bigr|,
\label{eq:supp_dev}
\end{equation}
\begin{equation}
\operatorname{Corr}(w)=\frac{\sum_{p}\delta_p^{w}\,\delta_p^{\text{ref}}}{\sqrt{\sum_{p}\bigl(\delta_p^{w}\bigr)^2\,\sum_{p}\bigl(\delta_p^{\text{ref}}\bigr)^2}},
\label{eq:supp_corr}
\end{equation}
where $P=5$ is the number of policies and $\text{ref}$ denotes the reference world.

\paragraph{Per-Policy Results.} \Cref{tab:supp_sim} reports the three metrics of every policy in the three worlds, from which \cref{tab:sim} is computed.

\begin{table*}[!htbp]
\caption{\textbf{Driving metrics of every policy in the three worlds.} Collision, off-road and progress in percent, measured in the NuRec reference world and in the worlds reconstructed by DGGT and \method.}
\label{tab:supp_sim}
\centering
\small
\setlength{\tabcolsep}{3pt}
\begin{adjustbox}{max width=\textwidth}
\begin{tabular}{@{}l ccc ccc ccc@{}}
\toprule
\multirow{2}{*}{Policy} & \multicolumn{3}{c}{Reference world} & \multicolumn{3}{c}{DGGT~\citep{chen2026dggt}} & \multicolumn{3}{c}{\method} \\
\cmidrule{2-4}\cmidrule{5-7}\cmidrule{8-10}
 & Collision & Off-road & Progress & Collision & Off-road & Progress & Collision & Off-road & Progress \\
\midrule
VaVAM~\citep{bartoccioni2025vavim} & 31.0 & 32.6 & 57.3 & 23.9 & 41.2 & 49.6 & 28.6 & 29.8 & 58.4 \\
ReCogDrive~\citep{xiong2026recogdrive} & 29.4 & 16.5 & 39.0 & 35.7 & 23.5 & 42.9 & 31.8 & 15.7 & 40.5 \\
SimWAM~\citep{zhao2026simwam} & 21.6 & 29.0 & 65.7 & 26.6 & 17.3 & 51.9 & 22.0 & 23.1 & 64.3 \\
Alpamayo~1.5~\citep{wang2025alpamayo} & 25.9 & 28.2 & 41.8 & 25.9 & 21.2 & 33.9 & 21.5 & 23.5 & 39.6 \\
Curious-VLA~\citep{chen2026devil} & 18.0 & 22.4 & 77.4 & 25.5 & 40.0 & 60.4 & 16.8 & 36.9 & 71.7 \\
\bottomrule
\end{tabular}
\end{adjustbox}
\end{table*}

\section{Additional Results}
\label{sec:supp_results}

\subsection{More Ablations}
\label{sec:supp_ablation}
\newlength{\sablw}\setlength{\sablw}{0.163\textwidth}
\begin{figure*}[!htbp]
\centering
\setlength{\tabcolsep}{1pt}
\renewcommand{\arraystretch}{0.5}
\begin{tabular}{@{}cccccc@{}}
\scriptsize Input & \scriptsize DGGT & \scriptsize \shortstack{Baseline\\+ \dataset} & \scriptsize \shortstack{+ Amodal Geo.\\Recovery} & \scriptsize \method & \scriptsize Ground truth \\[2pt]
\includegraphics[width=\sablw]{figures/ablation/pb34_input.pdf} & \includegraphics[width=\sablw]{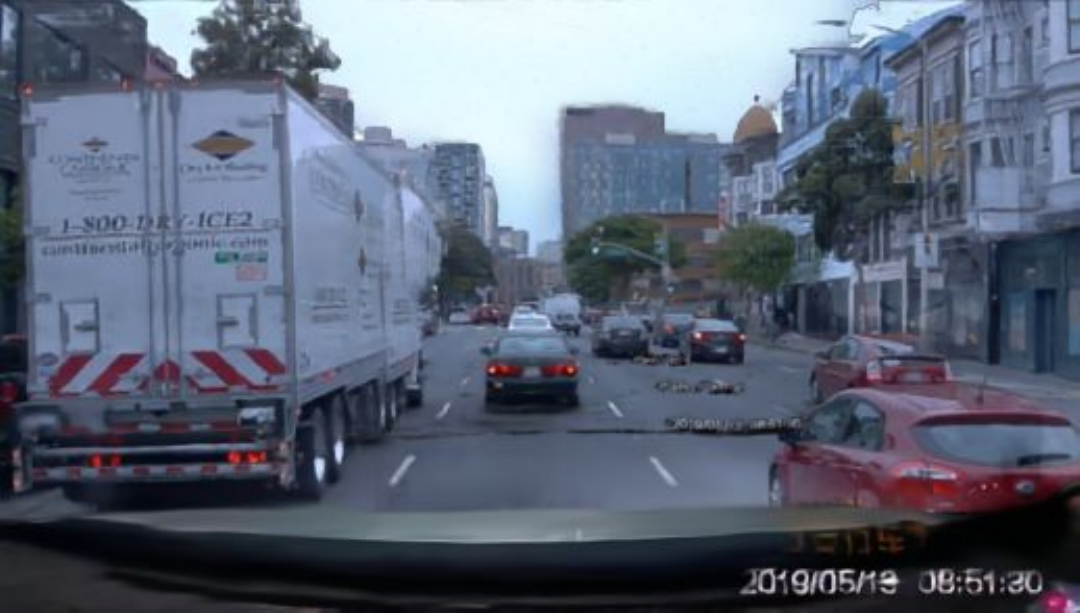} & \includegraphics[width=\sablw]{figures/ablation/pb34_finetune.pdf} & \includegraphics[width=\sablw]{figures/ablation/pb34_geo.pdf} & \includegraphics[width=\sablw]{figures/ablation/pb34_full.pdf} & \includegraphics[width=\sablw]{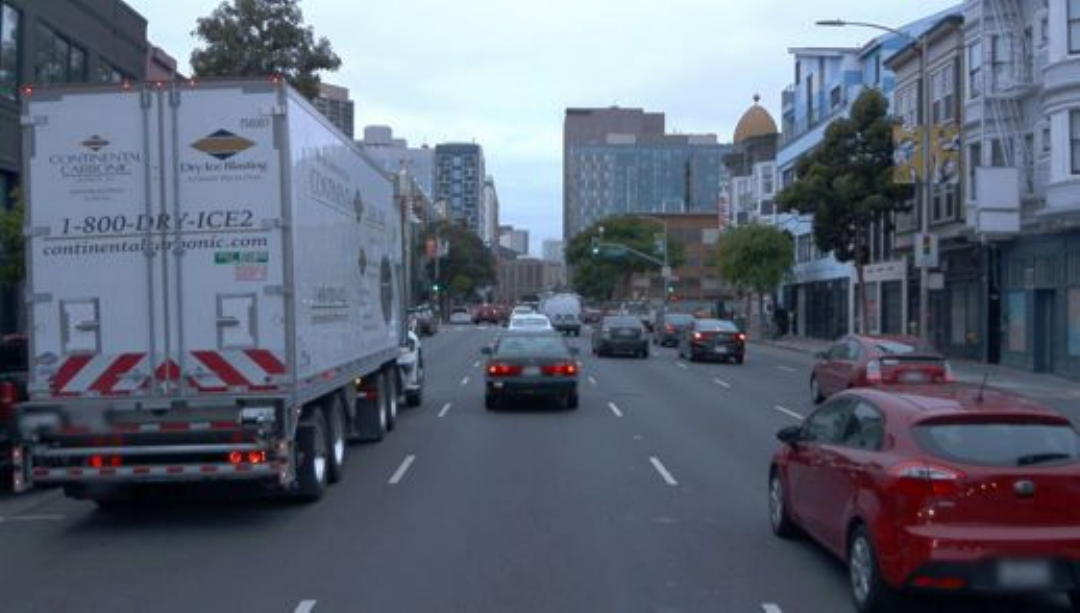} \\
\includegraphics[width=\sablw]{figures/ablation/pb19_input.pdf} & \includegraphics[width=\sablw]{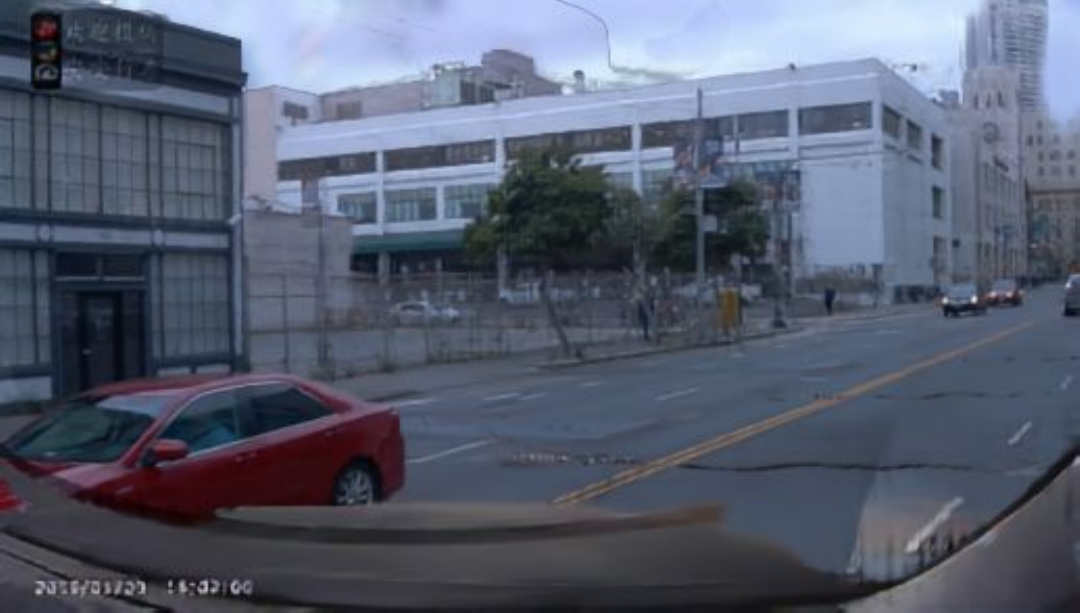} & \includegraphics[width=\sablw]{figures/ablation/pb19_finetune.pdf} & \includegraphics[width=\sablw]{figures/ablation/pb19_geo.pdf} & \includegraphics[width=\sablw]{figures/ablation/pb19_full.pdf} & \includegraphics[width=\sablw]{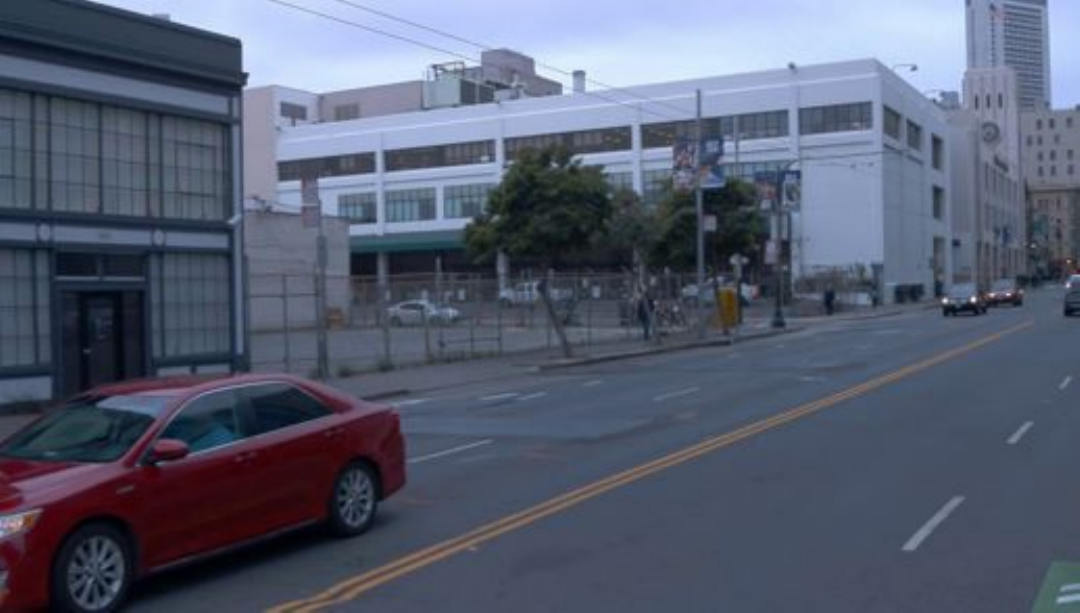} \\
\includegraphics[width=\sablw]{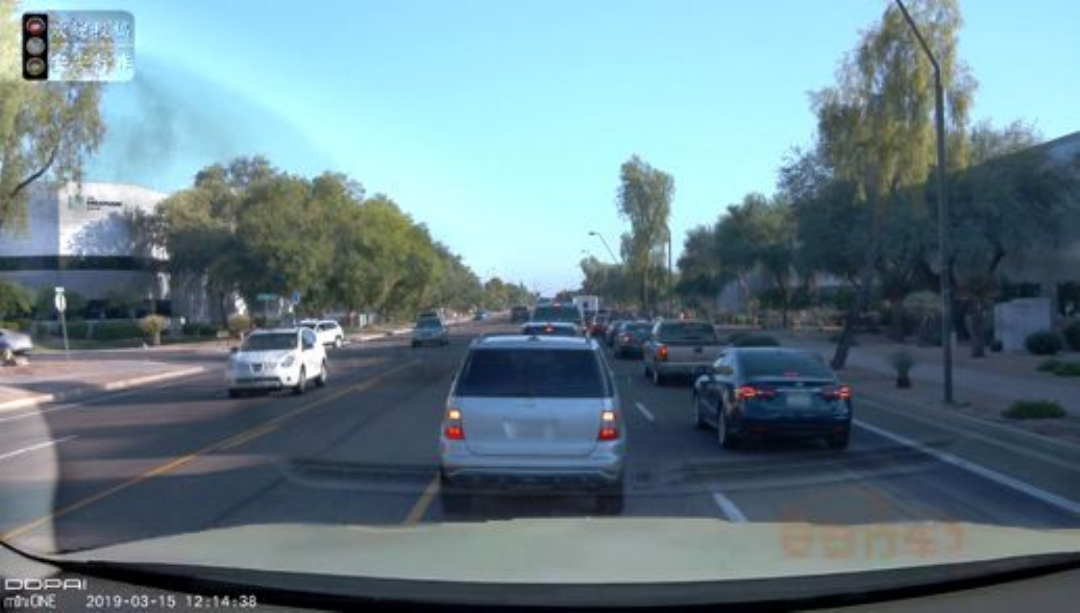} & \includegraphics[width=\sablw]{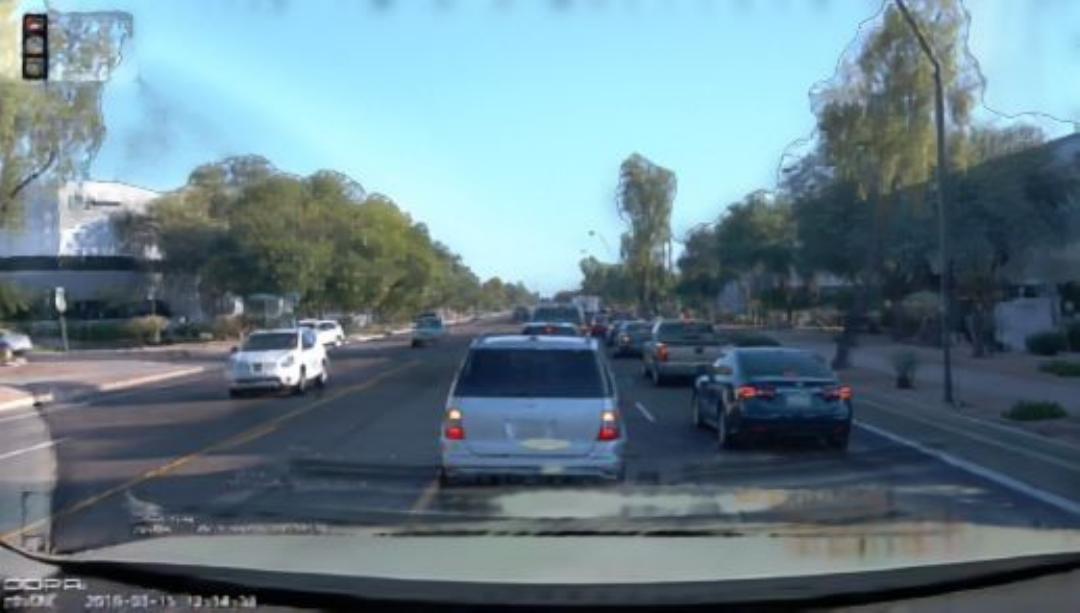} & \includegraphics[width=\sablw]{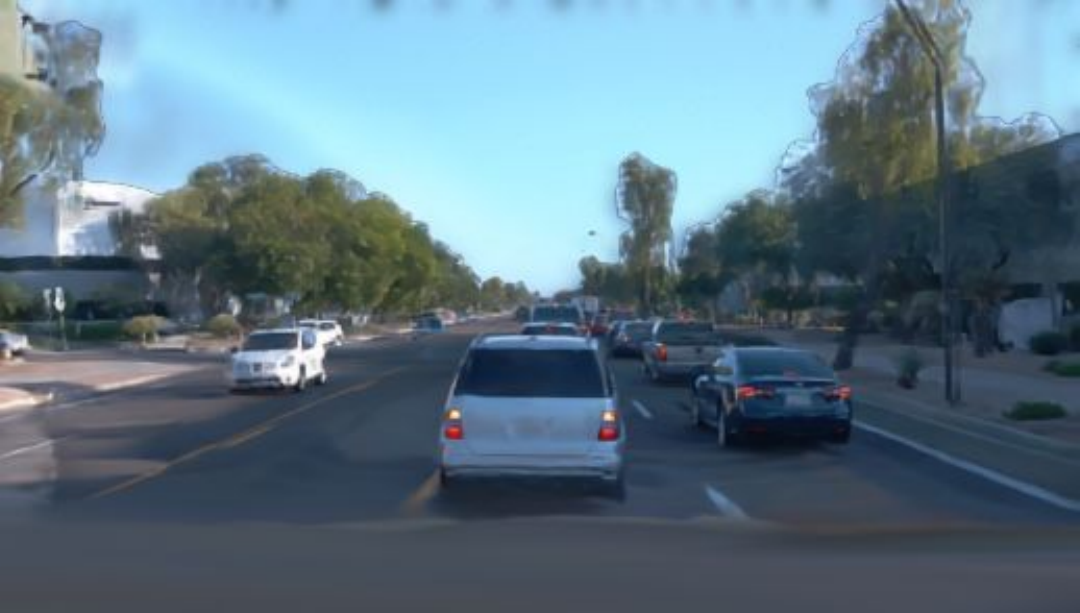} & \includegraphics[width=\sablw]{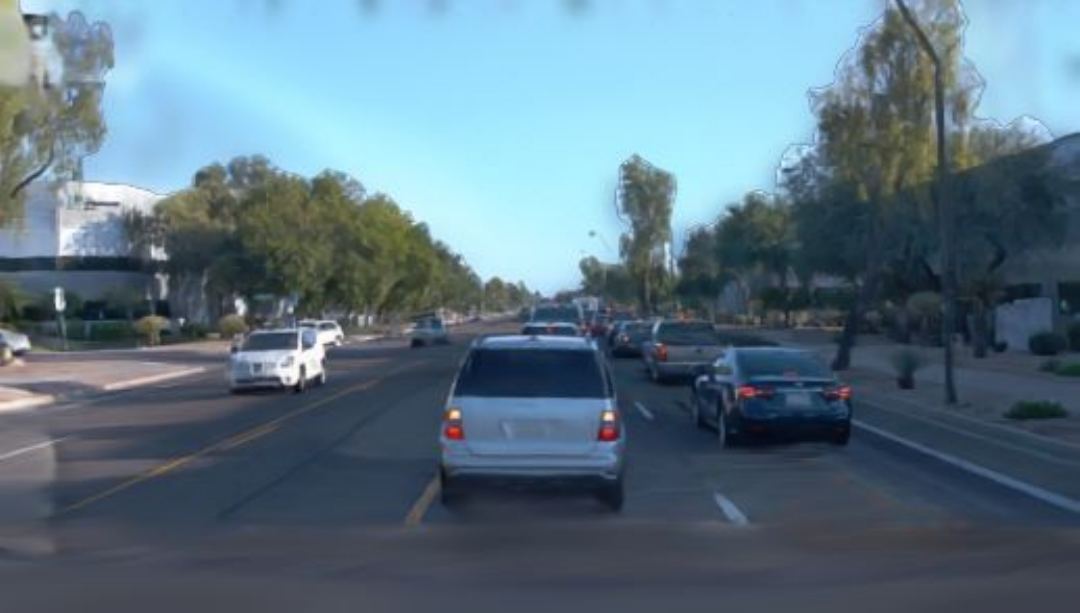} & \includegraphics[width=\sablw]{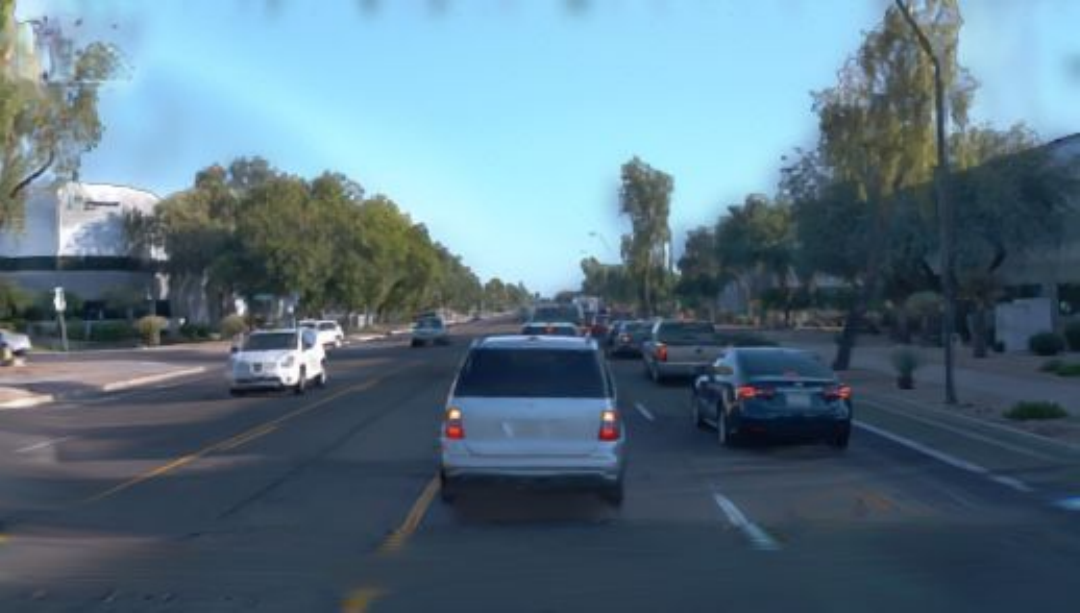} & \includegraphics[width=\sablw]{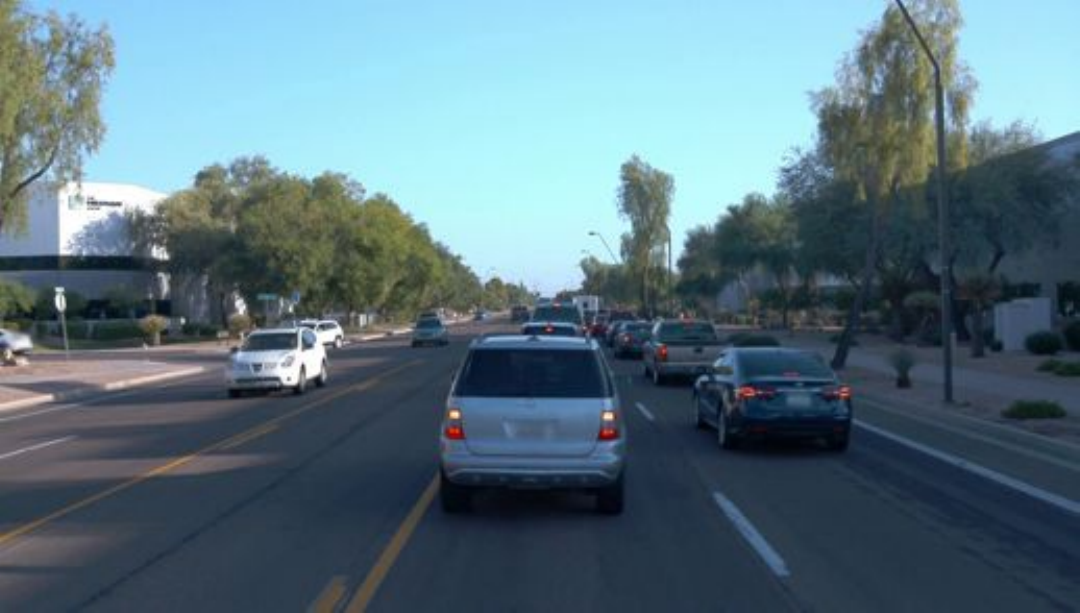} \\
\includegraphics[width=\sablw]{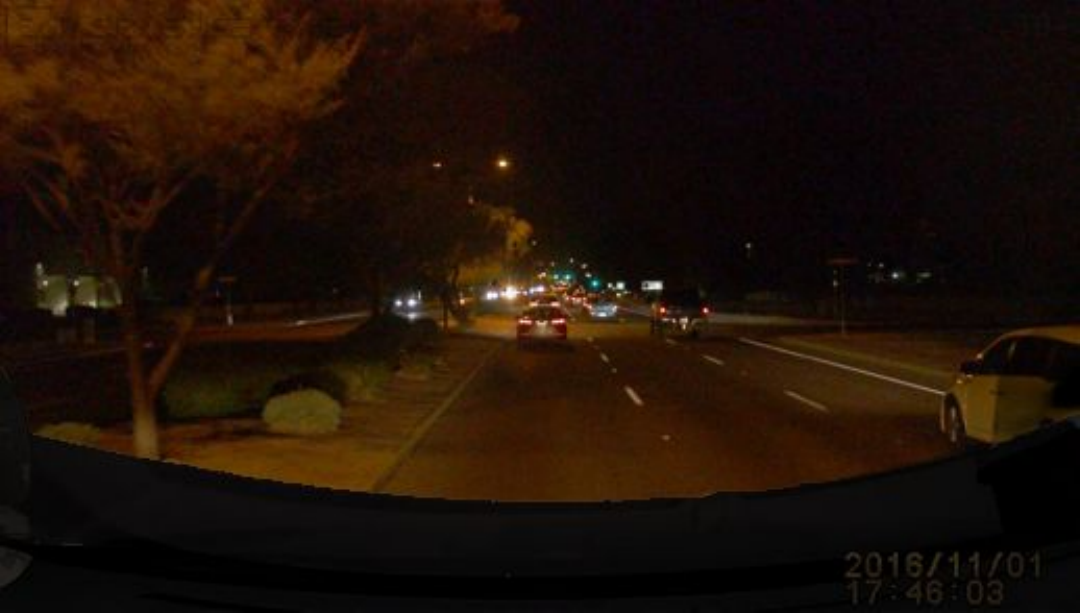} & \includegraphics[width=\sablw]{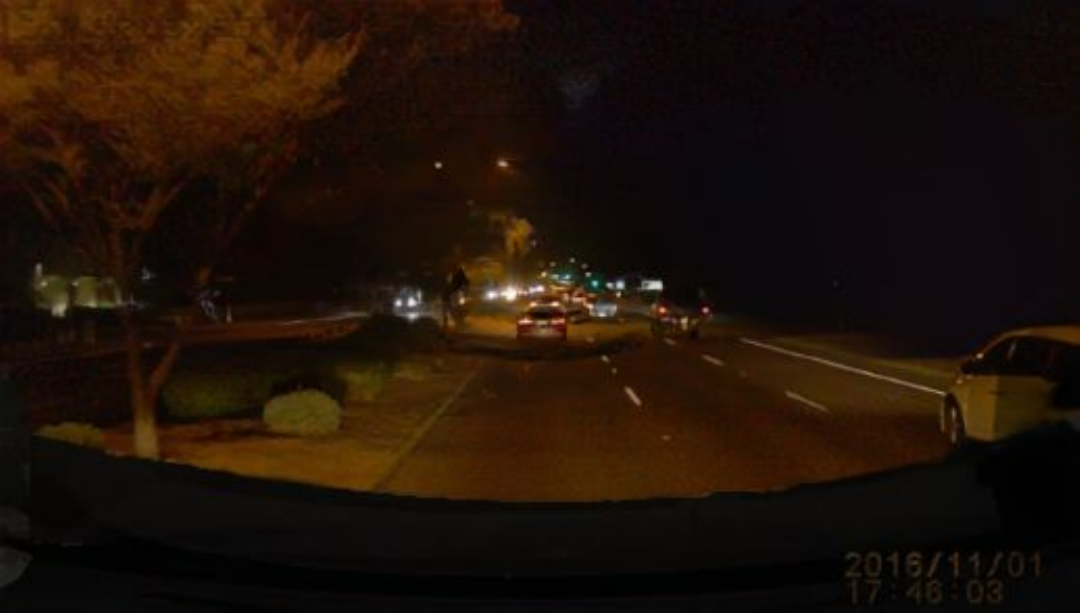} & \includegraphics[width=\sablw]{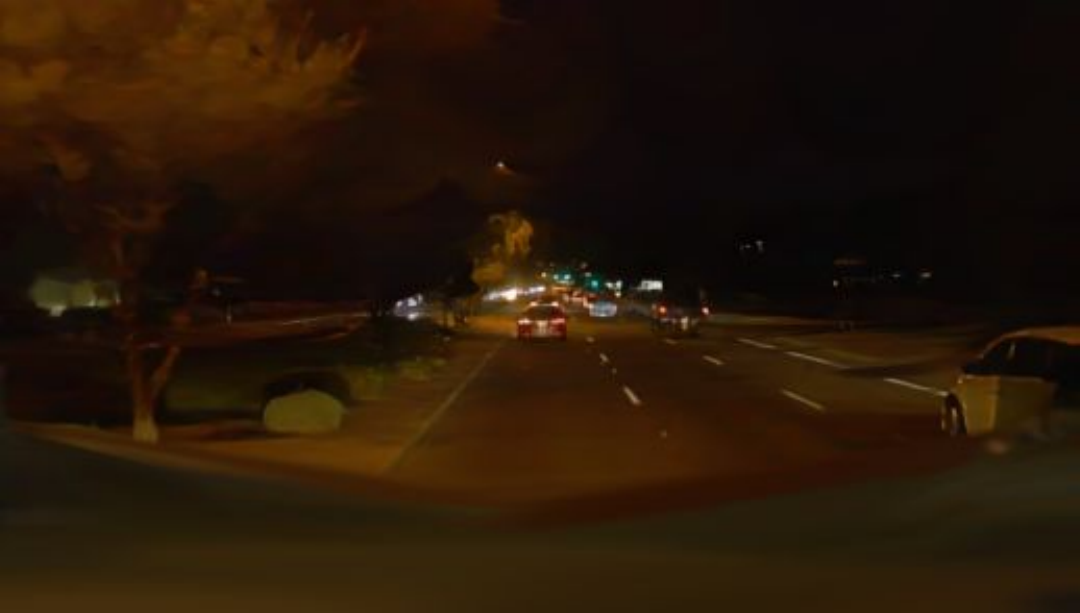} & \includegraphics[width=\sablw]{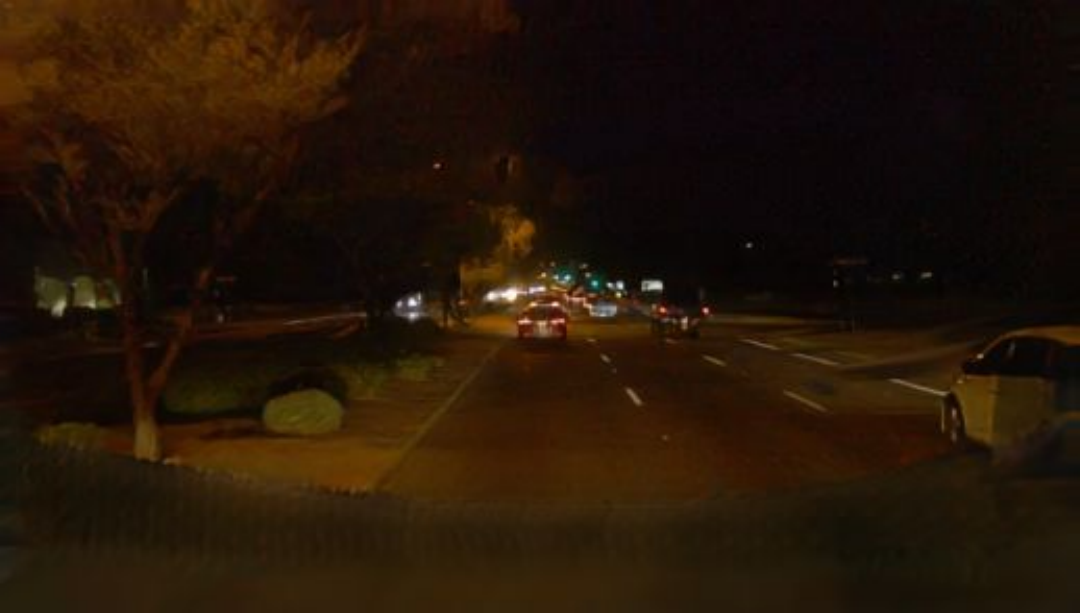} & \includegraphics[width=\sablw]{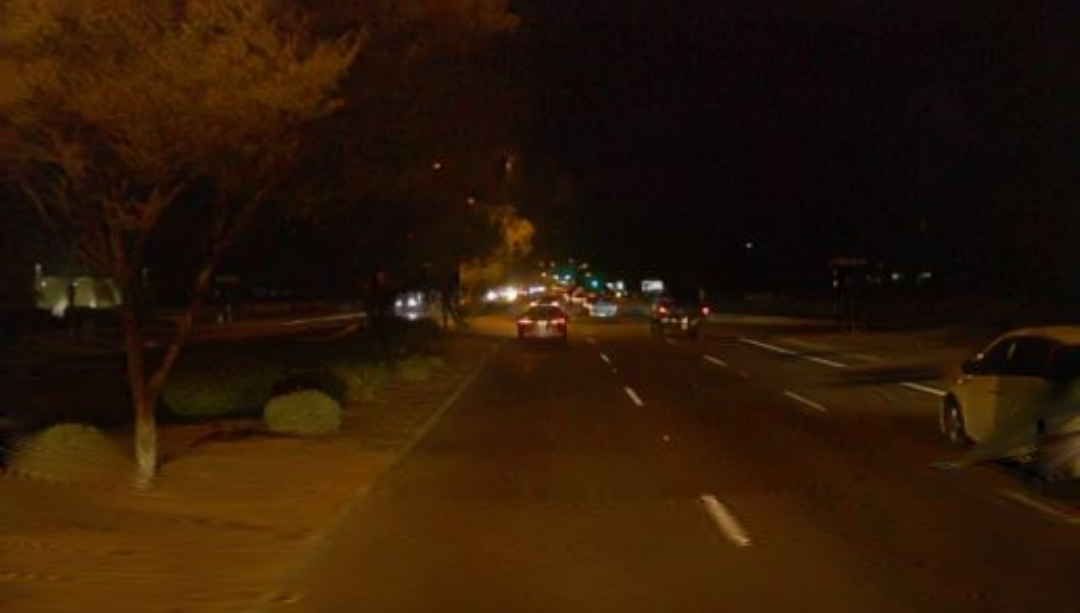} & \includegraphics[width=\sablw]{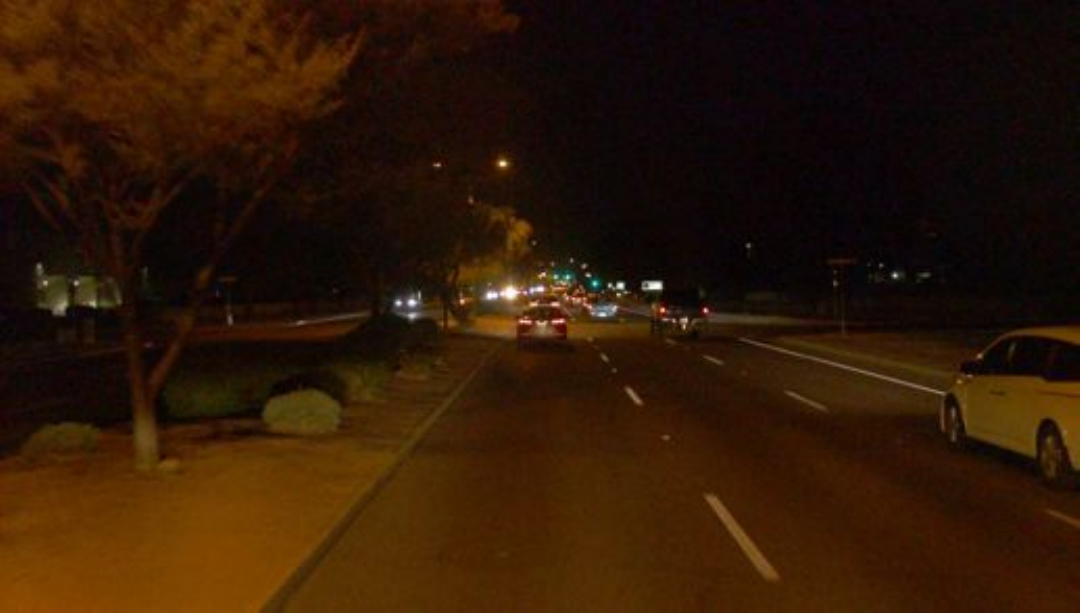} \\
\end{tabular}
\caption{\textbf{Extended visual ablation results.} The three columns from Baseline + \dataset to \method correspond to the model components in the ablation table (\cref{tab:ablation}). The first two rows are the cases of the visual ablation figure (\cref{fig:ablation}).}
\label{fig:supp_ablation}
\end{figure*}
\paragraph{Visual Ablation.} \Cref{fig:supp_ablation} shows the visual results of the ablation on model components in \cref{sec:ablation}, with the released DGGT and the ground truth as two more columns and with two more cases. The released DGGT reconstructs the occluders as part of the scene. As the third column of \cref{fig:supp_ablation} shows, the baseline only outputs a blurry color blob in the unobserved region, and the blob also covers content that is visible in the input. For example, in the first row, the bottom of the truck on the left is not occluded in the input, but it is covered by the gray blob. With amodal geometry recovery, the content covered by the blob reappears. With observed appearance reconstruction and generative completion, the content of the unobserved region changes from a blurry blob to sharp and plausible content.

\begin{table}[!htbp]
\caption{\textbf{Ablation of observability settings.} Results show that observability propagation improves overall performance.}
\label{tab:supp_obs}
\centering
\small
\setlength{\tabcolsep}{0pt}
\begin{tabular*}{\linewidth}{@{\extracolsep{\fill}}l ccc ccc@{}}
\toprule
\multirow{2}{*}{Setting} & \multicolumn{3}{c}{Observed region $\obs$} & \multicolumn{3}{c}{Unobserved region $\unobs$} \\
\cmidrule(r{2pt}){2-4}\cmidrule(l{2pt}){5-7}
 & PSNR$\uparrow$ & SSIM$\uparrow$ & LPIPS$\downarrow$ & PSNR$\uparrow$ & LPIPS$\downarrow$ & DISTS$\downarrow$ \\
\midrule
Full-frame supervision & 22.46 & 0.687 & 0.138 & \underline{22.39} & \underline{0.339} & \underline{0.273} \\
Segment.\ mask as observ. & \underline{22.63} & \textbf{0.700} & \textbf{0.128} & 21.36 & 0.368 & 0.291 \\
\textbf{With observ.\ propagation (\method)} & \textbf{22.65} & \underline{0.699} & \underline{0.129} & \textbf{22.90} & \textbf{0.318} & \textbf{0.267} \\
\bottomrule
\end{tabular*}
\end{table}

\begin{table*}[!htbp]
\caption{\textbf{Comparison with inpaint-then-reconstruct baselines} on the Waymo test split of \dataset. The baselines inpaint the four input frames with LaMa or FLUX.1 Fill and reconstruct the scene with DGGT.}
\label{tab:supp_cascade}
\centering
\small
\setlength{\tabcolsep}{3pt}
\begin{adjustbox}{max width=\textwidth}
\begin{tabular}{@{}lccc ccc ccc cc@{}}
\toprule
\multirow{2}{*}{Method} & \multicolumn{3}{c}{Full frame} & \multicolumn{3}{c}{Observed region $\obs$} & \multicolumn{3}{c}{Unobserved region $\unobs$} & \multicolumn{2}{c}{Depth} \\
\cmidrule{2-4}\cmidrule{5-7}\cmidrule{8-10}\cmidrule{11-12}
 & PSNR$\uparrow$ & SSIM$\uparrow$ & LPIPS$\downarrow$ & PSNR$\uparrow$ & SSIM$\uparrow$ & LPIPS$\downarrow$ & PSNR$\uparrow$ & LPIPS$\downarrow$ & DISTS$\downarrow$ & AbsRel$\downarrow$ & D-RMSE$\downarrow$ \\
\midrule
DGGT~\citep{chen2026dggt} & 18.52 & 0.594 & 0.275 & 20.05 & 0.643 & 0.190 & 13.63 & 0.621 & 0.359 & 0.177 & 5.63 \\
LaMa~\citep{suvorov2022resolution} + DGGT & \underline{20.98} & \underline{0.659} & \underline{0.210} & \underline{21.39} & \underline{0.676} & \underline{0.160} & \underline{20.21} & \underline{0.355} & \underline{0.269} & \textbf{0.109} & \underline{4.86} \\
FLUX.1 Fill~\citep{flux2024} + DGGT & 19.74 & 0.623 & 0.239 & 20.86 & 0.661 & 0.172 & 16.06 & 0.497 & 0.301 & 0.140 & 5.05 \\
\midrule
\method & \textbf{22.46} & \textbf{0.681} & \textbf{0.172} & \textbf{22.65} & \textbf{0.699} & \textbf{0.129} & \textbf{22.90} & \textbf{0.318} & \textbf{0.267} & \underline{0.114} & \textbf{4.83} \\
\bottomrule
\end{tabular}
\end{adjustbox}
\end{table*}

\begin{table*}[!htbp]
\caption{\textbf{Zero-shot results by region.} Metrics on the observed region $\obs$ and the unobserved region $\unobs$ of nuScenes and Argoverse2. The full-frame metrics are given in \cref{tab:zeroshot}.}
\label{tab:supp_zeroshot}
\centering
\small
\setlength{\tabcolsep}{3pt}
\begin{adjustbox}{max width=\textwidth}
\begin{tabular}{@{}l ccc ccc ccc ccc@{}}
\toprule
\multirow{3}{*}{Method} & \multicolumn{6}{c}{nuScenes} & \multicolumn{6}{c}{Argoverse2} \\
\cmidrule{2-7}\cmidrule{8-13}
 & \multicolumn{3}{c}{Observed region $\obs$} & \multicolumn{3}{c}{Unobserved region $\unobs$} & \multicolumn{3}{c}{Observed region $\obs$} & \multicolumn{3}{c}{Unobserved region $\unobs$} \\
\cmidrule{2-4}\cmidrule{5-7}\cmidrule{8-10}\cmidrule{11-13}
 & PSNR$\uparrow$ & SSIM$\uparrow$ & LPIPS$\downarrow$ & PSNR$\uparrow$ & LPIPS$\downarrow$ & DISTS$\downarrow$ & PSNR$\uparrow$ & SSIM$\uparrow$ & LPIPS$\downarrow$ & PSNR$\uparrow$ & LPIPS$\downarrow$ & DISTS$\downarrow$ \\
\midrule
DGGT~\citep{chen2026dggt} & 18.62 & 0.630 & \underline{0.241} & 12.38 & 0.644 & 0.369 & 18.23 & 0.621 & \underline{0.213} & 11.39 & 0.658 & 0.371 \\
STORM~\citep{yang2025storm} & \underline{19.96} & \underline{0.643} & 0.335 & 14.22 & 0.643 & 0.341 & \underline{19.18} & \underline{0.624} & 0.354 & 13.88 & 0.631 & 0.335 \\
Depth Anything 3~\citep{lin2025depth} & 18.98 & 0.527 & 0.275 & \underline{16.33} & \underline{0.547} & \underline{0.320} & 18.35 & 0.503 & 0.269 & 15.51 & \underline{0.556} & \underline{0.331} \\
Instant NuRec~\citep{huang2026instant} & 18.48 & 0.567 & 0.328 & 15.77 & 0.570 & 0.336 & 16.41 & 0.493 & 0.471 & \underline{15.96} & 0.577 & 0.346 \\
\midrule
\method & \textbf{20.31} & \textbf{0.694} & \textbf{0.162} & \textbf{19.39} & \textbf{0.394} & \textbf{0.286} & \textbf{20.80} & \textbf{0.673} & \textbf{0.148} & \textbf{19.43} & \textbf{0.362} & \textbf{0.281} \\
\bottomrule
\end{tabular}
\end{adjustbox}
\end{table*}

\newlength{\zsw}\setlength{\zsw}{0.1365\textwidth}%
\newlength{\zsh}\setlength{\zsh}{0.5676\zsw}%
\newcommand{\zsvd}{{\color{gray}\vbox to \dimexpr\zsh+\arraystretch\dp\strutbox\relax{\leaders\vbox to 6pt{\hrule width 0.4pt height 3pt\vfill}\vfill}}}%
\newcommand{\zssep}{\llap{\raisebox{-\arraystretch\dp\strutbox}[0pt][0pt]{\zsvd}\hspace{0.8pt}}}%
\newcommand{\zshd}[1]{{\color{gray}\hbox to #1{\leaders\hbox to 6pt{\vrule height 0.2pt depth 0.2pt width 3pt\hss}\hfill}}}%
\newcommand{\zsside}[2]{\raisebox{\dimexpr(\depth-\height)/2-0.5676\zsw*(#1-2)/2-0.9pt*(#1-1)\relax}[0pt][0pt]{\rotatebox[origin=c]{90}{\scriptsize\vphantom{dy}#2}}}
\begin{figure*}[!htbp]
\centering
\setlength{\tabcolsep}{1pt}
\renewcommand{\arraystretch}{0.5}
\begin{tabular}{@{}c@{\hspace{2pt}}ccccccc@{}}
 & \scriptsize Input & \scriptsize Ground truth & \scriptsize DGGT & \scriptsize STORM & \scriptsize Depth Anything 3 & \scriptsize Instant NuRec & \scriptsize \textbf{\method} \\[2pt]
\zsside{3}{nuScenes} & \includegraphics[width=\zsw]{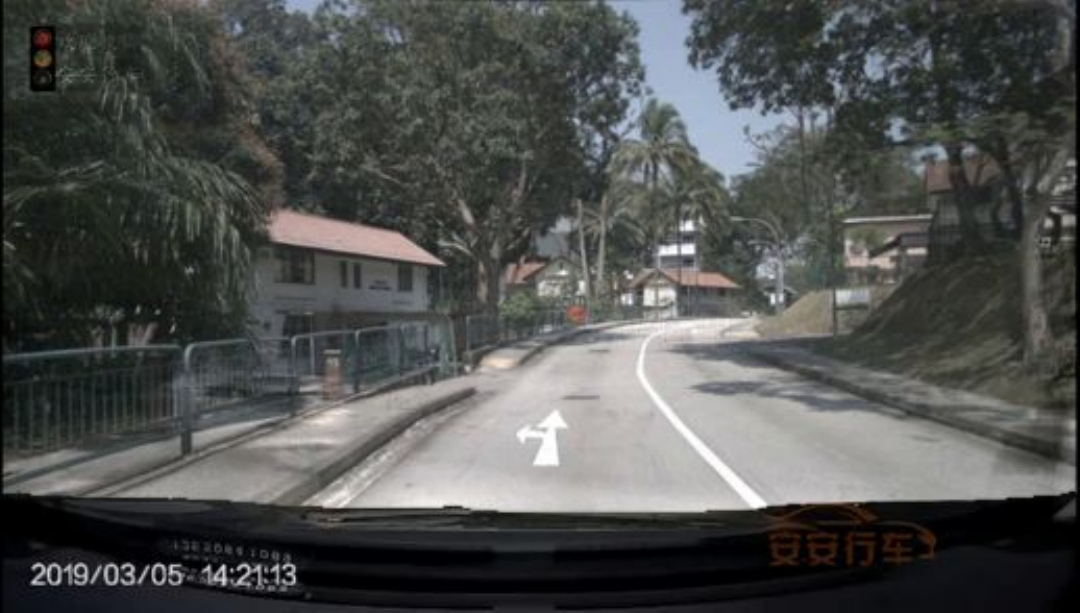} & \zssep\includegraphics[width=\zsw]{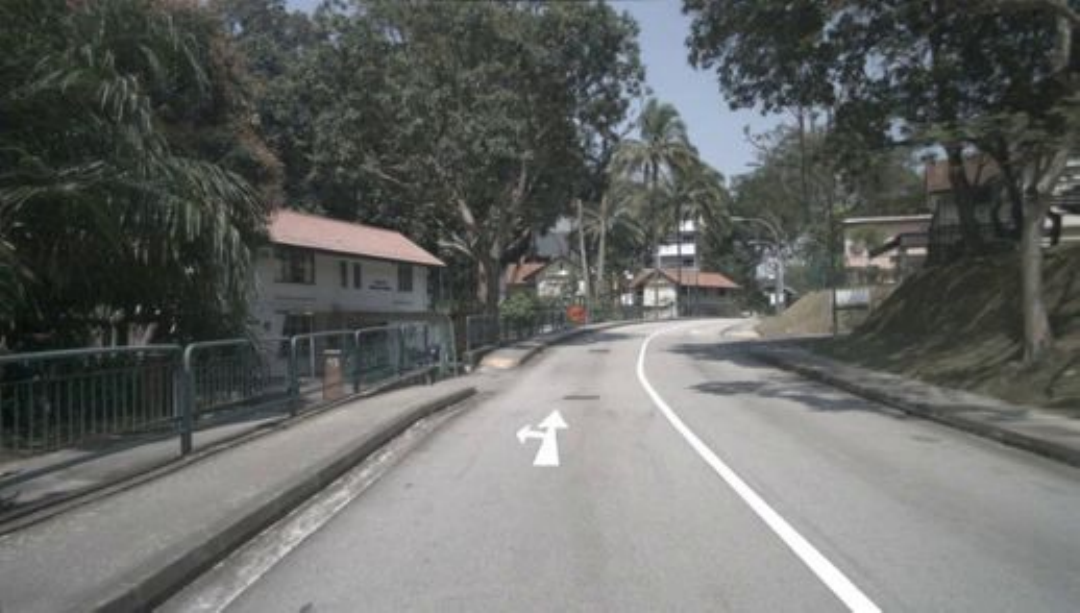} & \zssep\includegraphics[width=\zsw]{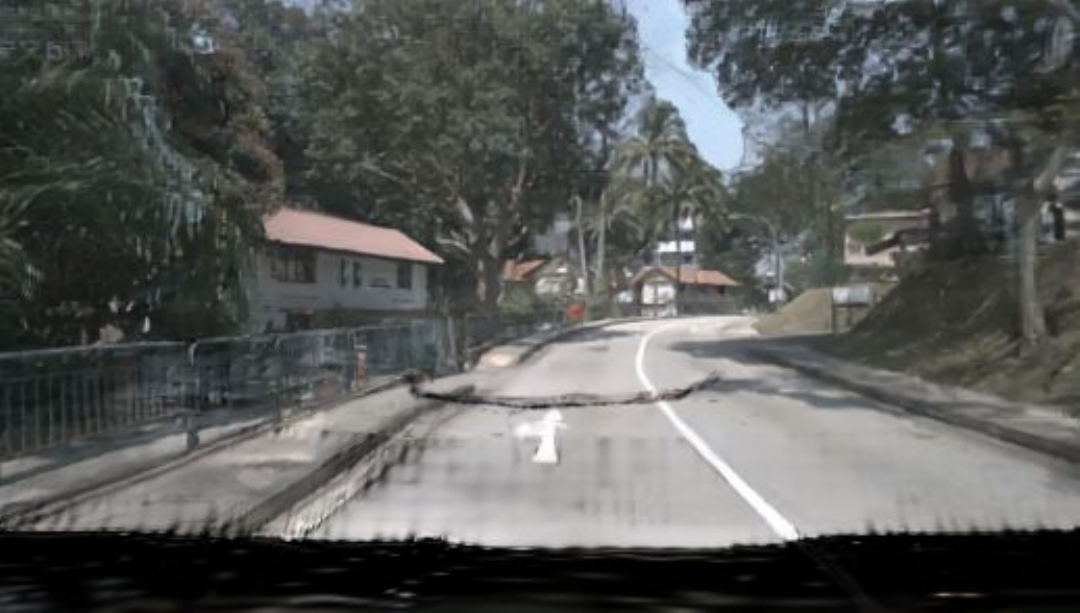} & \zssep\includegraphics[width=\zsw]{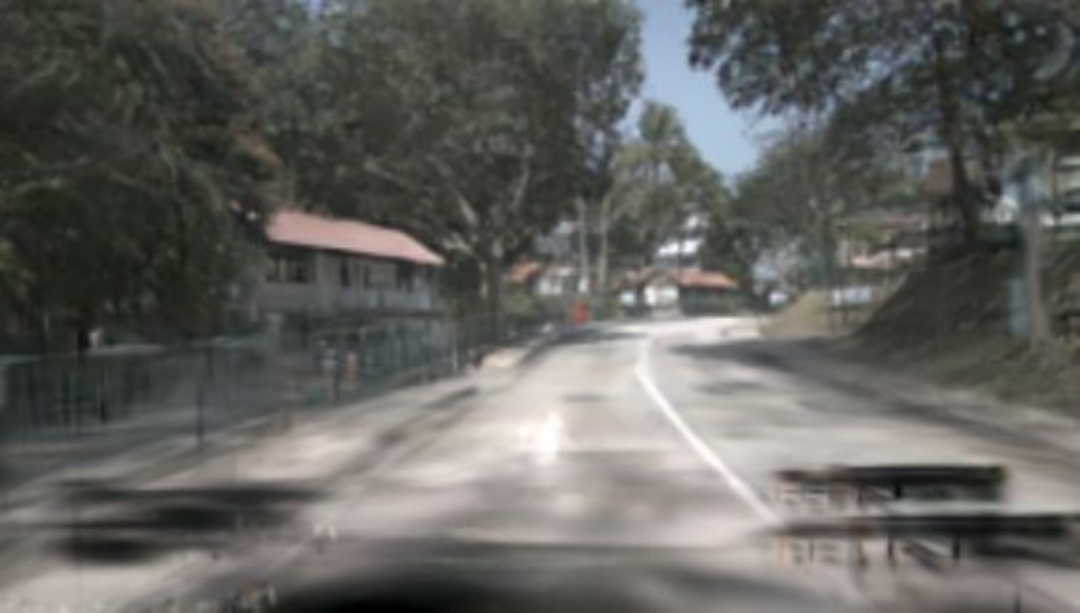} & \zssep\includegraphics[width=\zsw]{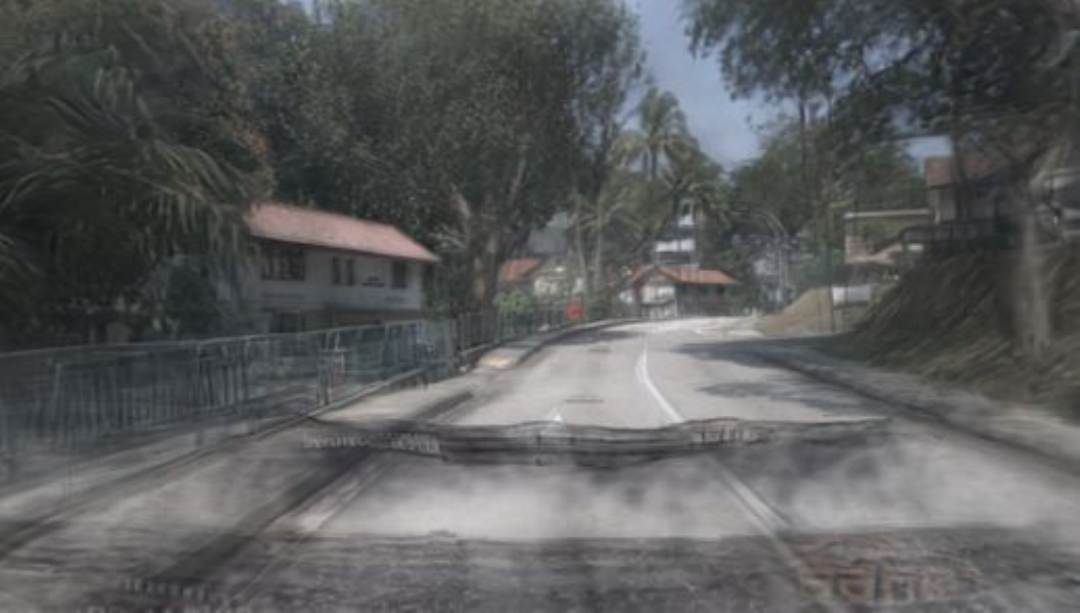} & \zssep\includegraphics[width=\zsw]{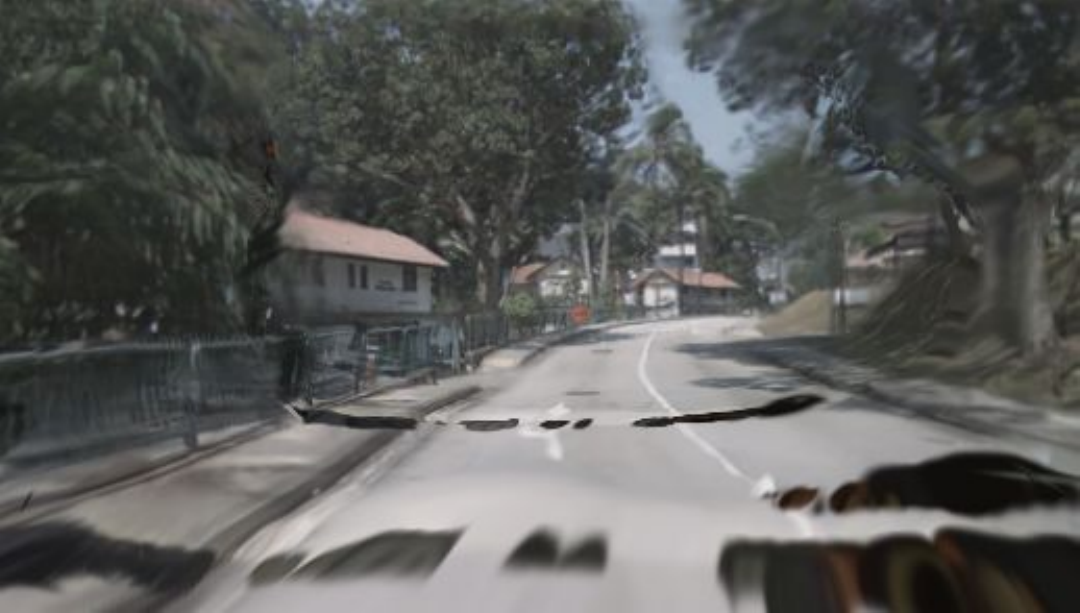} & \zssep\includegraphics[width=\zsw]{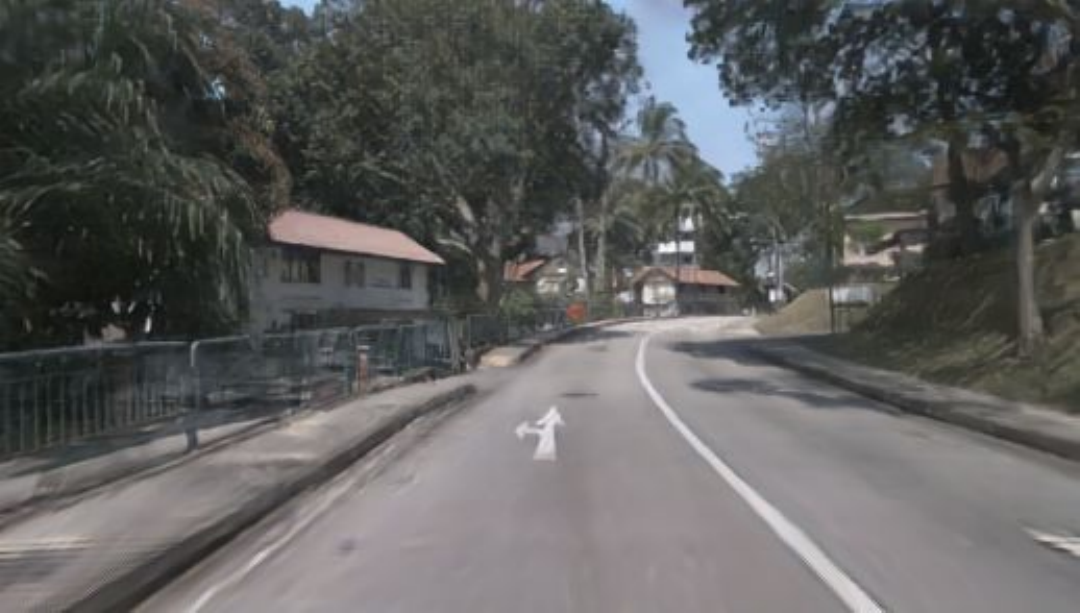} \\
 & \includegraphics[width=\zsw]{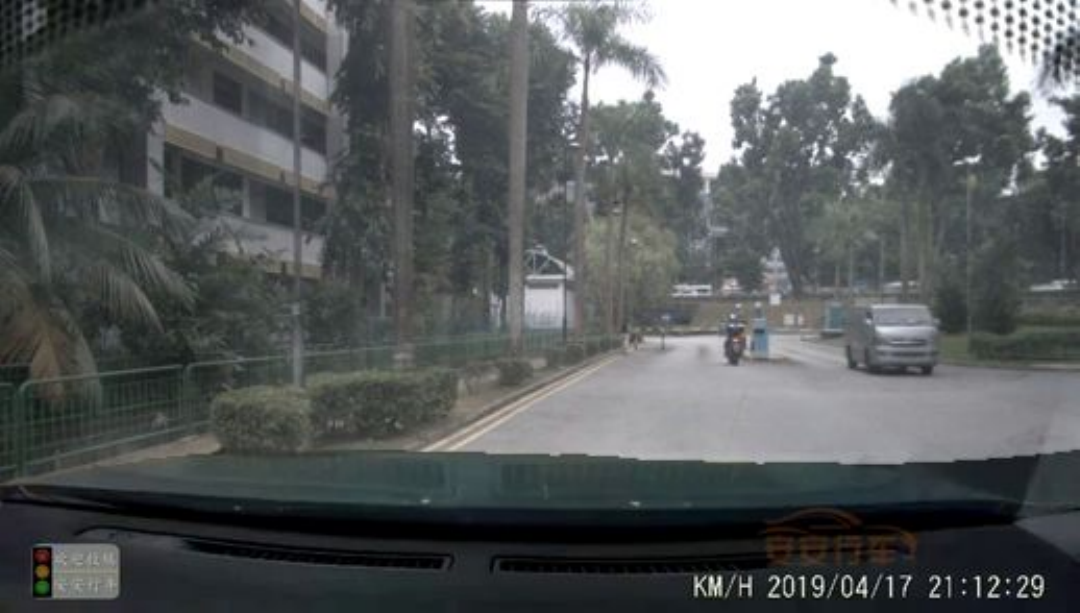} & \zssep\includegraphics[width=\zsw]{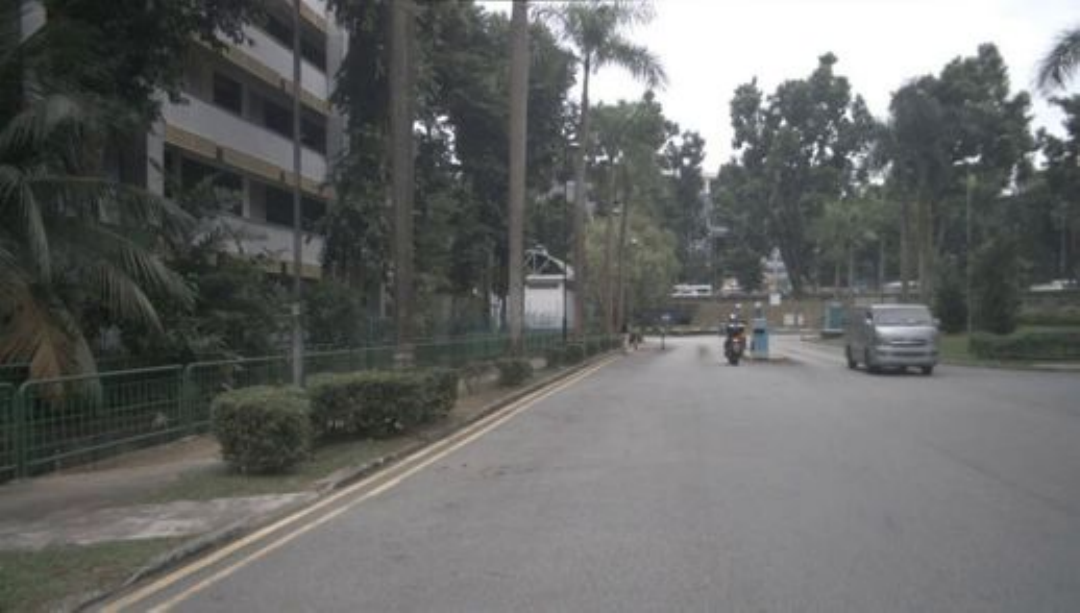} & \zssep\includegraphics[width=\zsw]{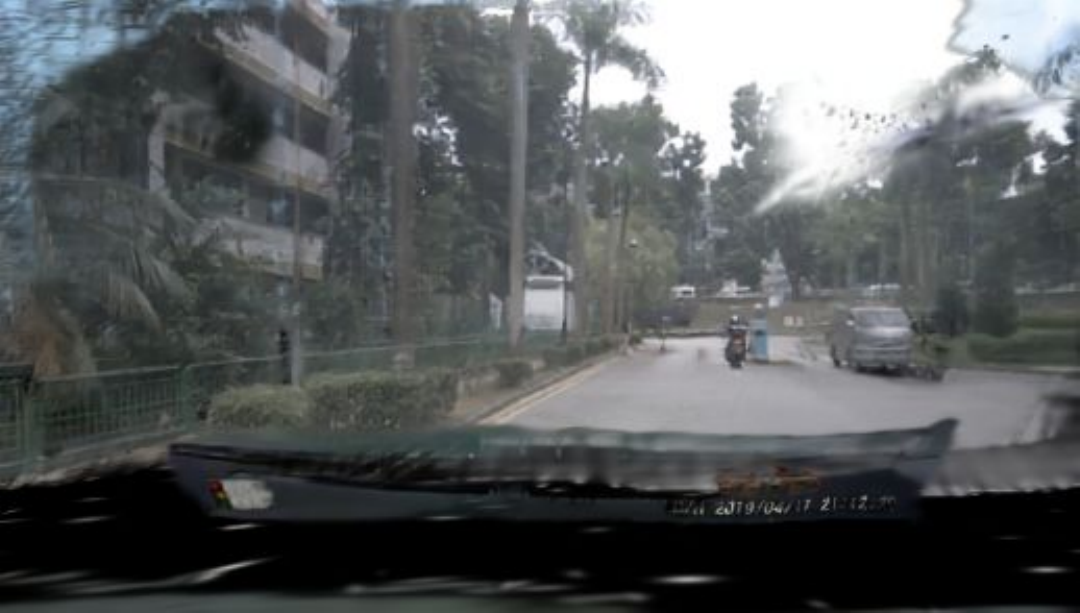} & \zssep\includegraphics[width=\zsw]{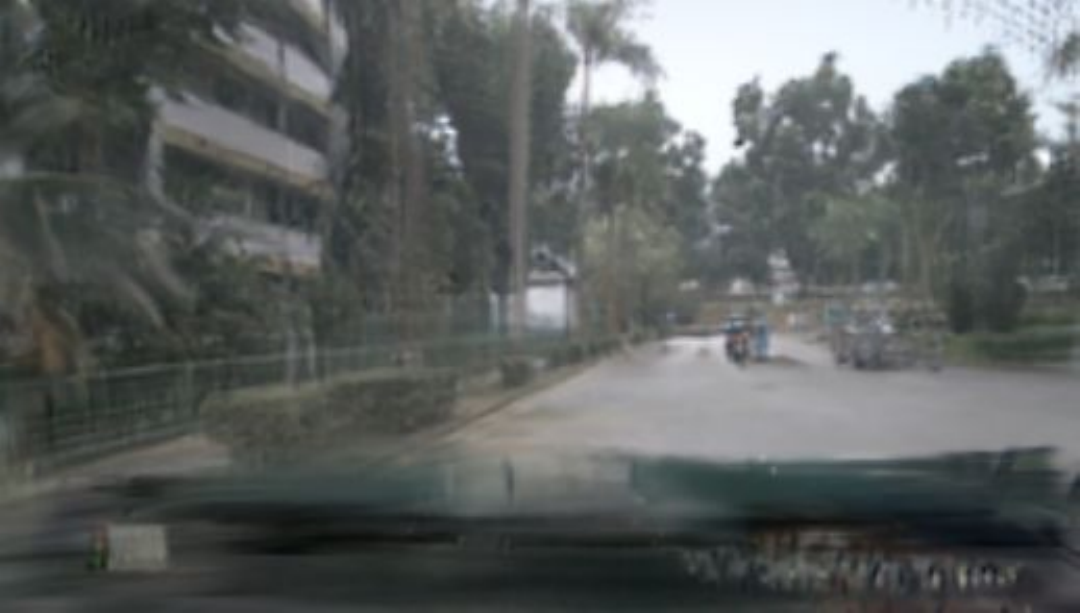} & \zssep\includegraphics[width=\zsw]{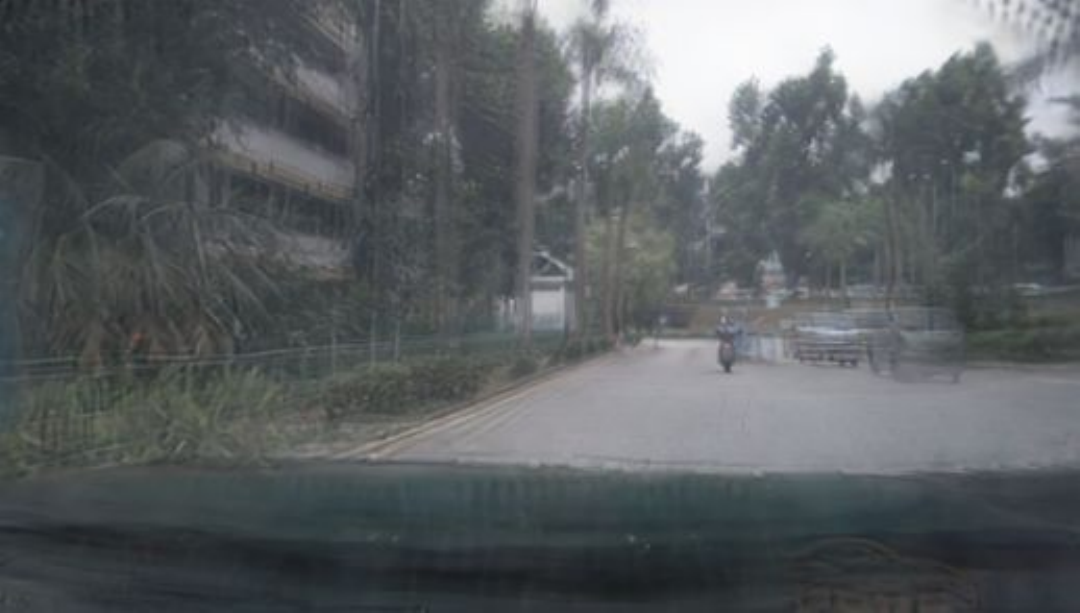} & \zssep\includegraphics[width=\zsw]{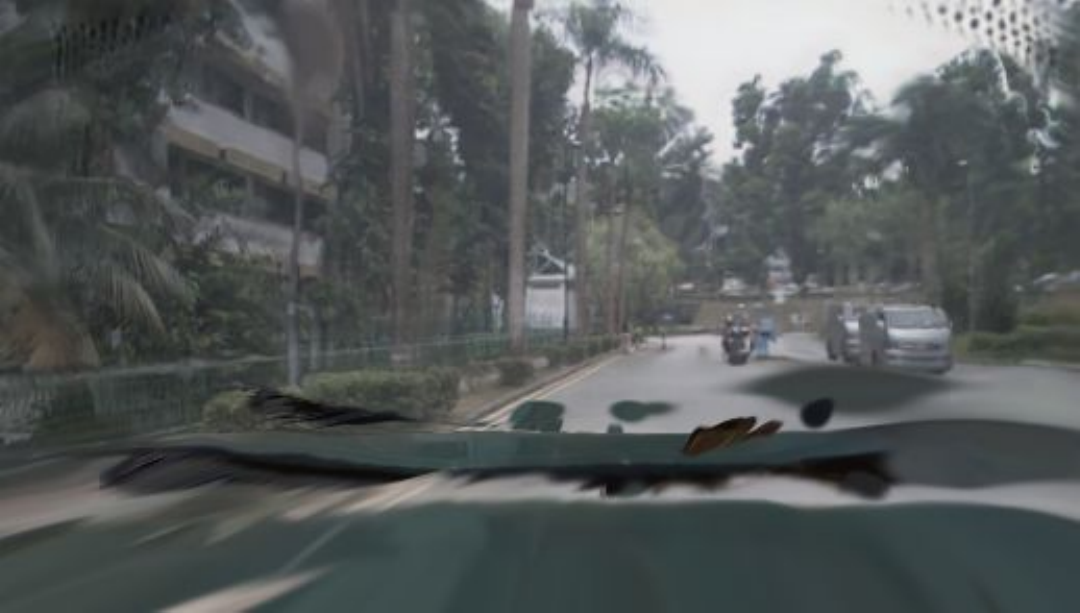} & \zssep\includegraphics[width=\zsw]{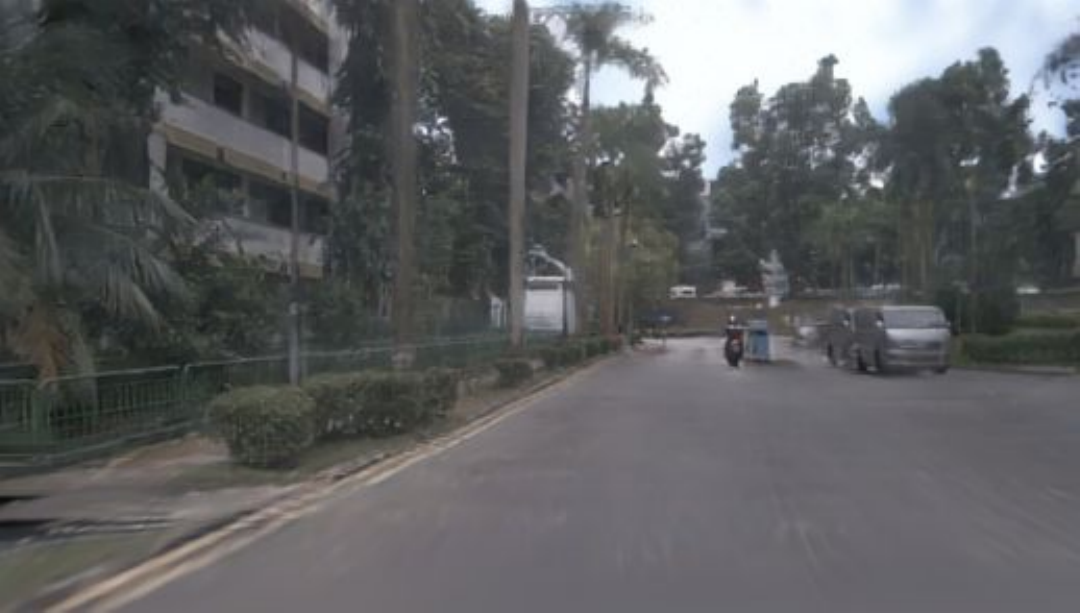} \\
 & \includegraphics[width=\zsw]{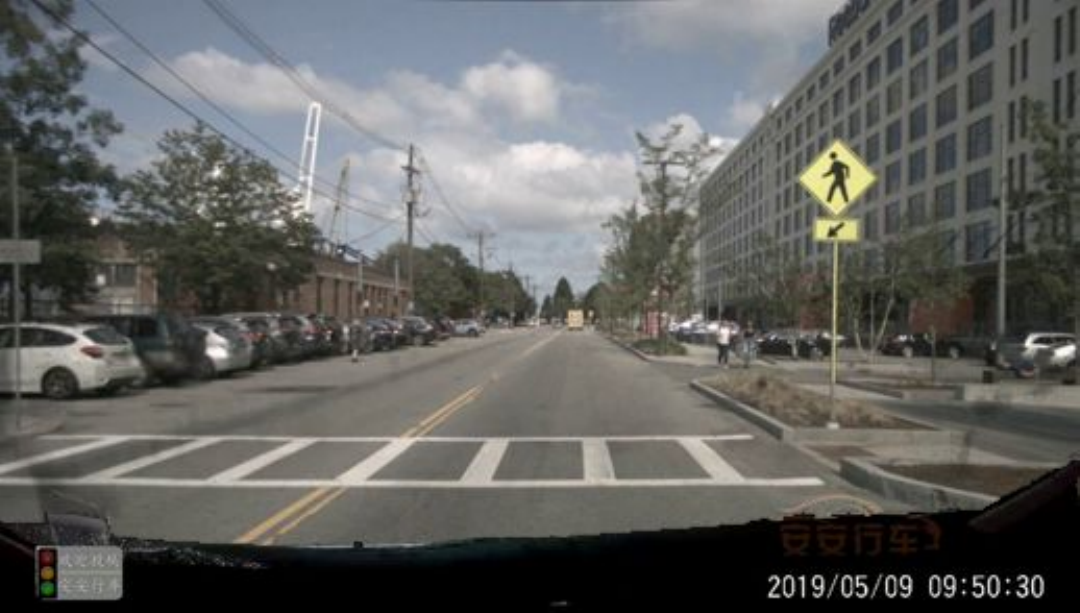} & \zssep\includegraphics[width=\zsw]{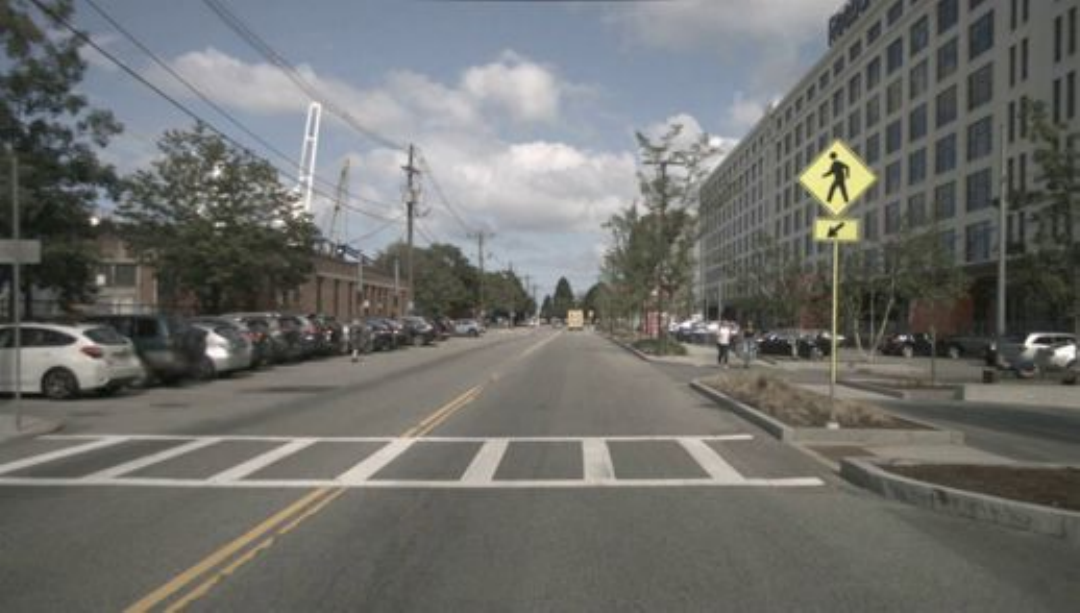} & \zssep\includegraphics[width=\zsw]{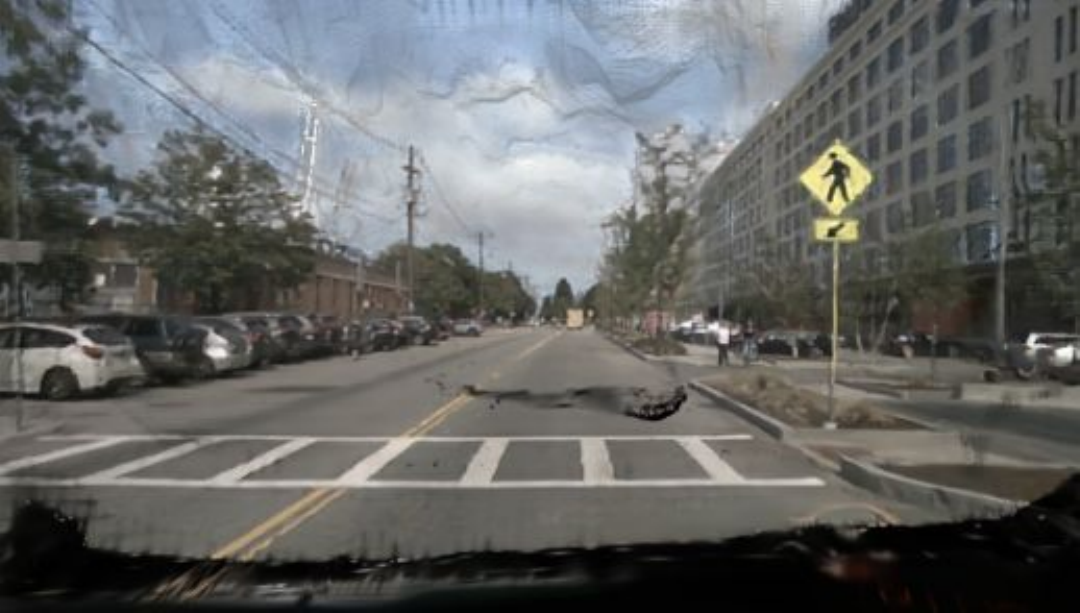} & \zssep\includegraphics[width=\zsw]{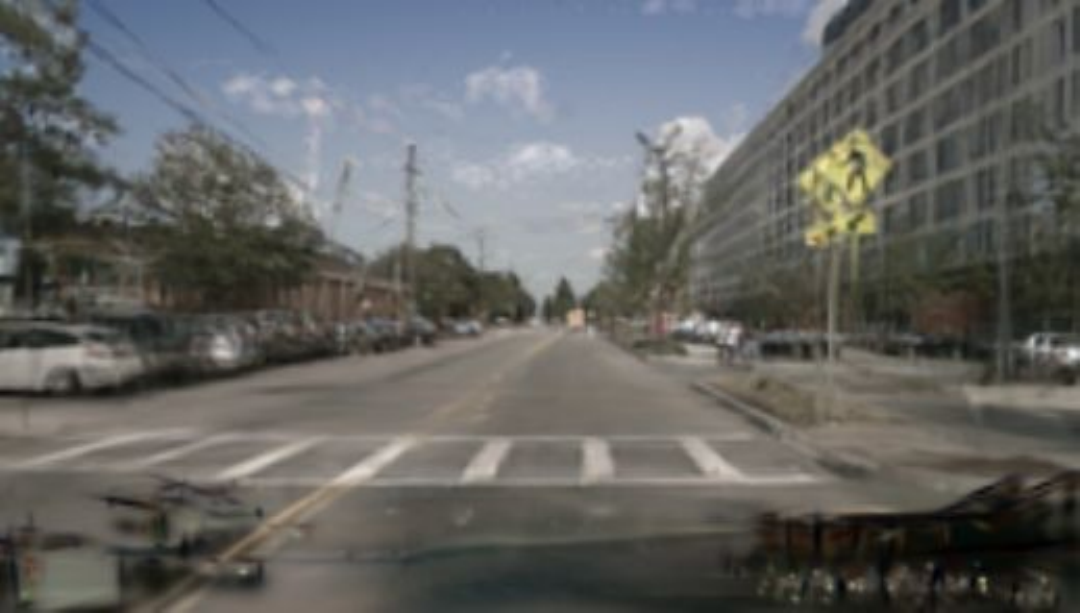} & \zssep\includegraphics[width=\zsw]{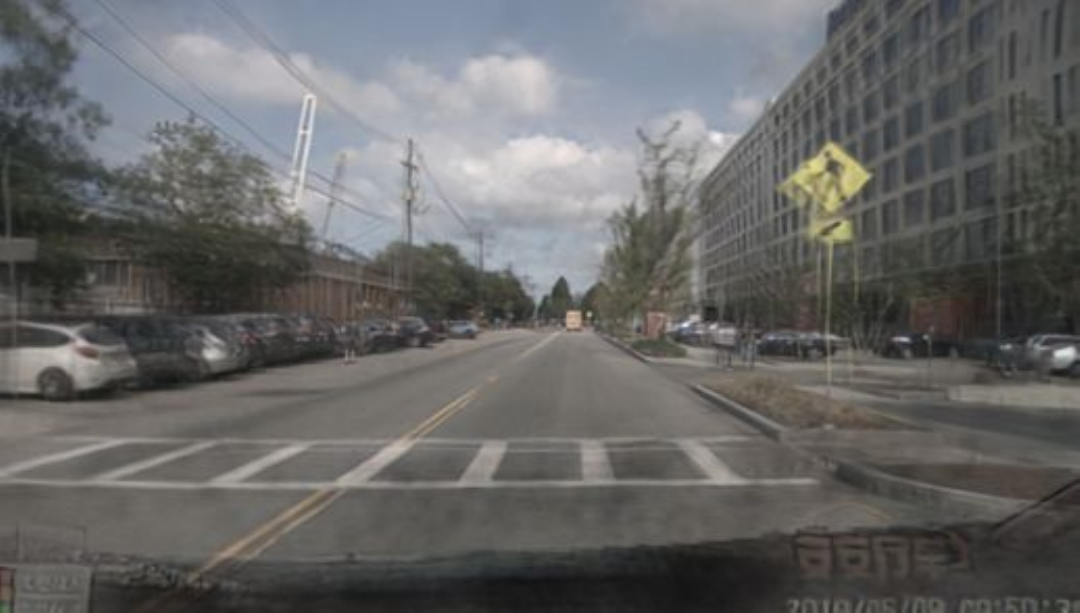} & \zssep\includegraphics[width=\zsw]{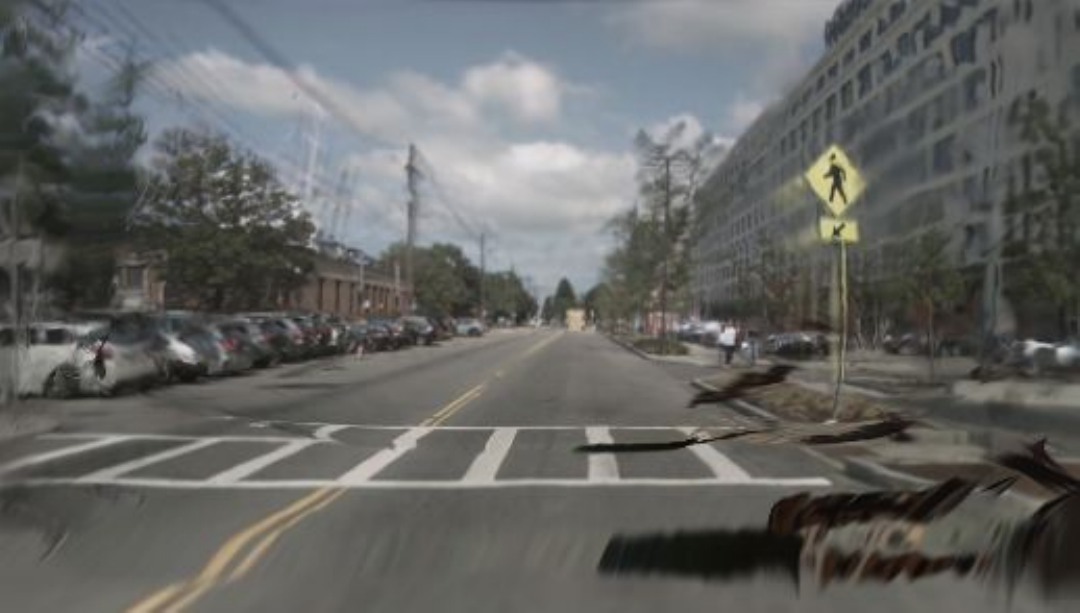} & \zssep\includegraphics[width=\zsw]{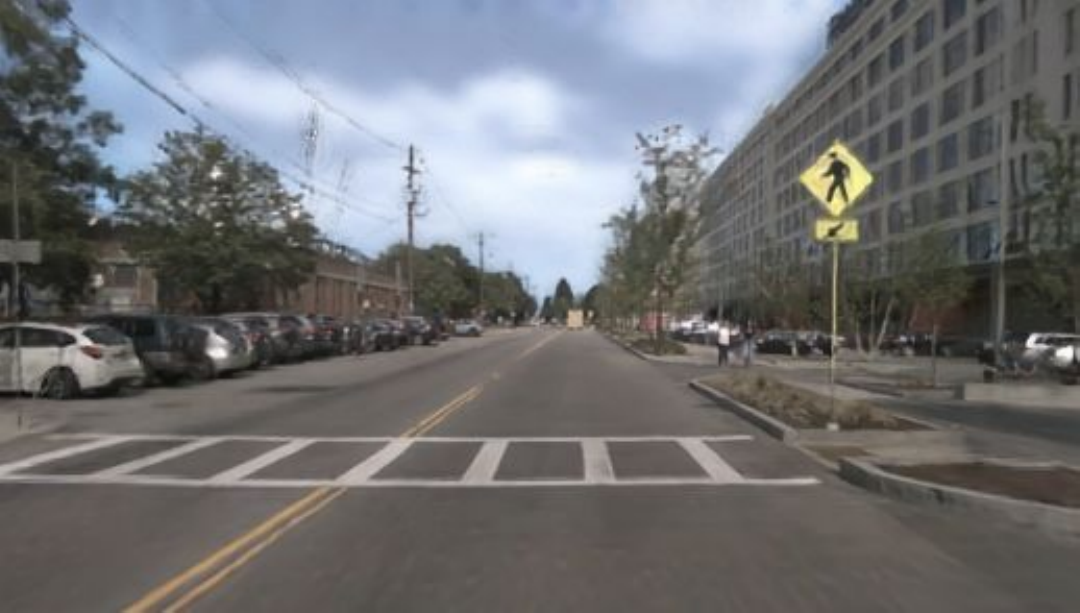} \\
 & \multicolumn{7}{c@{}}{\raisebox{1.3pt}[0pt][0pt]{\zshd{\dimexpr 7\zsw+12pt\relax}}} \\
\zsside{3}{Argoverse2} & \includegraphics[width=\zsw]{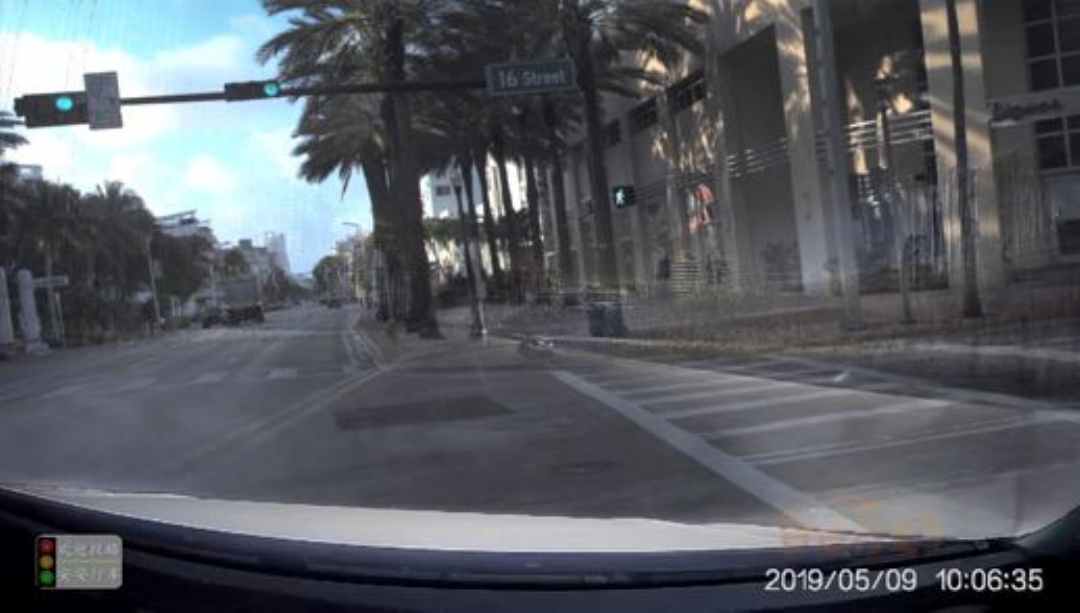} & \zssep\includegraphics[width=\zsw]{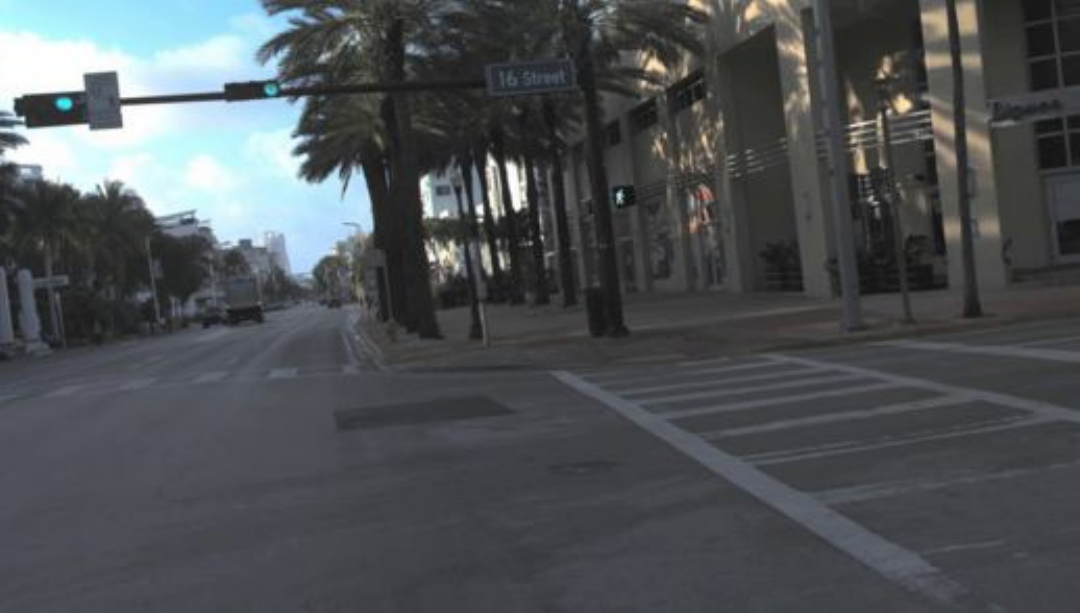} & \zssep\includegraphics[width=\zsw]{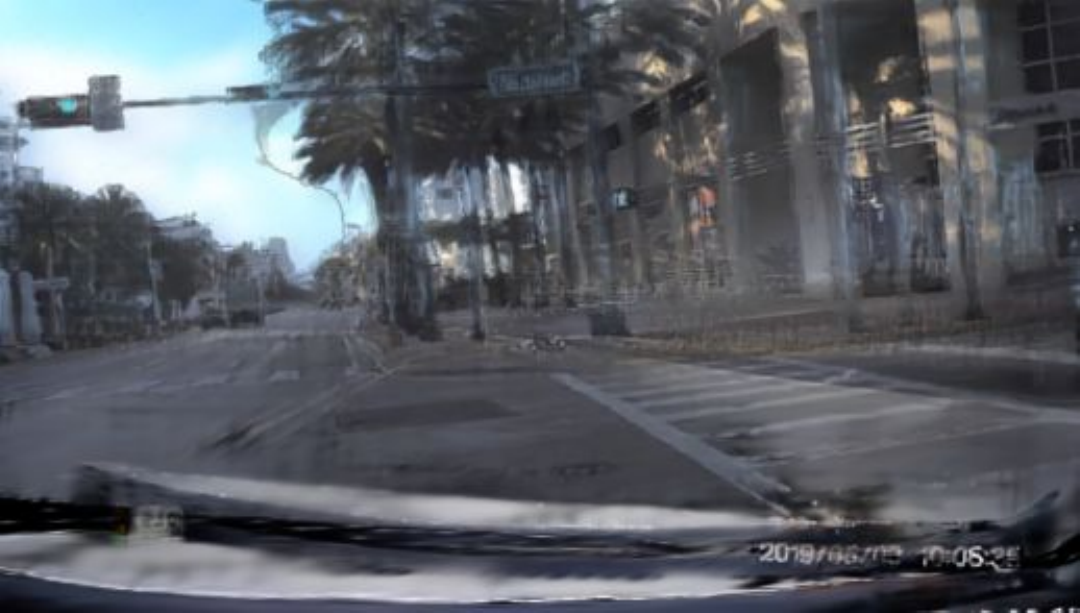} & \zssep\includegraphics[width=\zsw]{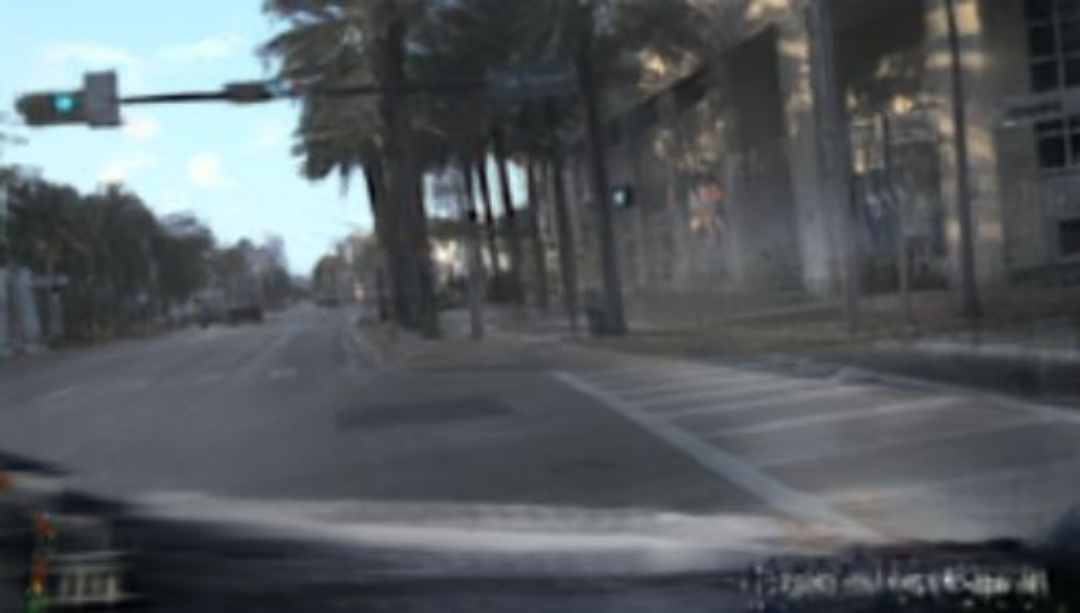} & \zssep\includegraphics[width=\zsw]{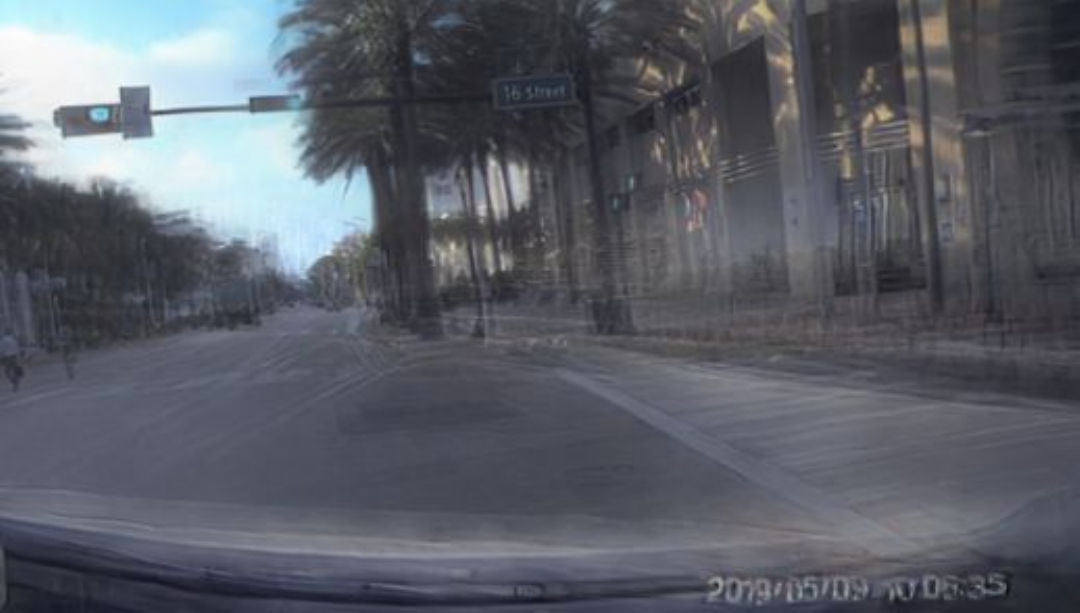} & \zssep\includegraphics[width=\zsw]{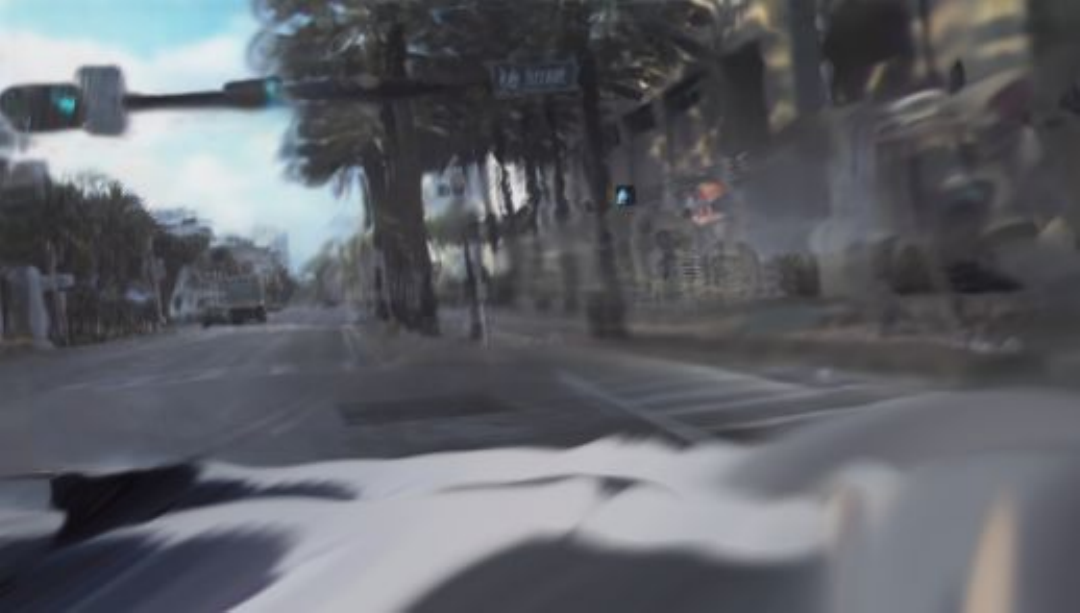} & \zssep\includegraphics[width=\zsw]{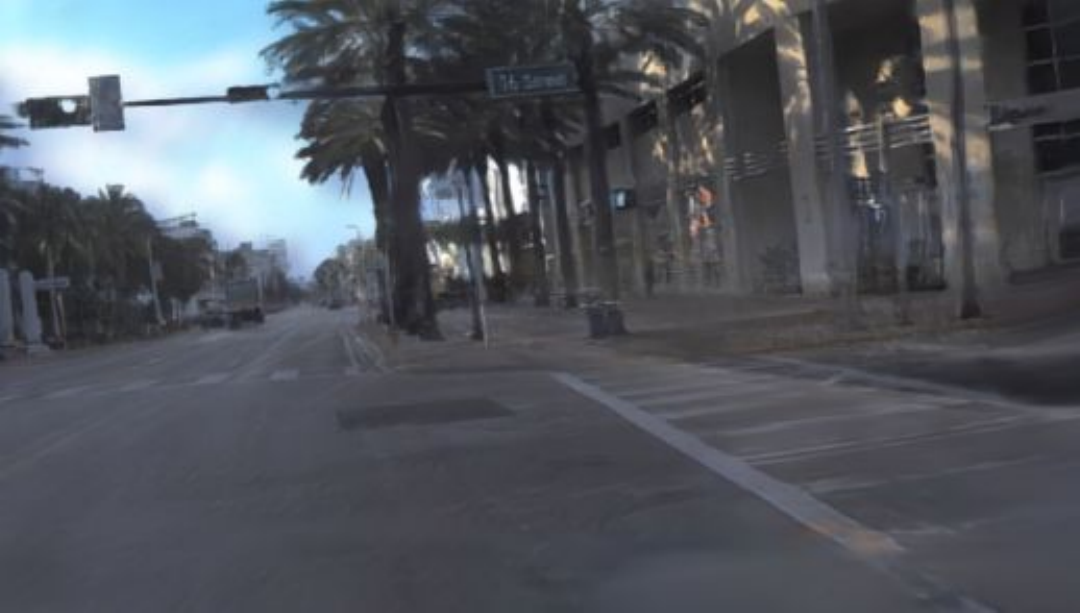} \\
 & \includegraphics[width=\zsw]{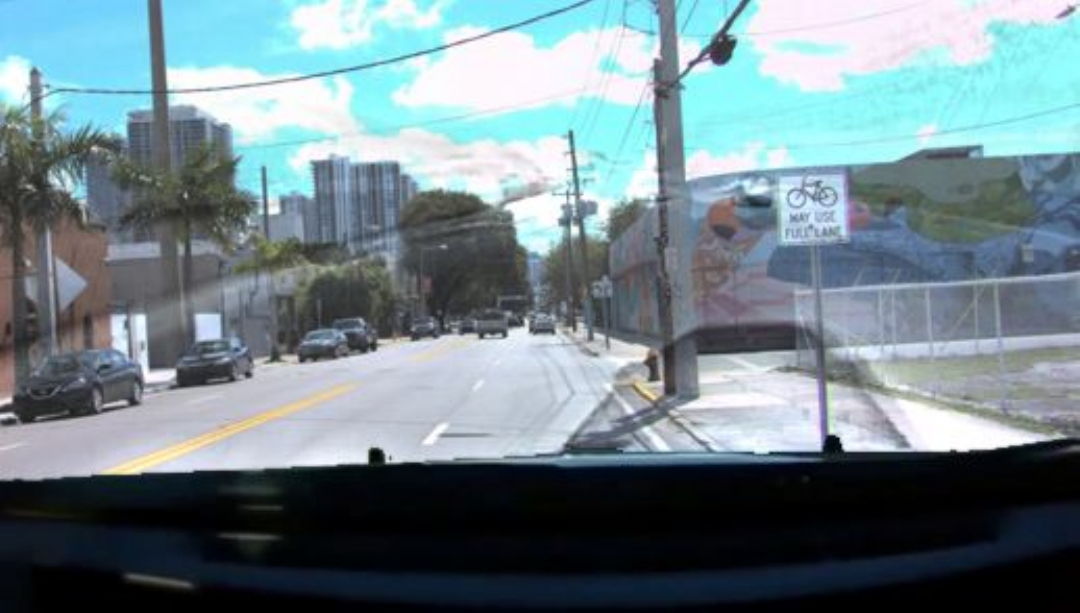} & \zssep\includegraphics[width=\zsw]{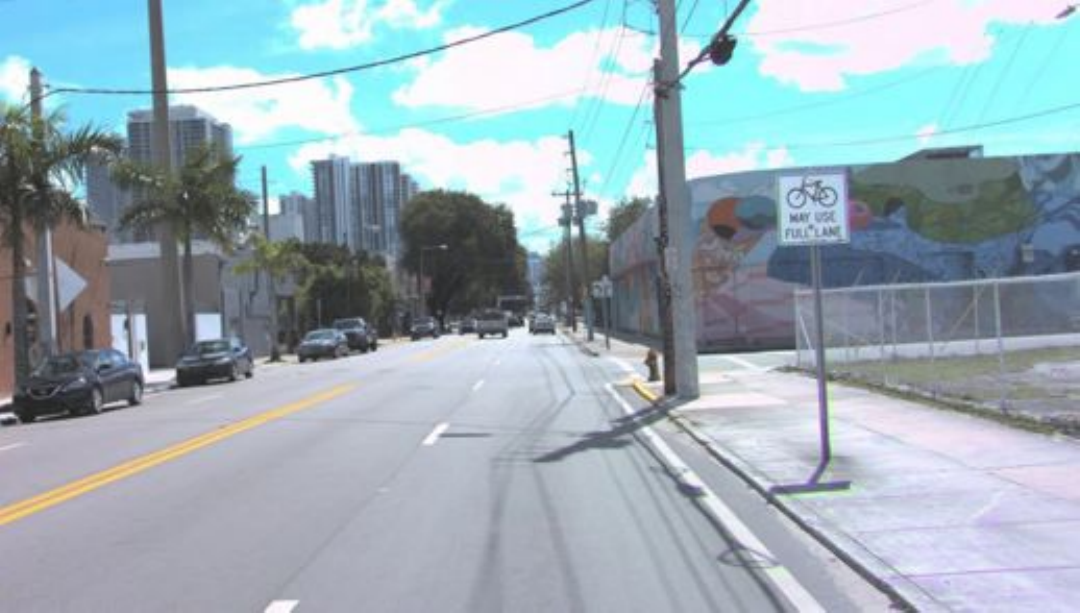} & \zssep\includegraphics[width=\zsw]{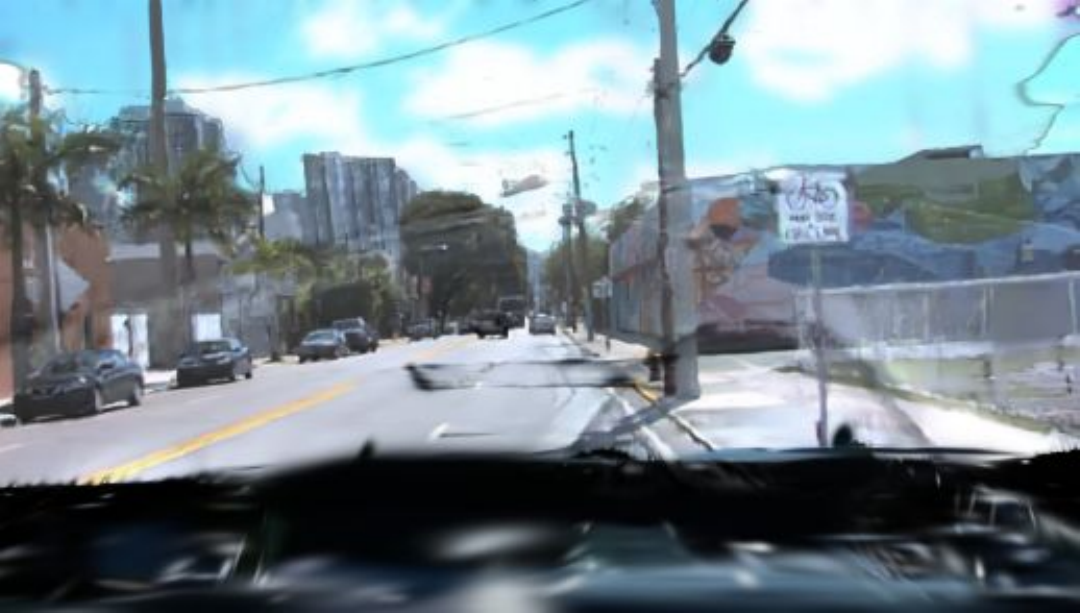} & \zssep\includegraphics[width=\zsw]{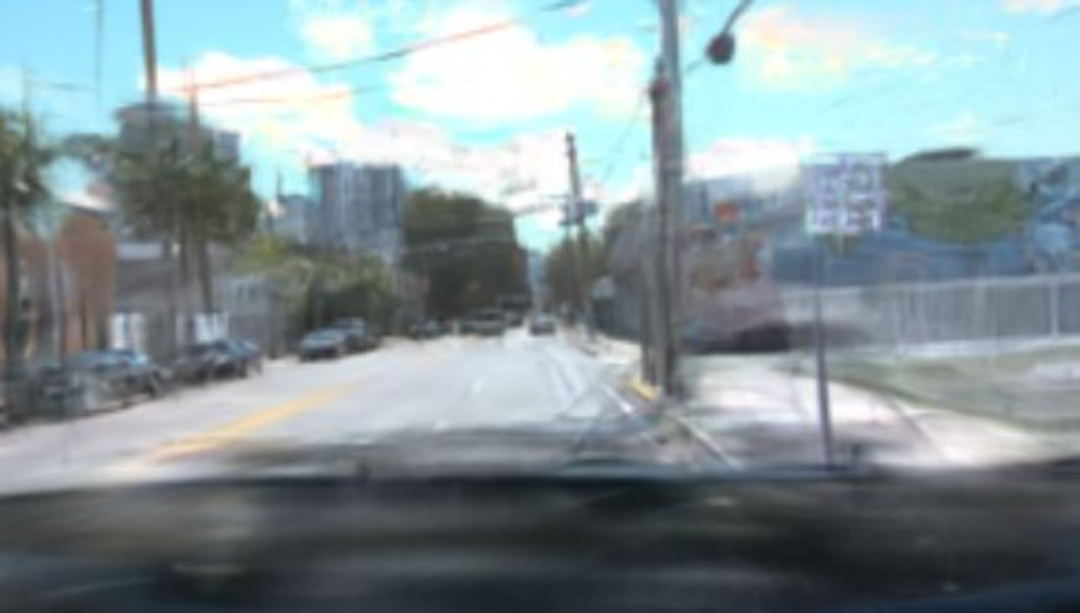} & \zssep\includegraphics[width=\zsw]{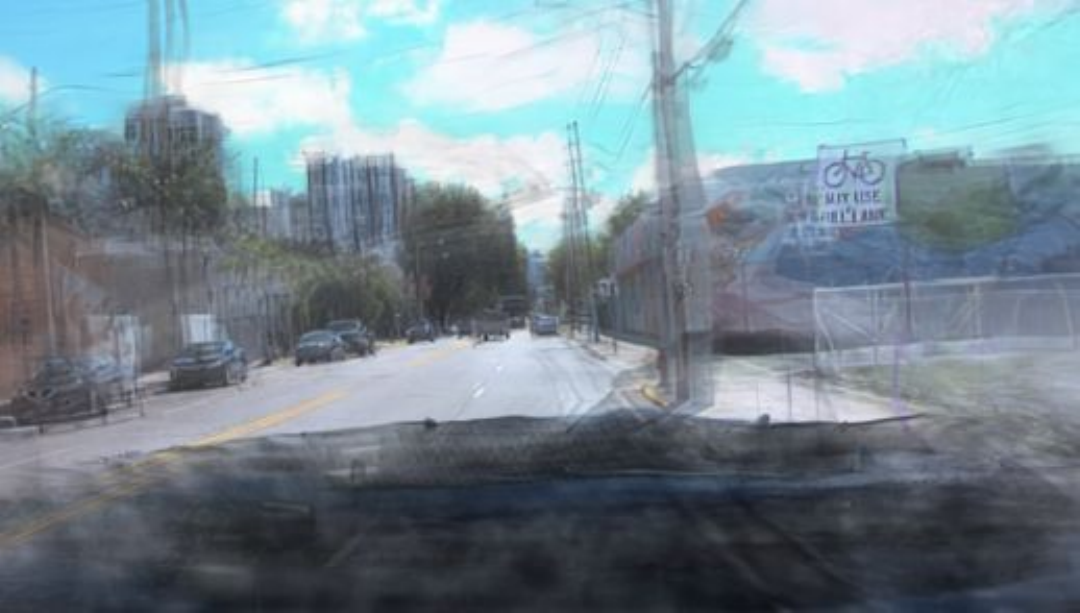} & \zssep\includegraphics[width=\zsw]{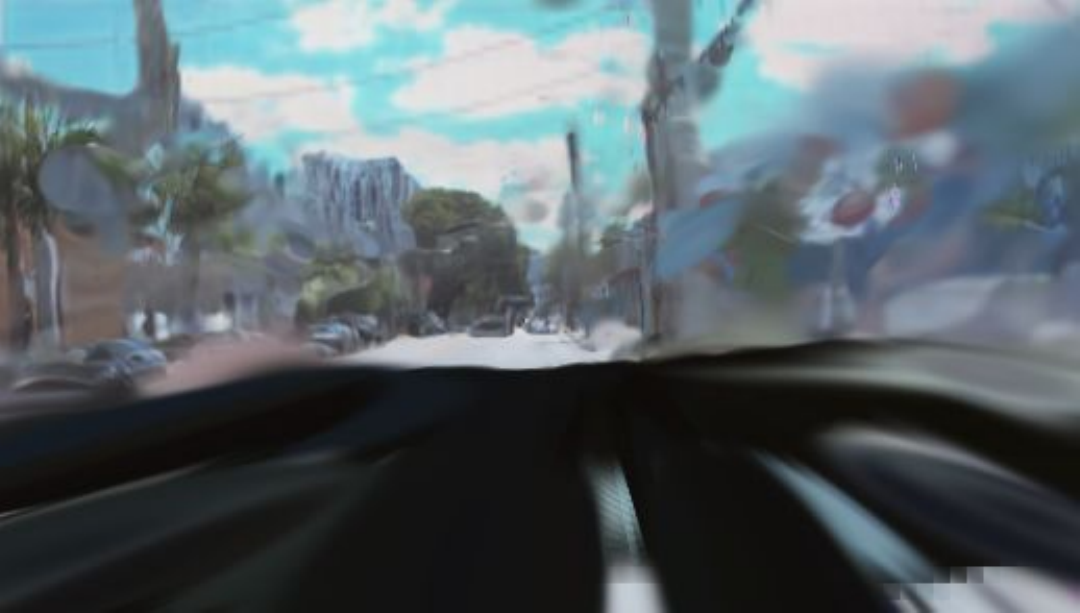} & \zssep\includegraphics[width=\zsw]{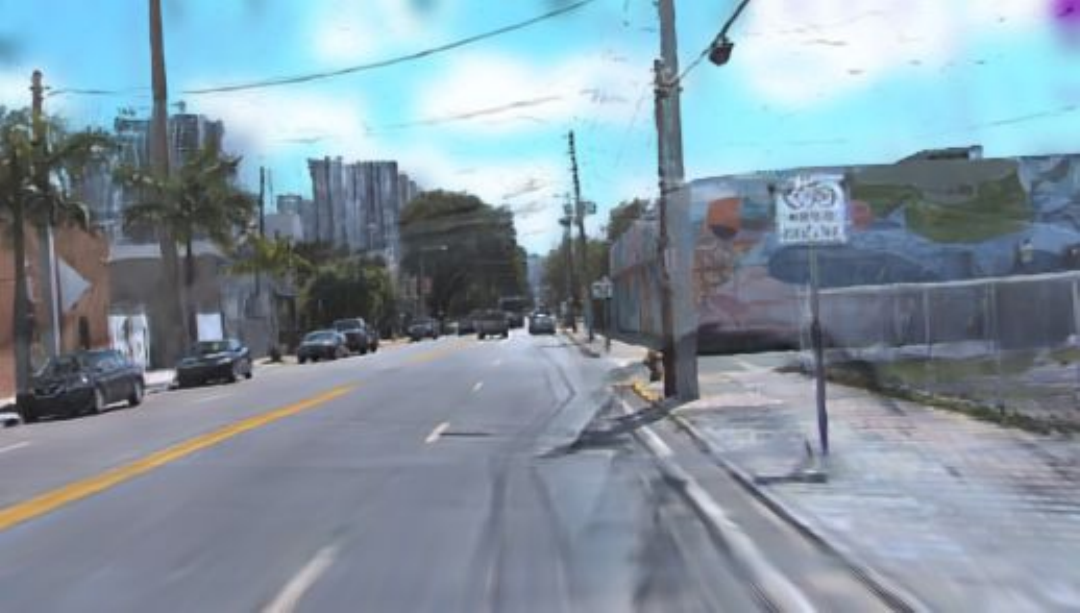} \\
 & \includegraphics[width=\zsw]{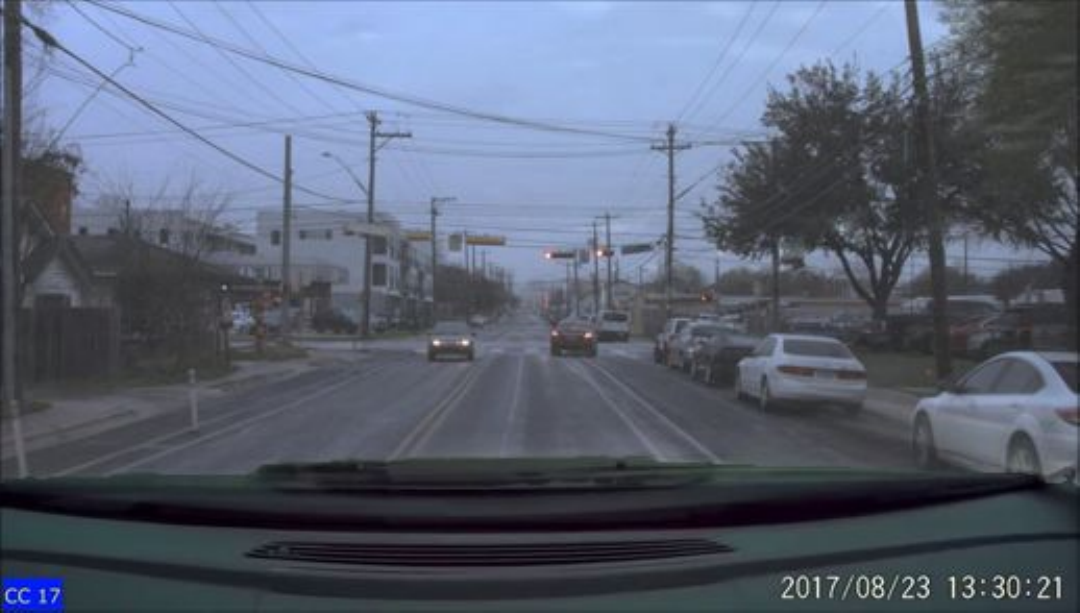} & \zssep\includegraphics[width=\zsw]{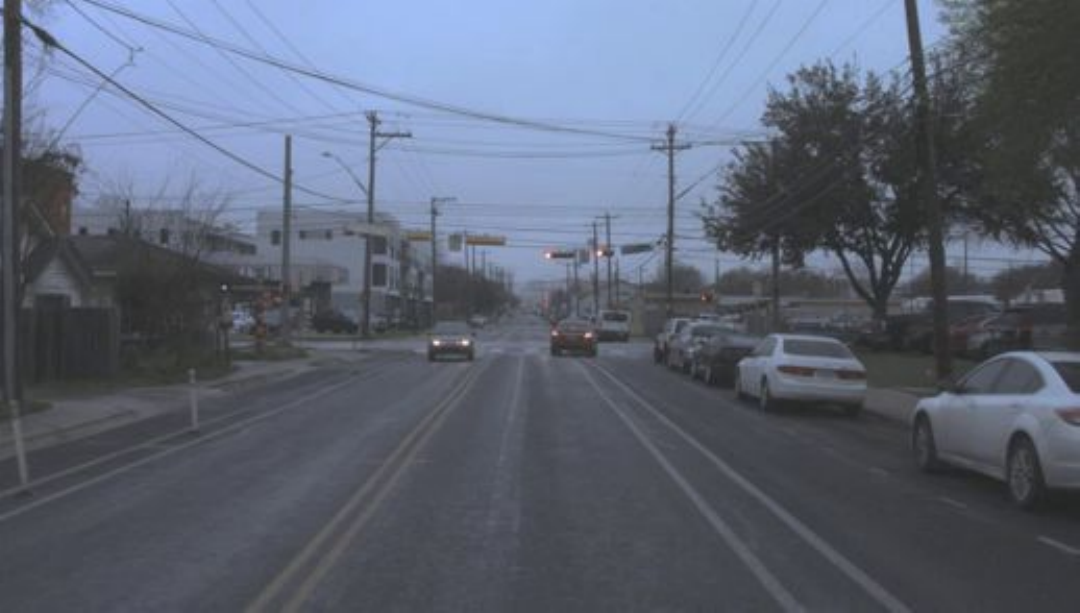} & \zssep\includegraphics[width=\zsw]{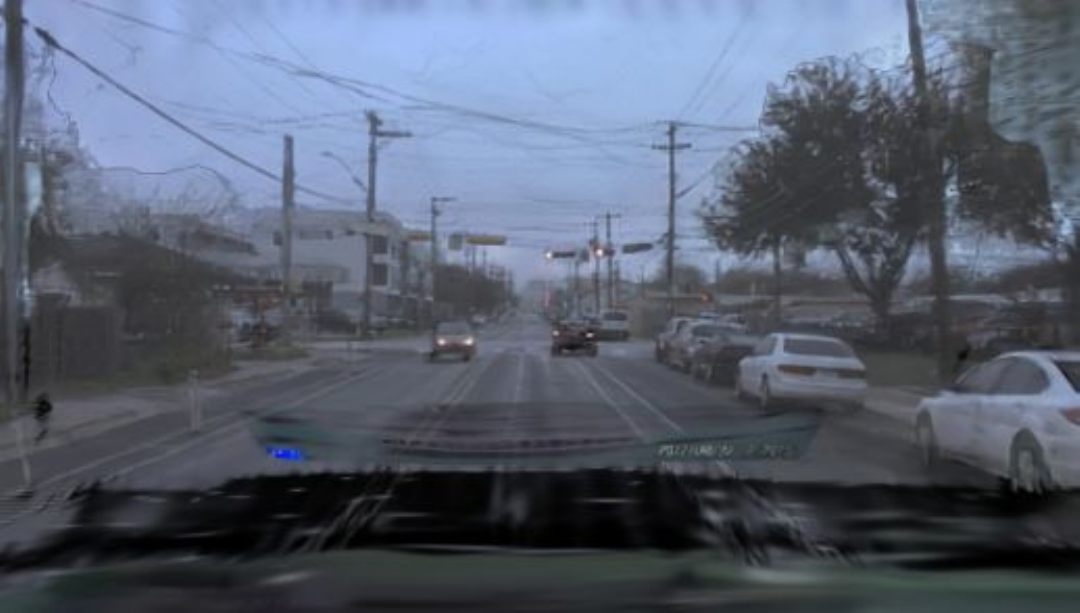} & \zssep\includegraphics[width=\zsw]{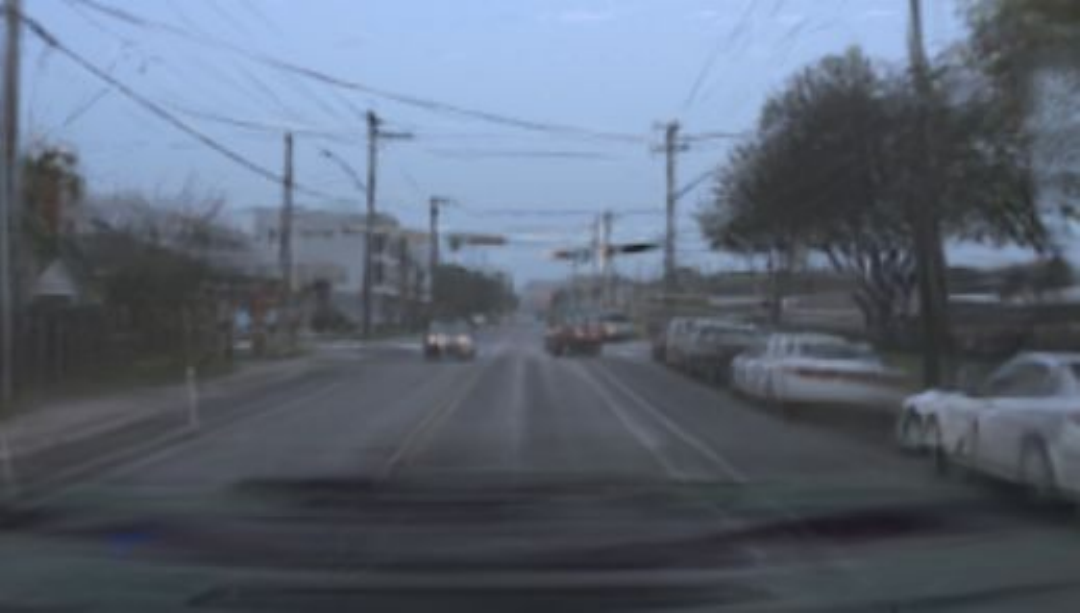} & \zssep\includegraphics[width=\zsw]{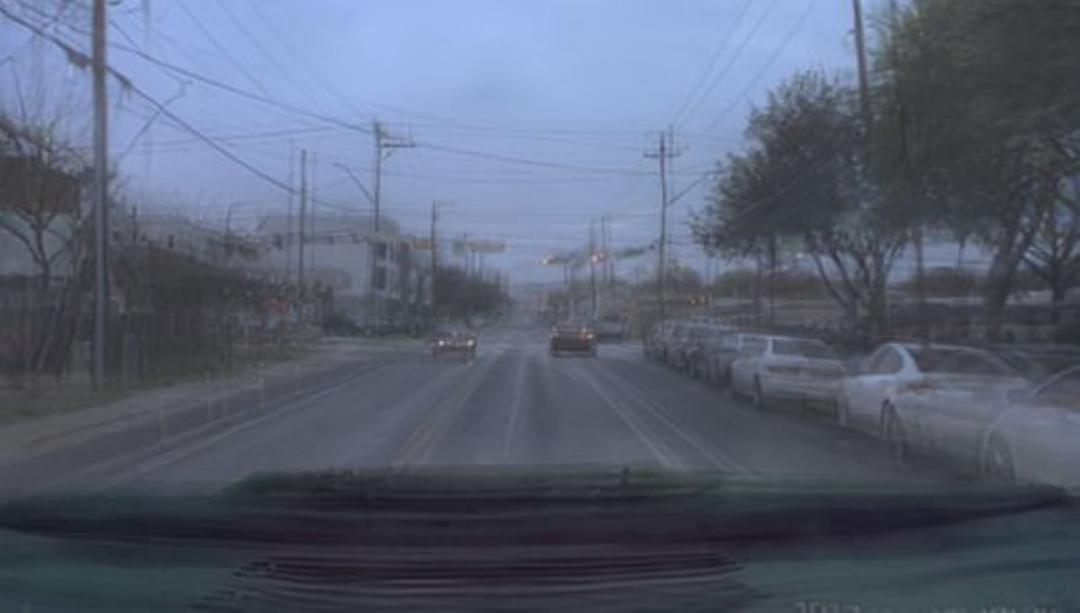} & \zssep\includegraphics[width=\zsw]{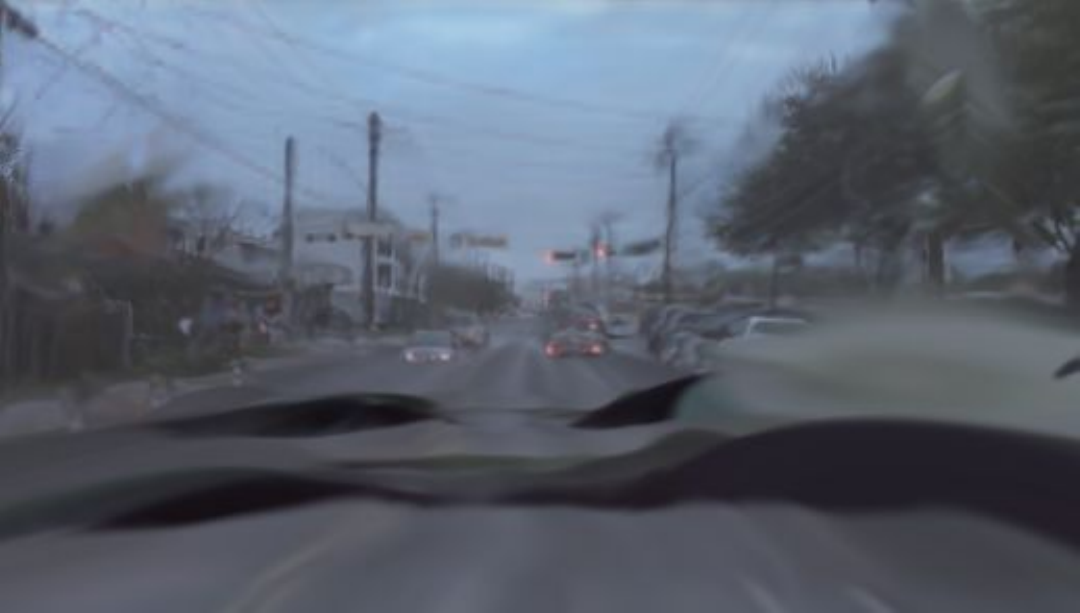} & \zssep\includegraphics[width=\zsw]{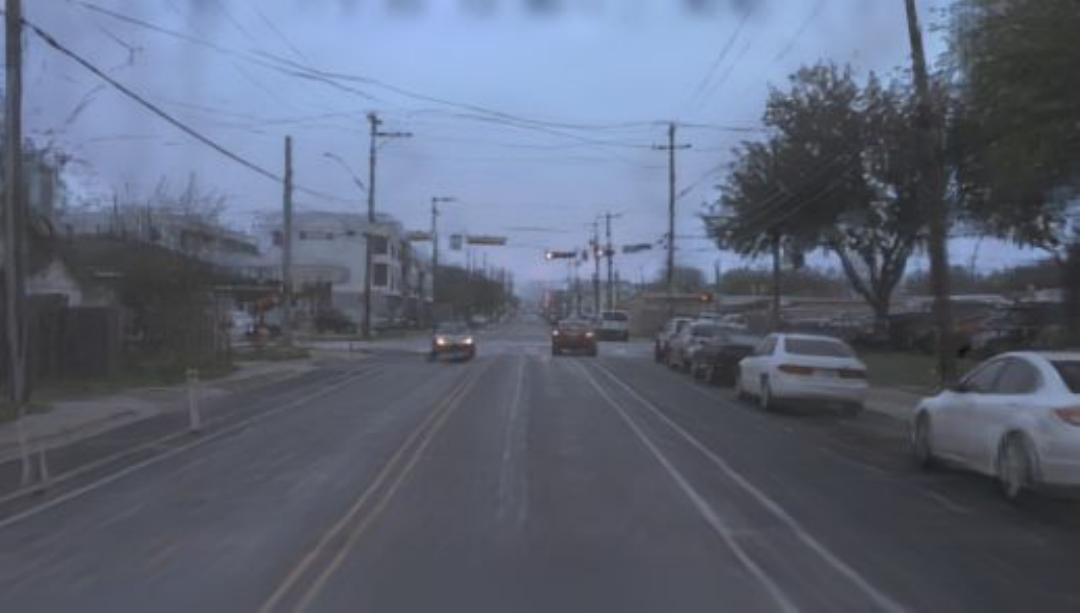} \\
\end{tabular}
\caption{\textbf{Zero-shot results on the nuScenes and Argoverse2 sources of \dataset.} Our method produces clearly better results than the baseline methods.}
\label{fig:supp_zeroshot}
\end{figure*}

\paragraph{Observability Design Ablation.} To verify the effectiveness of our observability design, we conduct an ablation with three observability configurations. All three share the other configurations and only differ in the observability that is used afterwards. The first configuration, full-frame supervision, does not use observability. Its appearance loss covers every pixel of the clean frame, so the network regresses the content behind the occluder directly. The second configuration uses the segmentation mask as observability. Every pixel under the occluder mask counts as unobserved, and nothing is propagated across frames. The third configuration is \method, which propagates observability across the input frames, a pixel under the occluder is observed if at least one frame observes its point. As shown in \cref{tab:supp_obs}, the second configuration is on par with \method in the observed region. However, in the unobserved region, it is clearly worse than \method on all metrics. Full-frame supervision is below \method on all metrics of both regions. This demonstrates the effectiveness of our observability design.

\subsection{Comparison with Inpaint-then-Reconstruct Baselines}
\label{sec:supp_cascade}
A natural alternative to \method is to remove the occluder in the images first and then run a standard reconstructor. We build two such baselines. Each of the four input frames is inpainted inside the occluder mask with LaMa~\citep{suvorov2022resolution} or with FLUX.1 Fill~\citep{flux2024}, and the completed frames are given to DGGT~\citep{chen2026dggt}. The mask is the same predicted mask that \method uses. \Cref{tab:supp_cascade} compares them with \method on the Waymo test split of \dataset. Inpainting the input frames improves DGGT on every metric, but \method still outperforms both baselines on most metrics.

\subsection{Zero-Shot Generalization}
\label{sec:supp_zeroshot}
\Cref{tab:supp_zeroshot} extends \cref{tab:zeroshot} with the metrics on the observed region $\obs$ and the unobserved region $\unobs$ of nuScenes and Argoverse2. \method is the best on every metric of both regions on both datasets. The gain is largest on $\unobs$, where \method exceeds the second-best method by more than 3\,dB in PSNR on both datasets. \Cref{fig:supp_zeroshot} shows held-out frames of both datasets. The baselines either reconstruct the hood and the dashboard as part of the scene or leave blurry and broken content in their place, while \method recovers the road behind them.


\begin{thebibliography}{60}
\providecommand{\natexlab}[1]{#1}
\providecommand{\url}[1]{\texttt{#1}}
\expandafter\ifx\csname urlstyle\endcsname\relax
  \providecommand{\doi}[1]{doi: #1}\else
  \providecommand{\doi}{doi: \begingroup \urlstyle{rm}\Url}\fi

\bibitem[Bartoccioni et~al.(2025)Bartoccioni, Ramzi, Besnier, Venkataramanan,
  Vu, et~al.]{bartoccioni2025vavim}
Florent Bartoccioni, Elias Ramzi, Victor Besnier, Shashanka Venkataramanan,
  Tuan-Hung Vu, et~al.
\newblock Vavim and vavam: Autonomous driving through video generative
  modeling.
\newblock \emph{arXiv preprint arXiv:2502.15672}, 2025.

\bibitem[Caesar et~al.(2020)Caesar, Bankiti, Lang, Vora, Liong,
  et~al.]{caesar2020nuscenes}
Holger Caesar, Varun Bankiti, Alex~H Lang, Sourabh Vora, Venice~Erin Liong,
  et~al.
\newblock nuscenes: A multimodal dataset for autonomous driving.
\newblock In \emph{CVPR}, pages 11618--11628, 2020.

\bibitem[Caesar et~al.(2022)Caesar, Kabzan, Tan, Fong, Wolff,
  et~al.]{caesar2022nuplanclosedloopmlbasedplanning}
Holger Caesar, Juraj Kabzan, Kok~Seang Tan, Whye~Kit Fong, Eric Wolff, et~al.
\newblock Nuplan: A closed-loop ml-based planning benchmark for autonomous
  vehicles, 2022.
\newblock \url{https://arxiv.org/abs/2106.11810}.

\bibitem[Carion et~al.(2026)Carion, Gustafson, Hu, Debnath, Hu,
  et~al.]{ICLR2026_e0982cbc}
Nicolas Carion, Laura Gustafson, Yuan-Ting Hu, Shoubhik Debnath, Ronghang Hu,
  et~al.
\newblock Sam 3: Segment anything with concepts.
\newblock In C.~Vondrick, B.~Hariharan, C.~Raffel, L.~Pinto, D.~Yang, and
  A.~Faust, editors, \emph{ICLR}, volume 2026, pages 138846--138923, 2026.
\newblock
  \url{https://proceedings.iclr.cc/paper_files/paper/2026/file/e0982cbc81401df3430ee1ff780dc7a2-Paper-Conference.pdf}.

\bibitem[Chen et~al.(2026{\natexlab{a}})Chen, Yang, Tan, Wang, Zhan,
  et~al.]{chen2026devil}
Canyu Chen, Yuguang Yang, Zhewen Tan, Yizhi Wang, Ruiyi Zhan, et~al.
\newblock Devil is in narrow policy: Unleashing exploration in driving vla
  models.
\newblock \emph{arXiv preprint arXiv:2603.06049}, 2026{\natexlab{a}}.

\bibitem[Chen et~al.(2026{\natexlab{b}})Chen, Liu, Li, Zeng, Zhu,
  et~al.]{chen2026physics}
Nuo Chen, Lulin Liu, Zihao Li, Ziyao Zeng, Zihao Zhu, et~al.
\newblock A physics-grounded benchmark for multi-agent dynamics in world
  models.
\newblock In \emph{ECCV}, pages 547--565, 2026{\natexlab{b}}.

\bibitem[Chen et~al.(2026{\natexlab{c}})Chen, Xiong, Chen, Li, Wang,
  et~al.]{chen2026dggt}
Xiaoxue Chen, Ziyi Xiong, Yuantao Chen, Gen Li, Nan Wang, et~al.
\newblock Dggt: Feedforward 4d reconstruction of dynamic driving scenes using
  unposed images.
\newblock In \emph{CVPR}, pages 1265--1276, 2026{\natexlab{c}}.

\bibitem[Chen et~al.(2024)Chen, Xu, Zheng, Zhuang, Pollefeys,
  et~al.]{chen2024mvsplat}
Yuedong Chen, Haofei Xu, Chuanxia Zheng, Bohan Zhuang, Marc Pollefeys, et~al.
\newblock Mvsplat: Efficient 3d gaussian splatting from sparse multi-view
  images.
\newblock In \emph{ECCV}, pages 370--386, 2024.

\bibitem[Chen et~al.(2026{\natexlab{d}})Chen, Gu, Jiang, Zhu, and
  Zhang]{chen2026periodic}
Yurui Chen, Chun Gu, Junzhe Jiang, Xiatian Zhu, and Li~Zhang.
\newblock Periodic vibration gaussian: Dynamic urban scene reconstruction and
  real-time rendering.
\newblock \emph{IJCV}, 134\penalty0 (3):\penalty0 83, 2026{\natexlab{d}}.

\bibitem[Chen et~al.(2025)Chen, Yang, Huang, De~Lutio, Martinez~Esturo,
  et~al.]{chen2025omnire}
Ziyu Chen, Jiawei Yang, Jiahui Huang, Riccardo De~Lutio, Janick
  Martinez~Esturo, et~al.
\newblock Omnire: Omni urban scene reconstruction.
\newblock In \emph{ICLR}, volume 2025, pages 85508--85527, 2025.

\bibitem[Dauner et~al.(2024)Dauner, Hallgarten, Li, Weng, Huang,
  et~al.]{NEURIPS2024_32768f7f}
Daniel Dauner, Marcel Hallgarten, Tianyu Li, Xinshuo Weng, Zhiyu Huang, et~al.
\newblock Navsim: Data-driven non-reactive autonomous vehicle simulation and
  benchmarking.
\newblock In A.~Globerson, L.~Mackey, D.~Belgrave, A.~Fan, U.~Paquet,
  J.~Tomczak, and C.~Zhang, editors, \emph{NeurIPS}, volume~37, pages
  28706--28719, 2024.
\newblock \doi{10.52202/079017-0902}.
\newblock
  \url{https://proceedings.neurips.cc/paper_files/paper/2024/file/32768f7faf1995026ef9821c696f3404-Paper-Datasets_and_Benchmarks_Track.pdf}.

\bibitem[Ding et~al.(2020)Ding, Ma, Wang, and Simoncelli]{ding2020image}
Keyan Ding, Kede Ma, Shiqi Wang, and Eero~P Simoncelli.
\newblock Image quality assessment: Unifying structure and texture similarity.
\newblock \emph{IEEE TPAMI}, 44\penalty0 (5):\penalty0 2567--2581, 2020.

\bibitem[Doh et~al.(2025)Doh, Lee, Chi, Huang, Lee, Kim, and
  Ramani]{doh2025occlusion}
Hyungjun Doh, Dong~In Lee, Seunggeun Chi, Pin-Hao Huang, Kwonjoon Lee, Sangpil
  Kim, and Karthik Ramani.
\newblock Occlusion-aware temporally consistent amodal completion for 3d
  human-object interaction reconstruction.
\newblock In \emph{ACM MM}, pages 52--61, 2025.

\bibitem[Dong et~al.(2026)Dong, Xu, Wang, Lu, Wu, et~al.]{dong2026robust}
Xiaoyun Dong, Qian Xu, Yun Wang, Yang Lu, Jen-Ming Wu, et~al.
\newblock Robust 4d driving scene reconstruction from imperfect visual priors.
\newblock \emph{arXiv e-prints}, pages arXiv--2607, 2026.

\bibitem[Dosovitskiy et~al.(2021)Dosovitskiy, Beyer, Kolesnikov, Weissenborn,
  Zhai, et~al.]{dosovitskiy2020vit}
Alexey Dosovitskiy, Lucas Beyer, Alexander Kolesnikov, Dirk Weissenborn,
  Xiaohua Zhai, et~al.
\newblock An image is worth 16x16 words: Transformers for image recognition at
  scale.
\newblock \emph{ICLR}, 2021.

\bibitem[Fang et~al.(2024)Fang, Li, Zhou, Xiao, Yu, et~al.]{fang2024abductive}
Jianwu Fang, Lei-lei Li, Junfei Zhou, Junbin Xiao, Hongkai Yu, et~al.
\newblock Abductive ego-view accident video understanding for safe driving
  perception.
\newblock In \emph{CVPR}, pages 22030--22040, 2024.

\bibitem[Gao et~al.(2026)Gao, Chen, Jiang, Liao, Shi, et~al.]{gao2026rad}
Hao Gao, Shaoyu Chen, Bo~Jiang, Bencheng Liao, Yiang Shi, et~al.
\newblock Rad: Training an end-to-end driving policy via large-scale 3dgs-based
  reinforcement learning.
\newblock \emph{NeurIPS}, 38:\penalty0 32551--32576, 2026.

\bibitem[Ghosh et~al.(2026)Ghosh, Pittaluga, Vuong, Chen, Alvarez-Padilla,
  et~al.]{ghosh2026dash2sim}
Anurag Ghosh, Francesco Pittaluga, Khiem Vuong, Angela Chen, Juan
  Alvarez-Padilla, et~al.
\newblock Dash2sim: Closed-loop driving simulation from in-the-wild dashcam
  videos.
\newblock \emph{arXiv preprint arXiv:2606.07366}, 2026.

\bibitem[Hayes et~al.(2026)Hayes, Hanson, Tu, Asthana, Zwicker,
  et~al.]{hayes2026ride}
Kevin~David Hayes, Alex Hanson, Allen Tu, Pranav Asthana, Matthias Zwicker,
  et~al.
\newblock Ride-splat: Reflection removal for in-the-wild driving environments.
\newblock \emph{arXiv preprint arXiv:2610.34632}, 2026.

\bibitem[Hu et~al.(2021)Hu, Shen, Wallis, Allen-Zhu, Li, et~al.]{hu2021lora}
Edward~J Hu, Yelong Shen, Phillip Wallis, Zeyuan Allen-Zhu, Yuanzhi Li, et~al.
\newblock Lora: Low-rank adaptation of large language models.
\newblock \emph{arXiv preprint arXiv:2106.09685}, 2021.

\bibitem[Huang et~al.(2026)Huang, Ren, Tyszkiewicz, Haefner, Shelley,
  et~al.]{huang2026instant}
Jiahui Huang, Jiawei Ren, Michal Tyszkiewicz, Bjoern Haefner, Michael Shelley,
  et~al.
\newblock Instant nurec: Feed-forward 3d gaussian reconstruction for driving
  scene simulation.
\newblock \emph{arXiv preprint arXiv:2607.14203}, 2026.

\bibitem[Kerbl et~al.(2023)Kerbl, Kopanas, Leimk{\"u}hler, Drettakis,
  et~al.]{kerbl20233d}
Bernhard Kerbl, Georgios Kopanas, Thomas Leimk{\"u}hler, George Drettakis,
  et~al.
\newblock 3d gaussian splatting for real-time radiance field rendering.
\newblock \emph{ACM Trans. Graph.}, 42\penalty0 (4):\penalty0 139--1, 2023.

\bibitem[Kulhanek et~al.(2024)Kulhanek, Peng, Kukelova, Pollefeys, and
  Sattler]{kulhanek2024wildgaussians3dgaussiansplatting}
Jonas Kulhanek, Songyou Peng, Zuzana Kukelova, Marc Pollefeys, and Torsten
  Sattler.
\newblock Wildgaussians: 3d gaussian splatting in the wild, 2024.
\newblock \url{https://arxiv.org/abs/2407.08447}.

\bibitem[Labs(2024)]{flux2024}
Black~Forest Labs.
\newblock Flux.
\newblock \url{https://github.com/black-forest-labs/flux}, 2024.

\bibitem[Labs et~al.(2025)Labs, Batifol, Blattmann, Boesel, Consul,
  et~al.]{labs2025flux1kontextflowmatching}
Black~Forest Labs, Stephen Batifol, Andreas Blattmann, Frederic Boesel, Saksham
  Consul, et~al.
\newblock Flux.1 kontext: Flow matching for in-context image generation and
  editing in latent space, 2025.
\newblock \url{https://arxiv.org/abs/2506.15742}.

\bibitem[Li et~al.(2025)Li, Xiong, Guo, Li, Yan, et~al.]{xiong2026recogdrive}
Yongkang Li, Kaixin Xiong, Xiangyu Guo, Fang Li, Sixu Yan, et~al.
\newblock Recogdrive: A reinforced cognitive framework for end-to-end
  autonomous driving, 2025.
\newblock \url{https://arxiv.org/abs/2506.08052}.

\bibitem[Lin et~al.(2025)Lin, Chen, Liew, Chen, Li, et~al.]{lin2025depth}
Haotong Lin, Sili Chen, Junhao Liew, Donny~Y Chen, Zhenyu Li, et~al.
\newblock Depth anything 3: Recovering the visual space from any views.
\newblock \emph{arXiv preprint arXiv:2511.10647}, 2025.

\bibitem[Liu et~al.(2026)Liu, Chen, Wang, Liu, Cong,
  et~al.]{liu2026openlongtail}
Lulin Liu, Nuo Chen, Yan Wang, Bangya Liu, Wenyan Cong, et~al.
\newblock Openlongtail: Generative scaling of long-tail driving data.
\newblock \emph{arXiv preprint arXiv:2607.09655}, 2026.

\bibitem[Lu et~al.(2026)Lu, Xu, Zheng, Zhang, Zhan, et~al.]{lu2026drivingrecon}
Hao Lu, Tianshuo Xu, Wenzhao Zheng, Yunpeng Zhang, Wei Zhan, et~al.
\newblock Drivingrecon: Large 4d gaussian reconstruction model for autonomous
  driving.
\newblock \emph{NeurIPS}, 38:\penalty0 167933--167952, 2026.

\bibitem[Martin-Brualla et~al.(2021)Martin-Brualla, Radwan, Sajjadi, Barron,
  Dosovitskiy, et~al.]{9578784}
Ricardo Martin-Brualla, Noha Radwan, Mehdi S.~M. Sajjadi, Jonathan~T. Barron,
  Alexey Dosovitskiy, et~al.
\newblock Nerf in the wild: Neural radiance fields for unconstrained photo
  collections.
\newblock In \emph{CVPR}, pages 7206--7215, 2021.
\newblock \doi{10.1109/CVPR46437.2021.00713}.

\bibitem[NVIDIA et~al.(2025)NVIDIA, de~Lutio, Fidler, Cobo, Gojcic,
  et~al.]{nvidia2025alpasim}
Y~Cao NVIDIA, R~de~Lutio, S~Fidler, GG~Cobo, Z~Gojcic, et~al.
\newblock Alpasim: A modular, lightweight, and data-driven research simulator
  for autonomous driving, 2025.

\bibitem[{NVIDIA Corporation}(2025)]{physicalai_av}
{NVIDIA Corporation}.
\newblock {PhysicalAI-Autonomous-Vehicles}: {NVIDIA} physical {AI} autonomous
  vehicles dataset.
\newblock
  \url{https://huggingface.co/datasets/nvidia/PhysicalAI-Autonomous-Vehicles},
  2025.
\newblock Version 25.10.

\bibitem[Overdulve et~al.(2026)Overdulve, Jorissen, and
  Michiels]{overdulve2026ssa}
Kristof Overdulve, Lode Jorissen, and Nick Michiels.
\newblock Ssa-3dgs: Unsupervised removal of screen-space artifacts for 3d
  gaussian splatting.
\newblock \emph{arXiv preprint arXiv:2607.05598}, 2026.

\bibitem[Qu et~al.(2026)Qu, Dai, Li, Wang, Shen, Zhang, and Cao]{qu2026deocc}
Yansong Qu, Shaohui Dai, Xinyang Li, Yuze Wang, You Shen, Shengchuan Zhang, and
  Liujuan Cao.
\newblock Deocc-1-to-3: 3d de-occlusion from a single image via self-supervised
  multi-view diffusion.
\newblock In \emph{AAAI}, volume~40, pages 8677--8685, 2026.

\bibitem[{Qwen Team}(2026)]{qwen35blog}
{Qwen Team}.
\newblock Qwen3.5: Towards native multimodal agents.
\newblock \url{https://qwen.ai/blog?id=qwen3.5}, February 2026.

\bibitem[Sabour et~al.(2023)Sabour, Vora, Duckworth, Krasin, Fleet,
  et~al.]{10204699}
Sara Sabour, Suhani Vora, Daniel Duckworth, Ivan Krasin, David~J. Fleet, et~al.
\newblock Robustnerf: Ignoring distractors with robust losses.
\newblock In \emph{CVPR}, pages 20626--20636, 2023.
\newblock \doi{10.1109/CVPR52729.2023.01976}.

\bibitem[Sabour et~al.(2025)Sabour, Goli, Kopanas, Matthews, Lagun,
  et~al.]{10.1145/3727143}
Sara Sabour, Lily Goli, George Kopanas, Mark Matthews, Dmitry Lagun, et~al.
\newblock Spotlesssplats: Ignoring distractors in 3d gaussian splatting.
\newblock \emph{ACM Trans. Graph.}, 44\penalty0 (2), April 2025.
\newblock ISSN 0730-0301.
\newblock \doi{10.1145/3727143}.
\newblock \url{https://doi.org/10.1145/3727143}.

\bibitem[Sun et~al.(2020)Sun, Kretzschmar, Dotiwalla, Chouard, Patnaik,
  et~al.]{sun2020scalability}
Pei Sun, Henrik Kretzschmar, Xerxes Dotiwalla, Aurelien Chouard, Vijaysai
  Patnaik, et~al.
\newblock Scalability in perception for autonomous driving: Waymo open dataset.
\newblock In \emph{CVPR}, pages 2443--2451, 2020.

\bibitem[Suvorov et~al.(2022)Suvorov, Logacheva, Mashikhin, Remizova, Ashukha,
  Silvestrov, Kong, Goka, Park, and Lempitsky]{suvorov2022resolution}
Roman Suvorov, Elizaveta Logacheva, Anton Mashikhin, Anastasia Remizova,
  Arsenii Ashukha, Aleksei Silvestrov, Naejin Kong, Harshith Goka, Kiwoong
  Park, and Victor Lempitsky.
\newblock Resolution-robust large mask inpainting with fourier convolutions.
\newblock In \emph{WACV}, pages 2149--2159, 2022.

\bibitem[Tonderski et~al.(2024)Tonderski, Lindström, Hess, Ljungbergh,
  Svensson, et~al.]{10657387}
Adam Tonderski, Carl Lindström, Georg Hess, William Ljungbergh, Lennart
  Svensson, et~al.
\newblock Neurad: Neural rendering for autonomous driving.
\newblock In \emph{CVPR}, pages 14895--14904, 2024.
\newblock \doi{10.1109/CVPR52733.2024.01411}.

\bibitem[Wang et~al.(2025{\natexlab{a}})Wang, Chen, Karaev, Vedaldi, Rupprecht,
  et~al.]{wang2025vggt}
Jianyuan Wang, Minghao Chen, Nikita Karaev, Andrea Vedaldi, Christian
  Rupprecht, et~al.
\newblock Vggt: Visual geometry grounded transformer.
\newblock In \emph{CVPR}, pages 5294--5306, 2025{\natexlab{a}}.

\bibitem[Wang et~al.(2024{\natexlab{a}})Wang, Cheng, Lei, Wang, Yin,
  et~al.]{wang2024dc}
Linhan Wang, Kai Cheng, Shuo Lei, Shengkun Wang, Wei Yin, et~al.
\newblock Dc-gaussian: Improving 3d gaussian splatting for reflective dash cam
  videos.
\newblock \emph{NeurIPS}, 37:\penalty0 99898--99920, 2024{\natexlab{a}}.

\bibitem[Wang et~al.(2024{\natexlab{b}})Wang, Leroy, Cabon, Chidlovskii, and
  Revaud]{wang2024dust3r}
Shuzhe Wang, Vincent Leroy, Yohann Cabon, Boris Chidlovskii, and Jerome Revaud.
\newblock Dust3r: Geometric 3d vision made easy.
\newblock In \emph{CVPR}, pages 20697--20709, 2024{\natexlab{b}}.

\bibitem[Wang et~al.(2025{\natexlab{b}})Wang, Luo, Bai, Cao, Che,
  et~al.]{wang2025alpamayo}
Yan Wang, Wenjie Luo, Junjie Bai, Yulong Cao, Tong Che, et~al.
\newblock Alpamayo-r1: Bridging reasoning and action prediction for
  generalizable autonomous driving in the long tail.
\newblock \emph{arXiv preprint arXiv:2511.00088}, 2025{\natexlab{b}}.

\bibitem[Wang et~al.(2025{\natexlab{c}})Wang, Klasson, Turkulainen, Wang,
  Kannala, et~al.]{wang2025desplat}
Yihao Wang, Marcus Klasson, Matias Turkulainen, Shuzhe Wang, Juho Kannala,
  et~al.
\newblock Desplat: Decomposed gaussian splatting for distractor-free rendering.
\newblock In \emph{CVPR}, pages 722--732, 2025{\natexlab{c}}.

\bibitem[Wang et~al.(2004)Wang, Bovik, Sheikh, and Simoncelli]{1284395}
Zhou Wang, A.C. Bovik, H.R. Sheikh, and E.P. Simoncelli.
\newblock Image quality assessment: from error visibility to structural
  similarity.
\newblock \emph{IEEE TIP}, 13\penalty0 (4):\penalty0 600--612, 2004.
\newblock \doi{10.1109/TIP.2003.819861}.

\bibitem[Wilson et~al.(2023)Wilson, Qi, Agarwal, Lambert, Singh,
  et~al.]{wilson2023argoverse}
Benjamin Wilson, William Qi, Tanmay Agarwal, John Lambert, Jagjeet Singh,
  et~al.
\newblock Argoverse 2: Next generation datasets for self-driving perception and
  forecasting.
\newblock \emph{arXiv preprint arXiv:2301.00493}, 2023.

\bibitem[Wu et~al.(2024)Wu, Yi, Fang, Xie, Zhang, et~al.]{wu20244d}
Guanjun Wu, Taoran Yi, Jiemin Fang, Lingxi Xie, Xiaopeng Zhang, et~al.
\newblock 4d gaussian splatting for real-time dynamic scene rendering.
\newblock In \emph{CVPR}, pages 20310--20320, 2024.

\bibitem[Wu et~al.(2025)Wu, Zheng, Guan, Vedaldi, and Cham]{wu2025amodal3r}
Tianhao Wu, Chuanxia Zheng, Frank Guan, Andrea Vedaldi, and Tat-Jen Cham.
\newblock Amodal3r: Amodal 3d reconstruction from occluded 2d images.
\newblock In \emph{ICCV}, pages 9181--9193. IEEE, 2025.

\bibitem[Xiao et~al.(2021)Xiao, Shao, Hao, Zhang, Chai, et~al.]{9565009}
Pengchuan Xiao, Zhenlei Shao, Steven Hao, Zishuo Zhang, Xiaolin Chai, et~al.
\newblock Pandaset: Advanced sensor suite dataset for autonomous driving.
\newblock In \emph{ITSC}, pages 3095--3101, 2021.
\newblock \doi{10.1109/ITSC48978.2021.9565009}.

\bibitem[Xie et~al.(2021)Xie, Wang, Yu, Anandkumar, Alvarez,
  et~al.]{xie2021segformer}
Enze Xie, Wenhai Wang, Zhiding Yu, Anima Anandkumar, Jose~M Alvarez, et~al.
\newblock Segformer: Simple and efficient design for semantic segmentation with
  transformers.
\newblock \emph{NeurIPS}, 34:\penalty0 12077--12090, 2021.

\bibitem[Yan et~al.(2024)Yan, Lin, Zhou, Wang, Sun, et~al.]{yan2024street}
Yunzhi Yan, Haotong Lin, Chenxu Zhou, Weijie Wang, Haiyang Sun, et~al.
\newblock Street gaussians: Modeling dynamic urban scenes with gaussian
  splatting.
\newblock In \emph{ECCV}, pages 156--173, 2024.

\bibitem[Yang et~al.(2025)Yang, Huang, Ivanovic, Chen, Wang,
  et~al.]{yang2025storm}
Jiawei Yang, Jiahui Huang, Boris Ivanovic, Yuxiao Chen, Yan Wang, et~al.
\newblock Storm: Spatio-temporal reconstruction model for large-scale outdoor
  scenes.
\newblock In \emph{ICLR}, volume 2025, pages 50446--50465, 2025.

\bibitem[Yang et~al.(2023)Yang, Chen, Wang, Manivasagam, Ma,
  et~al.]{yang2023unisim}
Ze~Yang, Yun Chen, Jingkang Wang, Sivabalan Manivasagam, Wei-Chiu Ma, et~al.
\newblock Unisim: A neural closed-loop sensor simulator.
\newblock In \emph{CVPR}, pages 1389--1399, 2023.

\bibitem[Yang et~al.(2024)Yang, Gao, Zhou, Jiao, Zhang,
  et~al.]{yang2024deformable}
Ziyi Yang, Xinyu Gao, Wen Zhou, Shaohui Jiao, Yuqing Zhang, et~al.
\newblock Deformable 3d gaussians for high-fidelity monocular dynamic scene
  reconstruction.
\newblock In \emph{CVPR}, pages 20331--20341, 2024.

\bibitem[Yu et~al.(2020)Yu, Chen, Wang, Xian, Chen, et~al.]{yu2020bdd100k}
Fisher Yu, Haofeng Chen, Xin Wang, Wenqi Xian, Yingying Chen, et~al.
\newblock Bdd100k: A diverse driving dataset for heterogeneous multitask
  learning.
\newblock In \emph{CVPR}, pages 2633--2642, 2020.

\bibitem[Zhang et~al.(2018)Zhang, Isola, Efros, Shechtman, and
  Wang]{zhang2018unreasonable}
Richard Zhang, Phillip Isola, Alexei~A Efros, Eli Shechtman, and Oliver Wang.
\newblock The unreasonable effectiveness of deep features as a perceptual
  metric.
\newblock In \emph{CVPR}, pages 586--595, 2018.

\bibitem[Zhao et~al.(2026)Zhao, Zhou, Xu, Sun, Zhou, et~al.]{zhao2026simwam}
Zongchuang Zhao, Xin Zhou, Tianyang Xu, Zhengyang Sun, Kaixuan Zhou, et~al.
\newblock Simwam: A simple world action model for end-to-end autonomous
  driving.
\newblock \emph{arXiv preprint arXiv:2608.07468}, 2026.

\bibitem[Zhou et~al.(2025)Zhou, Lin, Wang, Lu, Bai, et~al.]{zhou2025hugsim}
Hongyu Zhou, Longzhong Lin, Jiabao Wang, Yichong Lu, Dongfeng Bai, et~al.
\newblock Hugsim: A real-time, photo-realistic and closed-loop simulator for
  autonomous driving.
\newblock \emph{IEEE TPAMI}, 2025.

\bibitem[Zhou et~al.(2024)Zhou, Lin, Shan, Wang, Sun,
  et~al.]{zhou2024drivinggaussian}
Xiaoyu Zhou, Zhiwei Lin, Xiaojun Shan, Yongtao Wang, Deqing Sun, et~al.
\newblock Drivinggaussian: Composite gaussian splatting for surrounding dynamic
  autonomous driving scenes.
\newblock In \emph{CVPR}, pages 21634--21643, 2024.

\end{thebibliography}
\end{document}